%% file: main.tex
\documentclass[fleqn,10pt]{wlscirep}
\usepackage[utf8]{inputenc}
\usepackage[T1]{fontenc}
\usepackage{lineno}
\usepackage{amsmath}
\usepackage{amssymb}

\usepackage{subfiles}
\usepackage{hyperref}
\usepackage{xurl}
\usepackage[most]{tcolorbox}
\usepackage{tabularx}
\usepackage{algorithm}
\usepackage{algpseudocode}

\usepackage[most]{tcolorbox}
\tcbuselibrary{breakable,listings}
\usepackage{xcolor}
\usepackage{enumitem}

\usepackage{listings}
\usepackage{xcolor}

\usepackage{newfloat}
\usepackage{caption}
\usepackage[normalem]{ulem}
\definecolor{revblue}{RGB}{89, 151, 198}
\newcommand{\revadd}[1]{\textcolor{revblue}{#1}}

\usepackage[table]{xcolor}
\usepackage{graphicx}
\usepackage{multirow}
\usepackage{makecell}
\usepackage{booktabs}
\usepackage{fontawesome5}

\newcommand{\scenarioicon}[2]{%
    \makebox[1.5em][c]{\textcolor{#1}{\faIcon{#2}}}%
}

\DeclareFloatingEnvironment[
    fileext=lop,
    listname={List of Prompts},
    name=Prompt,
    placement=tbp
]{prompt}

\AtEndEnvironment{prompt}{\vspace{-8pt}}

\lstdefinestyle{jsonstyle}{
    basicstyle=\ttfamily\footnotesize,
    backgroundcolor=\color{white},
    frame=single,
    rulecolor=\color{gray!45},
    frameround=tttt,
    xleftmargin=0.5em,
    xrightmargin=0.5em,
    aboveskip=0.4em,
    belowskip=0.4em,
    columns=fullflexible,
    keepspaces=true,
    showstringspaces=false,
    breaklines=true
}

\title{Coordinated Participatory Sensing in Cities through Large Language Model Agents}

\author[1]{Xusen Guo}
\author[1]{Mingxing Peng}
\author[2]{Hai Yang}
\author[3]{Fan Zhang}
\author[4]{Flora Salim}
\author[1]{Jun Ma}
\author[1,*]{Yuxuan Liang}

\affil[1]{Intelligent Transportation Thrust, The Hong Kong University of Science and Technology (Guangzhou), China}
\affil[2]{Department of Civil and Environmental Engineering, The Hong Kong University of Science and Technology, Hong Kong, China}
\affil[3]{School of Earth and Space Sciences, Peking University, China}
\affil[4]{School of Computer Science and Engineering, University of New South Wales, Sydney, Australia}

\affil[*]{corresponding author: yuxuanliang@hkust-gz.edu.cn}

\begin{abstract} 
Participatory sensing can extend urban observation beyond fixed monitoring infrastructure, but coordinating sensing needs with distributed participant mobility under changing urban conditions remains challenging. We present CoSense, a framework for participatory sensing in cities, using role-specific large language model (LLM) agents to coordinate route generation, participant recruitment, and plan adaptation under explicit mobility and environmental constraints. We evaluate CoSense in mobility-grounded simulations using vehicle and bicycle-sharing data from five cities. Across three task scales, the framework improves coverage utility by 6.8--16.9\% over comparison methods, with clearer gains in medium and large settings. Cross-city analyses indicate spatial coverage gains depend on available mobility opportunities, while repeated-task experiments reveal differences between recruitment balance and participant travel burden. CoSense also adapts feasible sensing plans to changing participant availability, route constraints and sensing priorities. These results suggest that LLM-agent coordination can support responsive participatory sensing by aligning system-level objectives with heterogeneous participant mobility.
\\

\end{abstract}

\begin{document}

\flushbottom
\maketitle

\rfoot{\small\sffamily\bfseries\thepage/\pageref{LastMainPage}}


\section{Introduction} 
\label{sec1}

Modern cities generate heterogeneous data streams on mobility, air quality, energy use, and broader
urban dynamics~\cite{gonzalez2008understanding,song2010limits,tsybina2025smart,weng2024will}.
The value of urban sensing, however, lies not only in how much data are collected but also in
\emph{where} and \emph{when} observations are
made~\cite{fraisl2022citizen,gallotti2024distorted,xu2025using}. Measurements concentrated in
well-connected or frequently visited areas can leave other places under-observed, which can hide
local differences in mobility, environmental exposure, and infrastructure conditions and bias
our understanding of urban systems~\cite{desouza2021distribution,gallotti2024distorted,xu2025using,brazil2022environmental}.
Existing methods struggle to balance reach and detail, e.g., stationary monitors capture continuous
data only at fixed spots, while remote sensing misses fine-grained
activity~\cite{desouza2021distribution,bagkis2025evolving,weng2024will,zhang2025mobilecrowd}.
\textbf{Participatory sensing (PS)} can complement these systems by embedding data collection in
the everyday mobility of people and vehicles, extending observations to places that fixed
infrastructures cannot economically
cover~\cite{lane2008urban,calabrese2014urban,ji2016urban,fraisl2022citizen,zhang2025mobilecrowd}.

\begin{figure}
	\centering
	\includegraphics[trim={0.45cm 4.5cm 0.5cm 3.5cm}, clip, width=\linewidth]{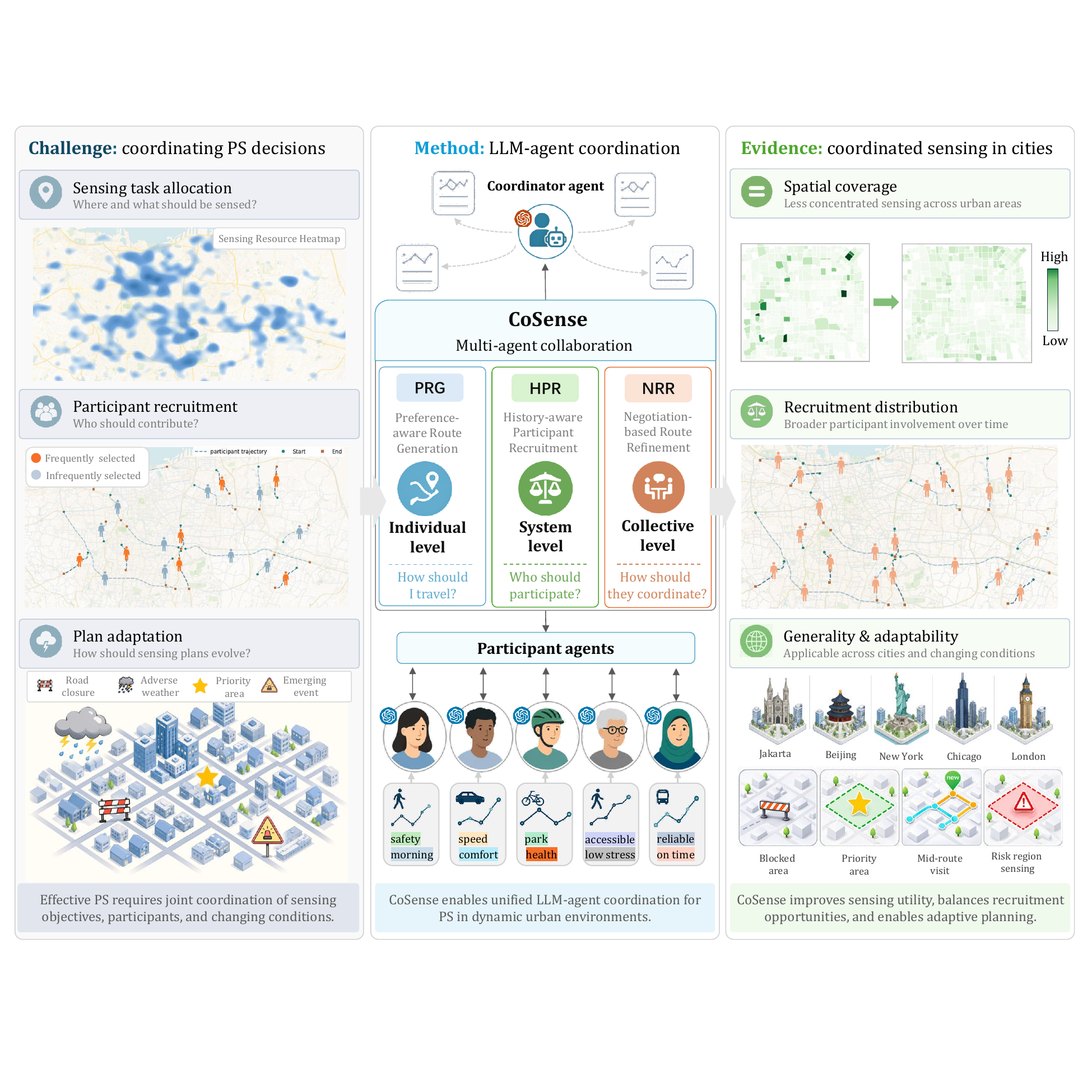} 
	\caption{
		\textbf{Coordination challenges in participatory sensing, our proposed CoSense framework,
		and evaluation evidence.} Left, participatory sensing requires interdependent decisions
		about where and what to sense, who should contribute and how plans should adapt as
		conditions change. Middle, CoSense links a coordinator agent with role-specific participant
		agents through preference-aware route generation, history-aware participant recruitment and
		negotiation-based route refinement. These interactions align sensing needs with distributed
		participant capabilities as urban conditions and sensing requirements evolve. Right, 
        mobility-grounded simulations across five cities show improved sensing utility, 
        broader spatial coverage in several cities, more balanced recruitment across tasks, 
        and adaptability to changing conditions.
	}
	\label{fig:framework}
\end{figure}

The flexibility that allows PS to extend urban observation also turns sensing into a coordination
problem spanning three interdependent decisions (Figure~\ref{fig:framework}). The first decision,
\emph{Sensing task allocation}, determines where and what to sense since information needs vary
across cities and regions~\cite{chon2013understanding,fraisl2022citizen}.
\emph{Participant recruitment} concerns who should contribute given differences in availability 
and mobility constraints~\cite{reddy2010recruitment,zhang2014crowdrecruiter,luo2012fairness,zhao2014fair},
as well as heterogeneous route preferences even for the same origin and destination~\cite{broach2012cyclists,lima2016understanding}.
\emph{Plan adaptation} decides how sensing assignments should be revised as priorities shift or
urban conditions are disrupted, for example by temporary road
closures~\cite{capponi2019survey,zheng2017mechanism,Guo2025AgentSenseLE}. Decisions in one
dimension can reshape the others. Directing effort towards less observed locations may require
participants to deviate from their preferred routes, while recruiting those who offer the greatest
immediate gains can lead to repeated reliance on the same contributors. Revising a route can, in
turn, alter both its sensing value and its feasibility. Effective PS therefore requires more than
optimizing each decision in isolation. It requires a mechanism that can align system-level sensing
objectives with distributed participant capabilities as sensing tasks unfold.

Existing PS methods are typically specialized for particular decisions and formalized objectives. 
Task allocation methods optimize quantities such as spatio-temporal coverage, detour cost or
budget efficiency~\cite{ji2016urban,wang2024urban,colarusso2026mobile,ji2023survey}.
Beyond task allocation, related studies have separately incorporated participant preferences ~\cite{chen2018survey,wu2021finegrained}, recruitment considerations 
~\cite{zhang2016incentives,liu2020fair} or adaptation to changing conditions~\cite{capponi2019survey,zheng2017mechanism}. 
Though these methods provide important foundations, they typically formulate each decision separately 
using predefined objectives and task representations~\cite{capponi2019survey,chen2018survey,ji2023survey}.
Accommodating new participant constraints or sensing priorities may require changes to individual formulations, 
making it difficult to coordinate interdependent decisions as tasks evolve. Recent advances in LLM agents 
offer two complementary capabilities: \emph{semantic interpretation} of heterogeneous sensing requirements and 
participant constraints, and \emph{interactive coordination} through the exchange and revision of 
proposals~\cite{brown2020language,guo2025_deepseekr1,Park2023GenerativeAI, hong2024metagpt,kim2026collaboration}.
AgentSense~\cite{Guo2025AgentSenseLE} first  explored LLM agents in participatory sensing, adapting sensing assignments 
generated by conventional planners in response to dynamic disturbances. Building on this, we investigate how
participant-level route planning can be coordinated with system-level sensing priorities across repeated and evolving tasks.
Specifically, we ask: \emph{how can participatory sensing in cities coordinate distributed participant mobility with evolving sensing
needs, and when does such coordination become most beneficial?}

To investigate this question, we develop \textbf{CoSense}, a framework that integrates LLM-based reasoning and 
interaction with conventional optimization to coordinate agents with heterogeneous objectives and constraints towards 
a shared citywide sensing goal. Unlike AgentSense~\cite{Guo2025AgentSenseLE}, which applies a multi-agent loop to refine 
sensing assignments at the solution level, CoSense adopts a coordinator--participant architecture in which agents 
represent different decision-making interests: participant agents pursue individual mobility objectives subject to 
personal constraints and preferences, while the coordinator pursues system-wide sensing objectives under resource 
constraints. As illustrated in Figure~\ref{fig:framework} (middle), CoSense connects three levels of decision-making through 
complementary coordination processes. At the individual level, \textit{preference-aware route generation} 
(PRG) addresses how each participant should travel by generating feasible route proposals that reflect 
individual constraints and preferences. At the system level, \textit{history-aware participant recruitment} 
(HPR) determines who should participate based on their potential sensing contributions and recruitment histories.
At the collective level, \textit{negotiation-based route refinement} (NRR) addresses how selected participants 
can coordinate their routes through targeted exchanges with the coordinator to reduce sensing 
redundancy and improve their joint contribution. Throughout these processes, LLM agents interpret 
heterogeneous requirements, exchange proposals and negotiate adjustments as sensing priorities, participant 
constraints and urban conditions evolve. Heuristic route planning, budget-constrained recruitment and 
deterministic route checks translate these interactions into feasible sensing plans, aligning individual mobility 
decisions with citywide sensing objectives.

To evaluate CoSense, we conduct controlled simulations with candidate participants instantiated from observed vehicle and bicycle-sharing trips across five cities (Jakarta, Beijing, New York, Chicago and London), alongside synthetic sensing requirements and participant preference profiles. Across three task scales, CoSense improves coverage utility by 6.8–16.9\% over baseline methods, with gains generally increasing with task scale. Comparative analyses across the five cities reveal that spatial coverage gains depend on available mobility opportunities, with broader potential access enabling greater improvements. Under repeated tasks, CoSense maintains high sensing utility while reducing recruitment concentration. Further analyses reveal trade-offs between coverage gains and participant travel burden, with the magnitude and distribution of detours varying across cities. Finally, CoSense adapts participant recruitment and routes to changes in participant availability, blocked areas, and sensing priorities. Together, these findings highlight the potential of LLM-agent coordination for participatory sensing in cities, with its benefits shaped by task scale and available urban mobility opportunities.


\section{Results} 
\label{sec2}


\subsection{Evaluation design}
\label{sec:eval_design}

\paragraph{Dataset settings.}
We evaluate CoSense in mobility-grounded participatory-sensing simulations constructed from
five urban mobility datasets: T-Drive \cite{tdriver2010} in Beijing, Grab-Posisi
\cite{grabposis2019} in Jakarta, Citi Bike trip data~\cite{citibike2026} in New York, Boris Bikes trip
data~\cite{tfl_cycling2026} in London, and Divvy trip data~\cite{divvybike2026} in Chicago. 
Participants are instantiated from observed trips, which provide their origins,  destinations, 
and travel times. Dataset statistics are summarized in Table~\ref{tab:mobility_dataset_summary}, 
and trip origin--destination (OD) distributions are shown in Figure~\ref{fig:dataset_intro}. 
For each dataset, we construct ten task instances at each of the Small, Medium, and Large scales, 
resulting in 30 instances per dataset and 150 instances across the five datasets. The three scales 
jointly vary spatial resolution, task duration, candidate-pool size, and sensing budget. 
See Supplementary Table~\ref{tab:sensing_task_settings} for complete task construction settings for all five datasets.

\paragraph{Urban attribute generation.}
To support context-aware and preference-aware route generation, we augment each sensing task region 
with contextual urban attributes that characterize its surrounding environment. These attributes 
capture three complementary dimensions of urban context: land use, economic activity, and, 
where available, local safety conditions. 
See Supplementary Sections~\ref{appendix:landuse_construction}--\ref{appendix:risk_construction}
for detailed data sources and attribute construction.

\paragraph{Participant profile generation.}
Participants' origins, destinations, and travel time windows are grounded in observed trips, while individual route preferences
are unavailable in the original mobility datasets. Motivated by empirical evidence of heterogeneous route choice preferences
~\cite{broach2012cyclists}, we construct lightweight synthetic participant profiles that combine demographic attributes,
behavioural traits, mobility information, and geographically grounded preferences. These profiles provide a controlled setting
for evaluating CoSense's ability to accommodate heterogeneous participant preferences in route generation and coordination.
See Supplementary Section~\ref{appendix:prefer_profiles} for detailed profile definitions and generation procedures.

\begin{figure}[!t]
	\centering
	\includegraphics[width=\linewidth]{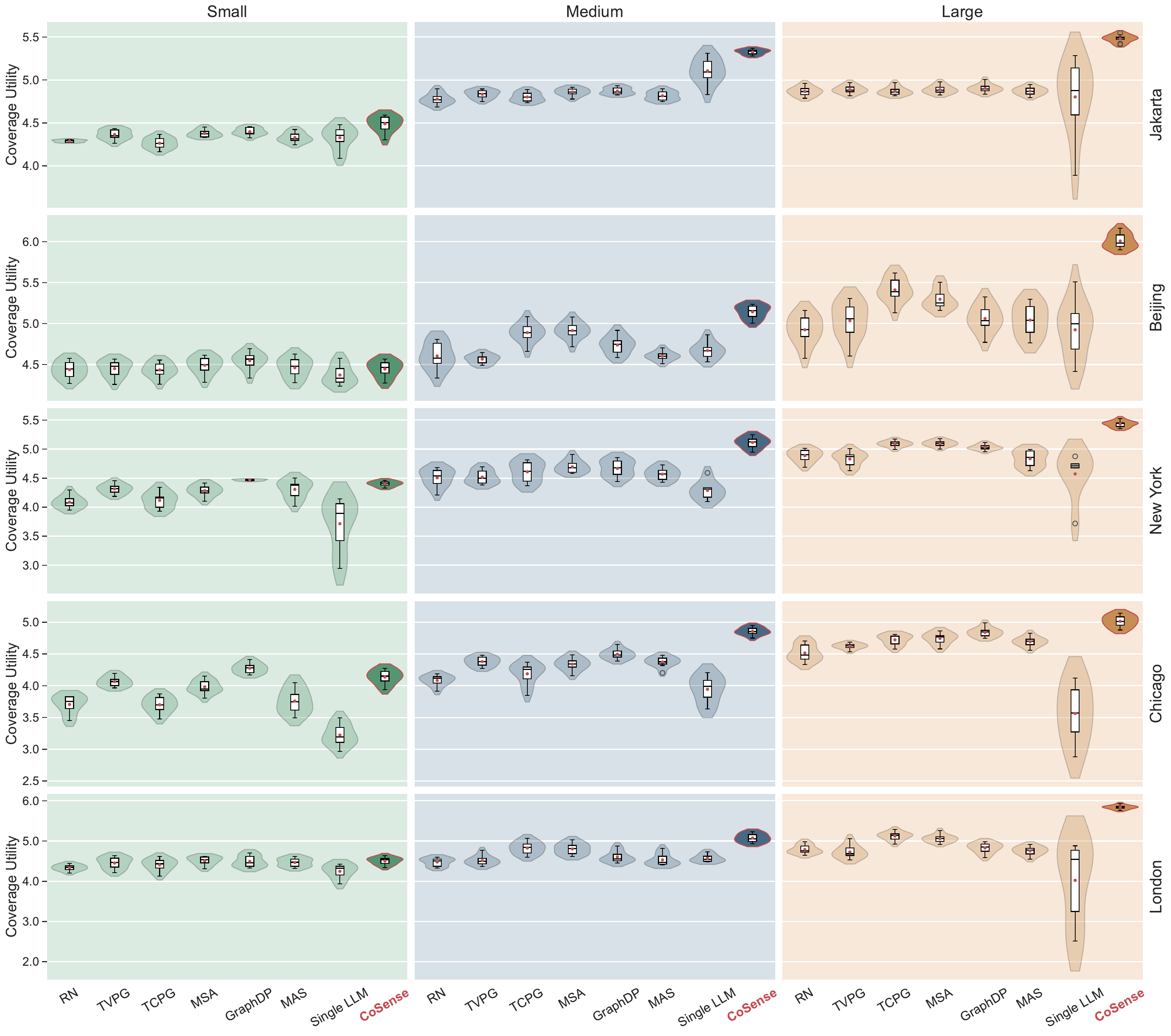}
	\caption{
		\textbf{Coverage utility across datasets and three task scales.}
		Each row corresponds to a dataset and each column to a task scale. Violin plots show 
        the distribution of coverage utility across 10 task instances for each setting; the inner box 
        spans the interquartile range (25th--75th percentiles), the central line denotes the median, 
        and the red point indicates the mean. RN, TVPG, TCPG, MSA, GraphDP, MAS, and single LLM 
        serve as comparison baselines. CoSense is shown as the rightmost violin in each subplot and 
        highlighted with a red outline. 
	}
	\label{fig:coverage_result}
\end{figure}

\paragraph{Baselines.}
We compare CoSense against seven representative baselines, including five
conventional optimization methods, a rule-based multi-agent method, and an end-to-end
single LLM method. The five conventional baselines are Random (RN), which
randomly inserts feasible sensing tasks into participant routes; Task Value
Priority Greedy (TVPG) and Task Cost Priority Greedy (TCPG), which prioritize
marginal coverage gain and recruitment-cost efficiency, respectively;
Multi-Start Simulated Annealing (MSA), which performs simulated-annealing-based
search; and Graph-based Dynamic Programming (GraphDP)~\cite{ji2016urban}, which
optimizes spatiotemporal coverage over a time-expanded graph.
We further include MAS, a rule-based multi-agent counterpart to CoSense. 
MAS follows the same coordination framework as CoSense but uses predefined rules instead of LLM reasoning and interaction. We also include a single LLM baseline, in which one LLM  directly generates the complete sensing plan for all participants from the global task specification, without role-specific agent decomposition or explicit inter-agent 
coordination.
AgentSense~\cite{Guo2025AgentSenseLE} primarily focuses on refining existing sensing plans through multi-agent interactions, whereas CoSense jointly coordinates participant-level route planning, history-aware recruitment, and inter-participant negotiation. Given their different planning objectives and coordination mechanisms, we do not include AgentSense as a direct baseline in the unified quantitative comparison.
To ensure a controlled comparison, all methods are evaluated on the same sensing task 
instances with identical participant pools, mobility information, sensing budgets, 
reward definitions, and route feasibility constraints. Method-specific 
differences are therefore restricted to how sensing plans are generated and coordinated. 
For the LLM-based comparison, both CoSense and the single LLM baseline use 
\textit{gpt-4.1-mini-2025-04-14} as the default underlying foundation model. 
See Supplementary Section~\ref{appendix:baseline_details} for implementation details 
and baseline-specific settings.

\paragraph{Evaluation metrics.}
We evaluate sensing performance using \textit{Coverage Utility}, \textit{Coverage Gini}, and \textit{Uncovered Rate}.
Coverage Utility measures overall spatiotemporal sensing value (Eq.~\eqref{eq:coverage_utility}), while Coverage
Gini and Uncovered Rate quantify spatial sensing concentration and the proportion of unobserved cells, respectively
(Eqs.~\eqref{eq:coverage_gini}--\eqref{eq:uncovered_rate}). We further assess spatial coverage gains and losses
across methods and blind spot recovery within candidate mobility envelopes (Supplementary
Section~\ref{appendix:urban_observation_analysis}). For participant outcomes, \textit{Route Satisfaction Score (RSS)}
measures alignment with the prescribed individual route preferences (Eq.~\eqref{eq:pss}), while total detour distance, average
detour distance among shared recruits, and detour distance Gini characterize participant route burden
(Eqs.~\eqref{eq:participant_distance_proxy}--\eqref{eq:detour_distance_gini}; Supplementary
Section~\ref{appendix:participant_distance_burden}). Across repeated tasks, recruitment frequency measures how
often each participant is selected, with its distribution summarized using the cumulative distribution function
(CDF). Finally, plan adaptation is evaluated through constraint satisfaction, target sensing gain, and changes
in sensing utility and cost. Detailed metric definitions are provided in Section~\ref{sec:methods_metrics}.


\subsection{Coverage utility across datasets and task scales}
\label{sec:results_utility}

\begin{figure}[!t]
    \centering
    \hspace*{0.025\linewidth}
    \includegraphics[width=0.98\linewidth]{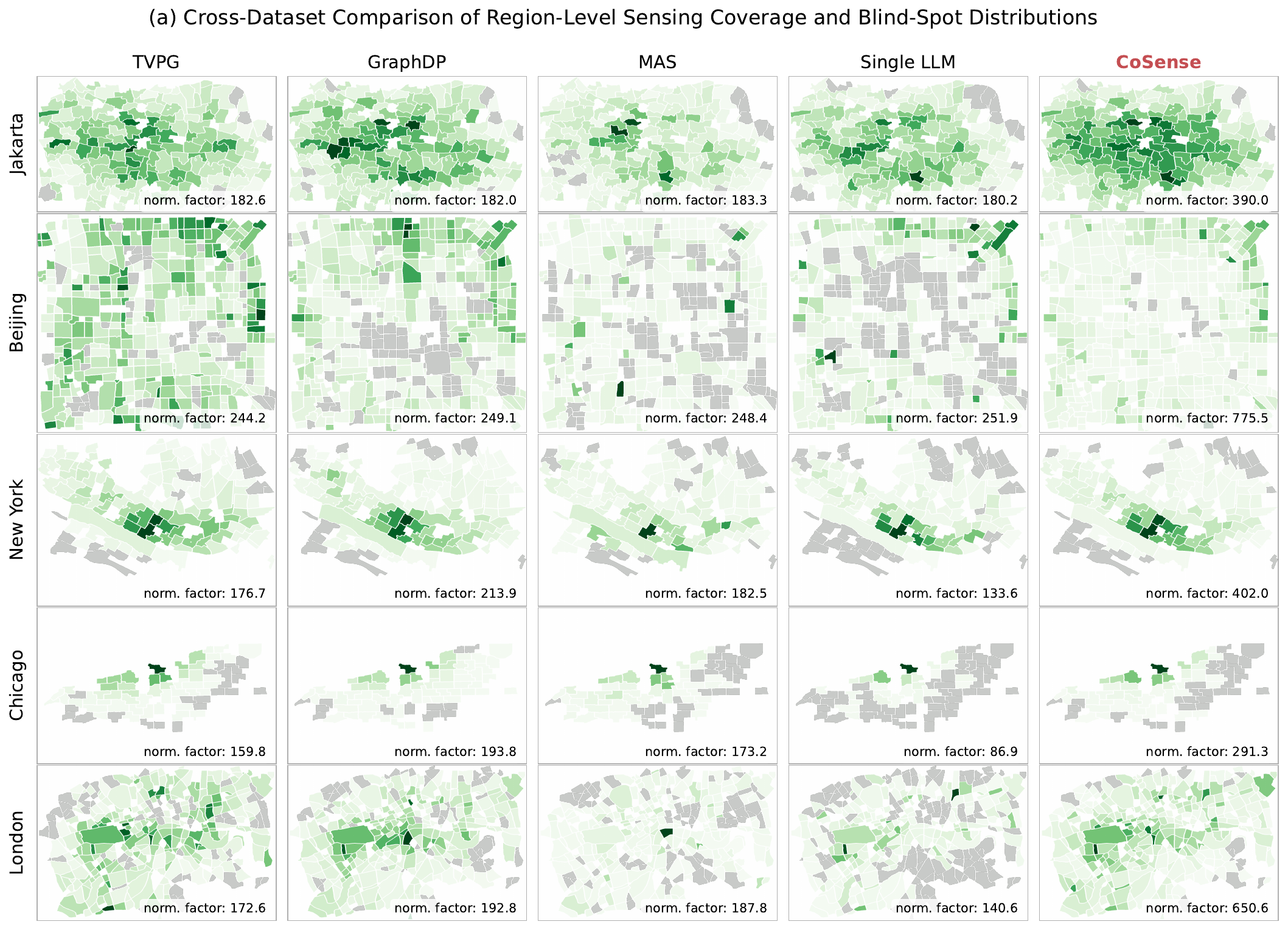}
    \includegraphics[width=\linewidth]{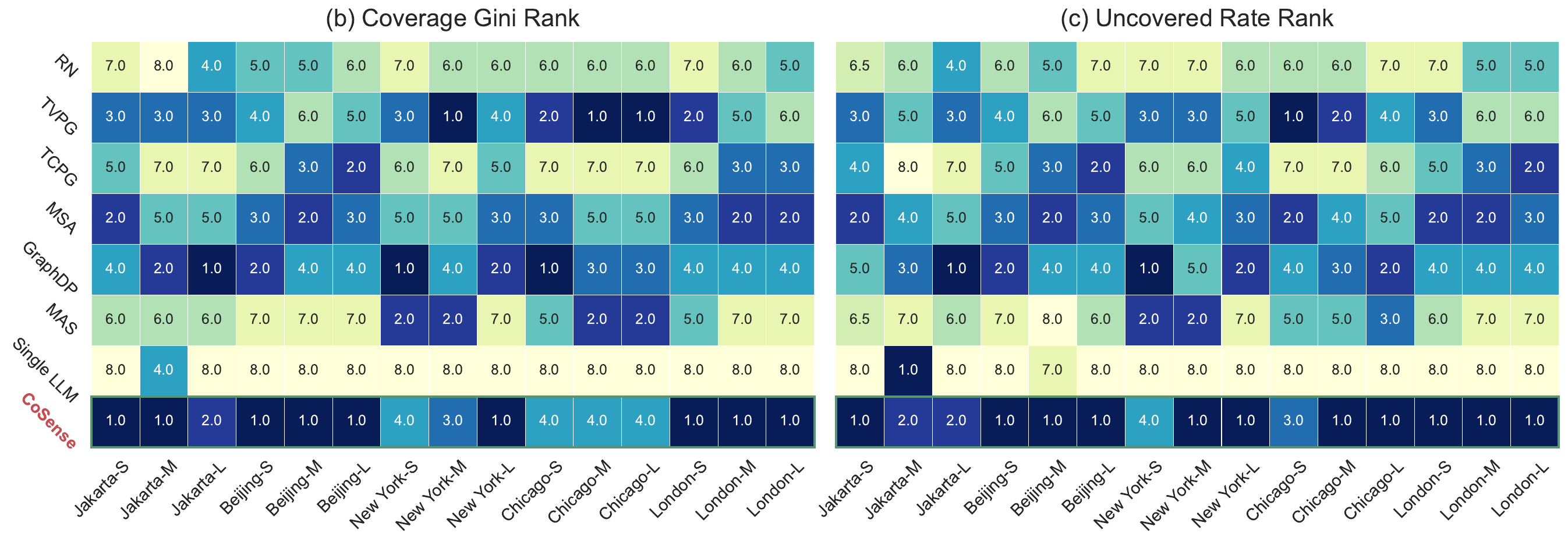}
    \caption{
        \textbf{Region-level sensing distributions and spatial coverage balance across five datasets.}
        (a) Region-level sensing distributions and blind spots for four representative baselines
        (TVPG, GraphDP, MAS, and single LLM) and CoSense under the Large configuration.
        Regional sensing volume is normalized separately for each method and city, with
        the normalization factor (task-averaged total sensing volume) shown in the
        lower-right corner of each panel. Darker green indicates higher relative
        sensing intensity. White regions denote \emph{shared sensing blind spots} that remain
        uncovered by all evaluated methods, whereas grey regions denote \emph{method-specific sensing blind spots}
        that are uncovered by the corresponding method but covered by at least one other method.
        (b--c) Method ranks based on \textit{Coverage Gini} and \textit{Uncovered Rate}, respectively,
        across the Small (S), Medium (M), and Large (L) configurations of the five datasets.
        Each value denotes the rank within a dataset--scale configuration, with lower ranks corresponding
        to lower spatial sensing concentration and fewer uncovered regions.
    }
    \label{fig:sensing_equity_analysis}
\end{figure}

Figure~\ref{fig:coverage_result} compares the coverage utility of CoSense and the baselines across
five datasets and three task scales. CoSense achieves the highest mean coverage utility in all Medium and Large settings. Across the 15 dataset--scale configurations, the average relative improvement of
CoSense over each comparison method ranges from 6.8\% relative to MSA to 16.9\% relative to the 
single LLM baseline. CoSense exceeds the best-performing baseline by more than 10\% on three datasets: 
Beijing (11.0\% over TCPG), Jakarta (12.2\% over GraphDP), and London (14.0\% over TCPG). 
By contrast, CoSense does not consistently outperform the optimization-based
baselines in the Small settings. One plausible explanation is that smaller configurations offer fewer route combinations and allow conventional optimization to find competitive solutions. As the task scale increases, the search space expands and the coordination problem becomes more complex, making coordination increasingly important.

The comparison with MAS examines the added value of LLM reasoning and interaction
within the same multi-agent decomposition. Although MAS remains competitive in some settings, it generally achieves
lower coverage utility than CoSense, particularly in Medium and Large
configurations, suggesting benefits from LLM-mediated reasoning and
interaction beyond rule-based coordination.
The single LLM baseline exhibits a different performance pattern. Although it occasionally produces 
competitive solutions, its coverage utility varies considerably across task instances, particularly 
in the Large settings. This variability is consistent with the difficulty of end-to-end planning 
with a single LLM, which must jointly reason over participant constraints, preferences, route generation, 
and recruitment decisions within a unified planning context. CoSense instead distributes route generation 
to participant agents while assigning recruitment and route refinement to the coordinator, enabling more 
structured interaction and coordination. Taken together with the MAS comparison, these results suggest 
complementary benefits from structured multi-agent decomposition and LLM-mediated reasoning and interaction 
across datasets and task scales. Complete numerical results for Coverage Utility, together with the 
corresponding RSS values, are reported in Tables~\ref{tab:jakarta_overall}--\ref{tab:london_overall}.

\subsection{Spatial sensing patterns and mobility opportunities}
\label{sec:results_spatial}

\paragraph{Spatial sensing distribution.}
We next examine how sensing effort is distributed across urban space and how sensing patterns differ across cities. Figure~\ref{fig:sensing_equity_analysis}(a) shows the regional sensing distributions and blind spots of four representative baselines and CoSense across the five datasets under the Large configuration. The normalization factor in each panel reports the task averaged total sensing volume, allowing sensing intensity and spatial distribution to be examined together. Following Sun et al.~\cite{Sun2019PredictingCC}, spatial grid cells are aggregated into regions based on the road network for visualization. \textit{Shared blind spots} identify locations unobserved by the compared methods, whereas \textit{method-specific blind spots} reveal differences in the placement of sensing effort. Supplementary Figures~\ref{appendix:fig_region_map_jakarta}--\ref{appendix:fig_region_map_london} provide results for all eight methods across the five datasets.

The results show that CoSense generally distributes sensing effort more broadly than the baselines. The contrast is particularly evident for MAS and the single LLM baseline in Beijing and London, where observations are concentrated in fewer regions. To quantify these patterns, Figure~\ref{fig:sensing_equity_analysis}(b--c) summarizes \textit{Coverage Gini} and \textit{Uncovered Rate} ranks across five datasets and three task scales. CoSense ranks first in 9 of the 15 configurations for \textit{Coverage Gini} and 11 for \textit{Uncovered Rate}, including all task scales in Beijing and London on both metrics. Among the baselines, TVPG and GraphDP perform comparatively well, but still lag behind CoSense. MAS shows less consistent rankings despite following the same coordinator-participant framework as CoSense, highlighting the benefit of LLM-based reasoning and interaction over predefined coordination rules. The single LLM baseline performs worst overall, ranking last in 13 of the 15 configurations, revealing clear limitations of single-agent global sensing planning. These results indicate that CoSense generally combines high sensing utility with less concentrated observations and fewer uncovered cells. Detailed metric values are reported in Supplementary Figures~\ref{appendix:fig_balance_jakarta}--\ref{appendix:fig_balance_london}.

\begin{figure}[!t]
    \centering
    \includegraphics[width=\linewidth]{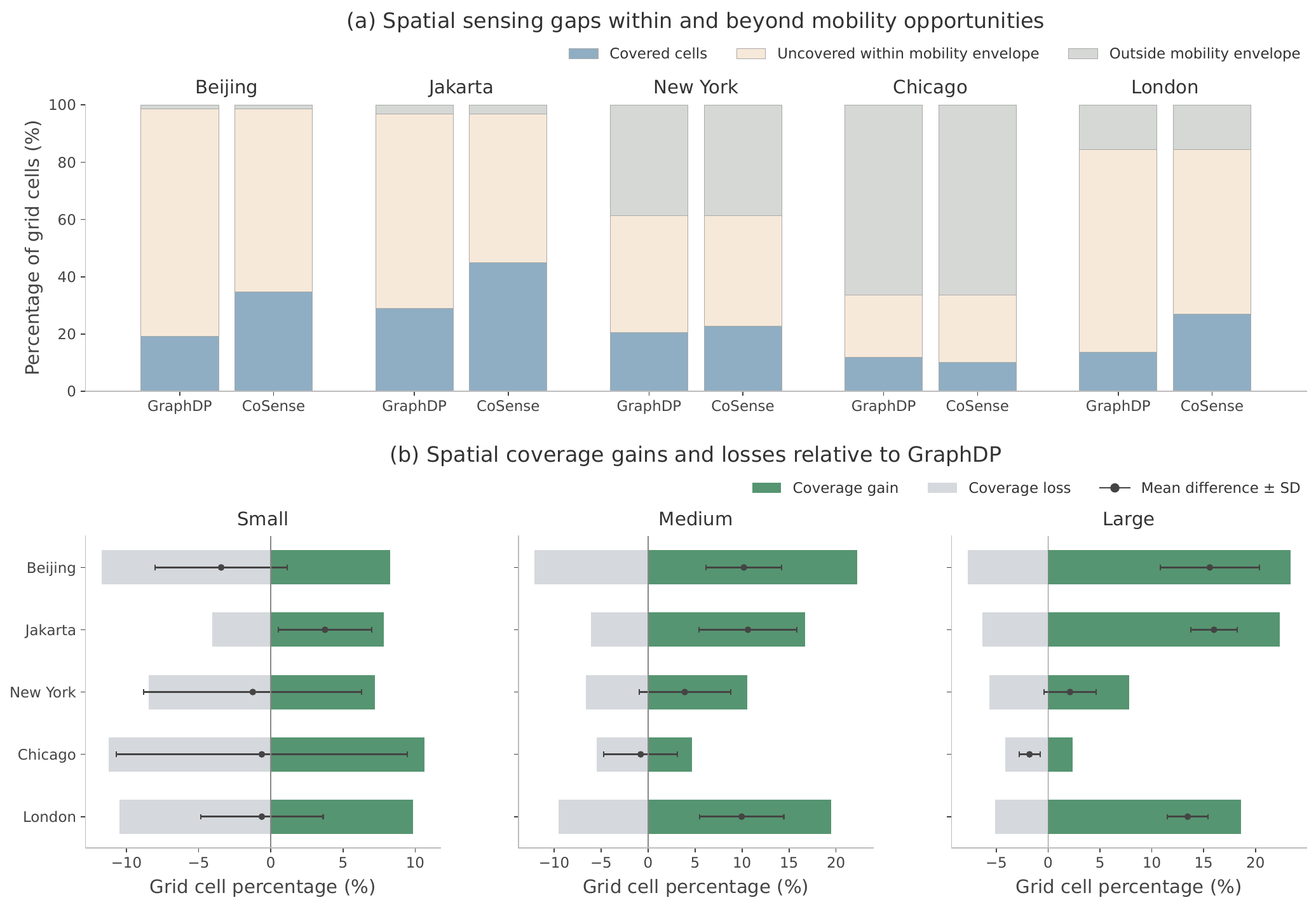}
    \caption{\textbf{Urban mobility opportunities and spatial sensing gaps across five city datasets.}
    (a) Mean percentages of covered cells, uncovered cells within the mobility envelope, and cells outside it under the Large configuration. The optimistic envelope uses all candidate participants' mobility constraints without applying the recruitment budget limit or accounting for joint route competition.
    (b) Coverage gained and lost by CoSense relative to GraphDP under the Small, Medium and Large configurations. Gains are cells covered only by CoSense; losses are cells covered only by GraphDP. All values are normalized by the total number of grid cells in each task and expressed as percentages. Bars show mean gains to the right and mean losses to the left. Dots show the mean difference (gain minus loss), with error bars indicating standard deviation across ten paired tasks.}
    \label{fig:urban_mobility_blindspots}
\end{figure}

\paragraph{Mobility opportunities across cities.}
To better understand the spatial sensing differences observed in Figure~\ref{fig:sensing_equity_analysis}(a), we examine the underlying mobility patterns and their potential sensing opportunities across the five cities. Supplementary Figure~\ref{fig:dataset_intro} shows distinct OD distributions, with relatively widespread movements in Beijing and Jakarta, more spatially concentrated trips in Chicago and London, and geographically separated activity areas in New York. These differences are reflected in the mobility envelopes in Figure~\ref{fig:urban_mobility_blindspots}(a), which estimate the spatial extent potentially accessible to candidate participants. Under the Large configuration, these envelopes cover 98.6\% and 96.8\% of the task grids in Beijing and Jakarta, respectively, followed by London (84.5\%), New York (61.3\%), and Chicago (33.7\%). These differences reveal two distinct sources of spatial sensing gaps. In Beijing, Jakarta, and London, most uncovered cells remain within the mobility envelope, indicating that potential sensing opportunities exist but are not fully utilized by the selected routes. By contrast, New York and Chicago have larger proportions of cells outside the envelope, suggesting that limited candidate mobility opportunities also contribute to their sensing gaps. This distinction highlights the different roles of participant mobility and sensing coordination across cities. Where mobility opportunities are broadly available, improved coordination can help redistribute sensing effort toward under-observed locations. Where potential access is limited, however, further coverage improvements may require recruiting participants with different mobility patterns. The mobility envelope construction is detailed in Supplementary Section~\ref{appendix:urban_observation_analysis}.

\paragraph{Spatial coverage gains across cities and task scales.}
Figure~\ref{fig:urban_mobility_blindspots}(b) compares the spatial coverage gains and losses of CoSense relative
to GraphDP across five cities and three task scales. Under the Large configuration, CoSense increases spatial
coverage by 15.60 percentage points in Beijing, 16.00 in Jakarta, and 13.46 in London, compared with a smaller
gain of 2.11 in New York and a decrease of 1.80 in Chicago. In Beijing and London, CoSense further recovers
29.3\% and 26.4\% of GraphDP's within-envelope blind spots, respectively. Coverage gains are generally more
pronounced under the Medium and Large configurations, particularly in cities with broader candidate mobility
opportunities. These results suggest that CoSense can more effectively use available mobility opportunities
to reduce spatial sensing gaps, with greater benefits in settings offering broader potential spatial access.
Comparisons with additional baselines are provided in Supplementary
Figure~\ref{appendix:fig_four_baseline_blindspots}.


\subsection{Participant recruitment, robustness and distance burden}
\label{sec:results_recruitment}

\begin{figure}
    \centering
    \includegraphics[width=\linewidth]{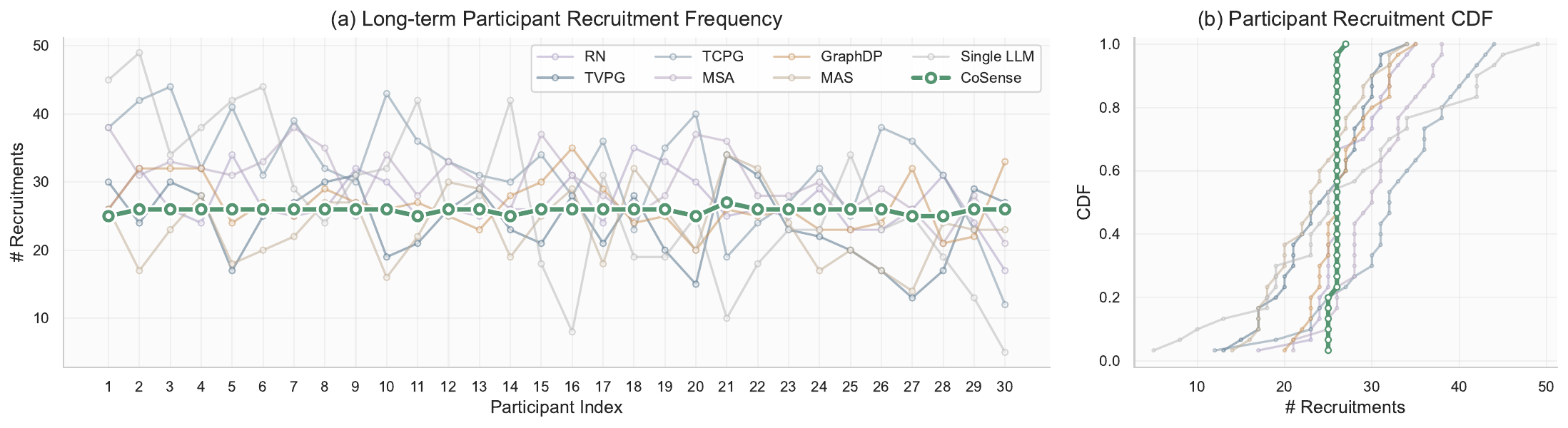}
    \includegraphics[width=\linewidth]{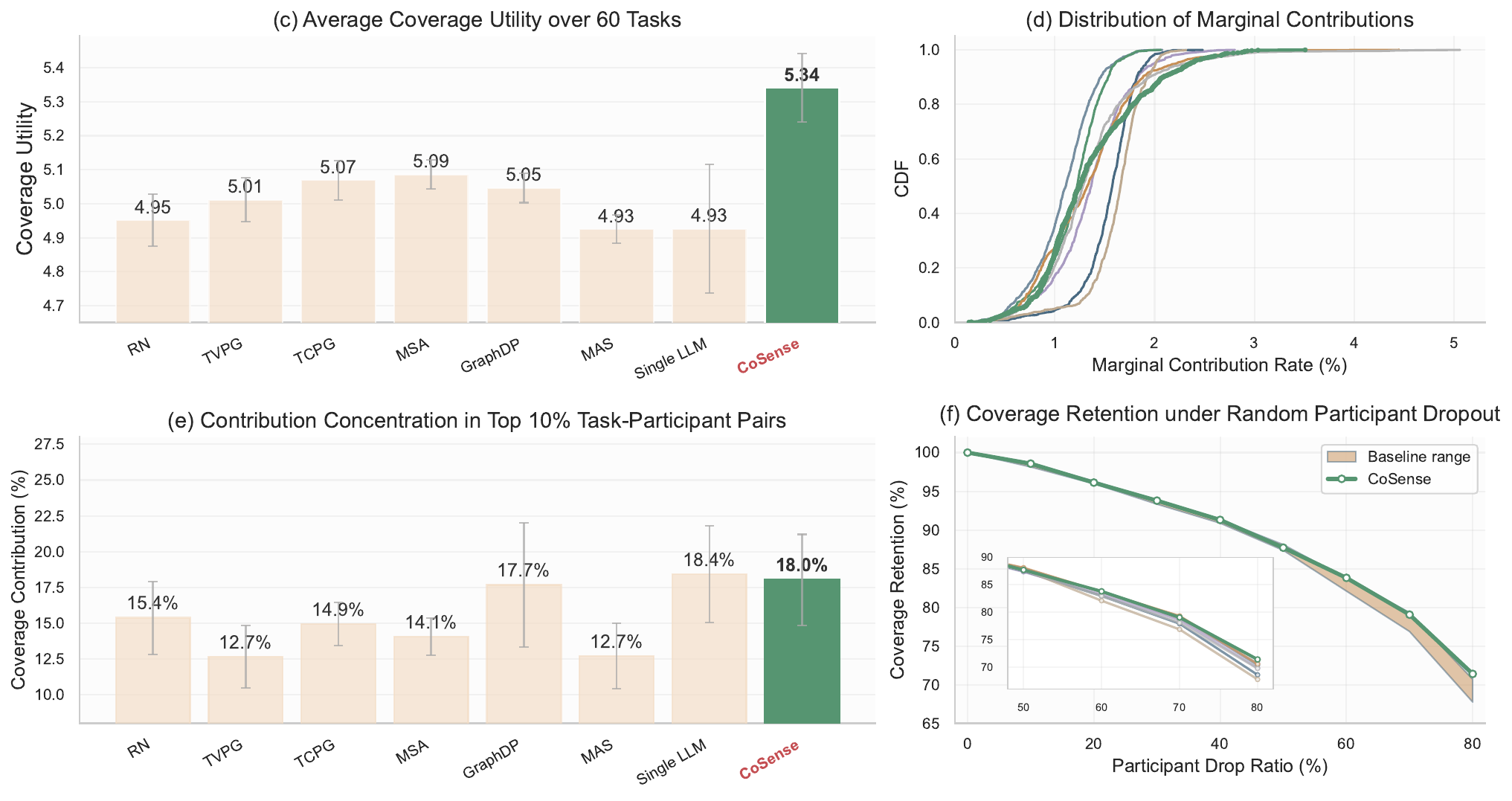}
    \includegraphics[width=\linewidth]{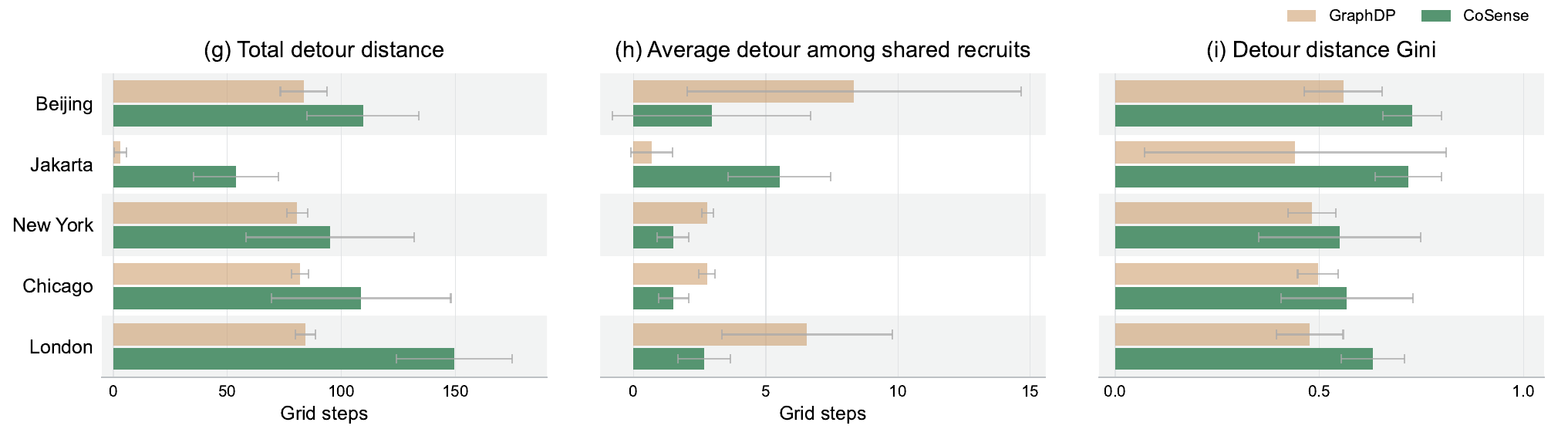}
    \caption{
        \textbf{Participant recruitment, sensing performance, and route burden.}
        (a--f) Recruitment patterns, sensing contributions, and robustness across 60 simulated sensing tasks under the Beijing Medium configuration with 30 candidate participants.
        (a) Participant recruitment frequency.
        (b) Cumulative distribution of recruitment counts.
        (c) Mean Coverage Utility, with standard deviations across tasks.
        (d) Cumulative distribution of participant--task marginal contributions.
        (e) Share of total sensing contribution from the top 10\% of participant--task pairs.
        (f) Coverage retention under random participant dropout, relative to the no-dropout setting. The shaded area indicates the baseline range, and the inset shows individual baselines at higher dropout ratios.
        (g--i) Participant distance burden across five city datasets under the Large configuration.
        (g) Total detour distance across recruited participants.
        (h) Average detour distance among participants recruited by both GraphDP and CoSense within each paired task.
        (i) Gini coefficient of detour distance among recruited participants.
        Detour distances are measured in grid steps.
        In (g--i), bars show means across ten paired tasks, with error bars indicating standard deviations.
    }
    \label{fig:participant_recruitment_analysis}
\end{figure}

\paragraph{Recruitment balance and sensing utility.}
To examine whether more balanced participant recruitment can be achieved without
compromising sensing performance, we conduct 60 simulated tasks under the Beijing
Medium configuration with 30 candidate participants, all of whom are temporally
available for each task. As shown in Figure~\ref{fig:participant_recruitment_analysis}(a,b),
by incorporating recruitment history, CoSense distributes recruitment opportunities
more evenly across participants than the baselines. Importantly, this improved balance
does not come at the expense of sensing utility. CoSense achieves the highest mean
Coverage Utility of 5.34, compared with 5.09 for the strongest baseline
(Figure~\ref{fig:participant_recruitment_analysis}(c)).
Figures~\ref{fig:participant_recruitment_analysis}(d,e) further show that
participant contributions remain heterogeneous, with the top 10\% of participant--task
pairs accounting for 18.0\% of total Coverage Utility contributions. This indicates that
balanced recruitment does not require equalizing individual contributions.
Supplementary Figure~\ref{appendix:fig_worker_task_contribution} further illustrates
these patterns through participant--task heatmaps and high-contribution networks.

\paragraph{Robustness to participant dropout.}
We further evaluate robustness by randomly removing increasing proportions of participants from the candidate pool. As shown in Figure~\ref{fig:participant_recruitment_analysis}(f), Coverage Utility decreases across all methods as dropout increases, but CoSense remains competitive and achieves the highest coverage retention under severe dropout. At an 80\% dropout ratio, CoSense retains 71.5\% of its no-dropout Coverage Utility, compared with 67.9\%--70.8\% for the baselines. These results demonstrate its robustness to substantial participant unavailability.

\paragraph{Participant distance burden.}
Beyond recruitment frequency, we examine participant route burden across five cities under the Large configuration
(Figure~\ref{fig:participant_recruitment_analysis}(g--i)). Detour distance measures the additional grid steps
relative to the shortest origin--destination route. CoSense incurs higher total detour distance than GraphDP in all
five cities (Figure~\ref{fig:participant_recruitment_analysis}(g)), but achieves shorter average detours among
shared recruits in Beijing, New York, Chicago, and London (Figure~\ref{fig:participant_recruitment_analysis}(h)).
For example, average detour distance decreases from 8.34 to 2.96 grid steps in Beijing and from 6.56 to 2.67 in
London. In these four cities, CoSense also recruits more participants than GraphDP
(Supplementary Figure~\ref{appendix:fig_urban_burden_summary}(a)). In contrast, both methods recruit all 30
available candidates in Jakarta, where CoSense achieves greater spatial coverage alongside longer average detours
(5.52 versus 0.69 grid steps). CoSense also exhibits higher detour distance Gini values across all five cities
(Figure~\ref{fig:participant_recruitment_analysis}(i)), indicating a less even distribution of route burden among
recruited participants. These results show that both the amount and distribution of additional travel vary across
cities and recruitment strategies. Further comparisons of average detour distance among all recruits and detour burden concentration are provided in Supplementary Section~\ref{appendix:participant_distance_burden}.


\subsection{Adaptation under simulated dynamic conditions}
\label{sec:results_adaptation}

To evaluate the plan adaptation capability of CoSense, we first generate initial
participant routes and then introduce changes in the participant pool, task
requirements, or operating conditions. CoSense subsequently adapts the sensing
plan to accommodate these changes. This analysis considers updates involving
participant availability, route constraints, participant needs, sensing
priorities, and contextual sensing requirements. We consider five classes of
simulated adaptation scenarios:
\begin{itemize}[leftmargin=*,itemsep=0em,topsep=0.0em]
    \item \textbf{Participant availability adaptation}: the sensing plan is updated
    	when participants join or leave the sensing task, requiring routes and
    	recruitment decisions to be adjusted to the changed participant pool, as
    	evaluated in the \textit{Participant Addition} and \textit{Participant Dropout} scenarios.
	\item \textbf{Constraint-aware rerouting}: participant routes are adjusted to avoid temporarily
		inaccessible areas, as evaluated in the \textit{Area Blocked} scenario.
	\item \textbf{Participant request adaptation}: newly introduced mid-route visits are
		incorporated to accommodate temporary itinerary changes or participant needs, as evaluated in
		the \textit{Mid-route Visit} scenario.
	\item \textbf{Dynamic sensing reallocation}: sensing effort is redirected towards newly
		designated priority areas, as evaluated in the \textit{Priority Area Sensing} scenario.
	\item \textbf{Context-aware sensing}: sensing effort is adjusted according to urban contextual
		information, including risk indicators derived from recorded crime data, POI-derived economic
		activity indicators, and vegetation-related land-use information. These settings correspond to
		the \textit{Risk-aware Sensing}, \textit{Economic-aware Sensing}, and
		\textit{Vegetation-aware Sensing} scenarios, respectively. They evaluate whether CoSense can
		translate high-level sensing requests into geographically grounded route adjustments while
		accounting for participant mobility constraints and preferences. Note that this simulated 
        setting is intended only to evaluate context-aware adaptation and should not be interpreted as 
        a deployment policy for routing real participants toward potentially unsafe locations.
\end{itemize}

\input{tables/dynamic_conditions}

\begin{figure}[!t]
	\centering
	\includegraphics[trim={0.2cm 8cm 0.2cm 0.5cm}, clip, width=\linewidth]{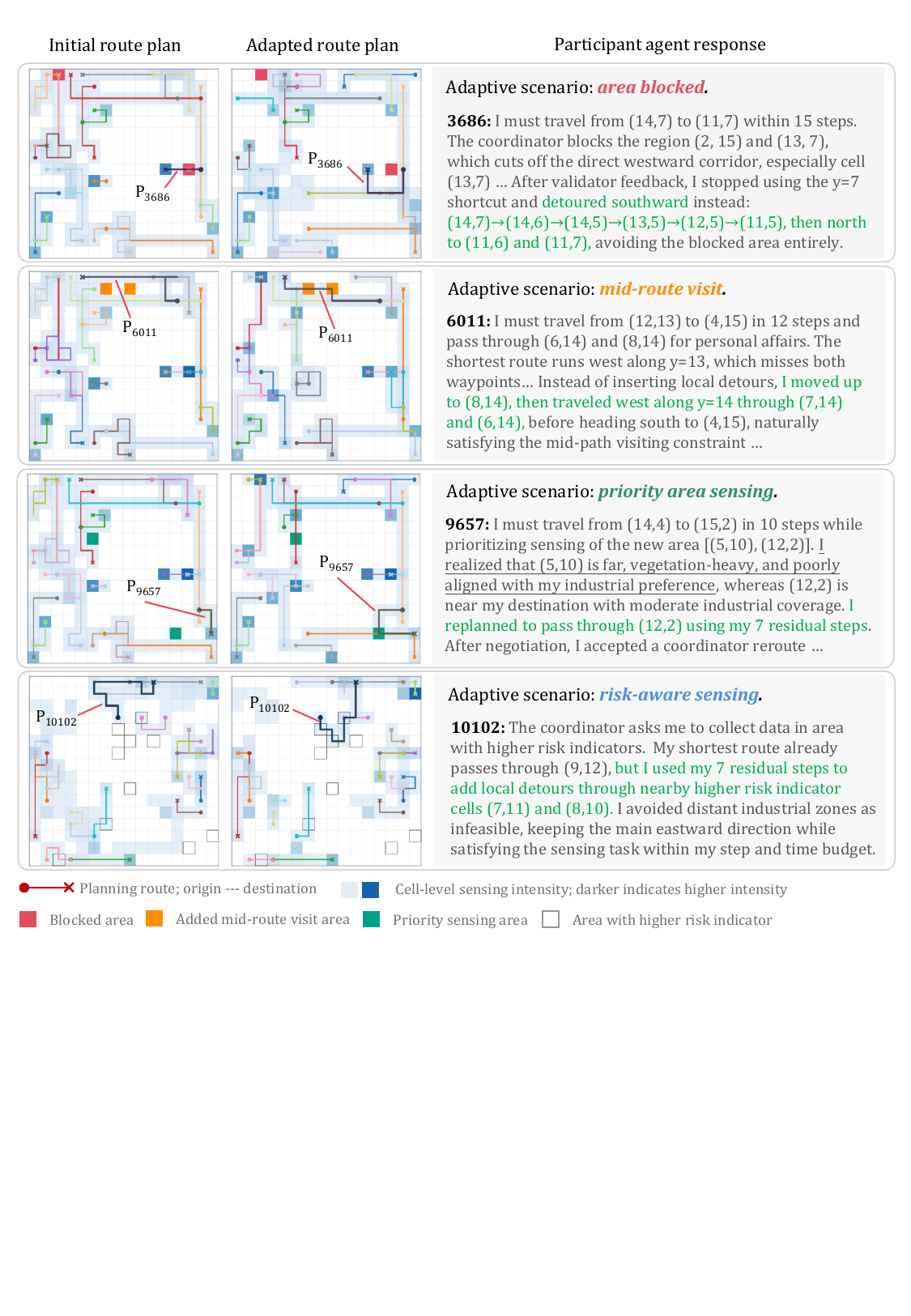}
	\caption{
		\textbf{Participant-specific route adaptation under dynamic scenarios.} 
        Four representative adaptive cases are shown, with the initial route, adapted route, 
        and corresponding participant-agent response presented for each case. The full set of 
        eight adaptive cases and additional details are provided in the 
        Supplementary Section~\ref{appendix:adaptive_cases_details}. 
        For readability, the participant agent responses shown here are summarized by 
        ChatGPT from the original agent reasoning traces.
	}
	\label{fig:adaptability_cases}
\end{figure}

Table~\ref{tab:adaptability} evaluates the plan adaptation capability of CoSense
across simulated task-update scenarios using the Beijing dataset. For each
scenario and task scale, we construct 10 test instances and report the mean and
standard deviation of Success Rate (SR), Target Sensing Gain (TSG), Relative
Coverage Utility (RCU), and Relative Cost Change (RCC); see Section~\ref{sec:methods_metrics}
for formal metric definitions.
CoSense achieves a 100\% success rate with zero variance across all scenarios
and task scales. For participant addition, dropout, area blocking, and mid-route
visits, RCU remains close to 100\%, while RCC is generally small or negative.
In particular, \textit{Area Blocked} yields RCC values of $-18.78\%$, $-2.00\%$,
and $-0.67\%$ at the Small, Medium, and Large scales, respectively.
For sensing priority adaptations, CoSense achieves positive TSG across all
scales in \textit{Priority Area Sensing} ($2.10$, $3.00$, and $1.80$), with RCU
remaining close to 100\% and RCC near zero. Similar results hold for
semantically specified objectives, with large scale TSG reaching $8.30$,
$60.80$, and $28.50$ for \textit{Risk-aware Sensing},
\textit{Economic-aware Sensing}, and \textit{Vegetation-area Sensing},
respectively. Overall, CoSense accommodates diverse plan updates while
largely preserving sensing utility and travel-cost performance.

Supplementary Section~\ref{appendix:baseline_adaptation_results} and
Tables~\ref{tab:adaptability_rn}--\ref{tab:adaptability_singlellm}
provide further comparisons with the baselines. While most baselines handle
participant addition, dropout, and area blocking well, their success rates
decline under more demanding adaptation scenarios. For example, Large scale
\textit{Mid-route Visit} reduces SR to 10\% for RN, 40\% for TCPG, and
20\% for GraphDP, compared with 100\% for CoSense. Although some baselines
achieve higher TSG in specific target area scenarios, these gains can come
at the cost of feasibility or overall sensing utility. Moreover, conventional
baselines require modifications tailored to individual scenarios, such as
route reconstruction to satisfy hard constraints and manually designed
target weighted rewards, limiting their flexibility across different
adaptation scenarios. In contrast, CoSense accommodates diverse participant,
route, and sensing priority updates within a unified coordination framework.

Figure~\ref{fig:adaptability_cases} illustrates four cases of route adaptation. 
The examples show that changes may extend beyond the directly affected
participant, as other participants' routes can also be adjusted to maintain
system level coordination and sensing performance. Participant agent responses 
provide interpretable accounts of these adjustments, highlighting considerations 
such as alternative route choices and sensing priorities. Although these responses 
do not reveal the model's internal reasoning, they offer insight into the generated 
decisions and make the adaptation process more transparent. Together, these examples 
demonstrate CoSense's ability to coordinate plan adaptation while providing human 
readable explanations of participant route changes.


\section{Discussion} 
\label{sec3}

\paragraph{Key findings and implications.} 
Our findings suggest that participatory sensing involves not only task allocation
but also coordination between system-level sensing objectives and distributed
participant mobility. LLM agents provide a flexible coordination layer for
interpreting heterogeneous requirements and participant constraints and exchanging
localized proposals, while deterministic planning and validation enforce route
feasibility and budget limits. The ablation results in Supplementary
Figure~\ref{fig:ablation_studies}(b--c) further support the contributions of the
three coordination modules. The scale-dependent results also help clarify when
such coordination is most useful. As participant pools and feasible route
combinations expand, individually attractive routes may increasingly overlap or
concentrate observations in the same regions. Coordination can reduce this
redundancy by aligning local decisions with citywide observation priorities.
This offers a plausible explanation for CoSense's clearer advantages in larger
settings and suggests that it is particularly useful when participant decisions
are strongly interdependent. Conventional optimization may remain sufficient
for smaller tasks with fewer competing route choices.

The cross-city results further show that the benefit of coordination depends on available mobility opportunities. 
These opportunities may in turn be shaped by urban spatial structure, including land-use patterns, urban sprawl, 
and the spatial organization of activity centres~\cite{jiang2016timegeo,bassolas2019hierarchical}, which may
influence the diversity of feasible sensing routes under given travel demands. When participant mobility provides 
broad potential access, coordination can redistribute sensing effort toward under-observed locations. 
Where potential access is limited, better coordination alone cannot eliminate these sensing gaps, 
and additional participants or complementary sensing sources may be required.
Participant-side outcomes introduce another important consideration. More balanced recruitment can reduce repeated reliance on a small subset of contributors, but it does not necessarily imply a more even distribution of travel burden. As sensing coverage expands, participants whose mobility makes them particularly valuable for reaching under-observed areas may otherwise accumulate disproportionate detours. Future coordination mechanisms should therefore track cumulative travel burden alongside recruitment history, impose participant-specific detour limits when necessary, and consider marginal sensing gains together with the additional travel required to obtain them. This would help prevent improvements in sensing coverage from being achieved by repeatedly shifting disproportionate effort onto a small number of participants.

\paragraph{Limitations.}
Our mobility-grounded simulations use synthetic participant profiles that capture heterogeneous preferences but are not calibrated to
individual behaviour, limiting conclusions about real-world participation. Grid-based detour measures also provide only an
approximation of participant travel burden. Differences in transport modes and task construction constrain our ability to isolate the
effects of urban spatial structure on sensing outcomes. Practical deployment raises additional concerns, particularly
the privacy of mobility and preference data~\cite{de2013unique,yabe2024mobility} and the uneven availability
of contextual urban data~\cite{herfort2023osm}.
Computational scalability presents a further challenge. As detailed in Supplementary Section~\ref{appendix:results_scalability}, inference overhead increases with the candidate pool size, while sensing utility shows diminishing gains. Participant-side reasoning accounts for most of this overhead. This could be mitigated by training smaller task-specific models for participant-side reasoning and screening candidates before detailed route generation to avoid unnecessary LLM calls. Parallel participant-side inference could further reduce response time, although it would not directly reduce total token consumption.

\paragraph{Practical deployment and future directions.}
Future work should examine CoSense in real urban sensing settings where sensing priorities, accessibility, and participant availability evolve over time. Such conditions arise, for example, in environmental monitoring when newly emerging hotspots require additional observations, or in infrastructure inspection when disruptions alter route accessibility. Field studies could therefore evaluate whether coordinated plan adaptation can improve sensing responsiveness while keeping participant burden, computational cost, and response time within practical limits.

\section{Methods}
\label{sec5}

\subsection{Participatory sensing problem formulation}

We consider a participatory sensing task conducted over a discretized urban region and a finite
time horizon. The sensing area is partitioned into a two-dimensional spatial grid
$\mathbf{G}=\{(i,j)\mid i=1,\ldots,I,\; j=1,\ldots,J\}$, and the task horizon is divided into
discrete intervals $\mathbf{T}=\{1,\ldots,T\}$. Let $\mathbf{U}=\{u_1,\ldots,u_N\}$ denote the set
of candidate participants. Each participant reports mobility constraints, including an origin, a
destination, a feasible travel-time window, and a travel speed. Each participant is also associated
with a recruitment cost and a preference profile describing their willingness to traverse different
types of urban regions. The sensing platform selects a subset of participants and assigns them
feasible sensing routes to maximize sensing utility while accounting for participant-specific
constraints and preferences.

Formally, each participant $u\in\mathbf{U}$ is represented as $u=\langle
	o_u,d_u,t_u^s,t_u^e,v_u,c_u,\mathbf{p}_u\rangle$, where $o_u,d_u\in\mathbf{G}$ denote the origin
and destination, $[t_u^s,t_u^e]$ is the feasible travel-time window, $v_u$ is the travel speed,
$c_u$ is the recruitment cost, and $\mathbf{p}_u$ is the participant-specific preference profile. A
sensing route for participant $u$ is an ordered sequence
$r_u=[(g_1,\tau_1),(g_2,\tau_2),\ldots,(g_{L_u},\tau_{L_u})]$, where $g_i\in\mathbf{G}$ and
$\tau_i\in\mathbf{T}$ satisfy $\tau_1\leq\cdots\leq\tau_{L_u}$. Let $\mathbf{R}_u$ denote the set
of routes satisfying the participant's origin--destination, travel-time, speed, and other
operational constraints. A route $r_u\in\mathbf{R}_u$ is additionally evaluated according to its
alignment with the participant's preferences.

Each participant is associated with a binary recruitment variable $x_u\in\{0,1\}$, where $x_u=1$
indicates that participant $u$ is recruited. Let $\mathbf{x}=\{x_u\}_{u\in\mathbf{U}}$,
$\mathbf{r}=\{r_u\}_{u\in\mathbf{U}}$, and $\mathbf{A}(\mathbf{x},\mathbf{r})$ denote the aggregate
spatiotemporal sensing tensor induced by the recruited participants and their routes. The sensing
task is formulated as
\begin{equation}
	\begin{aligned}
		\max_{\mathbf{x},\mathbf{r}} \quad &
		\phi\big(\mathbf{A}(\mathbf{x},\mathbf{r})\big)
		+ \eta \sum_{u\in\mathbf{U}} x_u S(r_u;\mathbf{p}_u) \\
		\text{s.t.} \quad                  &
		\sum_{u\in\mathbf{U}} c_u x_u \leq B,
		x_u\in\{0,1\}, \quad r_u\in\mathbf{R}_u,
		\quad \forall u\in\mathbf{U},
	\end{aligned}
	\label{eq:ps_formulation}
\end{equation}
where $\phi(\mathbf{A})$ evaluates spatiotemporal sensing utility, $S(r_u;\mathbf{p}_u)$
measures the alignment between route $r_u$ and participant $u$'s preferences, $\eta$ controls
the trade-off between system-level sensing utility and participant-level route satisfaction, and
$B$ is the recruitment budget. This formulation describes the objectives and constraints of an
individual sensing task. Across repeated tasks, CoSense additionally incorporates prior
recruitment records to moderate repeated reliance on the same participants and coordinates route
refinements to reduce redundant sensing. A detailed formulation is provided in Supplementary
Section~\ref{appendix:task_def}.


\subsection{Evaluation metrics}
\label{sec:methods_metrics}

\paragraph{Coverage Utility.}
Let $\mathbf{A} \in \mathbb{R}^{I \times J \times T}$ denote the sensing tensor, 
where $A(i,j,t)$ is the sensing volume collected in grid cell $(i,j)$ at time slice $t$. 
We measure overall sensing utility using an entropy--volume formulation:
\begin{equation}
\phi(\mathbf{A}) = \alpha E(\mathbf{A}) + (1-\alpha)\log Q(\mathbf{A}),
\label{eq:coverage_utility}
\end{equation}
where $Q(\mathbf{A}) = \sum_{i=1}^{I}\sum_{j=1}^{J}\sum_{t=1}^{T}A(i,j,t)$ is the 
total sensing volume, $E(\mathbf{A})$ is an entropy-based measure of the spatiotemporal 
distribution of sensing visits \cite{ji2016urban}, and $\alpha \in [0,1]$ controls the 
trade-off between sensing volume and distributional diversity. Higher $\phi(\mathbf{A})$ 
indicates greater sensing utility.

\paragraph{Coverage Gini.}
To quantify the spatial concentration of sensing effort, let $A_{ij}=\sum_{t=1}^{T}A(i,j,t)$ 
denote the cumulative sensing volume in grid cell $(i,j)$, and let $\bar{A}$ be the mean sensing volume 
across all $I \times J$ cells. Coverage Gini is defined as
\begin{equation}
G = \frac{\sum_{i=1}^{I}\sum_{j=1}^{J}\sum_{k=1}^{I}\sum_{l=1}^{J}
\left|A_{ij}-A_{kl}\right|}{2(IJ)^2\bar{A}},
\label{eq:coverage_gini}
\end{equation}
where lower values indicate a more spatially distributed sensing effort and higher values 
indicate greater spatial concentration.

\paragraph{Uncovered Rate.}
We define the Uncovered Rate as the proportion of eligible spatial cells that receive 
no sensing visits over the task horizon:
\begin{equation}
\mathrm{UR} = \frac{1}{|\mathbf{C}|}
\sum_{(i,j)\in\mathbf{C}}\mathbb{I}(A_{ij}=0),
\label{eq:uncovered_rate}
\end{equation}
where $\mathbf{C}$ denotes the set of eligible spatial cells and $\mathbb{I}(\cdot)$ 
is the indicator function. Lower values indicate better spatial coverage.

\paragraph{Participant Recruitment Frequency.}
To characterize the distribution of participant recruitment, we record the number 
of times each participant is recruited across repeated task instances. Let $r_n$ denote 
the recruitment frequency of participant $n$ among $N$ participants. 
The cumulative distribution function (CDF) of recruitment frequency is defined as
\begin{equation}
F(r)=\frac{1}{N}\sum_{n=1}^{N}\mathbb{I}(r_n\leq r),
\label{eq}
\end{equation}
where $\mathbb{I}(\cdot)$ is the indicator function. The CDF is used to compare 
the distribution and concentration of participant recruitment across methods.

\paragraph{Participant distance burden.}
For task $n$ and participant $u$, let $\ell_u^0=\|o_u-d_u\|_1$ denote the shortest grid distance
between the origin and destination, and let $L_{u,m}=\sum_k\|g_{k+1}-g_k\|_1$ denote the length of the
planned route under method $m$. We define the participant's detour distance as
\begin{equation}
    e_{u,m}=\max(L_{u,m}-\ell_u^0,0).
    \label{eq:participant_distance_proxy}
\end{equation}
We evaluate participant distance burden using three metrics: 
total detour distance, average detour distance among shared recruits, and detour distance Gini.

\textit{Total detour distance} measures the aggregate detour distance of all recruited participants:
\begin{equation}
    E_{n,m}
    =\sum_{u\in\mathbb{S}_{n,m}} e_{u,m},
    \label{eq:total_detour_distance}
\end{equation}
where $\mathbb{S}_{n,m}$ denotes the recruited set for task $n$ under method $m$.

\textit{Average detour distance} compares the same participants recruited by both baseline method and CoSense. Let
$\mathbb{S}_{n}^{\cap} =\mathbb{S}_{n,\mathrm{baseline}} \cap\mathbb{S}_{n,\mathrm{CoSense}}$
denote their shared recruited set. For each method,
\begin{equation}
    \bar{e}_{n,m}^{\cap}
    =\frac{1}{|\mathbb{S}_{n}^{\cap}|}
      \sum_{u\in\mathbb{S}_{n}^{\cap}} e_{u,m},
    \qquad |\mathbb{S}_{n}^{\cap}|>0.
    \label{eq:average_shared_detour_distance}
\end{equation}
This comparison assesses differences in route burden between methods while controlling for participant selection.

\textit{Detour distance Gini} measures how evenly detour distance is distributed among recruited participants. Let
$N_{n,m}=|\mathbb{S}_{n,m}|$. For a nonempty recruited set,
\begin{equation}
    G_{n,m}^{e} =
    \begin{cases}
        \displaystyle
        \frac{
            \sum_{u\in\mathbb{S}_{n,m}}
            \sum_{v\in\mathbb{S}_{n,m}}
            |e_{u,m}-e_{v,m}|
        }{
            2N_{n,m}E_{n,m}
        },
        & E_{n,m}>0,\\[1.2ex]
        0, & E_{n,m}=0.
    \end{cases}
    \label{eq:detour_distance_gini}
\end{equation}
Lower values indicate a more even distribution of detour distance. Unlike recruitment balance, which concerns selection
frequency across tasks, this metric describes the distribution of route burden within a task.

\paragraph{Plan adaptation metrics.}
\label{sec:plan_adaptation_metrics}
For each adaptation instance $n$, let $z_n=1$ if CoSense successfully adapts
the sensing plan to the introduced change and produces a valid, budget-feasible
solution that satisfies all applicable hard constraints, and $z_n=0$ otherwise.
The Success Rate over $N$ instances is
\begin{equation}
	\label{eq:adaptation_success_rate}
	\mathrm{SR}=\frac{1}{N}\sum_{n=1}^{N}z_n\times 100\%.
\end{equation}
For scenarios with a designated target area, let $V_n^{\mathrm{before}}$ and $V_n^{\mathrm{after}}$ 
denote the sensing activity within the target area before and after plan adjustment for adaptation 
instance $n$, respectively. We define the \emph{Target Sensing Gain} (TSG) as the average absolute 
increase in target-area sensing activity: 
\begin{equation} 
\label{eq:adaptation_target_gain}
\mathrm{TSG} = \frac{1}{N} \sum_{n=1}^{N} \left( V_n^{\mathrm{after}} - V_n^{\mathrm{before}} \right). 
\end{equation}
Let $\phi_n^{\mathrm{before}}$ and $\phi_n^{\mathrm{after}}$ be Coverage Utility before
and after adjustment, and let $C_n^{\mathrm{before}}$ and $C_n^{\mathrm{after}}$ be the
corresponding routing or recruitment costs. We report Relative Coverage Utility and Relative Cost
Change as
\begin{equation}
	\label{eq:adaptation_relative_metrics}
	\mathrm{RCU}=\frac{1}{N}\sum_{n=1}^{N}
	\frac{\phi_n^{\mathrm{after}}}{\phi_n^{\mathrm{before}}}\times100\%, \qquad
	\mathrm{RCC}=\frac{1}{N}\sum_{n=1}^{N}
	\frac{C_n^{\mathrm{after}}-C_n^{\mathrm{before}}}{C_n^{\mathrm{before}}}\times100\%.
\end{equation}
These metrics are averaged over the 10 simulated test instances for each scenario and task
scale. TSG is not applicable to scenarios without a designated sensing target.


\subsection{CoSense framework}

\begin{figure}
	\centering
	\includegraphics[trim={1.0cm 7.2cm 1.0cm 7.0cm}, clip, width=\linewidth]{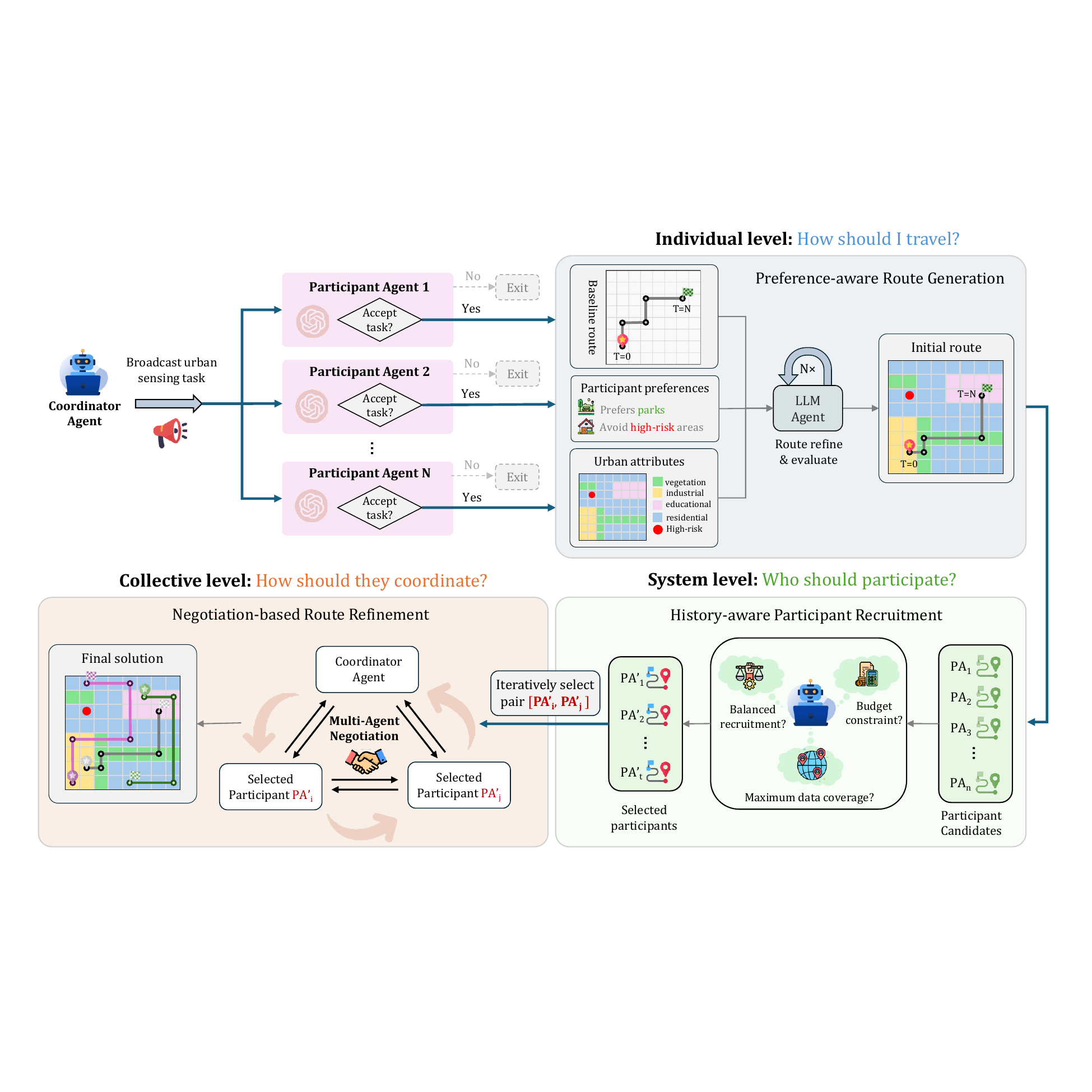}
	\caption{
		\textbf{Overview of the CoSense framework.} 
        The coordinator sends sensing requests to candidate participant agents,
        which assess task compatibility based on their availability,
        preferences and mobility constraints.
        To determine how each participant should travel,
        \textit{Preference-aware Route Generation} (PRG) enables participant
        agents to independently generate feasible routes that account for
        sensing opportunities and individual preferences.
        Based on these route proposals, the coordinator determines who
        should participate through \textit{History-aware Participant Recruitment}
        (HPR), balancing marginal sensing utility and recruitment histories
        under budget constraints.
        \textit{Negotiation-based Route Refinement} (NRR) then addresses how
        selected participants should coordinate their routes through targeted
        negotiation to reduce sensing redundancy while respecting individual
        mobility requirements.
        By combining independent parallel reasoning with selective recruitment 
        and targeted negotiation, CoSense limits unnecessary computational and 
        communication overhead while retaining the flexibility to adapt sensing 
        plans to evolving sensing requirements, participant constraints and   
        urban conditions.
	}
	\label{fig:cosense_framework}
\end{figure}

CoSense is a coordinator--participant framework that integrates LLM-based 
reasoning and interaction with established optimization procedures.
Participant agents reason about individual mobility objectives, constraints 
and preferences, while the coordinator agent manages citywide sensing 
objectives and resource allocation.
As illustrated in Figure~\ref{fig:cosense_framework}, CoSense organizes 
their collaboration into three levels of decision-making: 
\textit{preference-aware route generation} (PRG) at the individual level, 
\textit{history-aware participant recruitment} (HPR) at the system level, 
and \textit{negotiation-based route refinement} (NRR) at the collective level.
These processes progressively connect independent route planning, 
selective participant recruitment and targeted inter-agent negotiation, 
aligning individual mobility decisions with collective sensing objectives.
The framework also supports participant-specific route adjustments through 
coordinator--participant interactions as sensing requirements, participant 
needs or operating conditions evolve.
Detailed algorithms and corresponding LLM prompts are provided in 
Supplementary Sections~\ref{appendix:prg_details}--\ref{appendix:nrr_details}.

\paragraph{Preference-aware Route Generation (PRG).}
PRG determines how each participant should travel to contribute to 
urban sensing while accommodating individual mobility constraints 
and route preferences. As illustrated in Figure~\ref{fig:cosense_framework}, 
the coordinator first broadcasts sensing tasks to candidate participants, 
who independently decide whether to accept them according to their availability, 
itinerary constraints and preferences. Each accepting participant agent then 
generates a candidate route based on the task configuration and individual preferences,
without considering the routes of other participants at this stage.

For each participant $u$ that accepts a task, a heuristic route planner first
constructs a feasible baseline route $r_u^0$ that satisfies the prescribed mobility constraints.
Although this underlying routing problem is NP-hard~\cite{wang2024urban}, the heuristic solver efficiently produces a
feasible initialization, narrowing the search space for subsequent refinement.
Starting from $r_u^0$, an LLM iteratively proposes route modifications by considering the
participant-specific preference profile $\mathbf{p}_u$, grid-level urban attributes encountered
along the route, and the task configuration $\mathbf{F}$. Each proposed route is checked against
deterministic feasibility constraints. Infeasible routes are discarded, whereas feasible routes
replace the incumbent route only when they improve the composite utility:
\begin{equation}
	U(r_u;\mathbf{F},\mathbf{p}_u,\mathbf{G})
	=
	\lambda \cdot \phi(r_u;\mathbf{F})
	+
	(1-\lambda) \cdot S(r_u;\mathbf{p}_u,\mathbf{G}),
	\label{eq:route_utility}
\end{equation}
where $\phi(r_u;\mathbf{F})$ denotes the sensing-utility contribution of route $r_u$ under task
configuration $\mathbf{F}$, $S(r_u;\mathbf{p}_u,\mathbf{G})$ denotes its alignment with
participant $u$'s preferences, and $\lambda \in [0,1]$ controls the trade-off between sensing
utility and route satisfaction. The \emph{Route Satisfaction Score} is defined as
\begin{equation}
	S(r_u;\mathbf{p}_u,\mathbf{G})
	=
	\operatorname{sim}\big(\mathbf{p}_u,\mathbf{h}(r_u)\big)
	-
	\mu\,\operatorname{risk}(r_u),
	\label{eq:pss}
\end{equation}
where $\operatorname{sim}(\cdot,\cdot)$ measures the alignment between participant preferences
and the attributes encountered along the route, $\operatorname{risk}(r_u)$ aggregates
undesirable urban exposure, and $\mu$ controls the associated penalty. The empirical land-use
histogram of route $r_u$ is computed as
\begin{equation}
	\mathbf{h}(r_u)(k)
	=
	\frac{1}{L_u}
	\sum_{i=1}^{L_u}
	\mathbf{1}\!\left[\kappa(g_i)=k\right],
	\qquad k\in\mathbf{K},
\end{equation}
where $L_u$ is the route length, $\kappa(g_i)$ denotes the land-use category assigned to grid
cell $g_i$, and
\begin{equation}
	\mathbf{K} = \{\textit{vegetation}, \textit{industrial}, \textit{institutional}, \textit{medical}, \textit{residential}, \textit{commercial}, \textit{other}\}.
\end{equation}
These categories are derived from POI-based urban attributes associated with each grid cell. The
preference vector $\mathbf{p}_u$ is represented as a normalized distribution over $\mathbf{K}$,
where $\mathbf{p}_u(k)$ indicates participant $u$'s relative preference for traversing regions
of type $k$. This representation provides a compact and interpretable abstraction of participant
preferences, allowing the LLM to generate personalized routes while deterministic validation
preserves route feasibility. Algorithm~\ref{alg:route_generation} in the Supplementary Materials
provides the complete pseudocode and prompts of this module.

The independent route generation strategy is motivated by both 
computational and coordination considerations. Coordinating routes 
across the entire candidate pool before recruitment could incur 
substantial computational and communication costs, particularly as 
the number of participants increases, and lead to unnecessary 
negotiations over routes that may never be executed.
By deferring inter-agent negotiation until after recruitment, CoSense 
allows participant agents to reason independently and in parallel, 
while focusing subsequent coordination on overlapping routes among 
selected participants. This design reduces unnecessary interactions 
and facilitates scaling to larger participant pools.

\paragraph{History-aware Participant Recruitment (HPR).}
While PRG generates route proposals based on individual sensing 
opportunities and mobility preferences, HPR evaluates these proposals 
from a system-wide perspective. The coordinator incrementally recruits 
participants under the total budget $B$, accounting for the complementary 
sensing contributions of candidate routes and recruitment opportunities 
across repeated tasks. Let $\mathbf{S}$ denote the current set of 
recruited participants. For each budget-feasible candidate 
$u\notin\mathbf{S}$, the marginal coverage gain is computed as
\begin{equation}
    \Delta \phi(u\mid\mathbf{S})
    =
    \phi\big(\mathbf{A}(\mathbf{S}\cup\{u\})\big)
    -
    \phi\big(\mathbf{A}(\mathbf{S})\big),
    \label{eq:marginal_coverage}
\end{equation}
where $\mathbf{A}(\mathbf{S})$ denotes the aggregate sensing tensor 
induced by the routes of participants in $\mathbf{S}$. To account for 
recruitment opportunities across repeated tasks, we define a 
history-aware score as
\begin{equation}
    H(u)=\frac{1}{1+h_u},
\end{equation}
where $h_u$ denotes the number of previous tasks for which participant 
$u$ has been recruited. Participants recruited less frequently receive 
higher history-aware scores. The marginal coverage gain and history-aware 
score are normalized across the current budget-feasible candidates and 
combined into a composite recruitment score:
\begin{equation}
    J(u)
    =
    \beta\,\widetilde{\Delta\phi}(u\mid\mathbf{S})
    +
    (1-\beta)\,\widetilde{H}(u), \qquad \beta\in[0,1]
\end{equation}
where $\beta$ controls the trade-off between immediate sensing utility 
and balanced participant recruitment across repeated tasks.

When multiple candidates obtain scores within a predefined tie threshold, 
the coordinator invokes an LLM-based tie-breaking step that considers 
their participant profiles, candidate routes and recruitment histories. 
This allows contextual reasoning to complement quantitative recruitment 
criteria while respecting budget constraints. The selected participant 
is added to $\mathbf{S}$, and the procedure continues until no additional 
candidate can be recruited within the remaining budget.

By jointly considering marginal coverage gain and recruitment history, 
HPR coordinates independently generated route proposals at the system 
level while promoting more balanced recruitment opportunities. 
The resulting participant set also narrows the scope of subsequent 
inter-agent negotiation, allowing collective route refinement to focus 
on overlaps among selected participants. The complete pseudocode is provided in 
Algorithm~\ref{alg:participant_recruitment} in the Supplementary Materials.

\paragraph{Negotiation-based Route Refinement (NRR).}
NRR addresses how selected participants should coordinate their routes 
to improve their collective sensing contribution. Although HPR accounts 
for marginal sensing utility during recruitment, independently generated 
routes may still overlap, resulting in redundant sensing. The coordinator 
therefore focuses negotiation on highly overlapping route pairs among 
selected participants, seeking to reconcile collective sensing objectives 
with individual mobility requirements.

Given the selected participant set $\mathbf{S}$ and their routes 
$\{r_u \mid u\in\mathbf{S}\}$, the coordinator computes pairwise spatial 
overlap and prioritizes the route pair with the highest overlap.
Let $\mathbb{V}(r_u)$ denote the set of grid cells visited by route $r_u$.
The overlap between routes $r_u$ and $r_v$ is defined using the Jaccard 
similarity:
\begin{equation}
    \mathrm{Overlap}(r_u,r_v)
    =
    \frac{
        \left|\mathbb{V}(r_u)\cap\mathbb{V}(r_v)\right|
    }{
        \left|\mathbb{V}(r_u)\cup\mathbb{V}(r_v)\right|
    }.
\end{equation}
This normalized measure enables routes with different lengths to be 
compared consistently.

For each prioritized pair, the coordinator mediates a localized negotiation 
to generate alternative routes with lower spatial overlap. Candidate 
adjustments are checked against the relevant mobility constraints and 
retained only if they reduce pairwise overlap. Feasible and overlap-reducing 
proposals are then presented to the affected participant agents, which 
reason about their compatibility with individual requirements and preferences.
An adjustment is implemented only when accepted by the corresponding 
participants. Invalid, non-improving or rejected proposals may be revised 
in subsequent negotiation rounds, while route pairs for which repeated 
negotiations fail are excluded from further consideration.

By combining quantitative overlap assessment and deterministic feasibility 
checks with agent-based negotiation, NRR enables targeted collective 
coordination while respecting individual mobility requirements and preferences.
The complete procedure is provided in 
Algorithm~\ref{alg:negotiation_refinement} in the Supplementary Materials.

\section*{Data and code availability}

The mobility datasets used in this study are publicly available from their original sources. The
T-Drive trajectory dataset is available from Microsoft Research and is described in Yuan et
al.~\cite{tdriver2010}. The Grab-Posisi dataset is available through the ACM SIGSPATIAL repository
and is described in Huang et al.~\cite{grabposis2019}. New York Citi Bike trip data are available
at \url{https://citibikenyc.com/system-data}; London Santander Cycles trip data are available at
\url{https://cycling.data.tfl.gov.uk/}; and Chicago Divvy trip data are available at
\url{https://data.cityofchicago.org/Transportation/Divvy-Trips/fg6s-gzvg/about_data}.

Additional urban contextual data, including risk indicators, economic activity indicators, 
and POI-derived land-use attributes,  were collected from publicly available open-map,
government, and previously published sources, as detailed in the Supplementary Materials. The
processed spatiotemporal task instances, experimental configurations, and source code required to
reproduce the main results are available at \url{https://github.com/Guoxs/CoSense}.

\section*{Acknowledgments}

This work is supported by the National Natural Science Foundation of China (No. 62402414), the
Guangdong Basic and Applied Basic Research Foundation (No. 2025A1515011994), CCF-Kuaishou Large
Model Explorer Fund (NO. CCF-KuaiShou 2025018), the Guangzhou Municipal Science and Technology
Project (No. 2023A03J0011), the Guangzhou Industrial Information and Intelligent Key Laboratory
Project (No. 2024A03J0628), and the Guangdong Provincial Key Lab of Integrated Communication,
Sensing and Computation for Ubiquitous Internet of Things (No. 2023B1212010007).

\section*{Author contributions}

X.G. conceived the study, developed the methodology, conducted the experiments, and wrote the original manuscript.
M.P. contributed to methodology development, experimental analysis, and data visualization.
H.Y. contributed to the research design and interpretation of the results.
F.Z. contributed to refining the experimental design and critically reviewing and revising the manuscript.
F.S. and J.M. contributed to the interpretation of results and reviewed and revised the manuscript.
Y.L. supervised the research, provided scientific guidance, acquired funding, and reviewed and revised the manuscript.
All authors reviewed and approved the final manuscript.

\section*{Competing interests}
The authors declare no competing interests.

\newpage
\bibliography{ref}

\label{LastMainPage}

\clearpage

\appendix
\clearpage

\pagenumbering{arabic}

\setcounter{figure}{0}
\setcounter{table}{0}
\setcounter{equation}{0}

\renewcommand{\thepage}{\arabic{page}}
\renewcommand{\thefigure}{S\arabic{figure}}
\renewcommand{\thetable}{S\arabic{table}}
\renewcommand{\theequation}{\arabic{equation}}

\rfoot{\small\sffamily\bfseries\thepage/\pageref{LastPage}}

\begin{center}
	{\LARGE\bfseries Supplementary Materials}

\end{center}

\setlength{\tocsep}{2pc}

\titlecontents{section}[\tocsep]
  {\addvspace{6pt}\normalsize\bfseries\sffamily}
  {\contentslabel[\thecontentslabel]{\tocsep}}
  {}
  {\hfill\thecontentspage}
  []

\startcontents[appendix]
\printcontents[appendix]{}{1}{\setcounter{tocdepth}{2}}

\newpage

\subfile{supplementary}

\end{document}

%% file: tables/dynamic_conditions.tex
\begin{table*}

\setlength{\tabcolsep}{2.0pt}
\renewcommand{\arraystretch}{1.25}

\newlength{\scenariowidth}
\newlength{\metricwidth}

\setlength{\scenariowidth}{3.5cm}

\setlength{\metricwidth}{%
    (\linewidth-\scenariowidth-25\tabcolsep)/12%
}

\newcommand{\numcellwidth}{2.5em}

\newcommand{\meanbox}[1]{%
    \makebox[\numcellwidth][c]{#1}%
}

\newcommand{\stdbox}[1]{%
    \makebox[\numcellwidth][c]{$\pm$\,#1}%
}

\newcommand{\statcell}[2]{%
    \makecell[c]{%
        \rule{0pt}{2.5ex}\meanbox{#1}\\[-1.0pt]
        {\fontsize{7pt}{8pt}\selectfont
        \color{gray!75}\stdbox{#2}}\\[-0.1pt]
    }%
}

\newcommand{\statcellbold}[2]{%
    \makecell[c]{%
        \rule{0pt}{2.5ex}\textbf{\meanbox{#1}}\\[-1.0pt]
        {\fontsize{7pt}{8pt}\selectfont
        \color{gray!75}\stdbox{#2}}\\[-0.1pt]
    }%
}

\newcommand{\statcelldark}[2]{%
    \makecell[c]{%
        \rule{0pt}{2.5ex}\textbf{\meanbox{#1}}\\[-1.0pt]
        {\fontsize{7pt}{8pt}\selectfont
        \color{white!90}\stdbox{#2}}\\[-0.1pt]
    }%
}

\input{tables/metric_palette}

\caption{
\textbf{Plan adaptation performance of CoSense across simulated task-update scenarios.}
Results are reported as \textit{mean $\pm$ standard deviation} over 10 test instances
for each scenario and task scale using the Beijing dataset, with the mean shown
on the top line and the standard deviation on the bottom line of each cell.
}
\label{tab:adaptability}

{\fontsize{8pt}{9.5pt}\selectfont

\begin{tabular}{
@{}
>{\raggedright\arraybackslash}m{\scenariowidth}
*{12}{>{\centering\arraybackslash}m{\metricwidth}}
}

\Xhline{0.6pt}

\multirow{2}{*}{\makecell[l]{\textbf{Scenario}}}

& \multicolumn{3}{c}{
    \cellcolor{SRLight}
    \textcolor{SR}{{\faCheckCircle}\hspace{0.25em}\textbf{SR (\%) $\uparrow$}}
}

& \multicolumn{3}{c}{
    \cellcolor{TILight}
    \textcolor{TI}{{\faChartLine}\hspace{0.25em}\textbf{TSG $\uparrow$}}
}

& \multicolumn{3}{c}{
    \cellcolor{RCULight}
    \textcolor{RCU}{{\faIcon{map-marked-alt}}\hspace{0.25em}\textbf{RCU (\%) $\uparrow$}}
}

& \multicolumn{3}{c}{
    \cellcolor{RCCLight}
    \textcolor{RCC}{{\faCoins}\hspace{0.25em}\textbf{RCC (\%) $\downarrow$}}
}
\\

\cline{2-4}
\cline{5-7}
\cline{8-10}
\cline{11-13}

&
\cellcolor{SRLight}\textcolor{SR}{\textbf{S}} &
\cellcolor{SRLight}\textcolor{SR}{\textbf{M}} &
\cellcolor{SRLight}\textcolor{SR}{\textbf{L}}

&
\cellcolor{TILight}\textcolor{TI}{\textbf{S}} &
\cellcolor{TILight}\textcolor{TI}{\textbf{M}} &
\cellcolor{TILight}\textcolor{TI}{\textbf{L}}

&
\cellcolor{RCULight}\textcolor{RCU}{\textbf{S}} &
\cellcolor{RCULight}\textcolor{RCU}{\textbf{M}} &
\cellcolor{RCULight}\textcolor{RCU}{\textbf{L}}

&
\cellcolor{RCCLight}\textcolor{RCC}{\textbf{S}} &
\cellcolor{RCCLight}\textcolor{RCC}{\textbf{M}} &
\cellcolor{RCCLight}\textcolor{RCC}{\textbf{L}}
\\

\Xhline{0.4pt}


\scenarioicon{AdditionColor}{user-plus} Participant Addition
&
\cellcolor{SRCell}\color{SRText}\statcellgreen{100.00}{0.00} &
\cellcolor{SRCell}\color{SRText}\statcellgreen{100.00}{0.00} &
\cellcolor{SRCell}\color{SRText}\statcellgreen{100.00}{0.00}

&
\cellcolor{NA}-- &
\cellcolor{NA}-- &
\cellcolor{NA}--

&
\cellcolor{RCUGoodStrong}\statcellbold{100.88}{1.51} &
\cellcolor{RCUGood}\statcell{100.23}{0.82} &
\cellcolor{RCUGoodLight}\statcell{100.09}{0.55}

&
\cellcolor{RCCBad}\statcell{3.52}{5.02} &
\cellcolor{RCCBadLight}\statcell{0.08}{0.25} &
\cellcolor{RCCBad}\statcell{0.46}{1.15}
\\


\scenarioicon{DropoutColor}{user-minus} Participant Dropout
&
\cellcolor{SRCell}\color{SRText}\statcellgreen{100.00}{0.00} &
\cellcolor{SRCell}\color{SRText}\statcellgreen{100.00}{0.00} &
\cellcolor{SRCell}\color{SRText}\statcellgreen{100.00}{0.00}

&
\cellcolor{NA}-- &
\cellcolor{NA}-- &
\cellcolor{NA}--

&
\cellcolor{RCUBad}\statcell{98.15}{0.50} &
\cellcolor{RCUGood}\statcell{100.33}{0.86} &
\cellcolor{RCUBadLight}\statcell{99.65}{0.50}

&
\cellcolor{RCCGoodStrong}\statcellbold{-9.44}{6.46} &
\cellcolor{RCCGood}\statcell{-1.00}{2.78} &
\cellcolor{RCCGoodLight}\statcell{-0.42}{0.96}
\\


\scenarioicon{BlockedColor}{ban} Area Blocked
&
\cellcolor{SRCell}\color{SRText}\statcellgreen{100.00}{0.00} &
\cellcolor{SRCell}\color{SRText}\statcellgreen{100.00}{0.00} &
\cellcolor{SRCell}\color{SRText}\statcellgreen{100.00}{0.00}

&
\cellcolor{NA}-- &
\cellcolor{NA}-- &
\cellcolor{NA}--

&
\cellcolor{RCUBad}\statcell{96.96}{2.29} &
\cellcolor{RCUGoodStrong}\statcellbold{100.62}{0.73} &
\cellcolor{RCUNeutral}\statcell{99.94}{0.65}

&
\cellcolor{RCCGoodStrong}\statcellbold{-18.78}{7.42} &
\cellcolor{RCCGood}\statcell{-2.00}{3.80} &
\cellcolor{RCCGoodLight}\statcell{-0.67}{1.95}
\\


\scenarioicon{VisitColor}{route} Mid-route Visit
&
\cellcolor{SRCell}\color{SRText}\statcellgreen{100.00}{0.00} &
\cellcolor{SRCell}\color{SRText}\statcellgreen{100.00}{0.00} &
\cellcolor{SRCell}\color{SRText}\statcellgreen{100.00}{0.00}

&
\cellcolor{NA}-- &
\cellcolor{NA}-- &
\cellcolor{NA}--

&
\cellcolor{RCUGoodLight}\statcell{100.20}{0.55} &
\cellcolor{RCUNeutral}\statcell{99.95}{0.58} &
\cellcolor{RCUNeutral}\statcell{99.90}{0.44}

&
\cellcolor{RCCNeutral}\statcell{0.00}{0.00} &
\cellcolor{RCCNeutral}\statcell{0.00}{0.00} &
\cellcolor{RCCGoodLight}\statcell{-0.02}{0.06}
\\


\scenarioicon{PriorityColor}{star} Priority Area Sensing
&
\cellcolor{SRCell}\color{SRText}\statcellgreen{100.00}{0.00} &
\cellcolor{SRCell}\color{SRText}\statcellgreen{100.00}{0.00} &
\cellcolor{SRCell}\color{SRText}\statcellgreen{100.00}{0.00}

&
\cellcolor{TI1}\statcell{2.10}{1.04} &
\cellcolor{TI1}\statcell{3.00}{1.55} &
\cellcolor{TI1}\statcell{1.80}{0.75}

&
\cellcolor{RCUNeutral}\statcell{99.95}{1.00} &
\cellcolor{RCUGoodLight}\statcell{100.20}{0.73} &
\cellcolor{RCUBadLight}\statcell{99.82}{0.52}

&
\cellcolor{RCCBad}\statcell{0.53}{1.58} &
\cellcolor{RCCGoodLight}\statcell{-0.08}{0.25} &
\cellcolor{RCCNeutral}\statcell{0.00}{0.00}
\\


\scenarioicon{CrimeColor}{exclamation-triangle} Risk-aware Sensing
&
\cellcolor{SRCell}\color{SRText}\statcellgreen{100.00}{0.00} &
\cellcolor{SRCell}\color{SRText}\statcellgreen{100.00}{0.00} &
\cellcolor{SRCell}\color{SRText}\statcellgreen{100.00}{0.00}

&
\cellcolor{TI1}\statcell{5.70}{1.85} &
\cellcolor{TI1}\statcell{4.90}{2.30} &
\cellcolor{TI2}\statcell{8.30}{1.27}

&
\cellcolor{RCUGoodLight}\statcell{100.12}{0.66} &
\cellcolor{RCUNeutral}\statcell{100.06}{0.57} &
\cellcolor{RCUNeutral}\statcell{99.99}{0.36}

&
\cellcolor{RCCNeutral}\statcell{0.00}{0.00} &
\cellcolor{RCCBadLight}\statcell{0.08}{0.25} &
\cellcolor{RCCGoodLight}\statcell{-0.02}{0.06}
\\


\scenarioicon{EconomicColor}{building} Economic-aware Sensing
&
\cellcolor{SRCell}\color{SRText}\statcellgreen{100.00}{0.00} &
\cellcolor{SRCell}\color{SRText}\statcellgreen{100.00}{0.00} &
\cellcolor{SRCell}\color{SRText}\statcellgreen{100.00}{0.00}

&
\cellcolor{TI1}\statcell{3.40}{1.69} &
\cellcolor{TI2}\statcell{13.10}{2.43} &
\cellcolor{TI5}\color{white}\statcelldark{60.80}{7.35}

&
\cellcolor{RCUNeutral}\statcell{100.00}{0.47} &
\cellcolor{RCUNeutral}\statcell{100.03}{1.13} &
\cellcolor{RCUBadLight}\statcell{99.84}{0.51}

&
\cellcolor{RCCNeutral}\statcell{0.00}{0.00} &
\cellcolor{RCCBadLight}\statcell{0.08}{0.45} &
\cellcolor{RCCGoodLight}\statcell{-0.03}{0.09}
\\


\scenarioicon{VegetationColor}{leaf} Vegetation-area Sensing
&
\cellcolor{SRCell}\color{SRText}\statcellgreen{100.00}{0.00} &
\cellcolor{SRCell}\color{SRText}\statcellgreen{100.00}{0.00} &
\cellcolor{SRCell}\color{SRText}\statcellgreen{100.00}{0.00}

&
\cellcolor{TI1}\statcell{1.30}{0.46} &
\cellcolor{TI2}\statcell{10.10}{1.64} &
\cellcolor{TI3}\statcell{28.50}{4.22}

&
\cellcolor{RCUNeutral}\statcell{100.06}{0.69} &
\cellcolor{RCUGood}\statcell{100.28}{1.58} &
\cellcolor{RCUGoodLight}\statcell{100.14}{0.36}

&
\cellcolor{RCCNeutral}\statcell{0.00}{0.00} &
\cellcolor{RCCGoodLight}\statcell{-0.08}{0.45} &
\cellcolor{RCCGoodLight}\statcell{-0.02}{0.06}
\\

\Xhline{0.6pt}

\end{tabular}

}

\vspace{3pt}

{\fontsize{8pt}{9.5pt}\selectfont
\textbf{SR}: Success Rate;
\textbf{TSG}: Target sensing gain;
\textbf{RCU}: Relative Coverage Utility;
\textbf{RCC}: Relative Cost Change. \\
\textit{S}, \textit{M}, and \textit{L} denote the three task scales:
\textit{Small}, \textit{Medium}, and \textit{Large}.
Grey cells indicate metrics that are not applicable to the corresponding scenario.
}

\end{table*}

%% file: tables/metric_palette.tex
\definecolor{SR}{HTML}{569571}
\definecolor{SRLight}{HTML}{DBECE2}
\definecolor{SRCell}{HTML}{B8D3C2}
\definecolor{TI}{HTML}{C68E54}
\definecolor{TILight}{HTML}{F7E9D9}
\definecolor{TI1}{HTML}{F8F1EA}
\definecolor{TI2}{HTML}{F1E3D4}
\definecolor{TI3}{HTML}{E7D0B7}
\definecolor{TI4}{HTML}{D9B38C}
\definecolor{TI5}{HTML}{C68E54}
\definecolor{RCU}{HTML}{486981}
\definecolor{RCULight}{HTML}{D9E1E8}
\definecolor{RCUBad}{HTML}{E0C1A1}
\definecolor{RCUBadLight}{HTML}{F1E3D4}
\definecolor{RCUNeutral}{HTML}{F5F5F5}
\definecolor{RCUGoodLight}{HTML}{EEF5F0}
\definecolor{RCUGood}{HTML}{D6E6DC}
\definecolor{RCUGoodStrong}{HTML}{C2D9CB}
\definecolor{RCC}{HTML}{716482}
\definecolor{RCCLight}{HTML}{EBE7F0}
\definecolor{RCCGoodStrong}{HTML}{C2D9CB}
\definecolor{RCCGood}{HTML}{D6E6DC}
\definecolor{RCCGoodLight}{HTML}{EEF5F0}
\definecolor{RCCNeutral}{HTML}{F5F5F5}
\definecolor{RCCBadLight}{HTML}{F1E3D4}
\definecolor{RCCBad}{HTML}{E0C1A1}
\definecolor{NA}{HTML}{ECECEC}
\definecolor{AdditionColor}{HTML}{486981}
\definecolor{DropoutColor}{HTML}{486981}
\definecolor{BlockedColor}{HTML}{C68E54}
\definecolor{VisitColor}{HTML}{486981}
\definecolor{PriorityColor}{HTML}{C44E52}
\definecolor{CrimeColor}{HTML}{C44E52}
\definecolor{EconomicColor}{HTML}{569571}
\definecolor{VegetationColor}{HTML}{569571}
\definecolor{SR90}{HTML}{CDDFD4}
\definecolor{SR80}{HTML}{E1EDE5}
\definecolor{SR70}{HTML}{F5EBE0}
\definecolor{SR60}{HTML}{E8D2BB}
\definecolor{SRBad}{HTML}{DDBB98}
\definecolor{TIBad}{HTML}{DDBB98}

\definecolor{SRText}{HTML}{2E5B43}
\providecommand{\statcellgreen}[2]{%
    \makecell[c]{%
        \rule{0pt}{2.5ex}\textbf{\meanbox{#1}}\\[-1.0pt]
        {\fontsize{7pt}{8pt}\selectfont
        \color{SRText}\stdbox{#2}}\\[-0.1pt]
    }%
}

%% file: supplementary.tex
\setlength{\heavyrulewidth}{0.6pt}
\setlength{\lightrulewidth}{0.4pt}
\setlength{\cmidrulewidth}{0.4pt}
\setlength{\arrayrulewidth}{0.4pt}

\section{Dataset description and preprocessing}


\subsection{Datasets introduction}
\label{appendix:dataset_intro}

\begin{figure*}[!t]
	\centering
	\includegraphics[width=\linewidth]{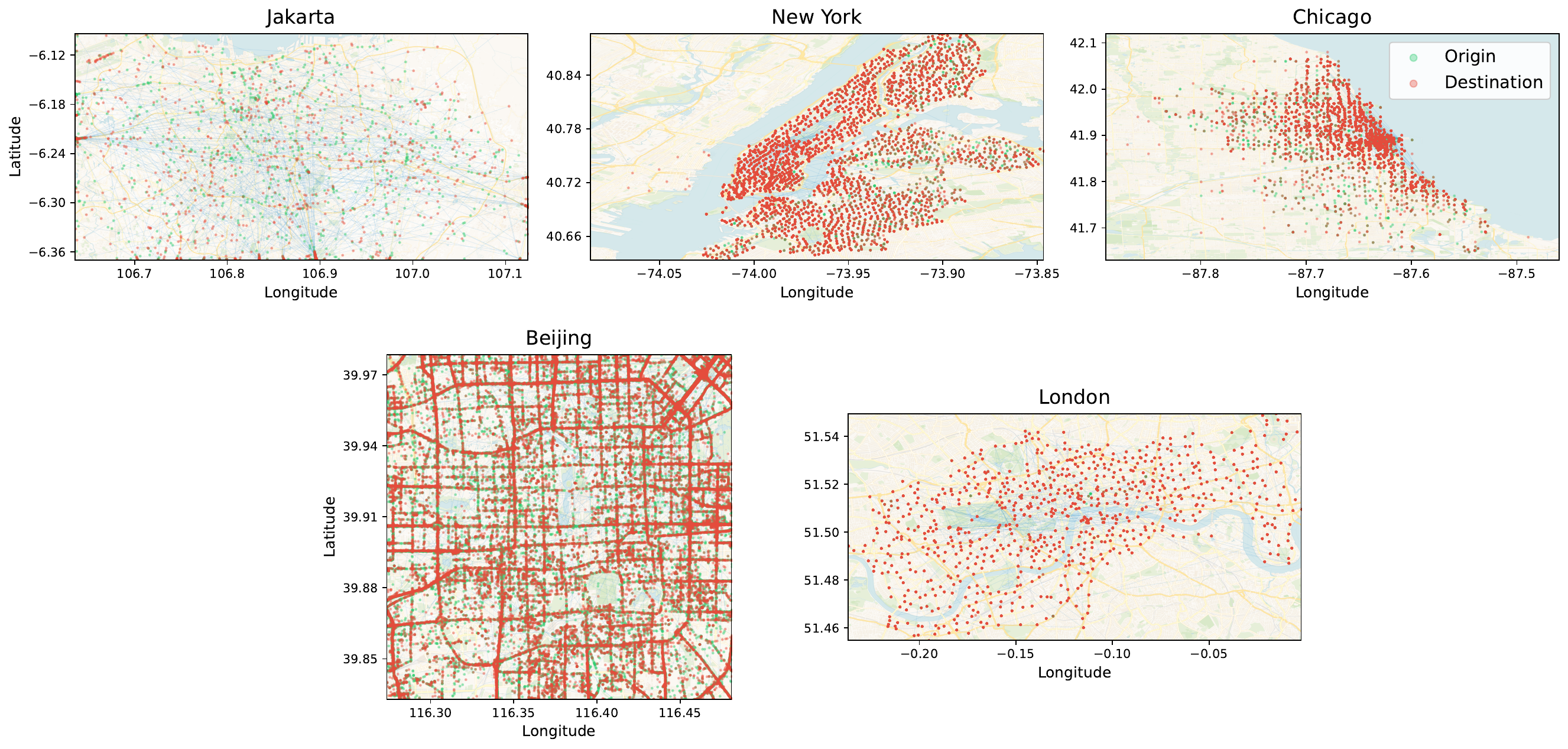}
	\caption{
		Spatial distribution of origin--destination (OD) trips across the five mobility datasets
		used in our experiments. Each panel shows a random sample of up to 30,000 trips from the
		whole dataset. Green points denote trip origins, red points denote destinations, and blue
		segments connect a subsample of OD pairs for visual clarity.
	}
	\label{fig:dataset_intro}
\end{figure*}

\input{tables/appendix_tabs/dataset_summary}

We evaluate CoSense on five real-world urban mobility datasets covering different cities, mobility
modes, data formats and spatial structures. The datasets include two GPS trajectory datasets,
T-Drive in Beijing and Grab-Posisi in Jakarta, and three bike-sharing origin--destination (OD)
datasets from New York, Chicago, and London. These datasets span taxi, ride-hailing, and
bike-sharing systems, enabling us to evaluate participatory sensing coordination under
heterogeneous movement patterns.

The Beijing dataset is derived from
T-Drive,\footnote{\url{https://www.kaggle.com/datasets/arashnic/tdriver?resource=download}} a
large-scale taxi trajectory dataset collected in Beijing. It contains one week of GPS trajectories
from 10,357 taxis, with approximately 15 million GPS points. Each record includes a taxi
identifier, timestamp, longitude, and latitude, which allows us to reconstruct continuous movement
traces. The Jakarta dataset is based on
Grab-Posisi,\footnote{\url{https://engineering.grab.com/grab-posisi}} a real-world GPS trajectory
dataset released by Grab. It contains tens of thousands of trajectories and more than 80 million
GPS pings from Southeast Asian ride-hailing trips, with fields such as timestamp, location, speed,
bearing, and GPS accuracy. For these two GPS-based datasets, we extract trajectory segments within
the selected ROI and convert them into grid-based movement records. The remaining three datasets
are station-based bike-sharing OD datasets. The New York dataset is obtained from Citi Bike system
data,\footnote{\url{https://citibikenyc.com/system-data}} which provides trip-level records
including ride ID, start and end times, start and end stations, station coordinates, and user type.
The Chicago dataset is obtained from Divvy
Trips,\footnote{\url{https://data.cityofchicago.org/Transportation/Divvy-Trips/fg6s-gzvg/about_data}}
which summarizes individual bike-sharing trips with origin, destination, and timestamps. The London
dataset is based on London Santander Cycles (Boris Bikes) trip records described by the Alan Turing
Institute,\footnote{\url{https://alan-turing-institute.github.io/TuringDataStories/stories/2022-10-06-Boris-Bikes/2023-07-07-Boris-Bikes.html}} where each journey contains start and end stations, start and end dates/times, and trip duration.
For these OD datasets, each trip is represented by its origin and destination coordinates 
and used to instantiate candidate participant mobility records.

Table~\ref{tab:mobility_dataset_summary} summarizes the five mobility datasets, including their
sensing modalities, temporal resolutions, and selected ROIs. We further visualize the sampled OD
distributions in Figure~\ref{fig:dataset_intro}. Jakarta shows a broad and diffuse movement pattern
over a large metropolitan area, reflecting the wide spatial coverage of ride-hailing trajectories.
New York exhibits dense OD activity along Manhattan and nearby boroughs, while Chicago is more
concentrated around the lakefront and central city area. Beijing presents a grid-like pattern
aligned with major roads and urban blocks, consistent with taxi GPS movements through the road
network. London shows OD trips concentrated in the central bike-sharing service region, with
visible east--west movement patterns. These differences indicate that the selected datasets cover
diverse mobility structures and provide heterogeneous testbeds for evaluating participant-aware
sensing task planning.


\subsection{Sensing task construction}
\label{appendix:task_cons}

\input{tables/appendix_tabs/detailed_task_settings}

We construct sensing task instances from the processed mobility records and the grid-level urban
contextual attributes. Each task instance defines a spatio-temporal sensing field, a task window, a
recruitment budget, and a set of feasible participants grounded in real trips. The goal is to
create comparable sensing scenarios across cities while preserving the mobility patterns and
contextual heterogeneity of each dataset. Each city ROI is represented as an $N_x \times N_y \times
	N_t$ spatio-temporal lattice. The spatial dimensions $(N_x,N_y)$ define the grid resolution, and
the temporal dimension $N_t$ is determined by the task window length and the dataset-specific time
interval. Given an ROI boundary $(\varphi_{\min},\varphi_{\max},\lambda_{\min},\lambda_{\max})$,
the spatial cell sizes are
\begin{equation}
	\Delta\varphi = \frac{\varphi_{\max}-\varphi_{\min}}{N_x},
	\qquad
	\Delta\lambda = \frac{\lambda_{\max}-\lambda_{\min}}{N_y}.
\end{equation}
A continuous coordinate $(\varphi,\lambda)$ is mapped to a grid cell by affine normalization.
Time is discretized using interval $\Delta t$. For a task window of length $W_l$, the number of
temporal slices is $W_l/\Delta t$. Table~\ref{tab:sensing_task_settings} summarizes the task
construction settings. For each dataset, we define Small, Medium, and Large settings. As the
scale increases, the spatial grid becomes finer, the task window becomes longer, and the number
of temporal slices increases from $8$ to $16$ and $32$. The number of candidate participants,
budget, reward per step, and nominal travel speed are also adjusted with scale, creating
increasingly complex coordination scenarios.

Candidate participants are instantiated from real trips observed within the selected task window.
For a trip, let $o=(r^{\mathrm{dep}},c^{\mathrm{dep}})$ and $d=(r^{\mathrm{arr}},c^{\mathrm{arr}})$
denote the origin and destination cells, and let $t_{\mathrm{dep}}$ and $t_{\mathrm{arr}}$ denote
the departure and arrival time indices relative to the task window. A trip is retained as a
feasible participant if both endpoints lie inside the ROI, the trip starts and ends within the task
window, the origin and destination cells are different, and the temporal indices satisfy $0 \leq
	t_{\mathrm{dep}} < t_{\mathrm{arr}} < N_t$. We further require a minimum travel duration of two
time steps and impose the following speed feasibility constraint:
\begin{equation}
	t_{\mathrm{arr}} - t_{\mathrm{dep}}
	\geq
	\frac{\|o-d\|_1}{v},
\end{equation}
where $\|o-d\|_1$ is the Manhattan distance between the origin and destination cells, and $v$ is
the nominal travel speed. Each feasible participant is represented as
\begin{equation}
	u_j =
	\langle
	\mathrm{participant\_id},\,
	o,\,
	d,\,
	t_{\mathrm{dep}},\,
	t_{\mathrm{arr}},\,
	v
	\rangle .
\end{equation}
Sensing targets are sampled from valid spatio-temporal grid cells. Each target is associated
with a spatial cell $g_i$, a time step $t_i$, a centroid location $\mathbf{x}_{g_i}$, the
per-step sensing reward $r_i$, and the corresponding urban contextual attributes
$\mathbf{a}_{g_i}$. These attributes include land-use composition, POI-based economic activity
indicator, and crime-based risk indicator when available. Formally, a sensing target is
represented as
\begin{equation}
	\tau_i =
	\left(
	g_i,\,
	t_i,\,
	\mathbf{x}_{g_i},\,
	\mathbf{a}_{g_i},\,
	r_i
	\right).
\end{equation}

Problem instances are generated in a reproducible sampling process. For each dataset and scale, we
first load the processed mobility records and filter them by the selected ROI. We then identify
high-activity dates and scan candidate sliding windows to find time periods with at least the
required number of feasible participants. From each valid window, we randomly draw the required
number of participants and sample sensing targets from the corresponding spatio-temporal grid. A
small temporal jitter is applied during window sampling to avoid repeatedly selecting identical
intervals.

This construction procedure creates sensing tasks with progressively increasing spatial coverage
requirements, temporal duration, and coordination difficulty. Small-scale instances focus on local
allocation under limited participant availability, whereas medium- and large-scale instances
require broader route planning and stronger coordination across participants. Applying the same
construction logic across all datasets ensures experimental comparability while retaining
city-specific mobility patterns and contextual differences.


\subsection{Urban contextual attribute construction}
\label{appendix:urban_attribute_construction}

\subsubsection{Land-use attribute construction}
\label{appendix:landuse_construction}

\begin{figure*}[!t]
	\centering
	\includegraphics[width=\linewidth]{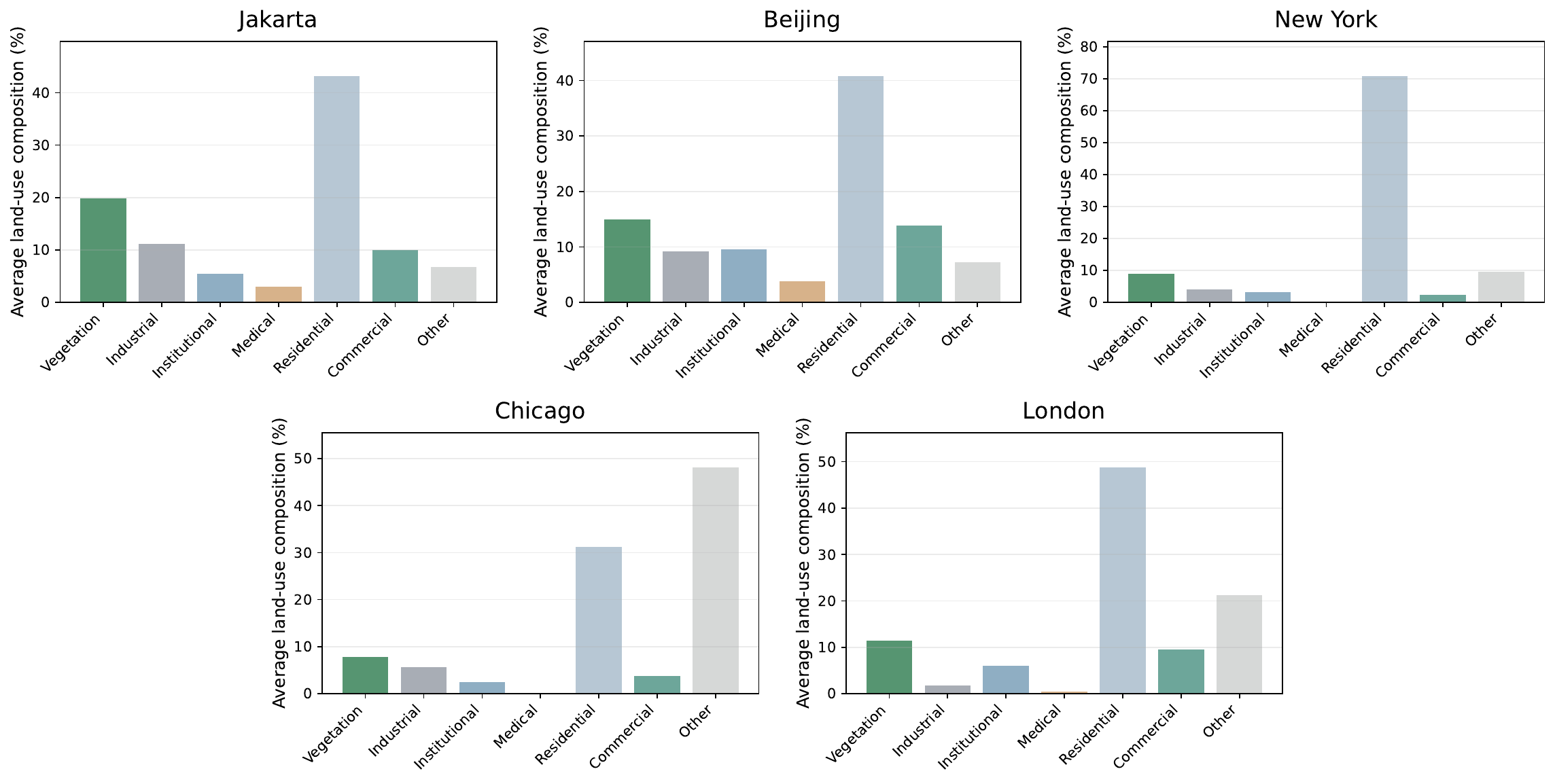}
	\caption{
		\textbf{Land-use composition} across five urban mobility datasets. Each panel reports the
		average area share of seven land-use categories within grid cells of the corresponding study
		area. Land-use attributes are derived from OpenStreetMap polygon features and aggregated to
		the grid level by spatial intersection.
	}
	\label{appendix:landuse_composition}
\end{figure*}

We annotate land-use context for five cities using a unified OpenStreetMap (OSM)-based pipeline.
The goal is to provide grid-level contextual signals that describe functional differences across
urban regions and can be used by CoSense for preference-aware route generation and context-aware
sensing coordination. For each city, polygonal OSM features are retrieved within the
dataset-specific ROI, mapped to a seven-category functional taxonomy, and aggregated onto the same
grid system as the large-scale experimental setting. This ensures that land-use annotations are
directly aligned with sensing tasks and route planning results. For each grid cell, land-use
composition is obtained by intersecting OSM polygons with the cell boundary, with areas measured
geodesically on the WGS-84 ellipsoid to avoid latitude-dependent distortion.

Land-use evidence is collected from OSM polygon features through the Overpass API. We retrieve
geometries tagged by commonly used functional or land-cover keys, including \texttt{landuse},
\texttt{leisure}, \texttt{natural}, \texttt{amenity}, \texttt{shop}, \texttt{building}, and
selected \texttt{waterway} tags. Raw OSM tags are mapped into seven land-use categories:
\emph{vegetation}, \emph{industrial}, \emph{institutional}, \emph{medical}, \emph{residential},
\emph{commercial}, and \emph{other}. Together, these categories provide a compact representation of
major urban functions. Specifically, let $g$ denote the grid cell, and $A_g$ is its geodesic area.
Each classified OSM polygon $p$ is intersected with overlapping grid cells, and its intersection
area is accumulated by category:
\begin{equation}
	A_{g,c} = \sum_{p \in \mathsf{P}_{g,c}} \mathrm{area}(g \cap p),
\end{equation}
where $\mathsf{P}_{g,c}$ denotes the set of OSM polygons of category $c$ intersecting cell $g$.
The raw area ratio is then computed as $r_{g,c}=A_{g,c}/A_g$. Since OSM polygons may not fully
cover the urban surface, the unmapped fraction is assigned to the \emph{other} category:
\begin{equation}
	u_g = \max(0,\; 1 - \sum_{c} r_{g,c}).
	\label{eq:unclassified-area}
\end{equation}
The final percentage of category $c$ in cell $g$ is computed as
\begin{equation}
	q_{g,c}
	= 100 \times
	\frac{r_{g,c} + \mathbb{I}[c=\mathrm{other}] u_g}
	{\sum_{c'} \left(r_{g,c'} + \mathbb{I}[c'=\mathrm{other}] u_g\right)}.
	\label{eq:landuse-percent}
\end{equation}
This process produces seven per-cell land-use attributes used as urban contextual features in
downstream experiments.

Figure~\ref{appendix:landuse_composition} summarizes the average land-use composition across grid
cells for the five cities. Residential land use accounts for a large share in most cities,
especially in New York, while Jakarta, Beijing, and London show more mixed land-use structures with
non-negligible shares of vegetation, commercial, institutional, and industrial categories. Chicago
has a particularly high proportion of the \emph{other} category, partly due to large water bodies
within the ROI and residual or unmapped OSM features. While the annotation depends on OSM coverage
and local tagging practices, our analysis relies on the relative functional composition of grid
cells rather than exact land-cover classification. The derived attributes therefore serve to expose
spatial differences in urban functions and provide semantic context for interpreting route planning
behavior.

\subsubsection{POI-based economic activity indicator construction}
\label{appendix:economic_construction}

\begin{figure*}[!t]
	\centering
	\includegraphics[width=\linewidth]{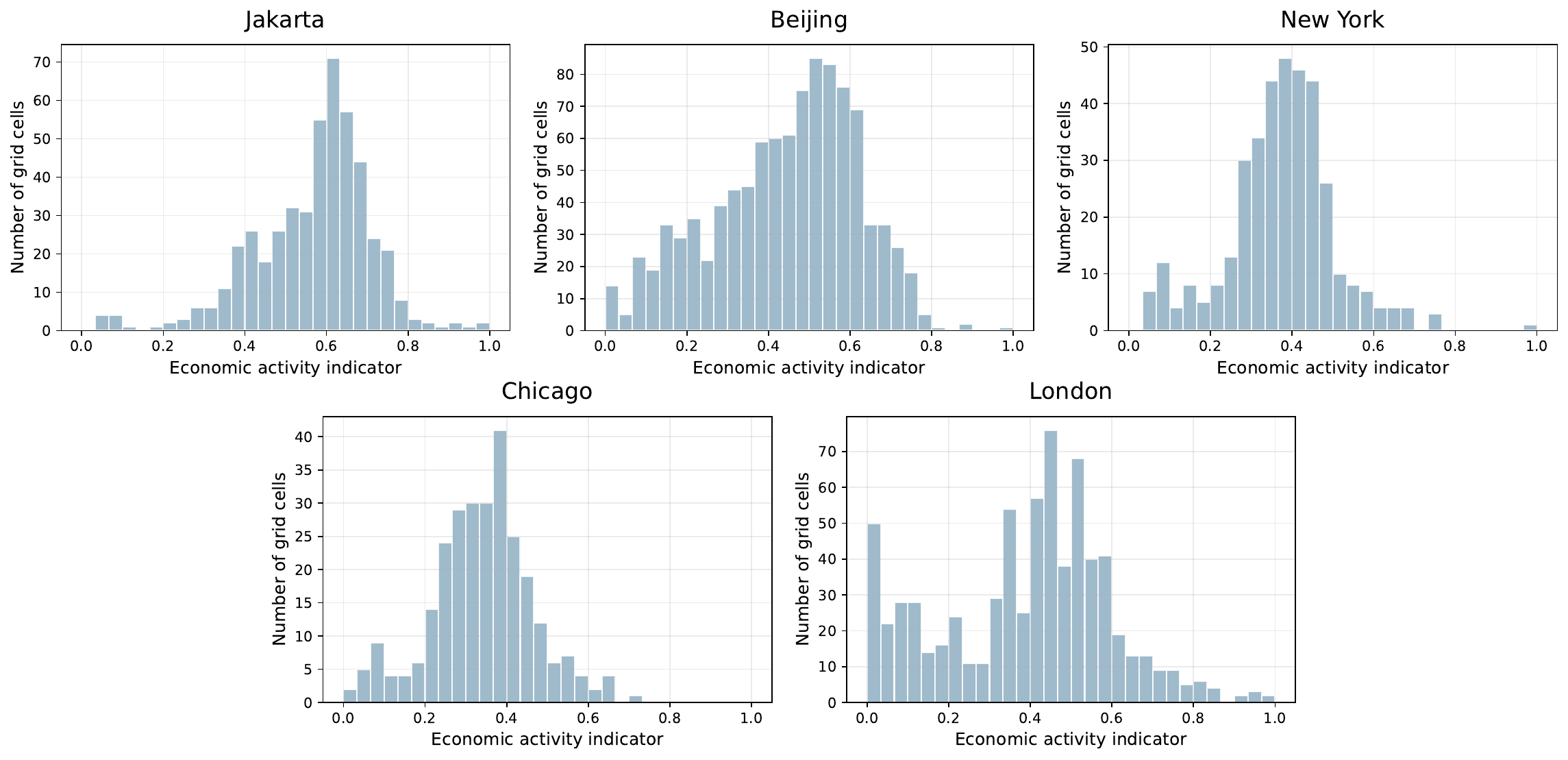}
	\caption{
		Distribution of \textbf{economic activity indicator} across spatial grid cells for the five cities.
		The indicator combines POI density, diversity, and related place attributes,
		normalized to $[0,1]$ per city. Histograms report the number of grid cells falling within
		each score bin ($30$ bins over $[0,1]$).
	}
	\label{appendix:urban_attr_economic}
\end{figure*}

We construct a cell-level economic activity indicator for five cities using POI data from the Google
Places API. The goal is not to estimate official income or socioeconomic statistics, but to provide
a spatially explicit contextual signal that reflects local commercial and service intensity. For
each city, POIs are queried around the center of each grid cell under the same grid system as the
Large experimental configuration in CoSense. This ensures that the resulting economic activity
attributes are directly aligned with sensing tasks and route planning results.

We focus on eight POI categories that are commonly associated with urban economic and service
activity: \texttt{restaurant}, \texttt{cafe}, \texttt{shopping\_mall}, \texttt{supermarket},
\texttt{bank}, \texttt{atm}, \texttt{lodging}, and \texttt{transit\_station}. For each grid cell
$g$, POIs returned from different categories are merged and deduplicated by place identifier. Let
$n_{g,c}$ denote the number of POIs of category $c$ in cell $g$, and let $A_g$ denote the
approximate ground area of the cell. We first compute the category-level POI density as $d_{g,c} =
	n_{g,c}/{A_g}$. A category-weighted POI density is then calculated as $\tilde{d}_g = \sum_{c} w_c
	d_{g,c}$, where the weights are set as $w=\{0.22, 0.14, 0.18, 0.12, 0.16, 0.06, 0.08, 0.04\}$ for
\texttt{restaurant}, \texttt{cafe}, \texttt{shopping\_mall}, \texttt{supermarket}, \texttt{bank},
\texttt{atm}, \texttt{lodging}, and \texttt{transit\_station}, respectively. These weights
emphasize dense commercial and service activities while also accounting for financial, hospitality,
and transit-related functions. In addition to weighted POI density, we compute four complementary
indicators. The first is POI category diversity, measured by the Shannon entropy of category
counts:
\begin{equation}
	H_g = -\sum_{c:n_{g,c}>0} \frac{n_{g,c}}{N_g}
	\log \frac{n_{g,c}}{N_g},
\end{equation}
where $N_g$ is the number of unique POIs in cell $g$. We also compute bank density $b_g$, the
ratio of high-rated POIs $\rho_g$, and the average rating $\bar{r}_g$ among POIs with available
rating information. These indicators capture different aspects of local commercial vitality. All
raw indicators are min--max normalized within each city to account for differences in POI
coverage and commercial intensity across urban contexts. For a raw feature $x_g$, the normalized
value is
\begin{equation}
	\hat{x}_g =
	\frac{x_g - \min_{g'} x_{g'}}
	{\max_{g'} x_{g'} - \min_{g'} x_{g'} + \epsilon},
\end{equation}
where $\epsilon$ is a small constant for numerical stability. The final indicator is
computed as a weighted combination:
\begin{equation}
	s_g^{\mathrm{econ}}
	=
	0.40\,\widehat{d}_g
	+ 0.20\,\widehat{H}_g
	+ 0.15\,\widehat{b}_g
	+ 0.15\,\widehat{\rho}_g
	+ 0.10\,\widehat{\bar{r}}_g.
	\label{eq:economic-proxy}
\end{equation}
The resulting indicator $s_g^{\mathrm{econ}}\in[0,1]$ is used as the economic contextual attribute
of grid cell $g$. A higher indicator indicates stronger relative commercial and service intensity
within the same city.

Figure~\ref{appendix:urban_attr_economic} shows the distribution of this indicator across
grid cells in the five cities. Beijing, New York, and Chicago exhibit right-skewed distributions,
where most cells have low-to-moderate scores and only a small number of cells show high commercial
intensity, while Jakarta and London show broader score distributions. These patterns suggest
heterogeneous POI-based economic contexts across cities and grid cells. Since the score is derived
from Google Places coverage and POI metadata rather than official socioeconomic statistics, it
should be interpreted as a contextual proxy rather than a ground-truth economic measure.
Nevertheless, it provides sufficient grid-level variation for evaluating whether CoSense can
respond to different urban contexts.

\subsubsection{Risk indicator construction}
\label{appendix:risk_construction}

\begin{figure*}[!t]
	\centering
	\includegraphics[width=\linewidth]{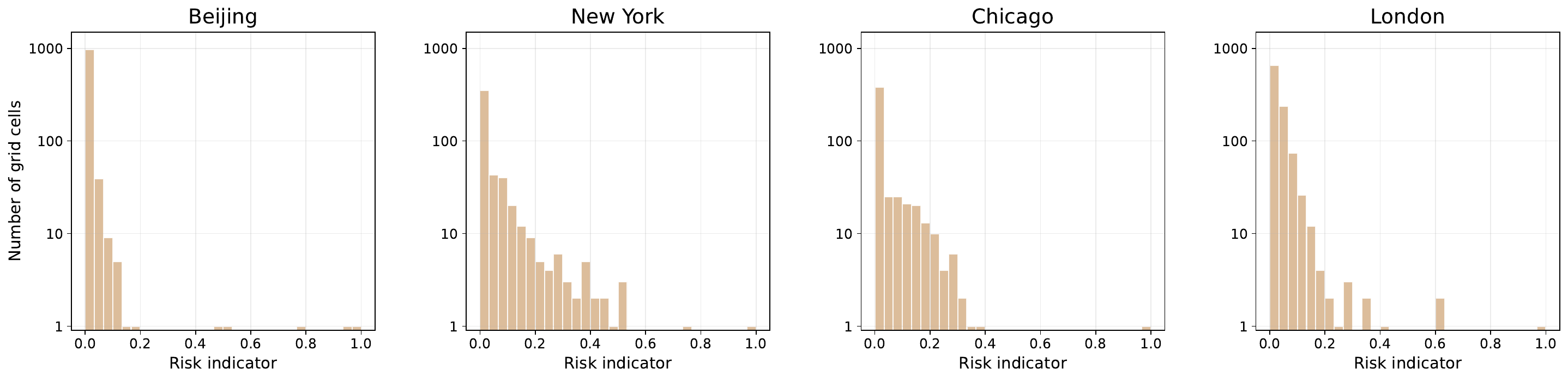}
	\caption{
		Distribution of \textbf{risk indicator} across spatial grid cells for four datasets.
		Jakarta is omitted due to the lack of matching publicly available geocoded crime data in the region of
		interest. The risk indicator on the x-axis is obtained by min–max normalizing per-cell
		crime counts to $[0,1]$ within each city. Histograms show the number of grid cells per bin
		($30$ bins over $[0,1]$) on a logarithmic y-axis.
	}
	\label{appendix:urban_attr_risk}
\end{figure*}

We construct a grid-level risk indicator using publicly available crime datasets for four cities:
Beijing, New York, Chicago, and London. Jakarta is excluded because we did not find a matching
publicly available geocoded crime data within the study ROI. The purpose of this attribute is not to estimate
absolute public safety risk, but to provide a spatial contextual signal that reflects relative
differences in recorded crime intensity across grid cells.

The Beijing crime records are obtained from the open-access dataset~\cite{zhang2025llm}. This
dataset contains approximately one million street and neighborhood crime records in China, with
geographic coordinates and timestamps extracted from public court judgment documents. For Beijing,
we retain records falling inside the study ROI and use their latitude--longitude coordinates for
spatial aggregation. The New York data are obtained from NYC Open
Data,\footnote{\url{https://data.cityofnewyork.us/Public-Safety/NYC-crime/qb7u-rbmr/about_data}}
which provides complaint records reported to the New York City Police Department, including
offenses classified as felonies, misdemeanors, and violations. The dataset includes incident-level
complaint records and spatial fields that allow crime events to be mapped to urban locations. The
Chicago data are obtained from the official Chicago Data
Portal,\footnote{\url{https://data.cityofchicago.org/Public-Safety/Crimes-2024/dqcy-ctma/about_data}}
which provides reported crime incidents from the Chicago Police Department. Records include
incident time, crime category, block-level location descriptions, and geographic coordinates, which
are used to aggregate crime events into grid-level risk indicators within the Chicago ROI. The
London data are obtained from the London street-level crime
dataset,\footnote{\url{https://www.kaggle.com/datasets/rahulladhani/london-street-level-crime-data-2024}}
which contains street-level crime records with temporal, categorical, and spatial information. We
retain records located within the London ROI and aggregate their spatial coordinates to the
corresponding grid cells to construct grid-level crime intensity. For each city, crime records are
spatially intersected with the study grid, and the resulting grid-level crime counts are used as
the basis for constructing crime-related contextual indicators.

All crime records are mapped onto the same large-scale grid system used in CoSense. For event-level
datasets with latitude and longitude coordinates, each crime record is assigned to the grid cell
containing its location. For aggregate spatial datasets, crime counts are transferred to grid cells
according to the matched spatial unit. For each grid cell $g$, we count the number of crime records
or aggregated incidents falling inside the cell:
\begin{equation}
	m_g = \sum_{i} \mathbb{I}[\mathrm{loc}_i \in g],
\end{equation}
where $\mathrm{loc}_i$ denotes the spatial location of crime record $i$. This produces a spatial
crime heatmap for each city, where higher values indicate more recorded incidents within the
corresponding grid cell. To make risk levels comparable within each city, we apply min--max
normalization to the per-cell crime counts:
\begin{equation}
	s_g^{\mathrm{risk}}
	=
	\frac{m_g - \min_{g'} m_{g'}}
	{\max_{g'} m_{g'} - \min_{g'} m_{g'} + \epsilon},
	\label{eq:risk-score}
\end{equation}
where $\epsilon$ is a small constant for numerical stability. The resulting indicator
$s_g^{\mathrm{risk}}\in[0,1]$ is used as the risk contextual attribute of grid cell $g$. A
higher indicator indicates a higher relative concentration of recorded crime incidents within the
same city.

Figure~\ref{appendix:urban_attr_risk} shows the distribution of this indicator across grid cells
for the four cities. The distributions are highly sparse and right-skewed: most grid cells have low
normalized scores, while only a small fraction of cells form moderate- or high-risk tails. This
pattern suggests strong spatial heterogeneity in the recorded crime data, but it should not be
interpreted as a precise representation of actual urban safety conditions. The sparsity may also
reflect differences in reporting practices, data coverage, geocoding precision, and the public
availability of crime records across cities. In our experiments, the risk indicator is therefore
used as a contextual proxy rather than a ground-truth safety label. Its role is to introduce
differentiated risk-related signals across grid cells, which is sufficient for evaluating whether
CoSense can respond to heterogeneous urban contexts.


\subsection{Participant preference profiles}
\label{appendix:prefer_profiles}

Empirical studies of human mobility have shown that individuals may follow different routes between the same origin and
destination, often exhibiting distinct routing preferences~\cite{lima2016understanding}.
Route choice is also influenced by the surrounding built environment, including land use, vegetation, and other urban
characteristics~\cite{broach2012cyclists,chen2018gps}. Motivated by these findings, we construct lightweight synthetic
participant profiles to introduce heterogeneous preferences into the sensing coordination process. While participants'
origins, destinations, and travel time windows are derived from observed trips, their preferences provide additional
soft guidance for selecting feasible sensing routes. Each profile contains demographic attributes, behavioural
traits, mobility information, and geographically grounded preferences, and is injected into the participant-agent
prompt to support personalized task acceptance and preference-aware route generation.
The complete profile template is shown below. Each participant profile includes
gender, age, age group, economic status, hobbies, speed, and a land-use preference vector. Gender
is sampled from three categories: male, female, and non-binary. Age is sampled from three
predefined groups: young participants aged 18--30, middle-aged participants aged 31--50, and senior
participants aged 51--70. Economic status is sampled from five levels: poor, low, middle, high, and
wealthy. Each participant is also assigned two to four hobbies from a candidate pool, such as
jogging, shopping, photography, reading, cycling, visiting parks, socializing, exploring new areas,
and volunteering. Geographic preferences are represented as a land-use affinity vector over six
urban attribute categories: vegetation, industrial, institutional, medical, residential, and
commercial areas. Each value lies in $[0,1]$ and indicates the participant's relative willingness
to traverse the corresponding type of region. These preferences are treated as soft guidance rather
than hard constraints, allowing CoSense to balance route feasibility, sensing utility, and
individual preference alignment.

\input{prompts/participant_profiles}

\input{tables/profile_design}

We further organize participants into five representative preference archetypes, as summarized in
Table~\ref{tab:profile_design}. \textit{Eco-enthusiasts} prefer green areas and quiet
neighbourhoods; \textit{city dwellers} favour residential and commercial regions;
\textit{industrial workers} are more willing to traverse industrial zones; \textit{community
	helpers} prefer areas near hospitals, schools, residential communities, and public facilities; and
\textit{explorers} exhibit relatively balanced preferences across urban environments. For synthetic
profile generation, we first sample demographic attributes and hobbies and then identify compatible
archetypes according to predefined rules involving age group, economic status, and behavioural
characteristics. These associations are introduced solely to construct heterogeneous and internally
coherent agent profiles and should not be interpreted as empirical relationships between
demographic characteristics and mobility preferences. The corresponding description and preference
vector define the participant's geographic preference profile.

The synthetic profiles are designed to provide a controlled and interpretable setting for evaluating CoSense's ability
to accommodate heterogeneous participant preferences under fixed travel demands. 
The preference archetypes and their associated affinity weights are illustrative rather than empirically calibrated.
They enable us to examine how participant preferences are incorporated into route generation and negotiation
alongside system-level sensing objectives. In real deployments, these profiles could be specified
or updated using user-reported preferences, historical mobility behaviour, or feedback from repeated sensing interactions.


\section{CoSense algorithmic details}

\subsection{Participatory sensing task definition}
\label{appendix:task_def}

We consider a participatory sensing program in which a sensing platform aims to collect
spatiotemporal data over a predefined urban region and a finite time horizon by leveraging the
routine mobility of participating individuals. Following standard formulations in urban
sensing~\cite{ji2016urban}, each participant reports mobility constraints, including an origin, a
destination, a travel speed, and a feasible travel-time window. Based on these inputs, the platform
determines which participants to recruit and assigns feasible sensing routes under a global budget
constraint, with the objective of maximizing overall sensing utility while respecting
participant-specific constraints and preferences.

The sensing region is discretized into a two-dimensional grid with index set
$\mathbf{G}=\{(i,j)\mid i=1,\dots,I,\;j=1,\dots,J\}$, and the sensing horizon is divided into
discrete time intervals $\mathbf{T}=\{1,\dots,T\}$. Let $\mathbf{U}=\{u_1,\dots,u_N\}$ denote the
set of candidate participants. Each participant $u\in\mathbf{U}$ is characterized by $u=\langle
	o_u,d_u,t_u^s,t_u^e,v_u,c_u,\mathbf{p}_u\rangle$, where $o_u,d_u\in\mathbf{G}$ denote the origin
and destination, $[t_u^s,t_u^e]$ is the feasible travel-time window, $v_u$ is the travel speed,
$c_u$ is the recruitment cost, and $\mathbf{p}_u$ denotes the participant-specific preference
profile. A feasible sensing route for participant $u$ is defined as an ordered sequence
\begin{equation}
	r_u=[(g_1,\tau_1),(g_2,\tau_2),\dots,(g_{L_u},\tau_{L_u})],
	\label{eq:route_definition_appendix}
\end{equation}
where $g_i\in\mathbf{G}$ and $\tau_i\in\mathbf{T}$, with $\tau_1\leq\cdots\leq\tau_{L_u}$. Let
$\mathbf{R}_u$ denote the set of feasible sensing routes for participant $u$. Each route
$r_u\in\mathbf{R}_u$ must satisfy participant-specific mobility and operational constraints,
including origin--destination consistency and travel-time feasibility, while seeking to align
with the participant's individual preferences.

To model participant recruitment, we introduce a binary variable
\begin{equation}
	x_u=
	\begin{cases}
		1, & \text{if participant $u$ is recruited}, \\
		0, & \text{otherwise}.
	\end{cases}
	\label{eq:selection_variable_appendix}
\end{equation}
Given a budget $B$, the total recruitment cost must satisfy
\begin{equation}
	\sum_{u\in\mathbf{U}} c_u x_u \leq B.
	\label{eq:budget_constraint_appendix}
\end{equation}
Let $\mathbf{x}=\{x_u\}_{u\in\mathbf{U}}$ and $\mathbf{r}=\{r_u\}_{u\in\mathbf{U}}$. Combining
participant recruitment and route assignment, the sensing task is formulated as
\begin{equation}
	\max_{\mathbf{x},\mathbf{r}} \quad
	\phi\big(\mathbf{A}(\mathbf{x},\mathbf{r})\big) + \eta\sum_{u\in\mathbf{U}}
	x_u S(r_u;\mathbf{p}_u) \\
	\text{s.t.}
	\sum_{u\in\mathbf{U}} c_u x_u \leq B, x_u\in\{0,1\},
	r_u\in\mathbf{R}_u,
	\forall u\in\mathbf{U}.
	\label{eq:overall_objective_appendix}
\end{equation}
where $\phi\big(\mathbf{A}(\mathbf{x},\mathbf{r})\big)$ evaluates spatiotemporal sensing
utility, $S(r_u;\mathbf{p}_u)$ measures the alignment between route $r_u$ and participant $u$'s
preference profile, and $\eta$ controls the trade-off between system-level sensing utility and
participant-level preference alignment. This formulation describes an individual sensing task.
Across repeated tasks, CoSense additionally incorporates prior recruitment records during
participant recruitment and coordinates route refinements to reduce redundant sensing.

\paragraph{Coverage utility.}
In PS, the collected data are represented by an aggregate spatiotemporal sensing tensor
$\mathbf{A}(\mathbf{x},\mathbf{r})\in\mathbb{R}^{I\times J\times T}$, where
$\mathbf{A}(\mathbf{x},\mathbf{r})(i,j,t)$ denotes the amount of data collected at grid cell
$(i,j)$ during interval $t$. For a route $r_u$, let $\mathbf{A}_{r_u}$ denote its sensing
contribution. The aggregate sensing tensor induced by the recruited routes is defined as
\begin{equation}
	\mathbf{A}(\mathbf{x},\mathbf{r})
	=
	\sum_{u\in\mathbf{U}}
	x_u\mathbf{A}_{r_u}.
	\label{eq:aggregate_sensing_appendix}
\end{equation}

Following~\cite{ji2016urban}, we define the coverage utility as
\begin{equation}
	\phi\big(\mathbf{A}(\mathbf{x},\mathbf{r})\big)
	=
	\alpha
	E\big(\mathbf{A}(\mathbf{x},\mathbf{r})\big)
	+
	(1-\alpha)
	\log
	Q\big(\mathbf{A}(\mathbf{x},\mathbf{r})\big),
	\qquad
	\alpha\in[0,1],
	\label{eq:coverage_utility_appendix}
\end{equation}
where
\begin{equation}
	Q\big(\mathbf{A}(\mathbf{x},\mathbf{r})\big)
	=
	\sum_{i=1}^{I}
	\sum_{j=1}^{J}
	\sum_{t=1}^{T}
	\mathbf{A}(\mathbf{x},\mathbf{r})(i,j,t)
	\label{eq:coverage_count_appendix}
\end{equation}
measures the total collected data volume, and $E\big(\mathbf{A}(\mathbf{x},\mathbf{r})\big)$ is
an entropy-based measure of the spatiotemporal distribution of sensing visits, as detailed
in~\cite{ji2016urban}.


\subsection{Preference-aware route generation details}
\label{appendix:prg_details}

\input{algs/PRG}

Given a sensing task broadcast by the coordinator, each candidate participant first decides whether
to accept the task according to their availability, itinerary constraints, and individual
preferences. For each participant $u$ that accepts a task, CoSense constructs a preference-aligned
feasible route before participant recruitment and route negotiation. The goal is to generate an
origin--destination route that satisfies the participant's mobility schedule while improving
sensing utility and aligning with individual preferences. The participant schedule is denoted as
$\Sigma_u=(o_u,d_u,t_u^{s},t_u^{e},v_u)$, where $o_u$ and $d_u$ are the reported origin and
destination, $t_u^{s}$ and $t_u^{e}$ specify the feasible travel-time window, and $v_u$ denotes the
travel speed. The participant-specific preference profile $\mathbf{p}_u$ characterizes the
participant's willingness to traverse different types of urban regions, while the grid map
$\mathbf{G}$ provides grid-level urban contextual attributes.

Algorithm~\ref{alg:route_generation} summarizes the preference-aware route generation process.
CoSense first invokes a heuristic route planner to obtain an initial route $r_u^0$ that satisfies
the hard mobility constraints and serves as a feasible origin--destination backbone. Starting from
this route, the participant agent iteratively refines it by considering the task configuration
$\mathbf{F}$, participant-specific mobility constraints, preference profile $\mathbf{p}_u$, and
grid-level urban attributes. Each refined route is evaluated by the following composite utility:
\begin{equation}
	U(r_u;\mathbf{F},\mathbf{p}_u,\mathbf{G})
	=
	\lambda \cdot \phi(r_u;\mathbf{F})
	+
	(1-\lambda) \cdot S(r_u;\mathbf{p}_u,\mathbf{G}),
	\label{eq:route_utility_appendix}
\end{equation}
where $\phi(r_u;\mathbf{F})$ denotes the sensing-utility contribution of route $r_u$ under task
configuration $\mathbf{F}$, $S(r_u;\mathbf{p}_u,\mathbf{G})$ denotes its alignment with
participant $u$'s preferences, and $\lambda\in[0,1]$ controls the trade-off between sensing
utility and participant preference alignment. The Route Satisfaction Score (RSS) follows
Eq.~\ref{eq:pss}, where the route attributes are represented by the empirical land-use histogram
$\mathbf{h}(r_u)$ and compared with the participant preference vector $\mathbf{p}_u$.

At each refinement step, the participant agent performs deterministic validation to ensure that the
candidate route remains executable under the mobility and operational constraints. Invalid routes
are discarded, and feasible routes are accepted only if they improve the current incumbent utility.
This design separates soft preference optimization from hard feasibility enforcement: the LLM
explores preference-aware and context-sensitive route alternatives, while the deterministic checker
guarantees route feasibility. The procedure returns the best feasible route $r_u^*$ found within
the maximum number of refinement iterations.

We next introduce the prompts used by the participant agent. The participant system prompt, shown
in \textit{Prompt 1}, defines the agent's action space and information interface. Rather than
allowing the LLM to freely generate arbitrary trajectories, the prompt grounds route generation in
a discrete spatiotemporal grid with explicit movement rules, speed-limited micro-steps, fixed
origin--destination requirements, and grid-bound constraints. It also provides access to
urban-attribute retrieval tools and semantic target-query tools based on the available urban
attributes, enabling the agent to inspect relevant grid cells before modifying a route. In this
way, the prompt translates natural-language route reasoning into a constrained planning process:
the agent can reason about land use, crime-related risk, economic-activity proxies, and
semantically specified sensing targets, while all proposed movements must remain consistent with
the grid-based mobility model.

\input{prompts/PA_system_prompt}

\input{prompts/PA_PRG_prompt}

\input{prompts/PA_route_refine_prompt}

Building on this system-level specification, the refinement prompt in \textit{Prompt 2} guides the
participant agent to improve a feasible initial route under task- and participant-specific
constraints. It provides the agent with the initial route, residual travel capacity, participant
preference profile, current coverage state, historical failed attempts, and coordinator
instructions. These inputs play complementary roles: the initial route preserves feasibility,
residual steps define the available detour budget, the preference profile introduces individual
preference signals, the coverage state discourages redundant visits, and the failed-attempt history
prevents repeated invalid strategies. The prompt therefore encourages the agent to allocate its
limited detour budget selectively.

CoSense further wraps LLM-based refinement in an iterative generation--validation--repair loop.
When a generated route violates hard constraints, the validator returns explicit diagnostic
feedback, which is inserted into the retry prompt shown in \textit{Prompt 3}. The retry prompt does
not simply ask the agent to regenerate a route; it restates the violated constraints and steers the
subsequent proposal toward task-consistent refinement. This feedback mechanism allows CoSense to
use the flexibility of language-model reasoning without relying on the LLM itself as the final
arbiter of feasibility. Overall, preference-aware route generation combines feasible
initialization, context-aware LLM refinement, and deterministic validation, enabling participant
agents to produce routes that are executable, sensing-aware, and aligned with individual
preferences.


\subsection{Participant recruitment details}
\label{appendix:hpr_details}

Once feasible candidate routes have been generated, the coordinator incrementally recruits a subset
of participants under the total budget $B$. The recruitment process balances marginal sensing
utility with balanced participant recruitment across repeated sensing tasks. Participants with high
marginal coverage gains are preferred because they contribute additional sensing value to the
current task, while participants recruited less frequently in previous tasks receive higher
history-aware scores, reducing repeated reliance on the same high-utility participants.

\input{algs/HPR}

\input{prompts/CA_tie_breaking_prompt}

Algorithm~\ref{alg:participant_recruitment} summarizes the history-aware participant recruitment
procedure. The coordinator starts from an empty recruited set $\mathbf{S}$ and iteratively selects
participants while the remaining budget is positive. At each iteration, it first filters out
candidates whose recruitment costs exceed the remaining budget. For each budget-feasible candidate
$u$, the coordinator computes the marginal coverage gain $\Delta\phi(u\mid\mathbf{S})$, which
measures the additional sensing utility obtained by adding route $r_u$ to the current recruited
set. It also computes the history-aware score $H(u)$, which assigns higher values to participants
recruited less frequently in previous tasks. The marginal coverage gains and history-aware scores
are normalized and combined into the composite recruitment score $J(u)$. Candidates whose scores
fall within the predefined tie threshold $\epsilon$ of the highest score form a set of
quantitatively comparable candidates. When this set contains more than one participant, the
coordinator invokes an LLM-based tie-breaking step that considers their candidate routes,
participant-specific profiles, and recruitment histories to make a context-aware selection.

The tie-breaking prompt used by the coordinator agent is shown in \textit{Prompt 4}. It provides
the LLM with information about the quantitatively comparable candidates and asks it to select one
participant by considering their recruitment histories and participant-specific contextual
information. Importantly, this prompt is activated only after all candidates in the tie set have
passed the budget-feasibility check and obtained comparable composite scores. Therefore, the LLM
does not override the composite recruitment criterion or budget constraint. Instead, it serves as a
constrained arbitration mechanism for near-equivalent candidates whose contextual differences are
difficult to capture through a fixed scalar score. The output is restricted to a single candidate
index, which can be directly returned to the recruitment procedure.


\subsection{Route negotiation details}
\label{appendix:nrr_details}

After participant recruitment, independently generated routes may still exhibit substantial spatial
overlap, causing redundant sensing over the same grid cells. The negotiation-based route refinement
module reduces such redundancy through targeted pairwise rerouting. Instead of replanning all
selected routes globally, CoSense repeatedly identifies the participant pair with the largest route
overlap and asks the coordinator agent to mediate a local refinement. This design avoids global
replanning while allowing route conflicts to be resolved through interaction among the coordinator
and participant agents.

\input{algs/NRR}
\input{prompts/CA_system_prompt}

Algorithm~\ref{alg:negotiation_refinement} summarizes the negotiation procedure. Given the selected
participants $\mathbf{S}$ and their current routes $\{r_u\}_{u\in\mathbf{S}}$, CoSense first
computes pairwise spatial overlap and selects the most overlapping route pair $(u,v)$ that has not
previously failed to reach agreement. If the maximum overlap is below the threshold $\tau$, the
refinement process terminates. Otherwise, the coordinator proposes alternative routes
$(\hat{r}_u,\hat{r}_v)$ together with participant-specific proposal messages $(m_u,m_v)$. Each
proposed route pair is first checked for feasibility and retained only if it reduces the pairwise
spatial overlap relative to the current routes. Feasible and overlap-improving proposals are then
evaluated by the corresponding participant agents, which return agreement decisions $(a_u,a_v)$ and
feedback messages $(f_u,f_v)$. If both participants agree, the proposed routes replace the current
routes; otherwise, the feedback is stored and used in the next negotiation round. A route pair is
added to the failed-pair set $\mathbf{P}_{\mathrm{fail}}$ when no feasible, overlap-improving, and
mutually acceptable refinement is found after $K$ rounds.

The coordinator system prompt in \textit{Prompt 5} defines route negotiation as a constrained
mediation problem. The coordinator is asked to reduce spatial overlap without treating overlap
reduction as the only objective; it must also preserve route feasibility, respect participant
preferences, follow task-specific instructions, and provide participant-specific proposal messages
that may encourage acceptance. This framing is important because route negotiation in participatory
sensing involves both system-level and participant-level objectives. A reroute that reduces overlap
may still be rejected if it violates a participant's mobility constraints, ignores preferred urban
environments, or introduces an unreasonable detour. The system prompt therefore establishes the
coordinator's role in balancing collective sensing efficiency with participant acceptability.

The coordinator rerouting prompt in \textit{Prompt 6} operationalizes the refinement step in
Algorithm~\ref{alg:negotiation_refinement}. It provides the coordinator with the two overlapping
routes, participant-specific preference profiles, prior feedback from previous negotiation rounds,
participant schedules, grid constraints, and task instructions. These inputs allow the coordinator
to search for complementary route adjustments rather than independently modifying each route. In
particular, the overlap ratio identifies the conflict to be resolved, the participant preference
profiles indicate which detours are likely to remain acceptable, and the feedback memories guide
the coordinator away from previously rejected proposals. The prompt also requires
participant-specific proposal messages, allowing the coordinator to communicate the intended
benefits of the proposed adjustments.

The participant negotiation prompt in \textit{Prompt 7} closes the negotiation loop from the
participant side. Each participant agent evaluates the proposed reroute relative to its current
route according to its mobility constraints, preference profile, task instructions, incentive
message, and accumulated feedback from previous negotiation rounds. The output consists of a binary
agreement decision and a free-form feedback message. This mechanism prevents the coordinator from
unilaterally imposing route changes and allows participant preferences to influence subsequent
negotiation rounds.

\input{prompts/CA_route_proposal_prompt}

\input{prompts/PA_negotiation_prompt}



\section{Additional results}
\label{appendix:ablation_details}

This section first provides baseline implementation details (Section~\ref{appendix:baseline_details}),
followed by analyses of participant profile and selection patterns (Section~\ref{appendix:participant_profile_analysis}),
foundation model sensitivity and component ablations (Section~\ref{appendix:ablations}),
and scalability and computational overhead (Section~\ref{appendix:results_scalability}). 
We then provide supporting results for the main experiments, 
including detailed performance comparisons (Section~\ref{appendix:perf_details}), 
spatial sensing distributions and coverage balance (Section~\ref{appendix:coverage_balance}),
mobility opportunities and spatial coverage (Section~\ref{appendix:urban_observation_analysis}),
participant distance burden (Section~\ref{appendix:participant_distance_burden}),
participant contributions across repeated tasks (Section~\ref{appendix:worker_task_contribution}), 
and plan adaptation under changing requirements and constraints (Section~\ref{appendix:adaptive_cases_details}).

\subsection{Baseline implementation details}
\label{appendix:baseline_details}

We compare CoSense with seven representative baselines that cover stochastic assignment, greedy
heuristics, metaheuristic search, dynamic programming, rule-based multi-agent coordination, and
LLM-based planning. The first five methods, including Random (RN), Task Value Priority Greedy
(TVPG), Task Cost Priority Greedy (TCPG), Multi-Start Simulated Annealing (MSA), and Graph-based
Dynamic Programming (GraphDP), are implemented following prior participatory sensing
studies~\cite{wang2024urban,ji2016urban}. These methods represent conventional planning strategies
used in urban sensing and mobile crowdsensing, ranging from randomized feasible assignment to
utility-driven optimization and graph-based route planning. We further include two agent-based
baselines, MAS and Single-LLM Agent, to evaluate the contribution of structured multi-agent
decomposition and LLM-agent reasoning and interaction.

\begin{itemize}[leftmargin=*,itemsep=0.1em,topsep=0em]

	\item \textbf{Random (RN).} RN is a stochastic assignment baseline. For each participant, an
		initial feasible route from the origin to the fixed destination is constructed using the
		\textit{Nearest Neighbor} heuristic~\cite{kool2018attention}. Sensing tasks are then randomly
		sampled and inserted into feasible positions along the route until no further feasible
		insertion is possible. Since RN ignores task utility, it serves as a stochastic reference
		baseline for feasible but non-optimized task assignment.
	\item \textbf{Task Value Priority Greedy (TVPG).} TVPG is a utility-driven greedy baseline.
		Starting from an initial feasible route, it repeatedly selects the task that provides the
		largest marginal coverage gain when inserted into a participant's route. Each candidate task
		is tested at feasible insertion positions, and the best task-route insertion is selected. If
		multiple tasks provide the same gain, the one with the lower associated cost is preferred.
		TVPG therefore emphasizes sensing effectiveness but does not explicitly consider participant
		preferences or recruitment history.
	\item \textbf{Task Cost Priority Greedy (TCPG).} TCPG follows the same insertion-based
		framework as TVPG, but prioritizes cost efficiency. At each step, it first selects the
		feasible task with the lowest associated cost. When multiple tasks have the same cost, the
		task with the higher marginal coverage gain is chosen. TCPG represents a cost-aware greedy
		strategy that tends to allocate lower-cost sensing tasks under limited budgets, but it may
		sacrifice coverage quality compared with value-prioritized methods. It serves as a useful
		contrast to TVPG by highlighting the trade-off between sensing cost and sensing utility.
	\item \textbf{Multi-Start Simulated Annealing (MSA).} MSA is a metaheuristic search baseline.
		It starts from multiple randomly generated feasible schedules and improves them through local
		modifications, such as task insertion, removal, swapping, and route adjustment. Candidate
		solutions are accepted according to a simulated annealing criterion, allowing the search to
		escape local optima while maintaining feasibility. Multiple restarts reduce sensitivity to
		initialization and improve robustness, but the method remains mainly coverage-oriented and
		does not model heterogeneous participant preferences.
	\item \textbf{Graph-based Dynamic Programming (GraphDP).} GraphDP formulates route planning as
		a graph-based dynamic programming problem. For each participant, it constructs a time-expanded
		location graph and searches for feasible paths that maximize spatiotemporal sensing coverage,
		measured by marginal entropy gain. After individual routes are generated, a participant
		replacement procedure further replaces low-contribution participants with better candidates to
		improve global coverage. GraphDP provides a strong optimization-based baseline, but it focuses
		primarily on coverage maximization.
	\item \textbf{Multi-Agent System (MAS).} MAS is a rule-based multi-agent baseline designed to
		compare LLM reasoning and interaction with predefined rules within the same multi-agent decomposition. 
        It follows the same overall multi-agent structure as CoSense, including
		participant-side route generation, coordinator-side participant recruitment, and
		post-recruitment route refinement. However, all LLM-driven components in CoSense are replaced
		with predefined algorithmic rules. Participant route generation uses predefined preference and
		coverage scores, participant recruitment combines marginal sensing utility and recruitment
		history through predefined scoring rules, and route refinement relies on overlap-based
		rerouting rules rather than natural-language negotiation. Because MAS preserves the
		multi-agent structure while removing LLM-based reasoning and interaction, it enables
		comparison between rule-based multi-agent coordination and LLM-agent coordination.
	\item \textbf{Single-LLM Agent.} The Single-LLM Agent is an end-to-end language-model planning
		baseline. Instead of decomposing the sensing problem across participant agents and a
		coordinator, a single LLM receives the global task description, participant information,
		budget constraints, and urban context, and directly generates a complete sensing plan for all
		participants. This baseline evaluates centralized LLM planning without role-specific agent
		decomposition or explicit inter-agent coordination. It therefore tests whether a single LLM
		can replace the structured participant--coordinator decomposition used by CoSense.
\end{itemize}

Together, these baselines enable three levels of comparison. The conventional non-LLM baselines
evaluate CoSense against established coverage- and cost-driven planning strategies. MAS examines 
the contribution of LLM-agent reasoning and interaction while preserving the same 
multi-agent decomposition as CoSense. The Single-LLM Agent evaluates centralized end-to-end 
LLM planning without structured multi-agent coordination. Together, these comparisons assess 
the complementary contributions of structured multi-agent decomposition and LLM-agent reasoning 
and interaction in CoSense.


\subsection{Participant profile and selection analysis}
\label{appendix:participant_profile_analysis}

\begin{figure}
	\centering
	\includegraphics[width=\linewidth]{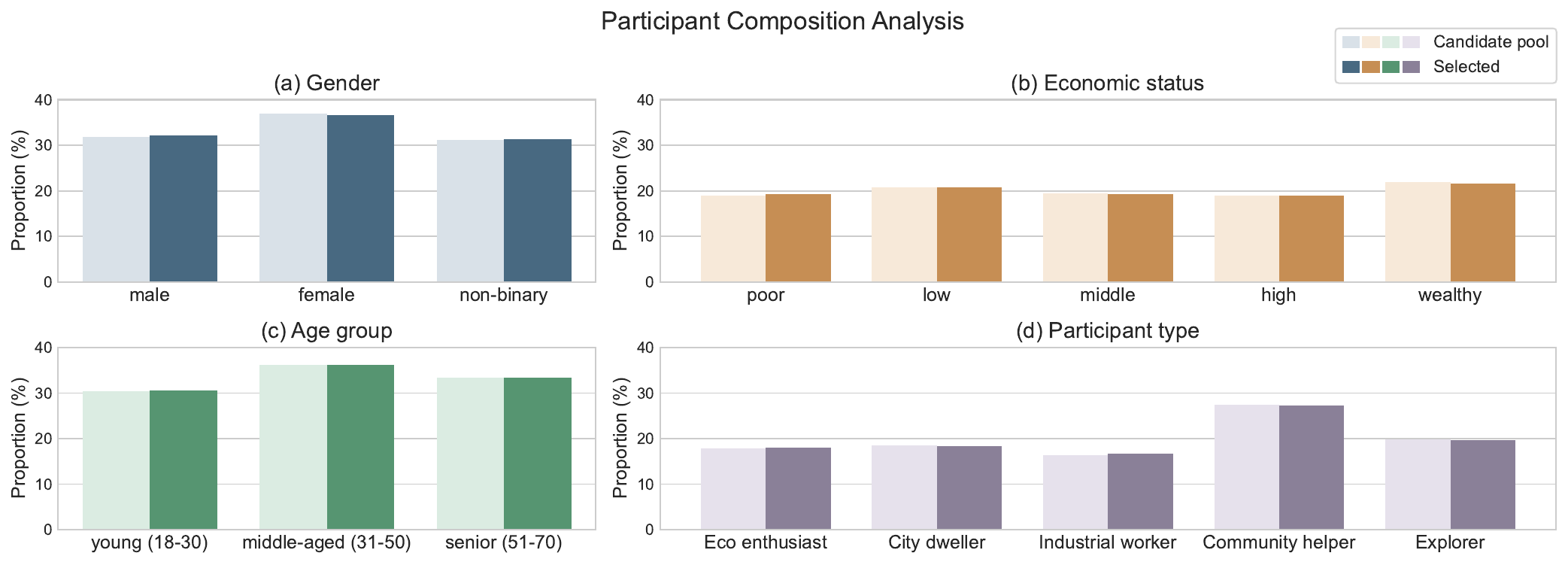}
	\caption{
        Profile composition of candidate and final participants selected by CoSense across gender, 
        economic status, age group, and participant profile type. Results are aggregated over 
        150 sensing tasks spanning five cities and three task scales, with 5,550 candidate participants
        observations and 4,490 selected participants observations.
    }
	\label{fig:participant_profile_selection}
\end{figure}

To investigate potential selection bias in CoSense, we analyze participant selection distributions 
across four profile attributes: gender, economic status, age group, and participant type. 
The analysis covers 150 sensing tasks across five cities and three task scales. As shown in
Figure~\ref{fig:participant_profile_selection}, the candidate pool is  built with relatively balanced 
representation across the four profile attributes during task construction, and CoSense selects participants 
from this pool based on the requirements of each sensing task. Across all four attributes, the distributions 
of selected participants closely follow those of the original candidate pool, indicating that 
CoSense largely preserves the initial profile distributions during  recruitment. These findings suggest 
that our framework exhibits no apparent systematic preference for particular participant profiles 
under the evaluated settings.


\subsection{Foundation model sensitivity and component ablations}
\label{appendix:ablations}

\begin{figure}
	\centering
	\includegraphics[width=\linewidth]{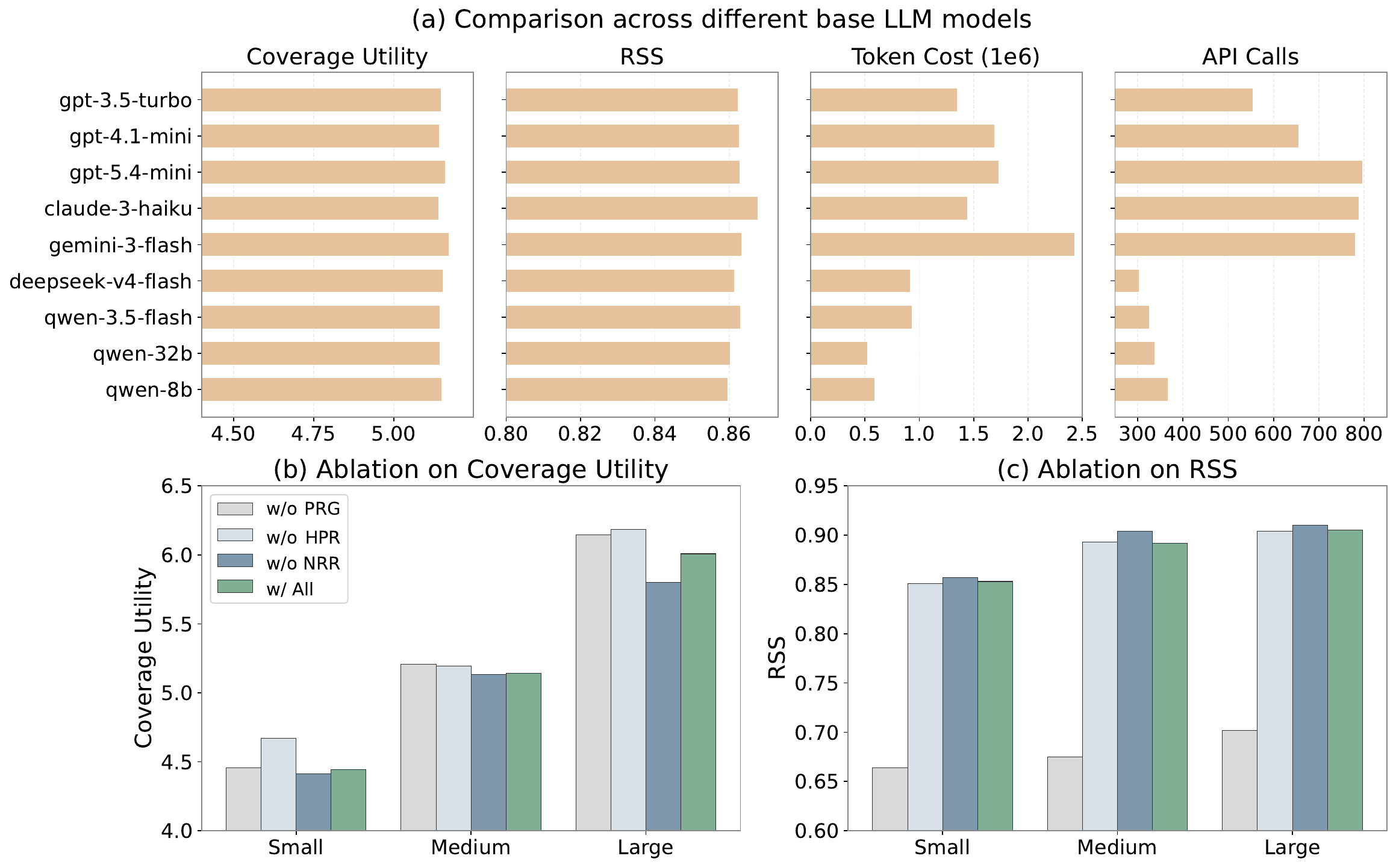}
	\caption{
		\textbf{Foundation model sensitivity and component ablations on the Beijing dataset.} 
        (a) Sensing performance and computational overhead of CoSense with nine foundation models
		under the Medium configuration, including Coverage Utility, Route Satisfaction Score (RSS),
		total token consumption ($10^6$ tokens), and API calls.
		(b--c) Component ablations under the Small, Medium, and Large configurations. ``w/ All''
		denotes the complete CoSense framework, while ``w/o PRG'', ``w/o HPR'', and ``w/o NRR''
		remove preference-aware route generation, history-aware participant recruitment, and
		negotiation-based route refinement, respectively.
	}
	\label{fig:ablation_studies}
\end{figure}

\input{tables/nego_analysis}

As a complementary analysis to the main results, we examine the sensitivity of CoSense to 
foundation model choice on the Beijing dataset. We also assess the contributions of its 
individual components through ablation studies. Specifically, we instantiate CoSense with 
nine representative LLMs under the Medium configuration and evaluate three variants that 
remove preference-aware route generation (PRG), history-aware participant recruitment (HPR), 
or negotiation-based route refinement (NRR). We report Coverage Utility and 
Route Satisfaction Score (RSS), defined in Eq.~\eqref{eq:pss}, to assess sensing utility and 
alignment with participant route preferences.

As shown in Figure~\ref{fig:ablation_studies}(a), CoSense achieves broadly comparable coverage
utility and RSS across the tested models, indicating that its sensing performance is not tied to a
single model provider or architecture. Several models achieve comparable sensing performance despite 
substantial differences in computational overhead. Token consumption and API calls, however, vary
considerably across models because of differences in response length, interaction patterns, and
route-generation behavior. These results suggest that the base model can be selected according to
the desired trade-off between sensing performance and inference overhead.

Figure~\ref{fig:ablation_studies}(b--c) shows the distinct contributions of the three CoSense
components. Removing PRG causes the largest and most consistent reduction in RSS across all task
scales, demonstrating its importance for aligning generated routes with participant preferences.
Removing HPR can modestly increase immediate coverage utility because recruitment decisions no
longer account for previous selection records. However, this variant is more likely to repeatedly
recruit participants with high short-term utility, leading to greater recruitment concentration
across repeated tasks. Removing NRR reduces coverage utility, particularly in the Large
configuration, where independently generated routes have more opportunities to overlap. Overall,
the ablation results confirm that the three components play complementary roles in coordinating
participatory sensing.

Table~\ref{tab:negotiation_effect} further isolates the effect of NRR across five cities under the
Medium configuration. Negotiation reduces the maximum route overlap in every city, with
particularly large reductions in New York and Chicago, where overlap decreases by approximately
60--70\%. In London, the maximum overlap is reduced to approximately 0.5\%. The reduction in
redundant route segments is accompanied by improvements in coverage utility, data entropy, and
covered data count across all five cities, indicating that sensing effort is redirected towards a
broader set of locations. These gains are achieved with only a small decrease in RSS, showing that
route negotiation improves collective sensing utility while largely preserving participant
preference alignment.


\subsection{Scalability and computational overhead}
\label{appendix:results_scalability}

\begin{figure}
	\centering
	\includegraphics[width=\linewidth]{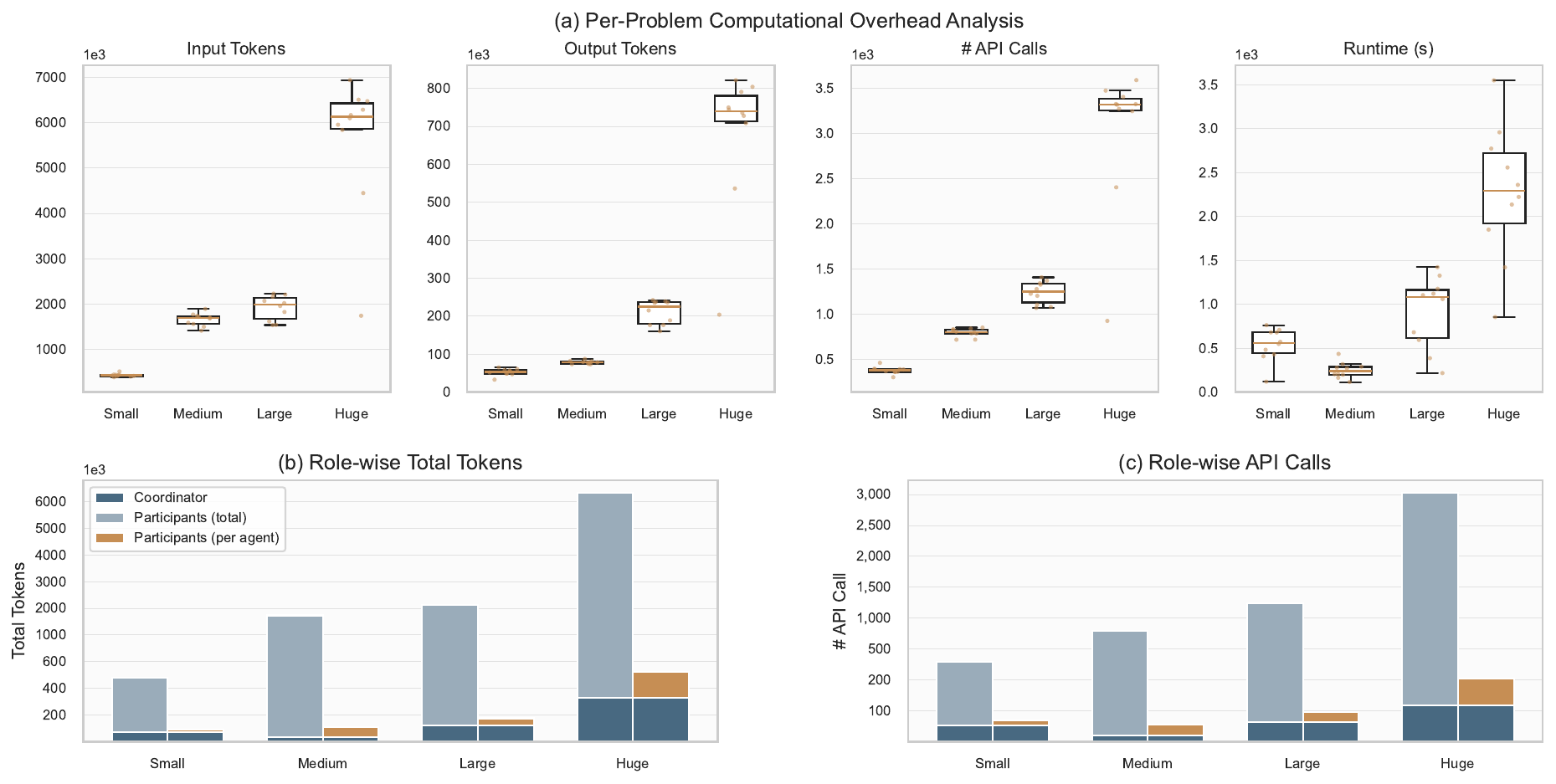}
	\hspace*{0.01\linewidth}
	\includegraphics[width=0.99\linewidth]{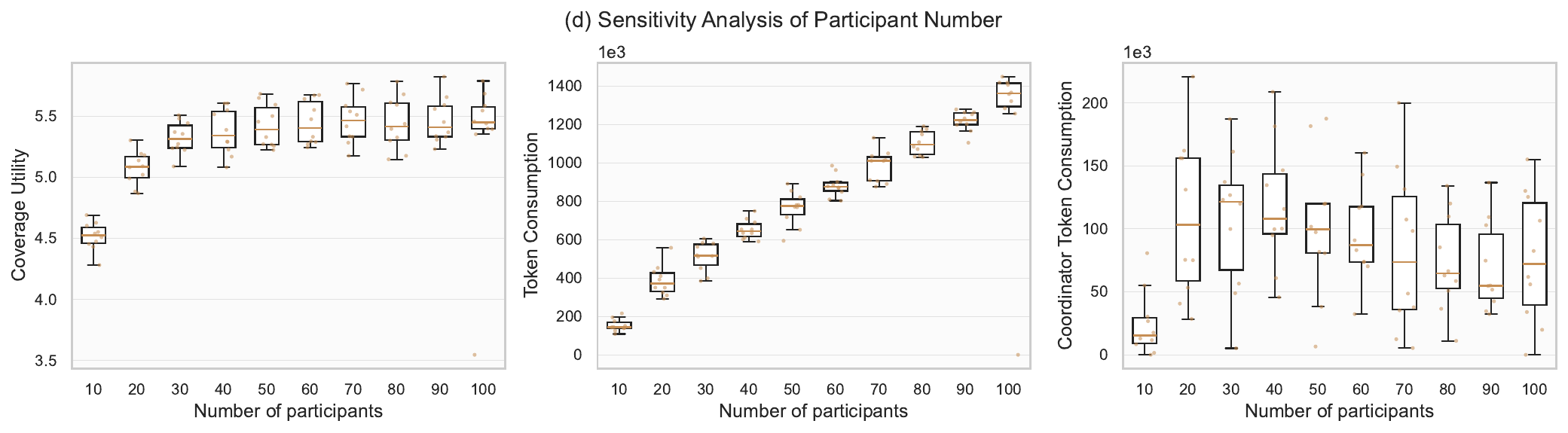}
    \caption{
    \textbf{Scalability and computational overhead of CoSense on the Beijing dataset.}
        (a) Per instance input tokens, output tokens, API calls, and runtime under the 
        Small, Medium, Large, and Huge configurations.
        (b--c) Token consumption and API calls by agent role.
        (d) Sensitivity to candidate pool size under the Beijing Medium configuration. 
    }
	\label{fig:token_usage_analysis}
\end{figure}

To characterize the computational demand of CoSense, we evaluate its inference
overhead under progressively larger sensing settings using the Beijing T-Drive
dataset. The Small, Medium, and Large configurations increase the sensing area
from 64 to 256 and 1024 regions, respectively. We further include a Huge
configuration that retains the Large task specification but increases the
candidate pool from 60 to 150 participants. This setting serves as a stress test
to examine computational scaling with participant number.

Figure~\ref{fig:token_usage_analysis}(a) shows that token consumption, API
calls, and runtime increase with task scale and candidate pool size.
Figures~\ref{fig:token_usage_analysis}(b--c) further show that participant
agents account for most token consumption and API calls, while the coordinator
contributes only a small share. This reflects the computational demand of
participant level route generation and refinement. Although participant agents
can operate in parallel, reducing inference latency, their combined token
consumption and API usage remain important computational costs.

To further examine computational scaling with participant number, we conduct
a sensitivity analysis under the Beijing Medium configuration using
\texttt{Qwen3-32B}. As shown in Figure~\ref{fig:token_usage_analysis}(d),
Coverage Utility increases rapidly with candidate pool size before gradually
saturating, whereas total token consumption grows almost linearly.
Coordinator side token consumption shows little variation, indicating that
the additional computational demand primarily comes from participant agents.
These results reveal diminishing sensing gains from expanding the candidate
pool while computational costs continue to increase, highlighting the need
to balance sensing performance against inference cost.


\subsection{Detailed coverage utility results}
\label{appendix:perf_details}

Tables~\ref{tab:jakarta_overall}--\ref{tab:london_overall} present the complete performance
comparison across five urban mobility datasets, including Beijing, Jakarta, New York, Chicago, and
London. We report coverage utility (Cov.) and Route Satisfaction Score (RSS) under Small, Medium,
and Large task scales. Each result is averaged over 10 task instances, with the standard deviation
shown in small font.

Overall, CoSense achieves the best coverage utility in most Medium- and Large-scale settings,
showing clearer performance advantages as task scale increases. This trend suggests that the
proposed multi-agent coordination mechanism becomes more beneficial in larger task scenarios. In
contrast, conventional non-LLM baselines such as RN, TVPG, TCPG, MSA, and GraphDP may perform
competitively in some Small-scale cases, but their advantages are less consistent across datasets
and scales.

In terms of RSS, CoSense also shows clear advantages over conventional optimization-based
baselines. Compared with RN, TVPG, TCPG, MSA, and GraphDP, CoSense consistently improves route
preference alignment by incorporating preference-aware route generation and participant-side
reasoning. The MAS baseline, which follows the same overall multi-agent structure but replaces
LLM-based reasoning with rule-based decisions, generally improves RSS over conventional baselines
but remains below CoSense in most cases. This indicates that LLM-based participant agents provide
additional flexibility in interpreting individual preferences and generating preference-aligned
sensing routes.

The Single-LLM baseline occasionally achieves high RSS, but its coverage utility is often
substantially lower than that of CoSense. This pattern suggests that centralized end-to-end
planning with a single LLM may have difficulty jointly coordinating participant-level route
preferences and system-level sensing objectives. By contrast, CoSense decomposes the sensing
process into participant-side route generation, coordinator-side participant recruitment, and
inter-agent route refinement. These detailed results further support the main finding that CoSense
achieves strong sensing utility while maintaining high route preference alignment across diverse
urban environments and task scales.

\input{tables/appendix_tabs/jakarta_perf}

\input{tables/appendix_tabs/beijing_perf}

\input{tables/appendix_tabs/new_york_perf}

\input{tables/appendix_tabs/chicago_perf}

\input{tables/appendix_tabs/london_perf}


\subsection{Spatial coverage distribution details}
\label{appendix:coverage_balance}

\begin{figure*}[!t]
	\centering
	\includegraphics[width=\textwidth]{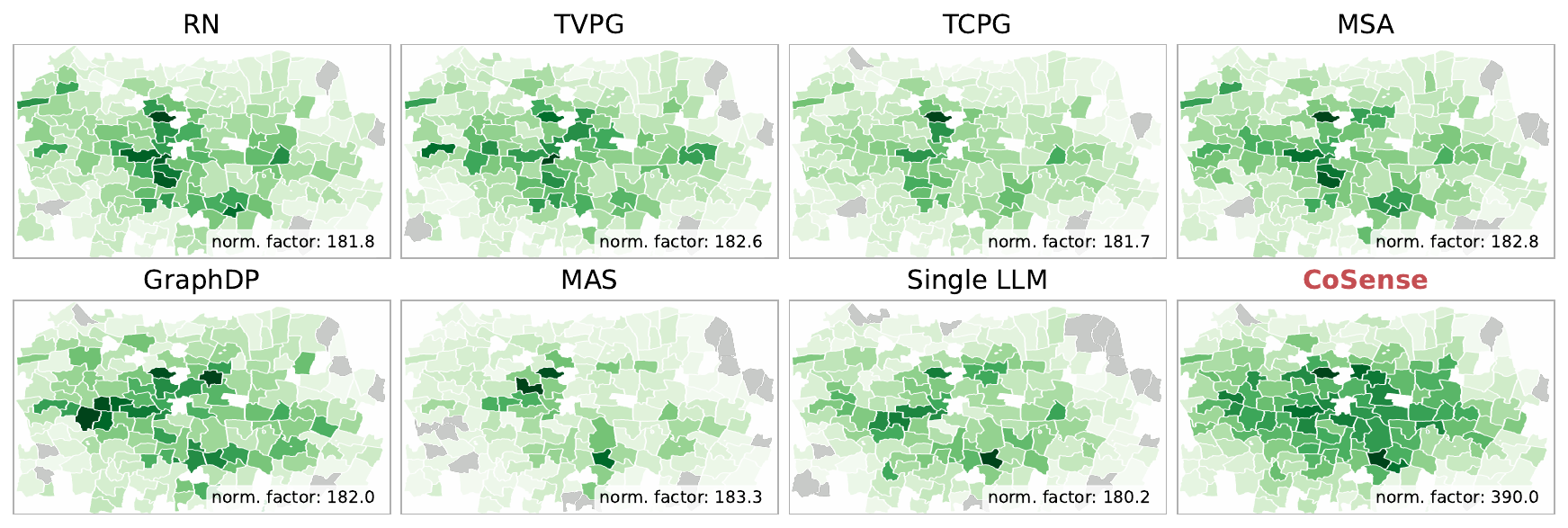}
	\caption{Region-level sensing distribution and blind spots on the \textbf{Jakarta} dataset 
	under the Large configuration. Regional sensing volume is normalized within each method; 
	darker green indicates a larger share of sensing effort. White and grey denote shared and 
	method-specific sensing blind spots, respectively.}
	\label{appendix:fig_region_map_jakarta}
\end{figure*}

\begin{figure*}[!t]
	\centering
	\includegraphics[width=\textwidth]{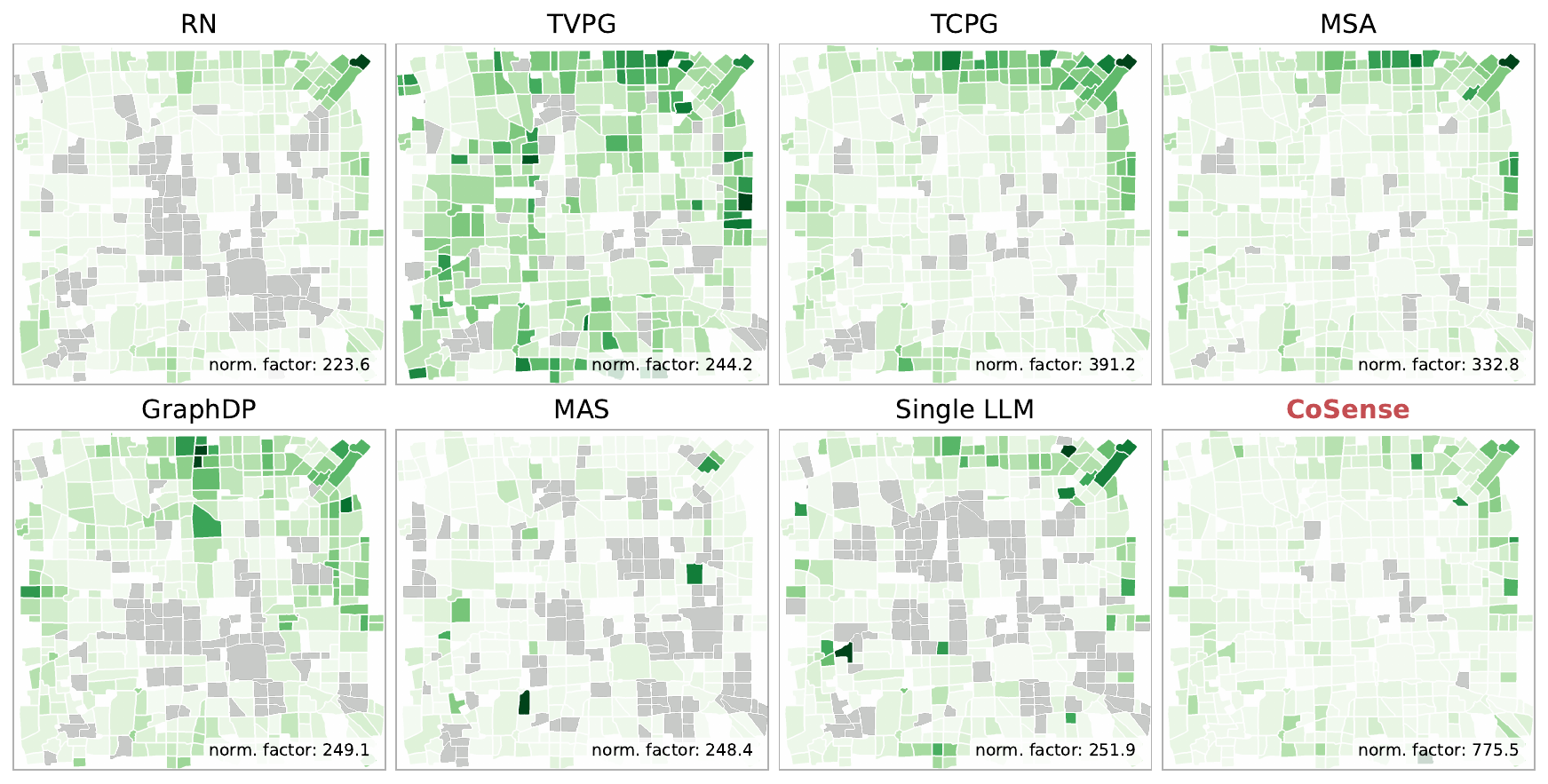}
	\caption{Region-level sensing distribution and blind spots on the \textbf{Beijing} dataset 
	under the Large configuration. Regional sensing volume is normalized within each method; 
	darker green indicates a larger share of sensing effort. White and grey denote shared and 
	method-specific sensing blind spots, respectively.}
	\label{appendix:fig_region_map_beijing}
\end{figure*}

\begin{figure*}[!t]
	\centering
	\includegraphics[width=\textwidth]{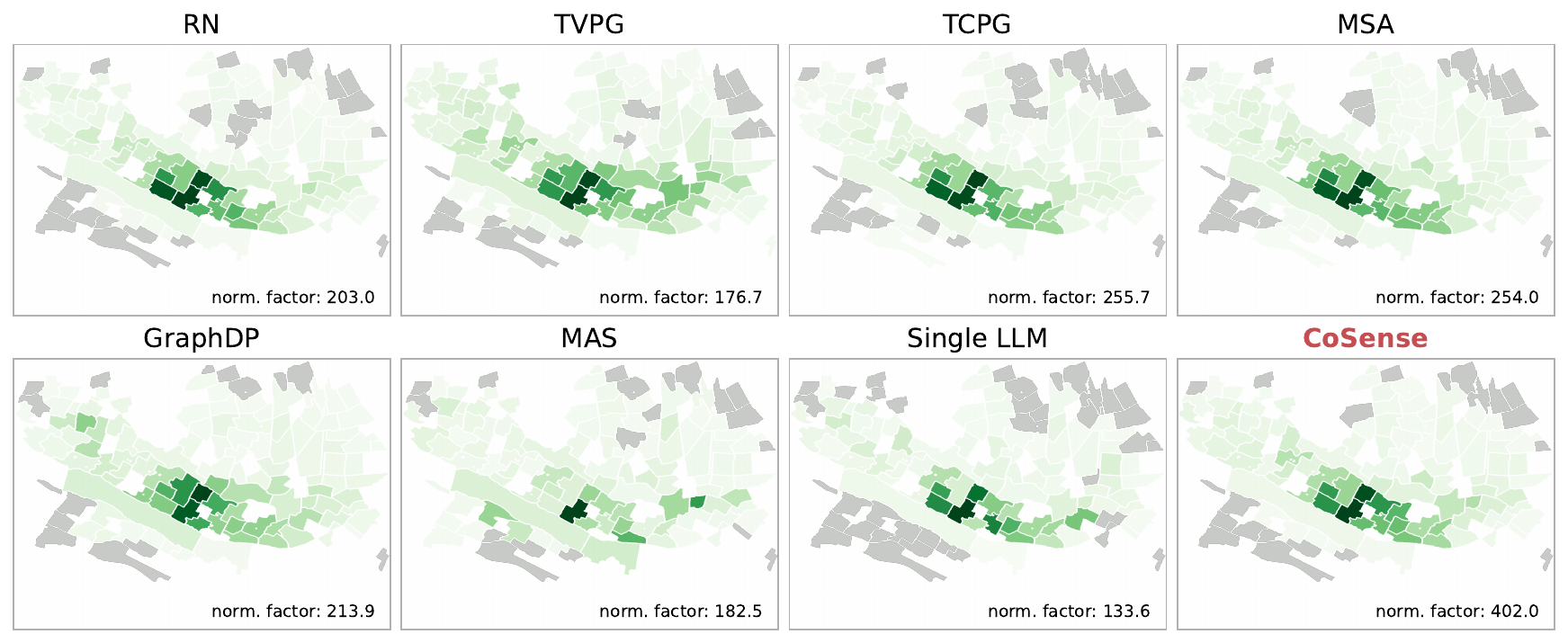}
	\caption{Region-level sensing distribution and blind spots on the \textbf{New York} dataset 
	under the Large configuration. Regional sensing volume is normalized within each method; 
	darker green indicates a larger share of sensing effort. White and grey denote shared and 
	method-specific sensing blind spots, respectively.}
	\label{appendix:fig_region_map_new_york}
\end{figure*}

\begin{figure*}[!t]
	\centering
	\includegraphics[width=\textwidth]{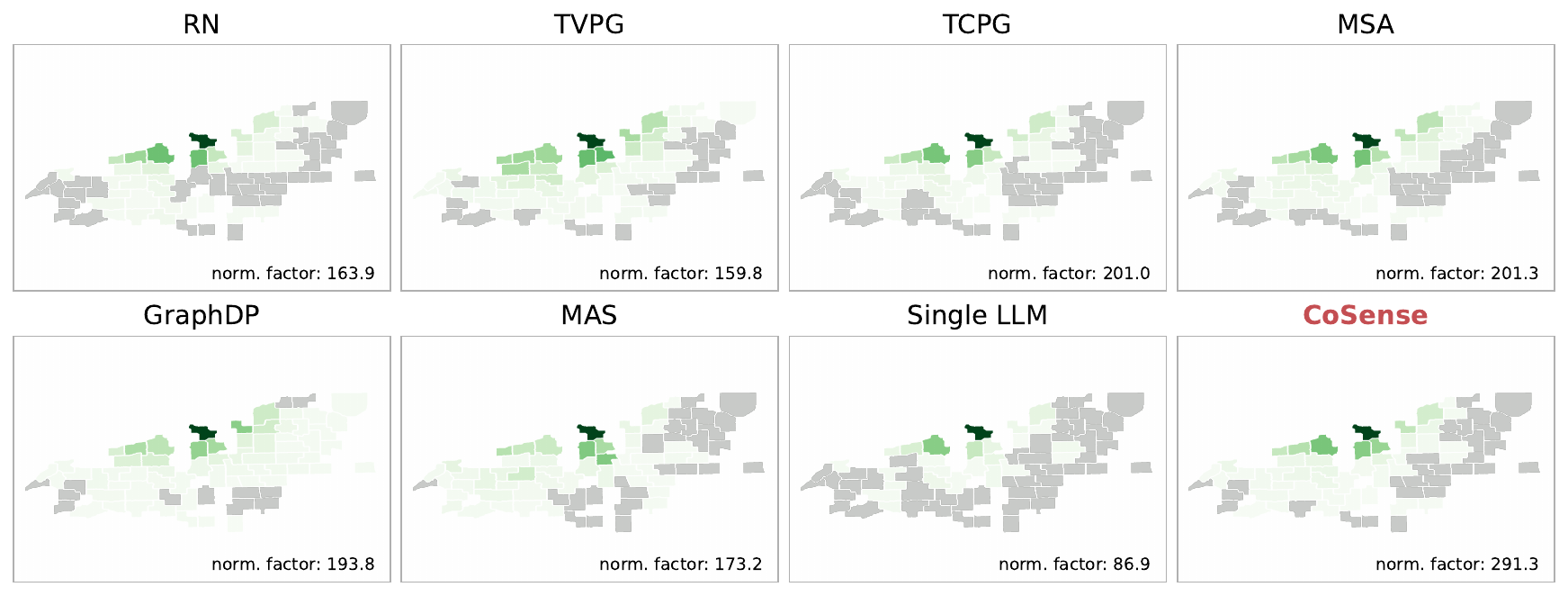}
	\caption{Region-level sensing distribution and blind spots on the \textbf{Chicago} dataset 
	under the Large configuration. Regional sensing volume is normalized within each method; 
	darker green indicates a larger share of sensing effort. White and grey denote shared and 
	method-specific sensing blind spots, respectively.}
	\label{appendix:fig_region_map_chicago}
\end{figure*}

\begin{figure*}[!t]
	\centering
	\includegraphics[width=\textwidth]{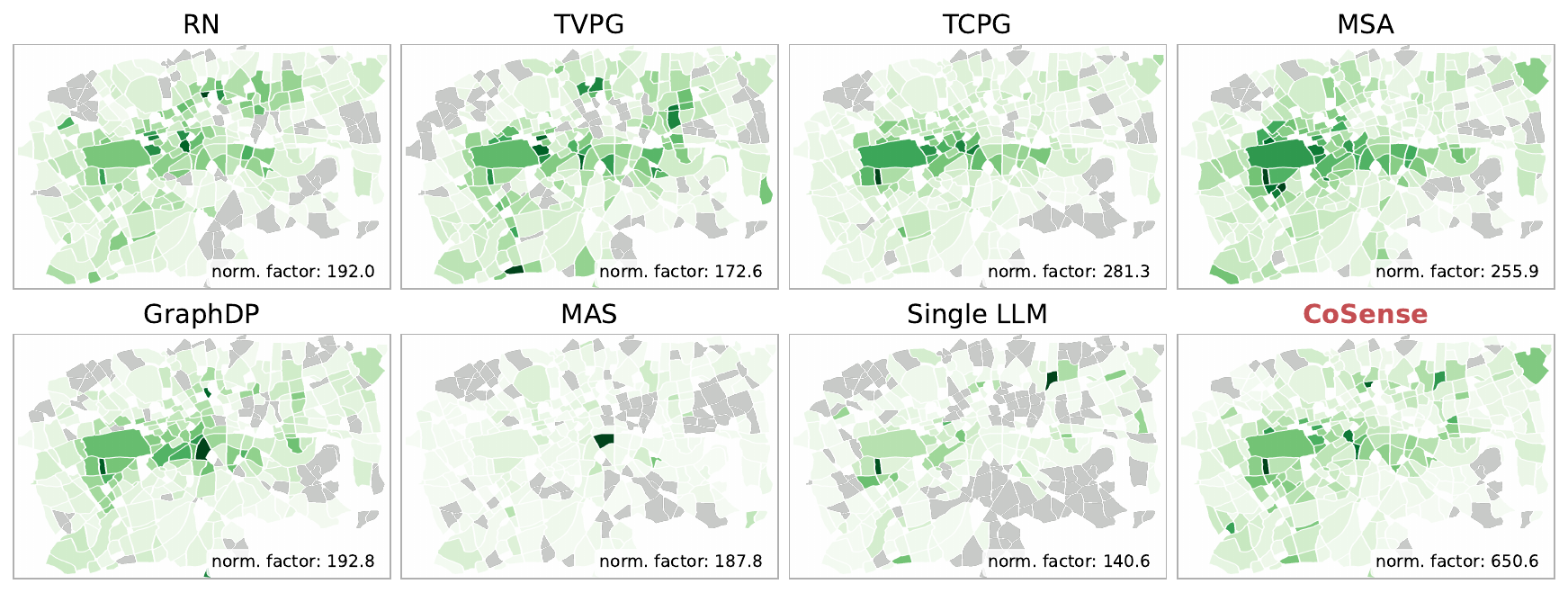}
	\caption{Region-level sensing distribution and blind spots on the \textbf{London} dataset 
	under the Large configuration. Regional sensing volume is normalized within each method; 
	darker green indicates a larger share of sensing effort. White and grey denote shared and 
	method-specific sensing blind spots, respectively.}
	\label{appendix:fig_region_map_london}
\end{figure*}

\begin{figure}[!t]
	\centering
	\includegraphics[width=0.9\linewidth]{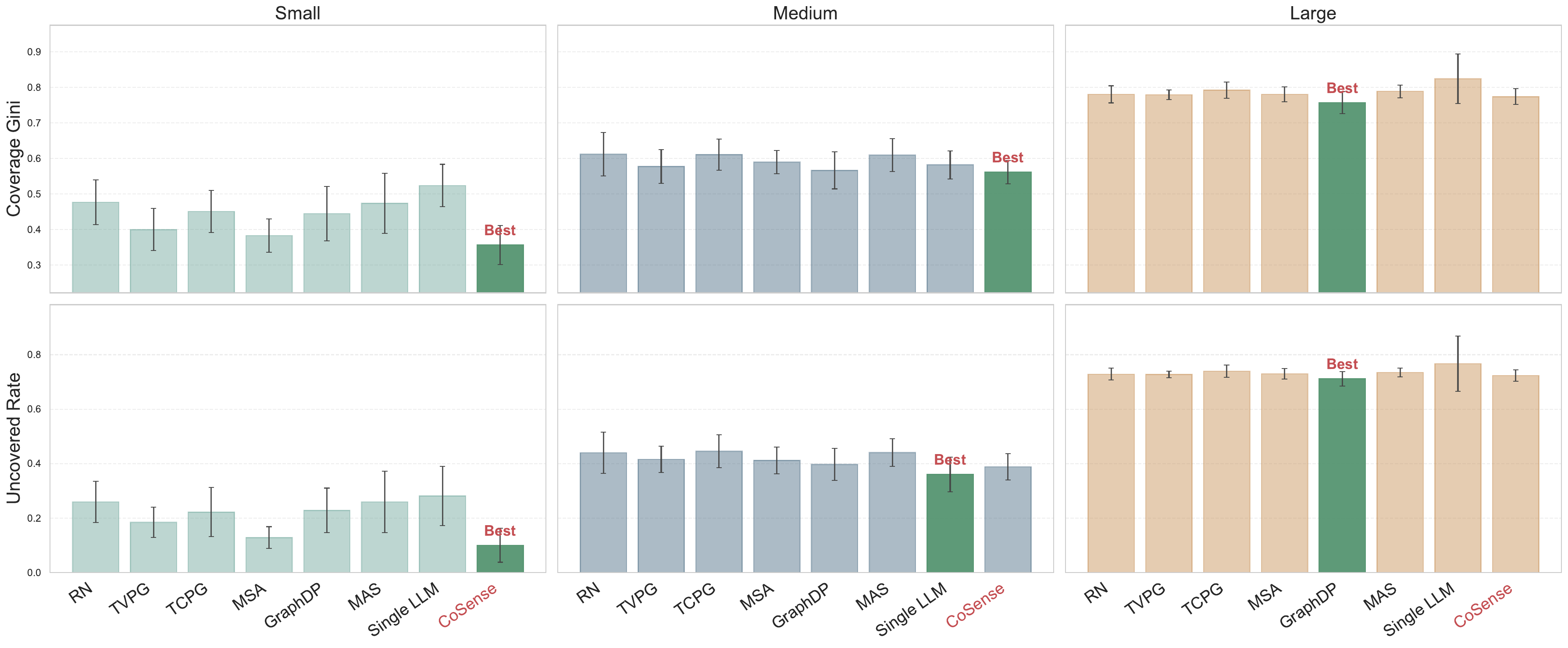}
	\caption{Spatial coverage balance on the \textbf{Jakarta} dataset across the Small, Medium, 
	and Large configurations. The top and bottom rows report \textit{Coverage Gini} and \textit{Uncovered Rate}, 
	respectively. Bars show the mean over 10 task instances, with error bars indicating one standard deviation.}
	\label{appendix:fig_balance_jakarta}
\end{figure}

\begin{figure}[!t]
	\centering
	\includegraphics[width=0.9\linewidth]{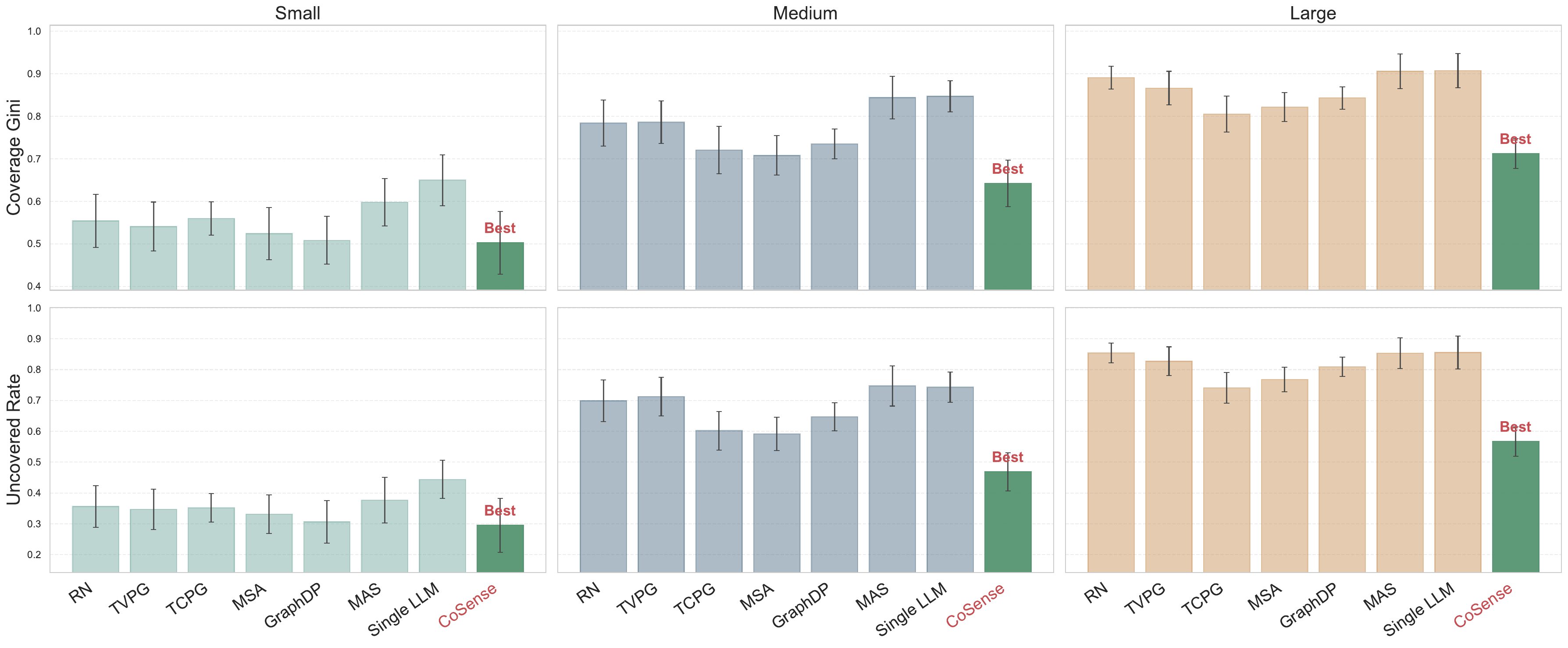}
	\caption{Spatial coverage balance on the \textbf{Beijing} dataset across the Small, Medium, 
	and Large configurations. The top and bottom rows report \textit{Coverage Gini} and \textit{Uncovered Rate}, 
	respectively. Bars show the mean over 10 task instances, with error bars indicating one standard deviation.}
	\label{appendix:fig_balance_beijing}
\end{figure}

\begin{figure}[!t]
	\centering
	\includegraphics[width=0.9\linewidth]{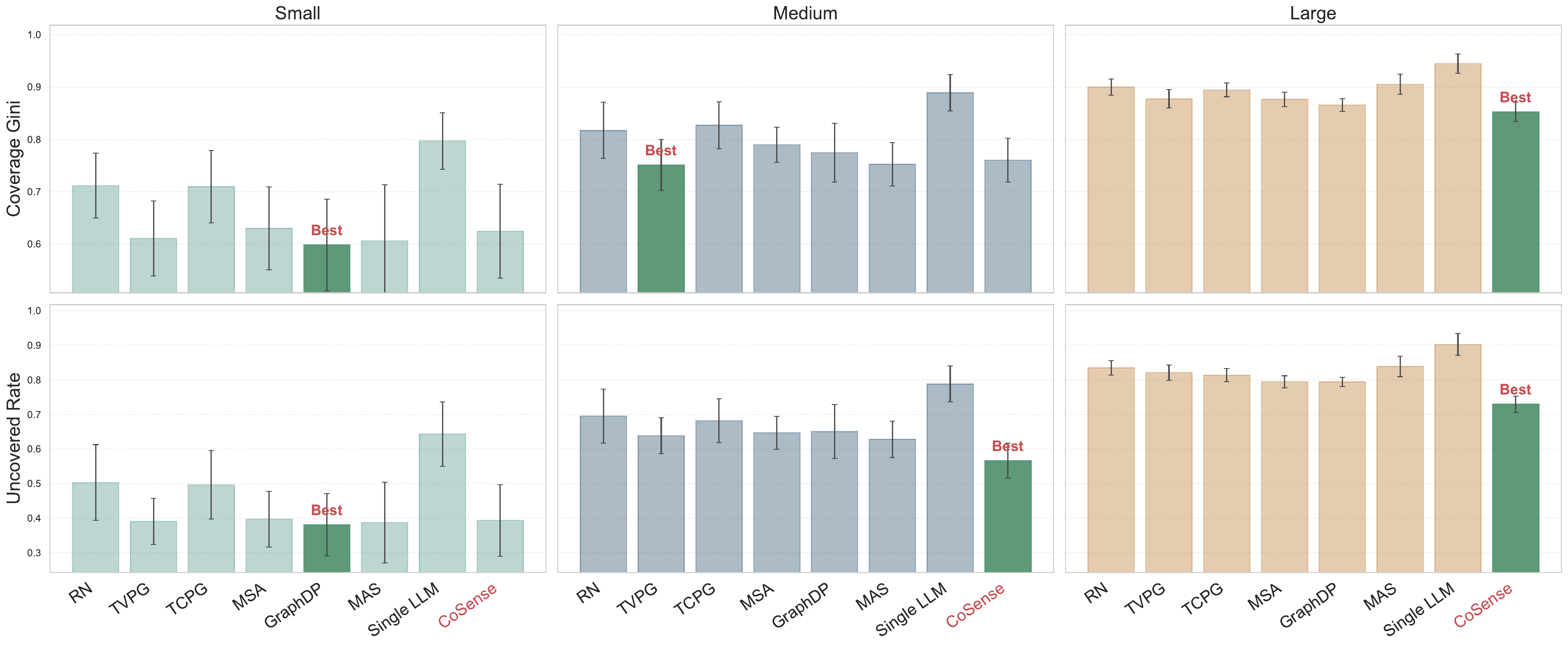}
	\caption{Spatial coverage balance on the \textbf{New York} dataset across the Small, Medium, 
	and Large configurations. The top and bottom rows report \textit{Coverage Gini} and \textit{Uncovered Rate}, 
	respectively. Bars show the mean over 10 task instances, with error bars indicating one standard deviation.}
	\label{appendix:fig_balance_new_york}
\end{figure}

\begin{figure}[!t]
	\centering
	\includegraphics[width=0.9\linewidth]{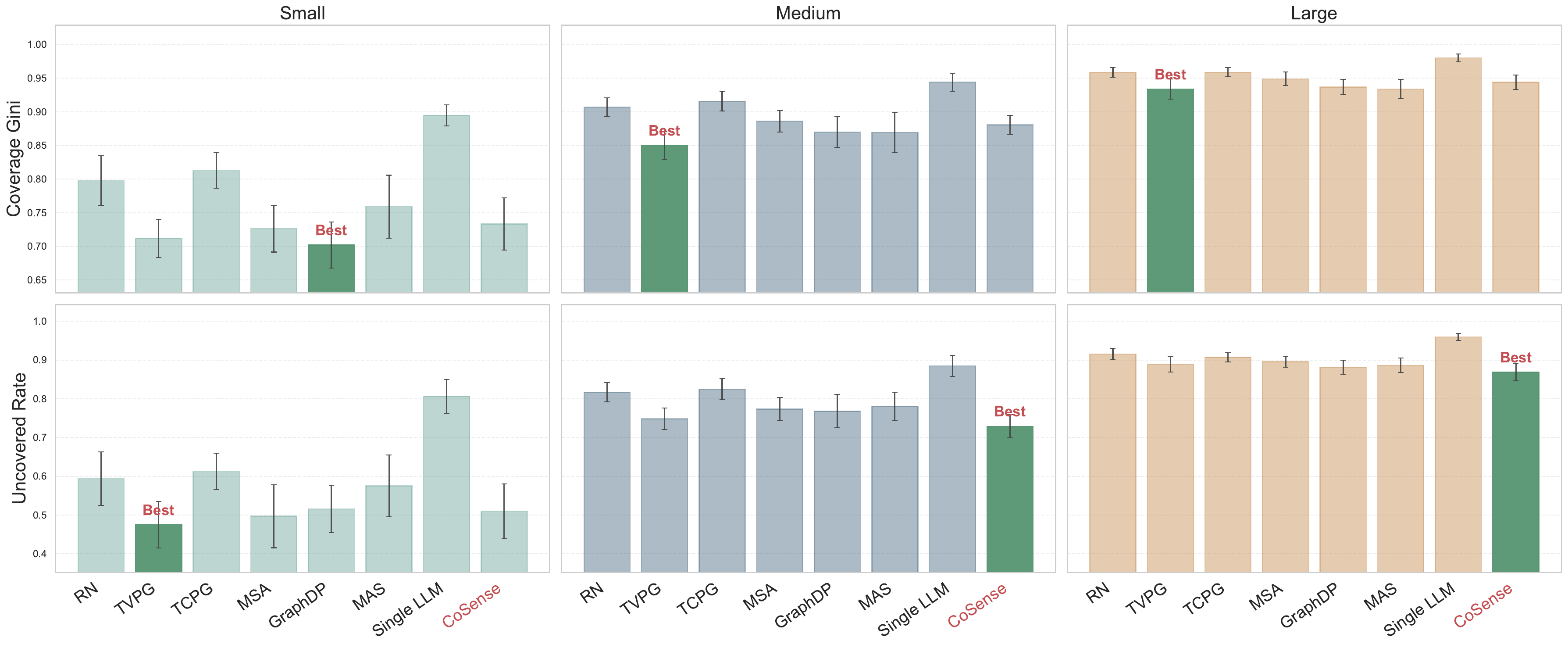}
	\caption{Spatial coverage balance on the \textbf{Chicago} dataset across the Small, Medium, 
	and Large configurations. The top and bottom rows report \textit{Coverage Gini} and \textit{Uncovered Rate}, 
	respectively. Bars show the mean over 10 task instances, with error bars indicating one standard deviation.}
	\label{appendix:fig_balance_chicago}
\end{figure}

\begin{figure}[!t]
	\centering
	\includegraphics[width=0.9\linewidth]{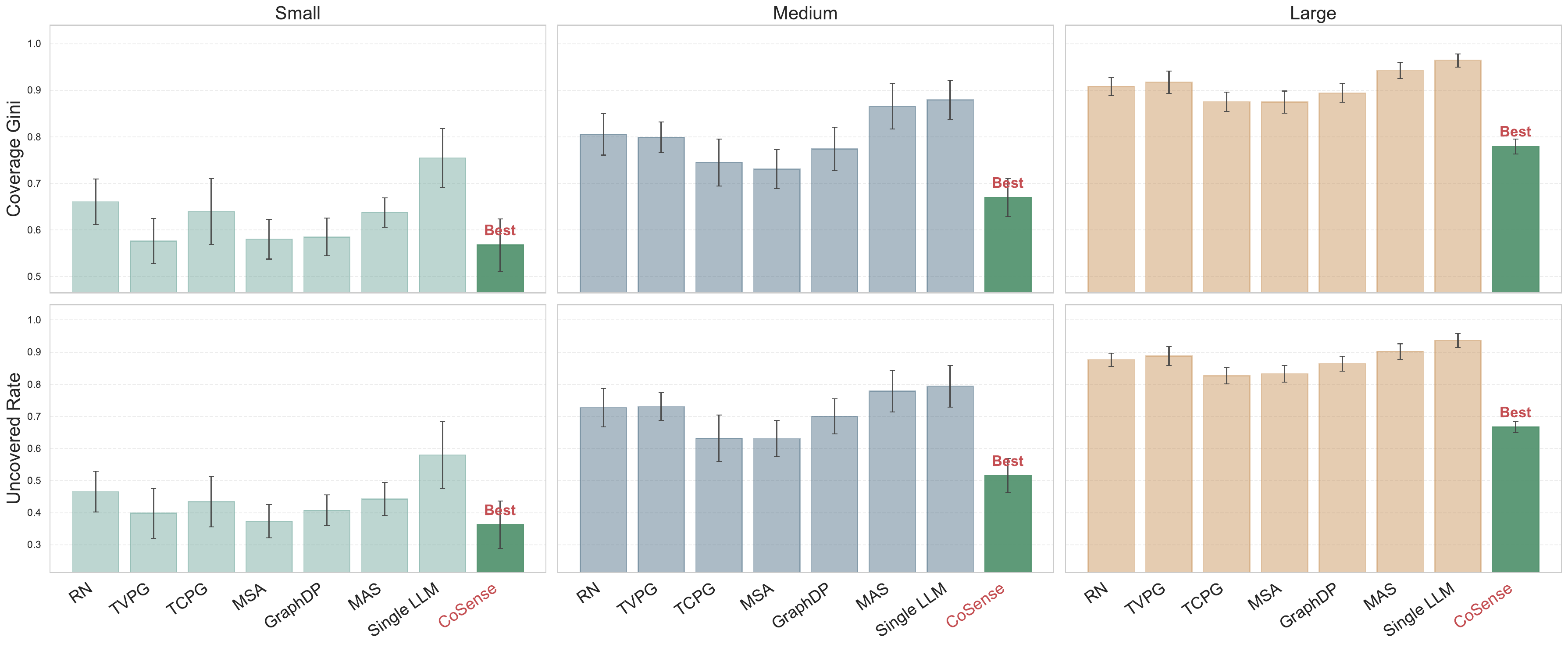}
	\caption{Spatial coverage balance on the \textbf{London} dataset across the Small, Medium, 
	and Large configurations. The top and bottom rows report \textit{Coverage Gini} and \textit{Uncovered Rate}, 
	respectively. Bars show the mean over 10 task instances, with error bars indicating one standard deviation.}
	\label{appendix:fig_balance_london}
\end{figure}

\begin{figure}[!t]
	\centering
	\includegraphics[width=0.9\linewidth]{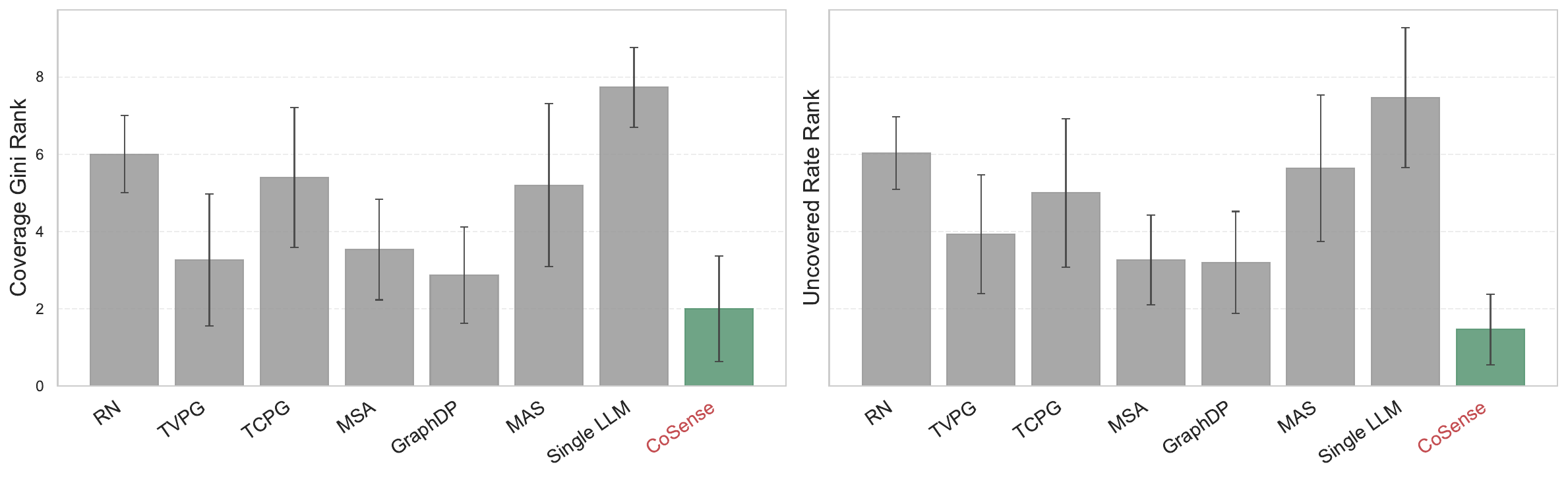}
	\caption{Average method ranks for spatial coverage balance across five datasets. 
	The left and right panels report average ranks based on \textit{Coverage Gini} and \textit{Uncovered Rate}, 
	respectively. Lower ranks indicate better spatial coverage balance.}
	\label{appendix:fig_balance_rank_avg}
\end{figure}

Supplementary Figures~\ref{appendix:fig_region_map_jakarta}--\ref{appendix:fig_region_map_london}
provide the region-level sensing distributions of all eight methods under the Large configuration, while
Figures~\ref{appendix:fig_balance_jakarta}--\ref{appendix:fig_balance_london}
report \textit{Coverage Gini} and \textit{Uncovered Rate} across the Small, Medium, and Large configurations.
The maps illustrate sensing distributions and shared or method-specific blind spots, while the bar charts quantify
spatial sensing concentration and uncovered regions.

The spatial maps and quantitative metrics reveal consistent differences among methods. CoSense generally distributes
sensing effort across more regions and leaves fewer method-specific blind spots, as reflected in its lower
\textit{Coverage Gini} and \textit{Uncovered Rate}. This advantage is particularly evident in Beijing and London,
where MAS and the single-LLM baseline concentrate sensing effort in fewer regions and leave substantial uncovered areas.
TVPG and GraphDP achieve relatively strong spatial coverage among the conventional baselines, but their performance
is less consistent than CoSense across task scales.

The city-level results also reveal differences in candidate mobility opportunities. Beijing, Jakarta, and London have
broader mobility envelopes, offering greater scope for redistributing sensing effort across urban regions.
In contrast, New York and Chicago have more limited potential spatial access, leaving a larger proportion of
locations unobserved across methods. Importantly, shared blind spots do not necessarily indicate
inaccessible regions, as they may also reflect incomplete use of available mobility opportunities.

Figure~\ref{appendix:fig_balance_rank_avg} summarizes the spatial coverage balance across datasets and task scales.
CoSense achieves the lowest average rank for both \textit{Coverage Gini} and \textit{Uncovered Rate},
indicating more consistent spatial sensing coverage. The single-LLM baseline ranks worst overall, while MAS
shows less consistent performance despite following the same coordinator--participant structure as CoSense.
Together, these results demonstrate that CoSense more consistently distributes sensing effort across urban regions.


\subsection{Additional details on mobility opportunities and spatial coverage}
\label{appendix:urban_observation_analysis}

This section provides additional details on mobility opportunities and spatial sensing coverage across the five city datasets. We first describe how spatial coverage and potential observation opportunities are measured, and then extend the coverage comparison to additional baselines. All analyses use ten paired task instances for each city and task scale.

\paragraph{Spatial coverage measurement.}
Spatial coverage is calculated from the planned final routes, counting each visited grid cell once 
regardless of visit frequency or time. The coverage rate is measured over the full task grid,
without additional road or reachability masks. This measure differs from \textit{Uncovered Rate}, 
which is calculated from the sensing tensor over eligible cells. Spatial coverage
differences therefore measure changes in the proportion of distinct grid cells visited by different methods.

\paragraph{Task-specific mobility opportunities.}
To distinguish sensing gaps within candidate mobility opportunities from those beyond them, we construct an
optimistic mobility envelope based on participants' mobility constraints. For each candidate participant $u$,
let $o_u$ and $d_u$ denote the origin and destination, $v_u$ the estimated movement speed in grid steps per
time step, and $t_u^s$ and $t_u^e$ the start and end times of the available travel window. We define
$\widehat v_u=\max(1,\operatorname{round}(v_u))$ and $\Delta t_u=t_u^e-t_u^s$. The potential observation
opportunities at grid cell $g$ are then estimated as
\begin{equation}
    M_n^+(g)=\sum_{u\in\mathbb{U}_n}
    \mathbb{I}\!\left[
    \|o_u-g\|_1+\|g-d_u\|_1
    \leq \widehat v_u(\Delta t_u+1)
    \right],
    \qquad
    \mathbb{R}_n^+
    =\{g\in\mathbb{C}_n:M_n^+(g)>0\}.
    \label{eq:mobility_opportunity_envelope}
\end{equation}
Here $\mathbb{U}_n$ denotes the candidate participant set for task $n$, and $\mathbb{C}_n$ denotes its full
spatial grid. The left-hand side of the inequality represents the minimum Manhattan distance required to travel
from the origin to the destination via cell $g$, while the right-hand side estimates the maximum travel distance
allowed by the participant's time window and movement speed. Accordingly, $M_n^+(g)$ counts the number of candidates that could potentially visit cell $g$, and $\mathbb{R}_n^+$ contains all cells accessible to at least one candidate. This mobility envelope provides an optimistic estimate of potential spatial access, without accounting for recruitment budgets, route competition, or road network connectivity.

For method $m$, let $\mathbb{V}_{n,m}$ denote the set of grid cells visited by its recruited participants.
The task grid is divided into three categories: covered cells $\mathbb{V}_{n,m}$, uncovered cells within the
mobility envelope $\mathbb{R}_n^+\setminus\mathbb{V}_{n,m}$, and uncovered cells outside the envelope
$\mathbb{C}_n\setminus(\mathbb{R}_n^+\cup\mathbb{V}_{n,m})$. This distinction helps identify whether spatial
sensing gaps arise from underused mobility opportunities or limited potential spatial access.

To quantify the proportion of a baseline's within-envelope blind spots recovered by CoSense, we calculate
\begin{equation}
    \mathbb{B}_{n,b}^+ = \mathbb{R}_n^+ \setminus \mathbb{V}_{n,b}, \qquad
    \mathrm{BSR}_{n,b} =
    \frac{|\mathbb{B}_{n,b}^+ \cap \mathbb{V}_{n,\mathrm{CoSense}}|}{|\mathbb{B}_{n,b}^+|}.
    \label{eq:blindspot_recovery_rate}
\end{equation}
Here $b$ denotes the baseline method. The recovery rate is calculated for each task and then averaged across tasks,
excluding cases where the baseline has no uncovered cells within the mobility envelope.

\begin{figure}[!t]
    \centering
    \includegraphics[width=\linewidth]{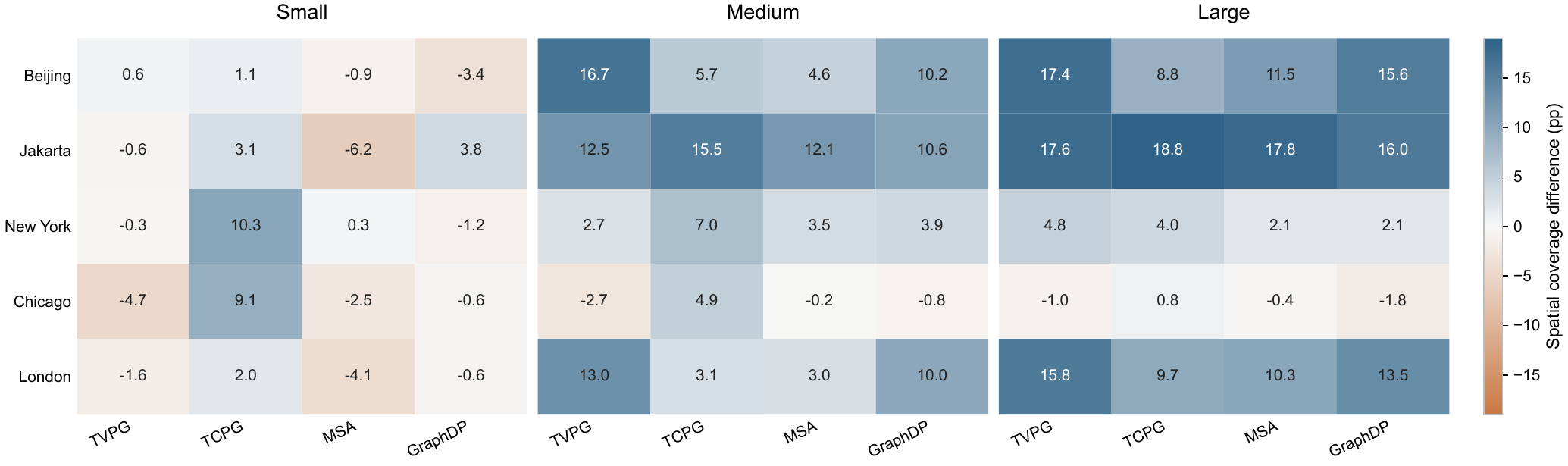}
    \caption{\textbf{Spatial coverage differences between CoSense and baseline methods in five datasets.}
    Each cell shows the mean difference in spatial coverage (CoSense minus baseline) over ten paired tasks
    for three task scales (Small, Medium, and Large). The baselines include TVPG,
    TCPG, MSA, and GraphDP. Values are expressed in percentage points, with positive values indicating
    greater spatial coverage under CoSense.
}
    \label{appendix:fig_four_baseline_blindspots}
\end{figure}

\paragraph{Spatial coverage across baselines.}
Figure~\ref{appendix:fig_four_baseline_blindspots} extends the spatial coverage comparison to four
baselines: TVPG, TCPG, MSA, and GraphDP. Coverage differences are calculated for each paired task and averaged
across ten instances. CoSense achieves greater spatial coverage than all four baselines in Beijing, Jakarta, and London under the Large configuration, with gains generally more pronounced in the Medium and Large settings. In contrast, improvements are smaller in New York, while Chicago shows mixed or negative differences across baselines and task scales. These cross-city patterns are broadly consistent across the four baselines, suggesting that the observed differences in spatial coverage are not specific to GraphDP.

\subsection{Additional details on participant distance burden}
\label{appendix:participant_distance_burden}

\begin{figure}[!t]
    \centering
    \includegraphics[width=\linewidth]{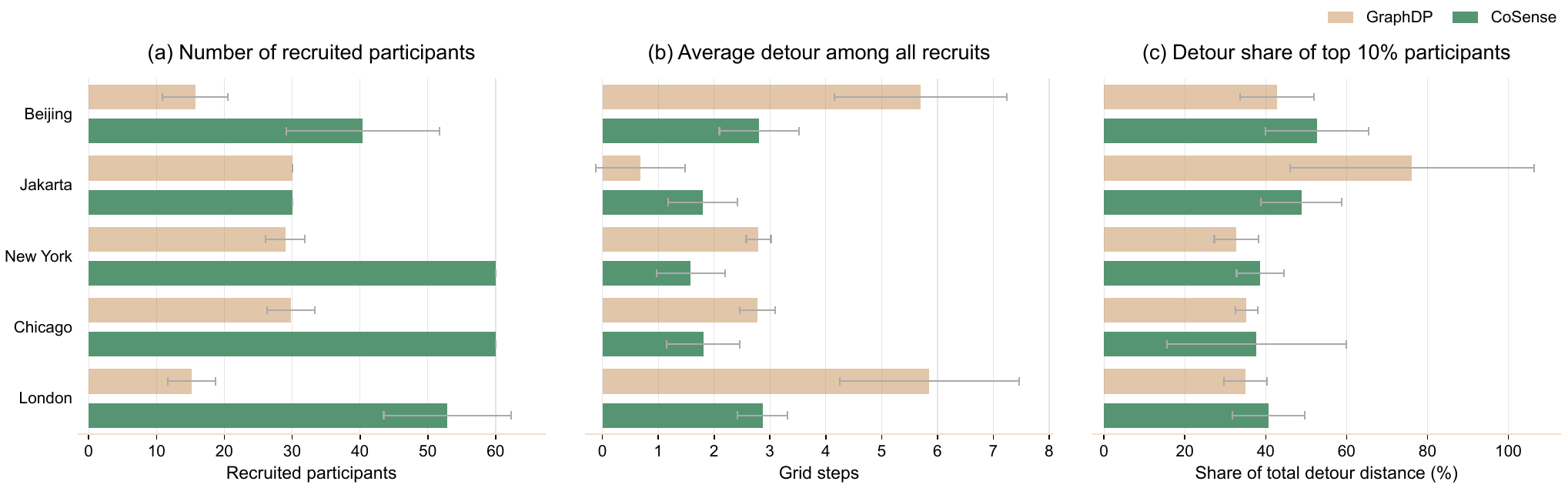}
    \caption{
        \textbf{Participant recruitment and detour distance distribution.}
        (a) Number of participants recruited by GraphDP and CoSense across five cities under the Large configuration.
        (b) Average detour distance among all recruited participants, measured in grid steps.
        (c) Share of total detour distance accounted for by the top 10\% of recruited participants with the longest
        detours. Bars show means with sample standard deviations across ten paired tasks. Tasks with zero total
        detour distance are excluded from (c).
    }
    \label{appendix:fig_urban_burden_summary}
\end{figure}

\paragraph{Participant recruitment and shared participants.}
Figure~\ref{appendix:fig_urban_burden_summary}(a) compares the number of participants recruited by GraphDP and CoSense
under the Large configuration. CoSense recruits more participants in Beijing, New York, Chicago, and London, while
both methods recruit all 30 candidates in Jakarta. Table~\ref{appendix:tab_shared_recruitment} further reports the
overlap between their recruited sets. In New York and Chicago, CoSense recruits the entire candidate pool, including
all participants selected by GraphDP. In Beijing and London, the recruited sets overlap only partially. These
recruitment patterns provide context for the matched participant comparisons in the main text, which compare detour
distances between methods for the same recruited individuals.
Figure~\ref{appendix:fig_urban_burden_summary}(b) compares the average detour distance among all recruited
participants. Consistent with the shared-recruit comparison in Figure~\ref{fig:participant_recruitment_analysis}(h),
CoSense achieves shorter average detours in Beijing, New York, Chicago, and London, but longer detours in Jakarta.
This suggests that the observed differences are not limited to the shared recruit subset.
Figure~\ref{appendix:fig_urban_burden_summary}(c) further examines the concentration of detour distance among
recruited participants. In Beijing, New York, and Chicago, the top 10\% of participants account for a larger
share of total detour distance under CoSense than under GraphDP. In contrast, this share is lower for CoSense
in Jakarta, while the difference in London is relatively small. Unlike detour distance Gini, which considers
all recruited participants, this measure focuses on those with the longest detours.

\input{tables/appendix_tabs/participant_recruitment_overlap.tex}

\begin{figure}[!t]
    \centering
    \includegraphics[width=\linewidth]{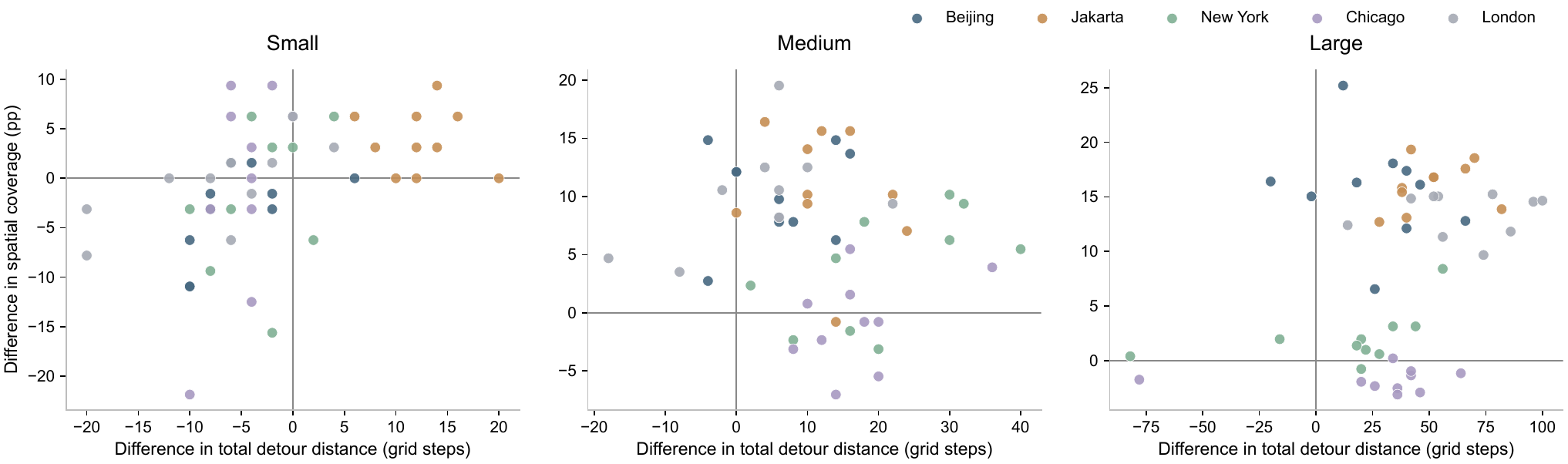}
    \caption{
        \textbf{Spatial coverage changes and total detour distance.}
        Each point represents a paired task under the Small, Medium, or Large configuration. Differences are
        calculated as CoSense minus GraphDP. The horizontal axis shows the difference in total detour distance
        (grid steps), while the vertical axis shows the difference in spatial coverage (percentage points).
        Positive values indicate greater spatial coverage or total detour distance under CoSense.
    }
    \label{appendix:fig_observation_burden}
\end{figure}

\paragraph{Spatial coverage and aggregate detour distance.}
We further examine the relationship between spatial coverage and total detour distance.
Figure~\ref{appendix:fig_observation_burden} compares the differences between CoSense and GraphDP across the Small,
Medium, and Large configurations. Each point represents a paired task, with differences calculated as CoSense minus
GraphDP for both metrics. Under the Small configuration, both coverage and detour distance differences vary considerably across tasks. In the Medium and Large configurations, Beijing, Jakarta, and London generally achieve greater spatial coverage, often accompanied by longer total detours. In contrast, Chicago shows little or no coverage improvement despite
increased detour distance in many tasks. New York also shows relatively small coverage gains, even when additional
travel is required. Overall, CoSense achieves greater spatial coverage in several cities. However, the extent of these gains varies across cities, even with similar increases in total detour distance.

\subsection{Participant--task contribution analysis}
\label{appendix:worker_task_contribution}

\begin{figure*}[!t]
    \centering
    \includegraphics[width=\linewidth]{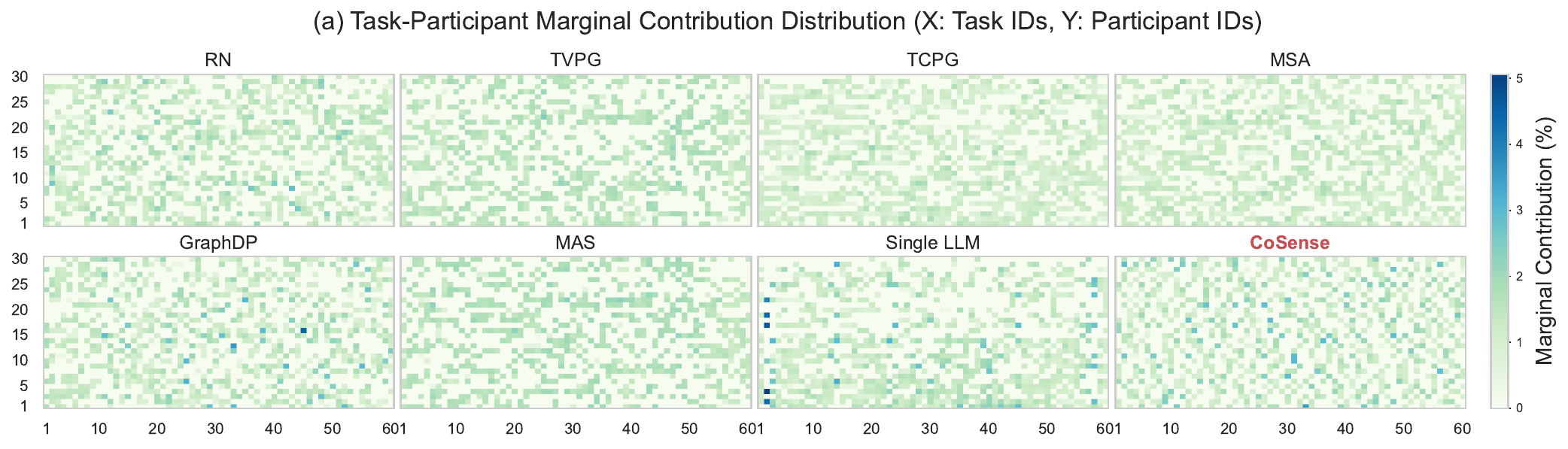}
    \includegraphics[width=\linewidth]{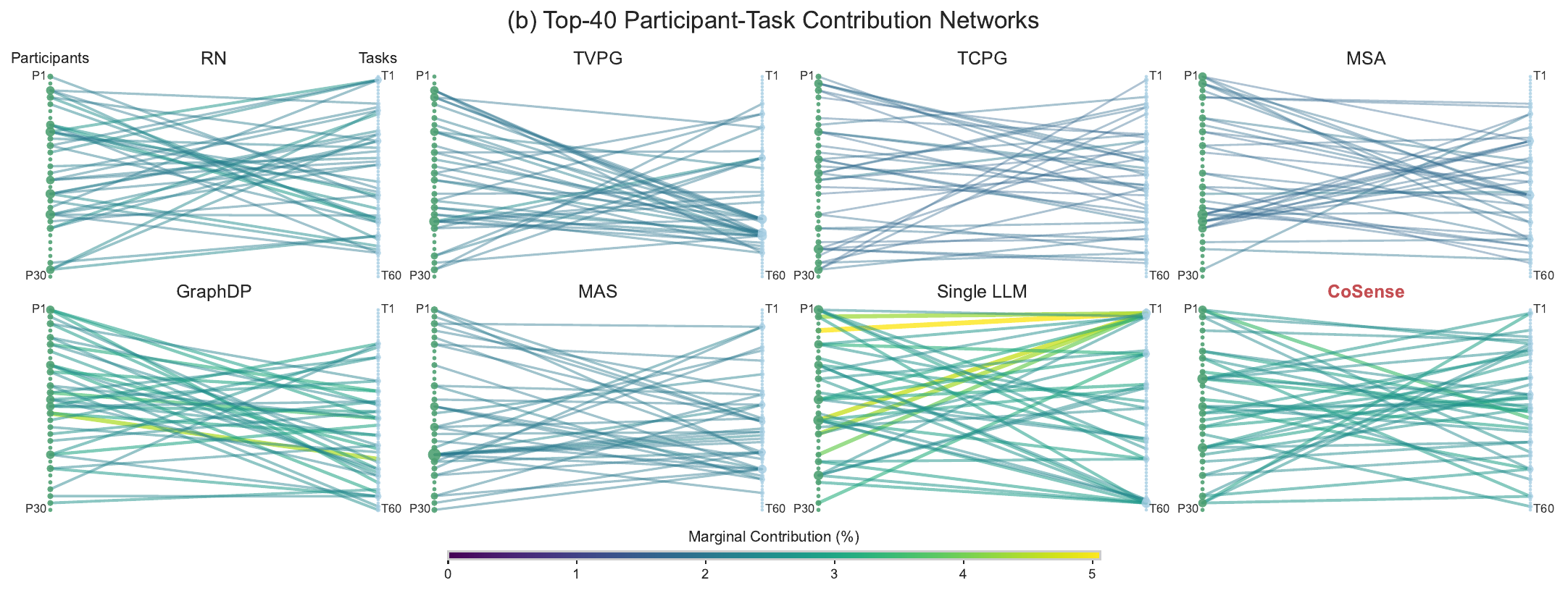}
    \caption{
        \textbf{Distribution of participant--task contributions across repeated sensing tasks.}
        Results cover all eight methods across 60 consecutive sensing tasks under the Beijing Medium configuration.
        (a) Participant--task marginal contribution heatmaps. Each cell represents the incremental Coverage Utility associated with a participant--task pair, expressed as a percentage of the task's Coverage Utility.
        (b) Bipartite networks of the top-40 participant--task pairs ranked by marginal contribution. Left nodes denote participants, right nodes denote tasks, and each edge represents a selected pair. Edge color and width indicate marginal contribution, with brighter and thicker edges representing larger contributions.
    }
    \label{appendix:fig_worker_task_contribution}
\end{figure*}

Figure~\ref{appendix:fig_worker_task_contribution} provides a detailed view of participant--task contributions
across 60 repeated sensing tasks. Figure~\ref{appendix:fig_worker_task_contribution}(a)
shows the marginal contribution of each participant--task pair, while Figure~\ref{appendix:fig_worker_task_contribution}(b)
visualizes the top-40 pairs with the highest contributions using bipartite networks. Together, these visualizations
allow us to examine both overall contribution patterns and the distribution of high value participant--task matches.

The heatmaps show that most participant--task pairs make relatively small contributions, with occasional
higher-contribution pairs across the different methods. Conventional baselines such as RN, TVPG, TCPG, and MSA
generally exhibit low-to-moderate contributions, while GraphDP produces several stronger pairs.
The single-LLM baseline shows more isolated high contribution pairs, whereas CoSense exhibits
a broader distribution of moderate contributions across participants and tasks. These patterns suggest
that CoSense maintains useful contributions across repeated sensing tasks rather than relying primarily
on a few exceptionally high contribution pairs.

The bipartite networks further illustrate how the top contribution pairs are distributed. Most conventional
baselines show relatively dispersed connections, although several stronger pairs appear under GraphDP.
The single-LLM baseline exhibits particularly strong connections concentrated around a smaller number
of participants and tasks. In contrast, CoSense's top-40 pairs span multiple participants and sensing
tasks, with relatively consistent contribution levels. Together with the heatmaps, these results provide
additional evidence that CoSense can identify valuable participant--task matches across repeated
sensing rounds while avoiding excessive concentration in a small number of dominant pairs.


\subsection{Detailed adaptation studies}
\label{appendix:detailed_adaptation_studies}

\subsubsection{Adaptation Results of Baseline Methods}
\label{appendix:baseline_adaptation_results}

\input{tables/appendix_tabs/baseline_adapt_results/RN_adapt_result}

\input{tables/appendix_tabs/baseline_adapt_results/TCPG_adapt_result}

\input{tables/appendix_tabs/baseline_adapt_results/TVPG_adapt_result}

\input{tables/appendix_tabs/baseline_adapt_results/MSA_adapt_result}

\input{tables/appendix_tabs/baseline_adapt_results/GraphDP_adapt_result}

\input{tables/appendix_tabs/baseline_adapt_results/MAS_adapt_result}

\input{tables/appendix_tabs/baseline_adapt_results/SingleLLM_adapt_result}

To provide meaningful comparisons under changing sensing conditions, we extend
seven baselines, including RN, TVPG, TCPG, MSA, GraphDP, MAS, and Single LLM, to
support the same adaptation scenarios evaluated for CoSense. For RN, TVPG,
TCPG, MSA, GraphDP, and MAS, their original participant selection
mechanisms are retained, while scenario-aware route re-planning is introduced
to accommodate updated participant availability, route constraints, and
sensing priorities. Single LLM retains its original centralized LLM-based
planning mechanism and handles the corresponding updates through
natural-language instructions and iterative tool interaction.

\paragraph{Baseline adaptation mechanisms.}

For participant addition and participant dropout scenarios, the candidate
participant pool is updated before planning. Newly available participants are
added with their origin, destination, temporal availability, and travel speed,
whereas unavailable participants are removed. The six conventional baselines
then rerun their native participant selection procedures on the updated
candidate set. Single LLM receives the same updated candidate pool as part of
its planning input and performs participant selection and route generation
accordingly.

For area-blocked scenarios, blocked cells are treated as hard spatial
constraints. For the conventional baselines, participants for whom no feasible
route exists under the updated blocked-area configuration are excluded before
selection. A time-expanded route is then reconstructed for each selected
participant such that all blocked cells are avoided while the required
destination is reached within the specified temporal constraints. For
Single LLM, the blocked cells are directly included in the adaptation
instruction, and generated routes are validated by the planning tool before
being accepted.

For mid-route visiting scenarios, the designated visiting cells are modeled as
participant-specific hard constraints. For the conventional baselines, the
route planning state is augmented with a bit mask indicating which required
cells have already been visited. A route is accepted only if it reaches the
participant's destination at the required arrival time while satisfying all
mandatory visits:
\begin{equation}
    o_i \rightarrow \mathbf{V}_i \rightarrow d_i,
\end{equation}
where $o_i$, $\mathbf{V}_i$, and $d_i$ denote the origin, set of required
visiting cells, and destination of participant $i$, respectively. For
Single LLM, the mandatory visits are specified directly in the adaptation
instruction. Routes that miss a required visiting area or violate other
feasibility constraints are rejected by the planning tool, and the
corresponding violations are returned as feedback for subsequent revision.

For target-area scenarios, including \textit{Priority Area Sensing},
\textit{Risk-aware Sensing}, \textit{Economic-aware Sensing}, and
\textit{Vegetation-area Sensing}, a target-cell set
$\mathbf{A}_{\mathrm{target}}$ is constructed from the corresponding task
instruction or geographic attribute layer. For the conventional baselines,
routes are reconstructed using a coverage-aware time-expanded dynamic program.
Visiting an uncovered cell provides a unit reward, while an uncovered target
cell receives an additional priority reward:
\begin{equation}
    r(c,t)
    =
    \mathbb{I}\!\left[c \text{ is uncovered at } t\right]
    \left(
        1
        +
        \lambda
        \mathbb{I}\!\left[c \in \mathbf{A}_{\mathrm{target}}\right]
    \right),
\end{equation}
where $r(c,t)$ denotes the sensing reward obtained by visiting cell $c$ at
time step $t$, $\mathbb{I}[\cdot]$ is the indicator function,
\revadd{$\mathbb{A}_{\mathrm{target}}$} denotes the set of target cells, and
$\lambda$ controls the additional priority assigned to target cells.
Accordingly, an uncovered non-target cell receives a unit reward, whereas an
uncovered target cell receives a reward of $1+\lambda$; cells that have
already been covered receive no additional reward. 
Single LLM instead receives the target cells directly through the
adaptation instruction and is asked to increase sensing activity within these
regions while maintaining route feasibility and the task budget. It is not
given the explicit target-weighted reward used by the conventional baselines.

Across all methods, the adapted solution is evaluated only after the generated
routes pass the same feasibility checks, including temporal validity,
origin--destination consistency, blocked-area avoidance, and mandatory
mid-path visits. All baselines use the same task budget and sensing cost
definition for evaluation.

\paragraph{Baseline adaptation results.}

Tables~\ref{tab:adaptability_rn}--\ref{tab:adaptability_singlellm} report the
adaptation results of the seven baselines. Several observations emerge from
these results.

First, participant-addition, participant-dropout, and area-blocked scenarios
are generally easier to accommodate than scenarios involving additional route
or sensing requirements. RN, TVPG, TCPG, MSA, GraphDP, and MAS achieve a
100\% success rate across all three task scales for these three scenarios.
Their RCU values also remain generally close to 100\%, indicating that
re-planning after participant-pool changes or blocked areas can preserve most
of the original sensing utility. Single LLM also achieves a 100\% success rate
in these scenarios, although its RCU and RCC exhibit substantially larger
variation, particularly at the Medium and Large scales.

Second, mandatory mid-route visits introduce a more challenging feasibility
constraint for several baselines as the task scale increases. For example, the
success rate of RN decreases from 100\% at the Small scale to 70\% and 10\% at
the Medium and Large scales, respectively. TCPG decreases to 40\% at both
Medium and Large scales, while GraphDP reaches only 30\% and 20\%. TVPG, MSA,
and MAS are more robust, but their Large-scale success rates still
decrease to 60\%, 60\%, and 70\%, respectively. Single LLM achieves 90\%
success at both Medium and Large scales, but its associated RCU and RCC vary
considerably across instances. These results indicate that dynamically
introduced participant-specific route constraints remain difficult to satisfy
consistently when they are not handled by a unified adaptation mechanism.

Third, the target-area scenarios reveal a trade-off between aggressively
shifting sensing activity toward specified regions and maintaining adaptation
feasibility. The explicitly target-aware conventional baselines can obtain
substantial TSG, particularly in larger \textit{Economic-aware Sensing}
instances. At the Large scale, TSG reaches 88.40 for RN, 98.40 for TVPG,
107.90 for TCPG, 110.10 for MSA, 89.30 for GraphDP, and 91.90 for MAS.
However, some methods simultaneously exhibit reduced success rates. For
example, RN achieves only 60\% success in Large-scale \textit{Priority Area
Sensing}, while GraphDP reaches 70\% in Small-scale
\textit{Vegetation-area Sensing} and MAS reaches only 20\%. Single LLM
shows a similar feasibility issue in the more demanding context-aware
scenarios, with its Large-scale success rate decreasing to 70\% for
\textit{Risk-aware Sensing} and 30\% for both \textit{Economic-aware Sensing}
and \textit{Vegetation-area Sensing}.

Finally, RCU remains relatively stable for most conventional baselines, whereas
GraphDP and Single LLM exhibit more pronounced degradation in several
large-scale settings. GraphDP reports Large-scale RCU values below 98\% in
multiple scenarios, including 96.47\% under participant dropout and 96.78\%
under \textit{Vegetation-area Sensing}. The variation is substantially larger
for Single LLM: its Large-scale RCU decreases to 70.51\% for
\textit{Risk-aware Sensing}, 72.14\% for \textit{Economic-aware Sensing}, and
51.58\% for \textit{Vegetation-area Sensing}. Its RCC also shows large
instance-to-instance variation, including a standard deviation of 341.51 in
Large-scale \textit{Vegetation-aware Sensing}.

Compared with these adapted baselines, CoSense maintains a 100\% success rate
across all evaluated scenarios and task scales, while keeping RCU close to
100\% and RCC near zero in most settings. Its TSG is not uniformly larger than
that of the explicitly target-optimized conventional baselines, since the
latter directly introduce a manually designed target-aware reward. The
distinction is instead that CoSense accommodates heterogeneous task updates
within the same multi-agent coordination framework while consistently
maintaining route feasibility and stable system-level sensing performance.


\subsubsection{Adaptation Cases of CoSense}
\label{appendix:adaptive_cases_details}

\begin{figure*}[!t]
    \centering
    \includegraphics[trim={0cm 7.6cm 0.0cm 5.0cm}, clip, width=\linewidth]{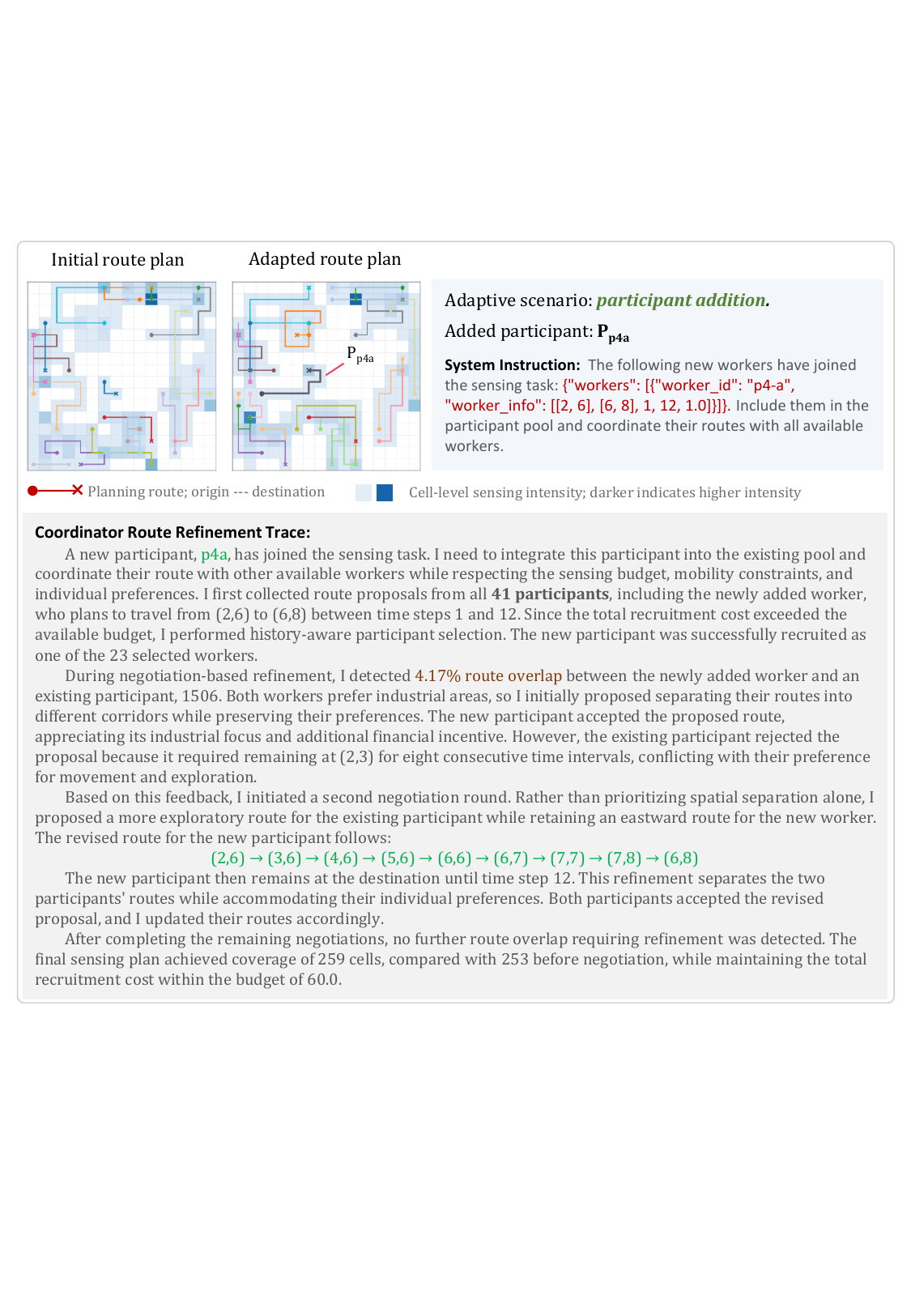}
    \caption{Adaptive route planning under participant addition. We show the initial route plan, adapted route plan, and route refinement trace for the coordinator agent.}
    \label{appendix:participant_addition}
\end{figure*}

\begin{figure*}[!t]
    \centering
    \includegraphics[trim={0cm 7.6cm 0.0cm 5.0cm}, clip, width=\linewidth]{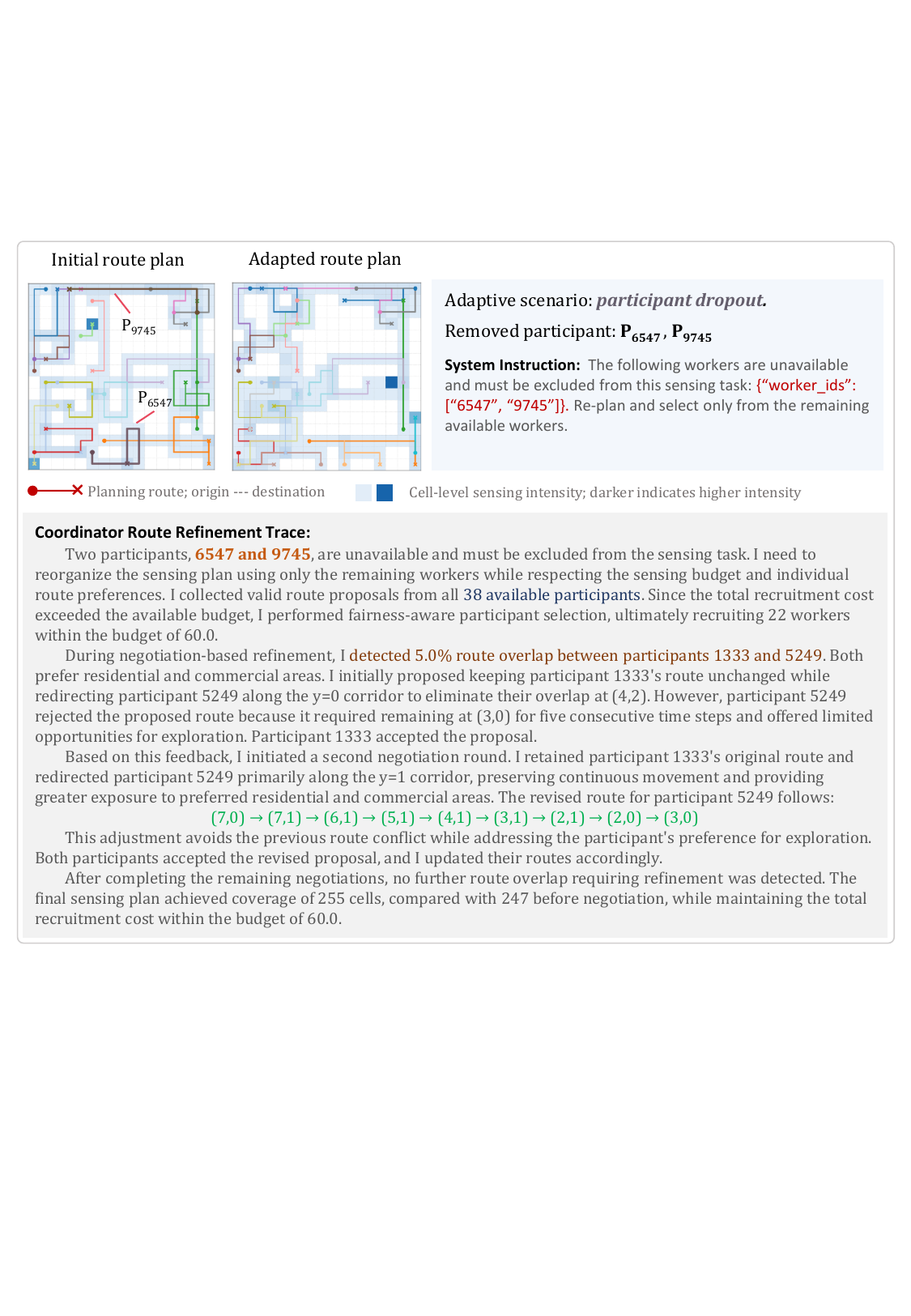}
    \caption{Adaptive route planning under participant dropout. We show the initial route plan, adapted route plan, and route refinement trace for the coordinator agent.}
    \label{appendix:participant_dropout}
\end{figure*}

\begin{figure*}[!t]
    \centering
    \includegraphics[trim={0cm 7.6cm 0.0cm 5.0cm}, clip, width=\linewidth]{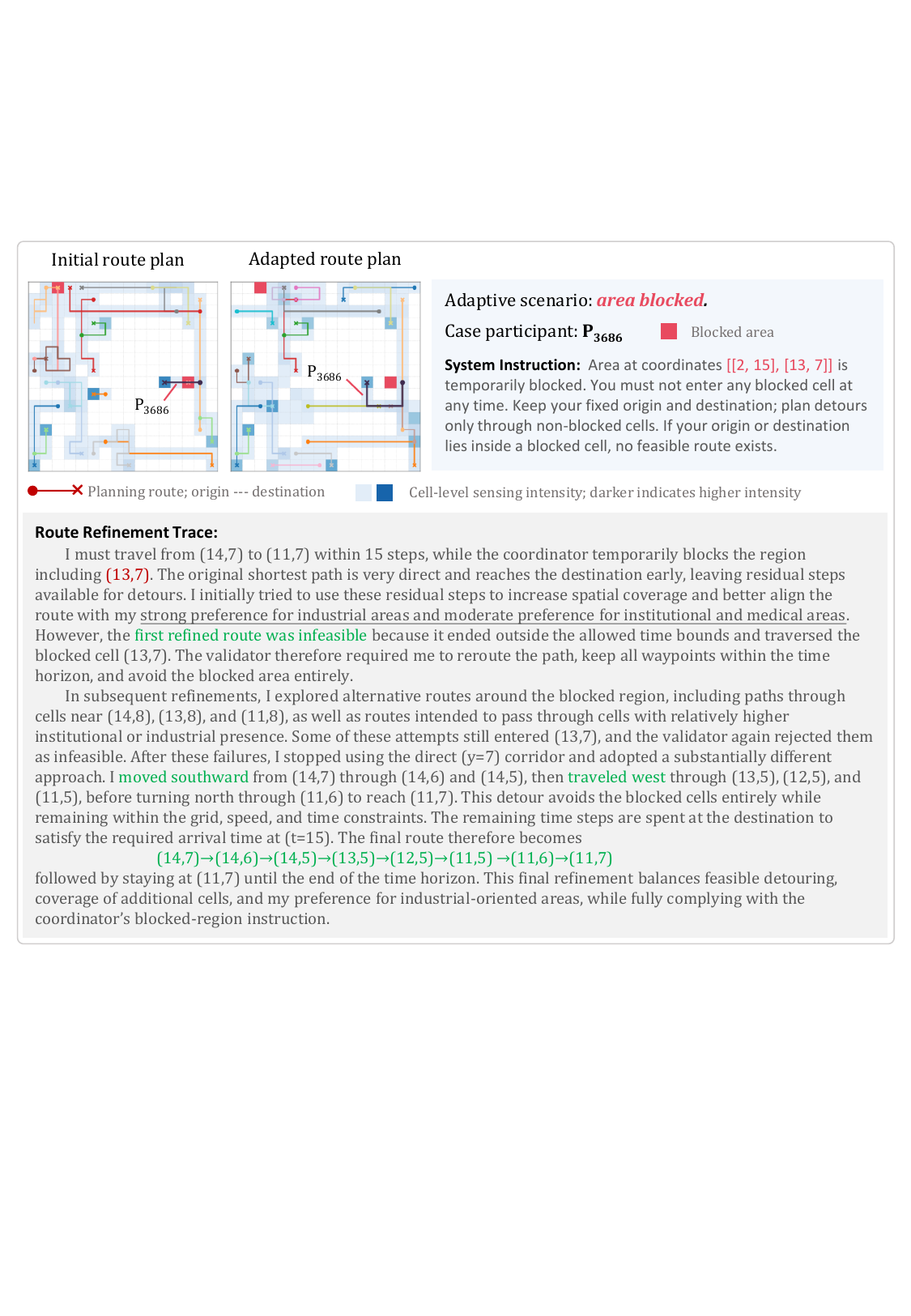}
    \caption{Adaptive route planning under temporarily blocked areas. We show the initial route plan, adapted route plan, and route refinement trace for one representative participant.}
    \label{appendix:area_blocked}
\end{figure*}

\begin{figure*}[!t]
    \centering
    \includegraphics[trim={0cm 8cm 0.0cm 5.0cm}, clip, width=\linewidth]{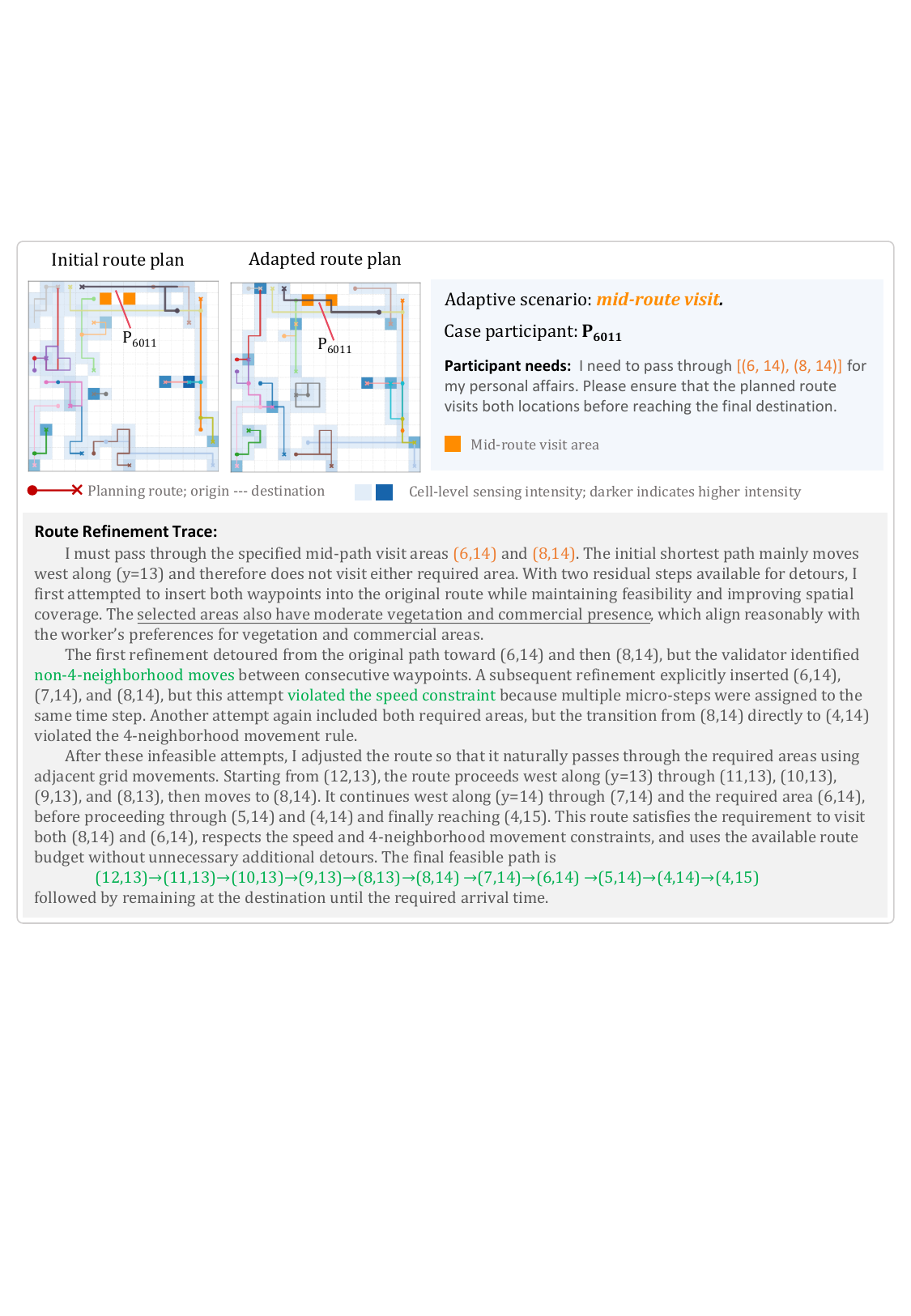}
    \caption{Adaptive route planning with required mid-route visits. We show the initial route plan, adapted route plan, and route refinement trace for one representative participant.}
    \label{appendix:mid_route_visit}
\end{figure*}

\begin{figure*}[!t]
    \centering
    \includegraphics[trim={0cm 7.2cm 0.0cm 5.0cm}, clip, width=\linewidth]{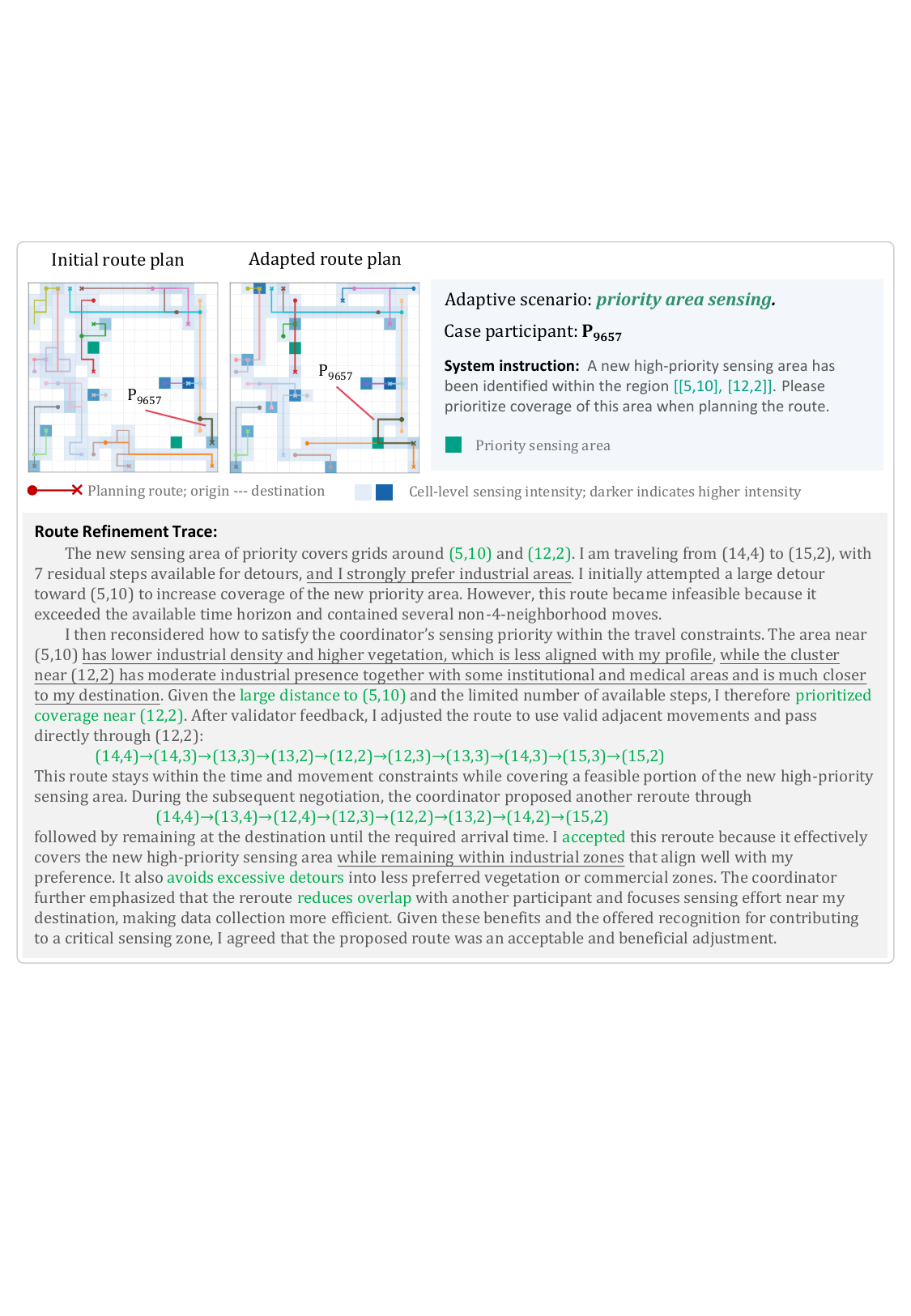}
    \caption{Adaptive route planning for newly prioritized sensing areas. We show the initial route plan, adapted route plan, and route refinement trace for one representative participant.}
    \label{appendix:priority_area_sensing}
\end{figure*}

\begin{figure*}[!t]
    \centering
    \includegraphics[trim={0cm 9cm 0.0cm 5.0cm}, clip, width=\linewidth]{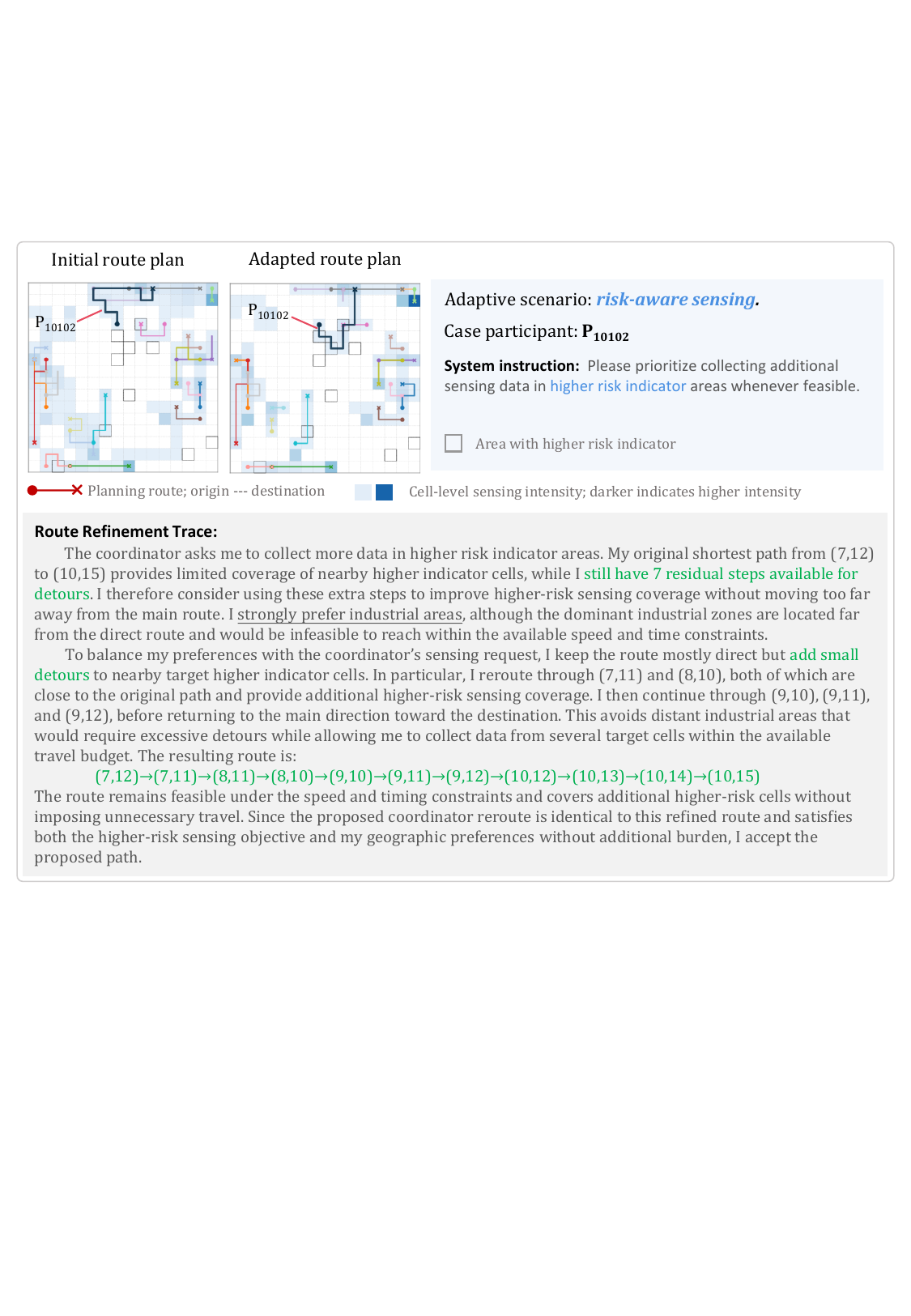}
    \caption{Adaptive route planning for risk-aware sensing. We show the initial route plan, adapted route plan, and route refinement trace for one representative participant.}
    \label{appendix:high_crime_area_sensing}
\end{figure*}

\begin{figure*}[!t]
    \centering
    \includegraphics[trim={0cm 9cm 0.0cm 5.0cm}, clip, width=\linewidth]{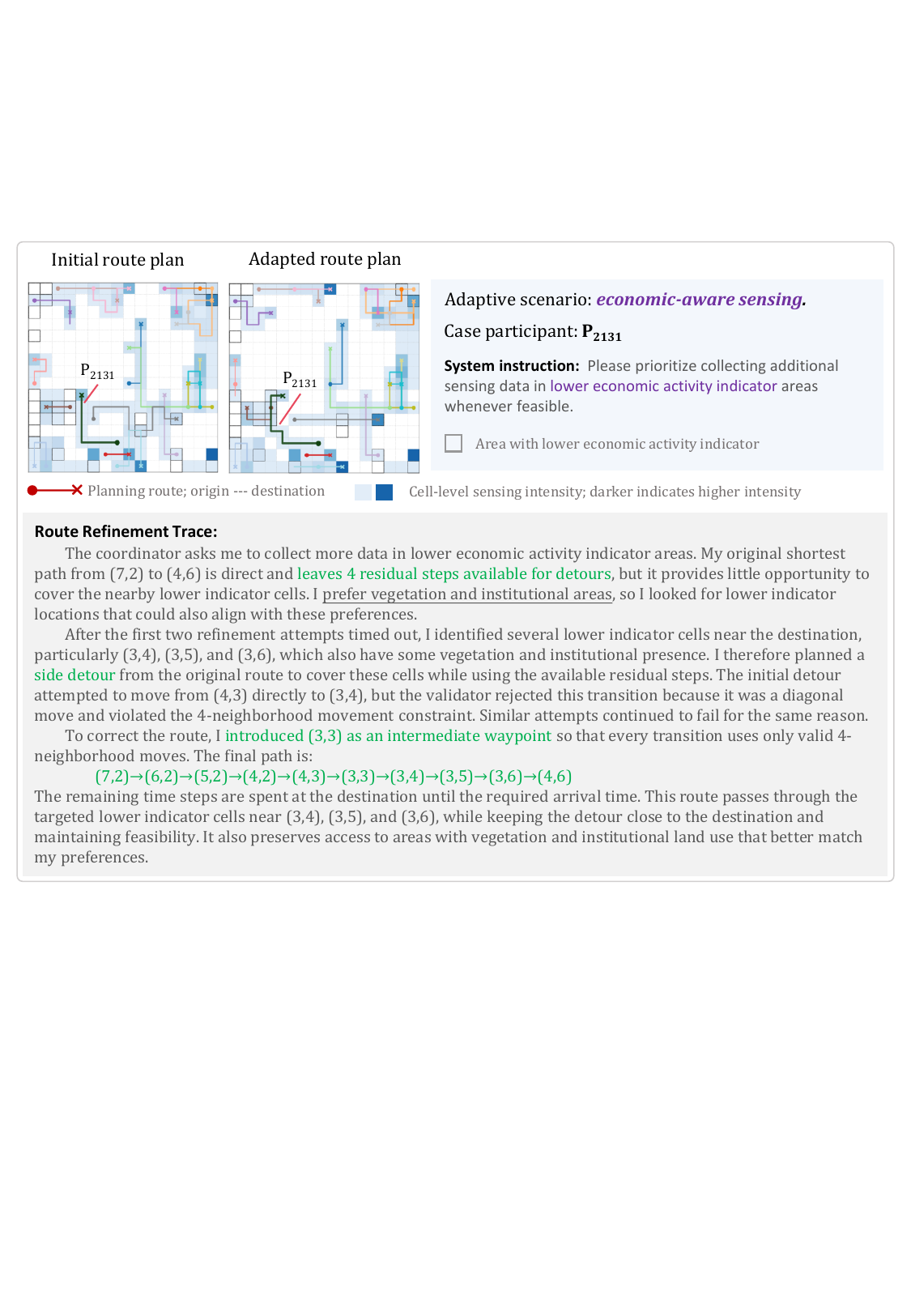}
    \caption{Adaptive route planning for economic-aware sensing. We show the initial route plan, adapted route plan, and route refinement trace for one representative participant.}
    \label{appendix:low_economic_area_sensing}
\end{figure*}

\begin{figure*}[!t]
    \centering
    \includegraphics[trim={0cm 8.5cm 0.0cm 5.0cm}, clip, width=\linewidth]{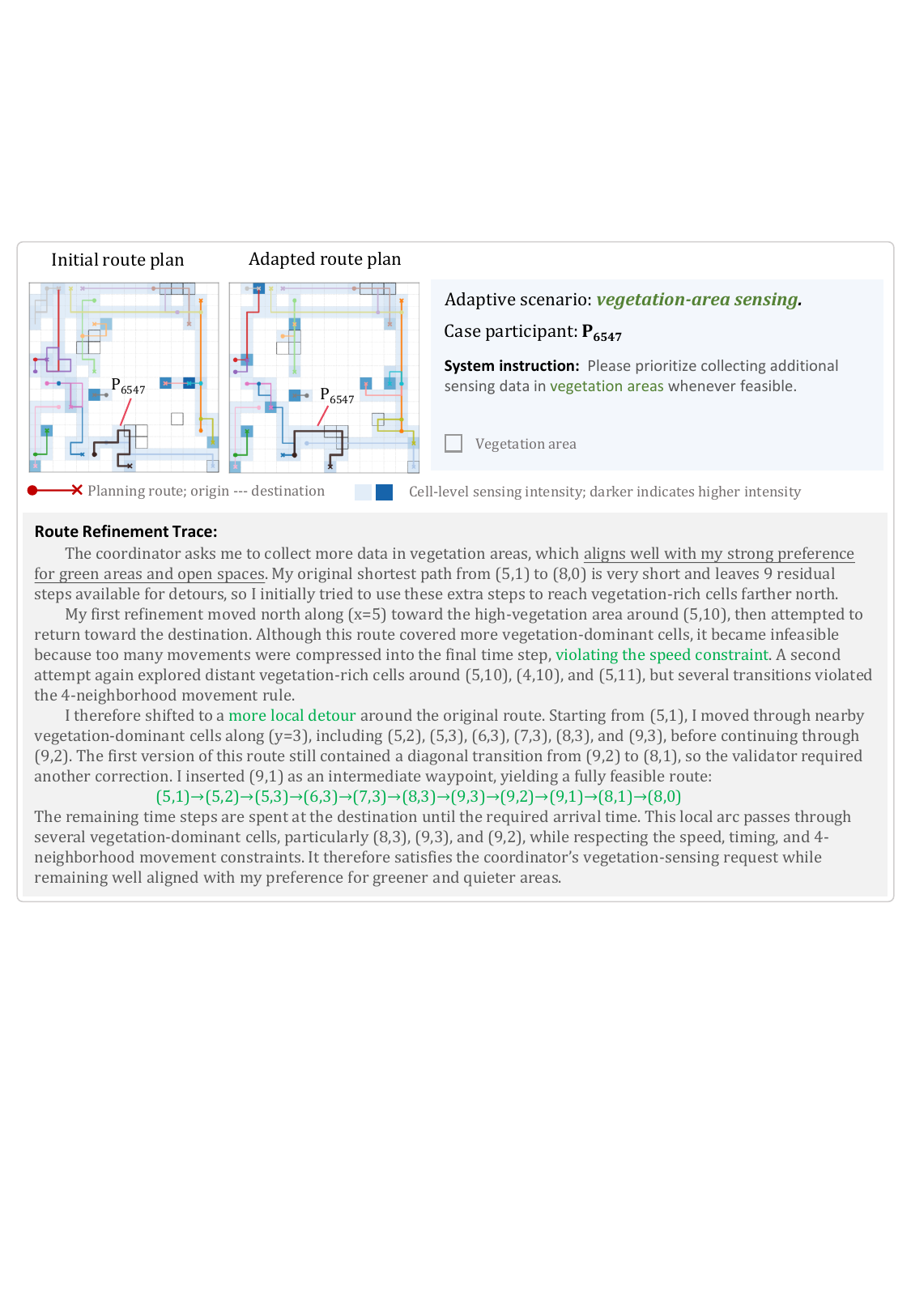}
    \caption{Adaptive route planning for vegetation area sensing. We show the initial route plan, adapted route plan, and route refinement trace for one representative participant.}
    \label{appendix:vegetation_area_sensing}
\end{figure*}

Figures~\ref{appendix:participant_addition}--\ref{appendix:vegetation_area_sensing}
provide eight detailed examples of how CoSense adapts sensing plans
and participant routes to changing sensing requirements and constraints.
These cases illustrate two complementary forms of adaptation:
coordinator-level adjustments to participant availability and
participant-level route refinement in response to updated sensing
requirements.

In the participant addition case
(Figure~\ref{appendix:participant_addition}),
the Coordinator incorporates a newly available worker through
history-aware recruitment and coordinates their route with existing
participants. When route overlap is detected, the Coordinator
initiates negotiation to reduce redundant sensing while respecting
individual preferences. An initial proposal is rejected by an existing
participant because of excessive stationary time. The Coordinator
then incorporates this feedback and proposes alternative routes,
eventually reaching agreement between both participants.
Similarly, when previously available participants become unavailable
(Figure~\ref{appendix:participant_dropout}), the Coordinator
excludes them, reselects participants from the remaining pool,
and refines overlapping routes through negotiation. These cases
demonstrate how CoSense accommodates changes in participant
availability through recruitment and interactive coordination.

The remaining cases illustrate participant-level route adaptation.
When previously available regions become inaccessible, the
participant agent can abandon the original corridor and construct
an alternative route around the blocked areas
(Figure~\ref{appendix:area_blocked}).
Participant-specific requirements can also be incorporated into
the route, as shown by the mid-route visit case, where the route
is reorganized to pass through the required intermediate locations
before reaching the destination
(Figure~\ref{appendix:mid_route_visit}).
When new sensing priorities are introduced, the participant does
not necessarily pursue the entire target region. Instead, it
considers the remaining travel budget, accessibility, and its
geographic preferences, prioritizing sensing opportunities
that can be reached without compromising route feasibility
(Figure~\ref{appendix:priority_area_sensing}).

Similar behavior is observed for sensing requirements defined
by urban attributes. In the risk-aware sensing case, the participant
uses available detour capacity to cover nearby higher risk indicator
cells while avoiding distant regions that would require excessive
travel (Figure~\ref{appendix:high_crime_area_sensing}).
For economic-aware sensing, the route is redirected toward nearby
lower indicator cells that also provide reasonable alignment
with the participant's land-use preferences
(Figure~\ref{appendix:low_economic_area_sensing}).
In the vegetation sensing case, an initially overextended detour
toward distant green areas is replaced by a shorter local route
through vegetation-dominant cells
(Figure~\ref{appendix:vegetation_area_sensing}).
These cases illustrate how participant agents jointly consider
sensing requirements, mobility constraints, remaining travel
capacity, and individual route preferences.

The refinement traces further illustrate two complementary
mechanisms underlying CoSense's adaptation capability.
At the Coordinator level, negotiation incorporates participant
feedback to resolve route conflicts and improve plan acceptance,
as demonstrated in the participant addition and dropout cases.
At the Participant level, direct LLM-based route generation
can produce invalid diagonal transitions, excessive movement
within a single time step, or trajectories that cannot reach
the destination within the required time horizon.
CoSense therefore employs explicit route-validation tools
to check movement, speed, spatial, and temporal constraints.
The validator returns targeted feedback on infeasible transitions,
allowing the participant agent to revise its route by introducing
valid intermediate waypoints or selecting a shorter alternative.
Figures~\ref{appendix:area_blocked},
\ref{appendix:mid_route_visit},
\ref{appendix:low_economic_area_sensing}, and
\ref{appendix:vegetation_area_sensing} illustrate how this
tool-assisted refinement converts initially infeasible proposals
into executable routes.

%% file: tables/appendix_tabs/dataset_summary.tex
\begin{table*}[!t]
\centering
\small
\caption{Summary of the five mobility datasets and selected ROI.}
\label{tab:mobility_dataset_summary}
\begin{tabular}{lccccc}
\toprule
Dataset & City & Modality & Days & $\Delta t$ & ROI $(\mathrm{lat}_{\min}, \mathrm{lat}_{\max}, \mathrm{lon}_{\min}, \mathrm{lon}_{\max})$ \\
\midrule
Grab-Posisi & Jakarta & GPS & 4 & 15 min & $(-6.3701, -6.0939, 106.6356, 107.1241)$ \\
T-Drive & Beijing & GPS & 7 & 15 min & $(39.8328, 39.9785, 116.2737, 116.4809)$ \\
citibike\_nyc & New York & OD & 7 & 15 min & $(40.6334, 40.8863, -74.0867, -73.8467)$ \\
divvy\_chicago & Chicago & OD & 7 & 15 min & $(41.6300, 42.1200, -87.8900, -87.4600)$ \\
london\_bikes & London & OD & 7 & 10 min & $(51.4548, 51.5494, -0.2368, -0.0023)$ \\
\bottomrule
\end{tabular}
\end{table*}

%% file: tables/appendix_tabs/detailed_task_settings.tex
\begin{table*}[!t]
\centering
\small
\renewcommand{\arraystretch}{1.0}
\setlength{\tabcolsep}{5pt}
\caption{Sensing task construction settings across cities and task scales.}
\label{tab:sensing_task_settings}
\begin{tabular}{lcccccccc}
\toprule
Dataset & Scale & Grid (lat$\times$lon$\times$time) & \# Regions & Time period (min) & Participants & Budget & Reward/step & Travel speed \\
\midrule
\multirow{3}{*}{Jakarta}
& Small  & $8\times4\times8$     & 32  & 120 & 15 & 40.0  & 1.0  & 1.0 \\
& Medium & $16\times8\times16$   & 128 & 240 & 30 & 60.0  & 0.5  & 2.0 \\
& Large  & $32\times16\times32$  & 512 & 480 & 30 & 100.0 & 0.25 & 4.0 \\
\midrule
\multirow{3}{*}{Beijing}
& Small  & $8\times8\times8$     & 64   & 120 & 20 & 40.0  & 1.0  & 1.0 \\
& Medium & $16\times16\times16$  & 256  & 240 & 40 & 60.0  & 0.5  & 2.0 \\
& Large  & $32\times32\times32$  & 1024 & 480 & 60 & 100.0 & 0.25 & 4.0 \\
\midrule
\multirow{3}{*}{New York}
& Small  & $4\times8\times8$     & 32  & 120 & 20 & 40.0  & 1.0  & 1.0 \\
& Medium & $8\times16\times16$   & 128 & 240 & 40 & 60.0  & 0.5  & 2.0 \\
& Large  & $16\times32\times32$  & 512 & 480 & 60 & 100.0 & 0.25 & 4.0 \\
\midrule
\multirow{3}{*}{Chicago}
& Small  & $4\times8\times8$     & 32  & 120 & 20 & 40.0  & 1.0  & 1.0 \\
& Medium & $8\times16\times16$   & 128 & 240 & 40 & 60.0  & 0.5  & 2.0 \\
& Large  & $16\times32\times32$  & 512 & 480 & 60 & 100.0 & 0.25 & 4.0 \\
\midrule
\multirow{3}{*}{London}
& Small  & $8\times8\times8$     & 64   & 120 & 20 & 40.0  & 1.0  & 1.0 \\
& Medium & $16\times16\times16$  & 256  & 240 & 40 & 60.0  & 0.5  & 2.0 \\
& Large  & $32\times32\times32$  & 1024 & 480 & 60 & 100.0 & 0.25 & 4.0 \\
\bottomrule
\end{tabular}
\end{table*}

%% file: prompts/participant_profiles.tex
\begin{prompt}[!t]
\centering
\begin{tcolorbox}[
enhanced,
colback=gray!10!white,
colframe=gray!80!white,
arc=2mm,
boxrule=1pt,
left=1mm,
right=1mm,
top=1mm,
bottom=1mm
]
\small

\textbf{\# Participant Profile Template}

\begin{lstlisting}[style=jsonstyle]
{
    "worker_id": ID,
    "gender": {"male" | "female" | "non-binary"},
    "age": integer,
    "age_group": {"young" | "middle_aged" | "senior"},
    "economic_status": {"poor" | "low" | "middle" | "high" | "wealthy"},
    "hobbies": [hobby_1, hobby_2, ...],
    "type": {"eco_enthusiast" | "city_dweller" | "industrial_worker" 
            | "community_helper" | "explorer"},
    "description": "summary of route preferences",
    "preferences": {
        "vegetation_area": float,
        "industrial_area": float,
        "institutional_area": float,
        "medical_area": float,
        "residential_area": float,
        "commercial_area": float
    },
    "speed": float
}
\end{lstlisting}

\end{tcolorbox}
\label{prompt:participant_profiles}
\end{prompt}

%% file: tables/profile_design.tex
\begin{table}[!t]
\centering
\small
\caption{Preference archetypes used to generate synthetic participant profiles. Values indicate the affinity of each archetype to different land-use categories.}
\begin{tabular}{lcccccc}
\toprule
Archetype & Vegetation & Industrial & Institutional & Medical & Residential & Commercial \\
\midrule
Eco-enthusiast & 0.9 & 0.1 & 0.2 & 0.2 & 0.4 & 0.3 \\
City dweller & 0.4 & 0.2 & 0.3 & 0.4 & 0.7 & 0.9 \\
Industrial worker & 0.2 & 0.9 & 0.4 & 0.4 & 0.3 & 0.2 \\
Community helper & 0.3 & 0.3 & 0.4 & 0.7 & 0.8 & 0.6 \\
Explorer & 0.7 & 0.4 & 0.6 & 0.4 & 0.4 & 0.5 \\
\bottomrule
\end{tabular}
\label{tab:profile_design}
\end{table}

%% file: algs/PRG.tex
\begin{algorithm}[!t]
\small
\caption{Preference-Aware Route Generation}
\label{alg:route_generation}
\begin{algorithmic}[1]

\Require Task configuration $\mathbf{F}$; grid map $\mathbf{G}$ with urban attributes; an accepted participant $u$ with mobility schedule $\Sigma_u=(o_u,d_u,t_u^s,t_u^e,v_u)$, where $o_u/d_u$ are the origin/destination, $t_u^s/t_u^e$ specify the feasible travel-time window, and $v_u$ is the travel speed; participant-specific preference profile $\mathbf{p}_u$; maximum iterations $I_{\max}$; trade-off $\lambda\in[0,1]$

\Ensure Feasible route $r_u^*$ (or $\varnothing$ if infeasible)

\State $r_u^0 \gets \text{BaselinePlanner}(\Sigma_u,\mathbf{F})$
\Comment{Feasible baseline route generation}

\If{$r_u^0=\varnothing$}
    \State \Return $\varnothing$
\EndIf

\State $V_u^0 \gets U(r_u^0;\mathbf{F},\mathbf{p}_u,\mathbf{G})$
\Comment{Eq.~\ref{eq:route_utility_appendix}}

\State $(r_u^*,V_u^*) \gets (r_u^0,V_u^0)$

\For{$i=1$ to $I_{\max}$}
    \State $r_u^i \gets \text{LLMRefine}(r_u^*,\mathbf{F},\Sigma_u,\mathbf{p}_u,\mathbf{G})$
    \If{\textsc{Valid}$(r_u^i,\Sigma_u,\mathbf{F})$}
        \State $V_u^i \gets U(r_u^i;\mathbf{F},\mathbf{p}_u,\mathbf{G})$
        \If{$V_u^i>V_u^*$}
            \State $(r_u^*,V_u^*) \gets (r_u^i,V_u^i)$
        \EndIf
    \EndIf
\EndFor

\State \Return $r_u^*$

\end{algorithmic}
\end{algorithm}

%% file: prompts/PA_system_prompt.tex
\begin{prompt}[!t]
\centering
\begin{tcolorbox}[
enhanced,
colback=gray!10!white,
colframe=gray!80!white,
arc=2mm,
boxrule=1pt,
left=1mm,
right=1mm,
top=1mm,
bottom=1mm,
]
\small

\textbf{\# Prompt 1: Participant Agent System Prompt}\

You are a participant agent in an urban sensing task on a 2D spatiotemporal grid of size
\textcolor{blue}{\{grid\_x}\} $\times$ \textcolor{blue}{\{grid\_y\}} with
\textcolor{blue}{\{time\_steps\}} time steps.

\medskip
\textbf{Movement rules:}
\begin{itemize}[leftmargin=1.2em,itemsep=0em,topsep=0em]
\item You can only move up, down, left, or right by one grid cell per micro-step, or stay in place.
\item When \textcolor{blue}{\{speed\}} $>1$, you may take multiple micro-steps within the same integer time step, so consecutive points may share the same time index $t$.
\item You must not take more than \textcolor{blue}{\{speed\}} micro-steps within any single integer time step.
\item The path must start at the origin at the departure time and end at the destination at the arrival time.
\item All coordinates must remain within the grid bounds.
\end{itemize}

\medskip

Your goal is to plan a feasible route that balances spatiotemporal sensing coverage with your personal geographic preferences.

You may use the tool \textcolor{magenta}{\textit{retrieve\_geo\_attributes}} to query land-use attributes, optional crime risk, and optional economic level for any grid cell before deciding your route.

\medskip
For specific data-collection instructions, call the matching tool to list priority grids on this map:
\begin{itemize}[leftmargin=1.2em,itemsep=0em,topsep=0em]
\item \textcolor{magenta}{\textit{get\_high\_risk\_area\_grids}}: high-crime cells with normalized crime rate $>$ \textcolor{blue}{\{crime\_rate\_min\}}.
\item \textcolor{magenta}{\textit{get\_low\_economic\_area\_grids}}: low-economic cells with economic score $<$ \textcolor{blue}{\{low\_economic\_max\}}.
\item \textcolor{magenta}{\textit{get\_high\_landuse\_area\_grids(landuse\_type)}}: cells where the given land-use type has the highest share.
\end{itemize}

\medskip

The available land-use types are \textcolor{blue}{\{landuse\_types\}}. Short names such as vegetation, industrial, and residential may also be used. For example, the instruction ``vegetation areas'' corresponds to \textcolor{magenta}{\textit{get\_high\_landuse\_area\_grids("vegetation\_area")}}.

\end{tcolorbox}
\label{prompt:PA_system}
\end{prompt}

%% file: prompts/PA_PRG_prompt.tex
\begin{prompt}[!t]
\centering
\begin{tcolorbox}[
enhanced,
colback=gray!10!white,
colframe=gray!80!white,
arc=2mm,
boxrule=1pt,
left=1mm,
right=1mm,
top=1mm,
bottom=1mm,
]
\small

\textbf{\# Prompt 2: Preference-Aware Route Refinement Prompt}\

Optimize the route for a worker traveling from \textcolor{blue}{\{start\_point\}} to \textcolor{blue}{\{end\_point\}}, with a speed limit of \textcolor{blue}{\{speed\}} grids per time step.

\medskip
\textbf{Initial path from shortest-path solver:}\
\textcolor{blue}{\{initial\_path\_str\}}

\medskip
Residual steps available for detours: \textcolor{blue}{\{residual\_steps\}}

\textbf{Worker profile:}\
\textcolor{blue}{\{worker\_profile\}}

\textbf{Current coverage state:}\
\textcolor{blue}{\{coverage\_section\}}

\textbf{Iteration history:}\
\textcolor{blue}{\{iteration\_history\_section\}}


\textbf{Important coordinator instructions:}\
\textcolor{blue}{\{instructions\}}

\medskip
Generate an optimized route by following these rules:

\begin{enumerate}[leftmargin=1.4em,itemsep=0em,topsep=0em]
    \item Use residual steps to add waypoints through areas matching the worker's preferences.
    \item Ensure the path remains feasible, including correct start and end points, speed limits, and grid bounds.
    \item Maximize coverage of unvisited cells according to the coverage state above.
    \item Satisfy the coordinator instructions whenever compatible with feasibility.
    \item Avoid strategies that failed in previous iterations.
\end{enumerate}

\medskip
\textbf{Output format:}
\begin{lstlisting}[style=jsonstyle]
{
    "final_path": [[x, y, t], ...],
    "explanation": "Brief reasoning for route choices."
}
\end{lstlisting}

Return only a single JSON object. Do not include markdown, code fences, or extra text.

\end{tcolorbox}
\label{prompt:PA_PRG}
\end{prompt}

%% file: prompts/PA_route_refine_prompt.tex
\begin{prompt}[!t]
\centering
\begin{tcolorbox}[
enhanced,
colback=gray!10!white,
colframe=gray!80!white,
arc=2mm,
boxrule=1pt,
left=1mm,
right=1mm,
top=1mm,
bottom=1mm,
]
\small

\textbf{\# Prompt 3: Route Refinement Retry Prompt}\

Your previous path was infeasible.

\medskip
\textbf{Validation feedback:}\
\textcolor{blue}{\{check\_info\}}

\medskip
\textbf{Previous path:}\
\textcolor{blue}{\{previous\_path\}}

\medskip
\textbf{Constraints reminder:}
\begin{itemize}[leftmargin=1.2em,itemsep=0em,topsep=0em]
\item Start: \textcolor{blue}{\{start\_point\}}; End: \textcolor{blue}{\{end\_point\}}.
\item Path length: exactly \textcolor{blue}{\{K\}} steps.
\item Movement: each consecutive waypoint must be a 4-neighborhood move with Manhattan distance $\leq 1$, or stay in place.
\item Speed: at most \textcolor{blue}{\{speed\}} micro-steps are allowed within any single integer time step. The time index $t$ may repeat when speed $>1$.
\item Grid bounds: $[0,\textcolor{blue}{\{grid\_x\}}) \times [0,\textcolor{blue}{\{grid\_y\}})$.
\item Time range: $[0,\textcolor{blue}{\{time\_steps\}})$.
\end{itemize}

\textbf{Important coordinator instructions:}\
\textcolor{blue}{\{instructions\}}

\textbf{Output format:}
\begin{lstlisting}[style=jsonstyle]
{
    "final_path": [[x, y, t], ...],
    "explanation": "Brief explanation."
}
\end{lstlisting}

Return only a single JSON object. Do not include additional text or multiple objects.

\end{tcolorbox}
\label{prompt:PA_route_refine}
\end{prompt}

%% file: algs/HPR.tex
\begin{algorithm}[!t]
\small
\caption{History-Aware Participant Recruitment}
\label{alg:participant_recruitment}
\begin{algorithmic}[1]

\Require Candidate participants $\mathbf{U}$ with feasible routes $\{r_u\}_{u\in\mathbf{U}}$; participant-specific preference profiles $\{\mathbf{p}_u\}_{u\in\mathbf{U}}$; historical recruitment counts $\{h_u\}_{u\in\mathbf{U}}$; recruitment costs $\{c_u\}_{u\in\mathbf{U}}$; total budget $B$; trade-off $\beta\in[0,1]$; tie threshold $\epsilon$

\Ensure Recruited participant set $\mathbf{S}$

\State $\mathbf{S}\gets\varnothing$, \quad $B_{\mathrm{rem}}\gets B$

\While{$B_{\mathrm{rem}} > 0$}

    \State $\mathbf{U}_{\mathrm{feas}}
    \gets
    \{u\in\mathbf{U}\setminus\mathbf{S}
    \mid c_u\leq B_{\mathrm{rem}}\}$
    \Comment{Budget-feasible candidates}

    \If{$\mathbf{U}_{\mathrm{feas}}=\varnothing$}
        \State \textbf{break}
    \EndIf

    \ForAll{$u\in\mathbf{U}_{\mathrm{feas}}$}

        \State $\Delta\phi(u\mid\mathbf{S})
        \gets
        \phi\big(\mathbf{A}(\mathbf{S}\cup\{u\})\big)
        -
        \phi\big(\mathbf{A}(\mathbf{S})\big)$
        \Comment{Marginal coverage gain}

        \State $H(u)\gets \frac{1}{1+h_u}$
        \Comment{History-aware score}

    \EndFor

    \State Normalize
    $\{\Delta\phi(u\mid\mathbf{S})\}_{u\in\mathbf{U}_{\mathrm{feas}}}$
    and
    $\{H(u)\}_{u\in\mathbf{U}_{\mathrm{feas}}}$
    to obtain
    $\widetilde{\Delta\phi}(u\mid\mathbf{S})$
    and
    $\widetilde{H}(u)$

    \ForAll{$u\in\mathbf{U}_{\mathrm{feas}}$}

        \State $J(u)
        \gets
        \beta\cdot\widetilde{\Delta\phi}(u\mid\mathbf{S})
        +
        (1-\beta)\cdot\widetilde{H}(u)$
        \Comment{Composite recruitment score}

    \EndFor

    \State $\mathbf{C}
    \gets
    \left\{
    u\in\mathbf{U}_{\mathrm{feas}}
    \;\middle|\;
    J(u)\geq
    \max_{w\in\mathbf{U}_{\mathrm{feas}}}J(w)-\epsilon
    \right\}$
    \Comment{Quantitatively comparable candidates}

    \If{$|\mathbf{C}|=1$}

        \State $u^*\gets$ the unique participant in $\mathbf{C}$

    \Else

        \State $u^*
        \gets
        \text{LLMTieBreak}
        \left(
        \mathbf{C},
        \{r_u\}_{u\in\mathbf{C}},
        \{\mathbf{p}_u\}_{u\in\mathbf{C}},
        \{h_u\}_{u\in\mathbf{C}}
        \right)$
        \Comment{Context-aware tie-breaking}

    \EndIf

    \State $\mathbf{S}\gets\mathbf{S}\cup\{u^*\}$
    \State $B_{\mathrm{rem}}\gets B_{\mathrm{rem}}-c_{u^*}$

\EndWhile

\State \Return $\mathbf{S}$

\end{algorithmic}
\end{algorithm}

%% file: prompts/CA_tie_breaking_prompt.tex
\begin{prompt}[!t]
\centering
\begin{tcolorbox}[
enhanced,
colback=gray!10!white,
colframe=gray!80!white,
arc=2mm,
boxrule=1pt,
left=1mm,
right=1mm,
top=1mm,
bottom=1mm,
]

\small 

\textbf{\# Prompt 4: Tie-Breaking Prompt}\

You are a coordinator agent resolving a tie among quantitatively comparable participant candidates.

\medskip
All candidates satisfy the budget and feasibility constraints. Select the candidate by considering: 
\begin{itemize}[leftmargin=1.2em,itemsep=0em,topsep=0em]
\item complementarity of the candidate route with the currently selected routes;
\item participant-specific mobility constraints and route preferences;
\item Participants' socioeconomic attributes.
\end{itemize}

\medskip
\textbf{Candidates:}\
\textcolor{blue}{\{candidate\_profiles\}}

\medskip
Return only the 0-based index of the selected candidate as a single integer.

\end{tcolorbox}
\label{prompt:CA_tie_breaking}
\end{prompt}

%% file: algs/NRR.tex
\begin{algorithm}[!t]
\small
\caption{Negotiation-Based Route Refinement}
\label{alg:negotiation_refinement}
\begin{algorithmic}[1]

\Require Task configuration $\mathbf{F}$; selected participants $\mathbf{S}$ with routes $\{r_u\}_{u\in\mathbf{S}}$; participant schedules $\{\Sigma_u\}_{u\in\mathbf{S}}$; participant-specific preference profiles $\{\mathbf{p}_u\}_{u\in\mathbf{S}}$; grid map $\mathbf{G}$; overlap threshold $\tau$; maximum negotiation rounds $K$; maximum route-pair refinements $M_{\max}$

\Ensure Refined routes $\{r_u\}_{u\in\mathbf{S}}$ and failed-pair set $\mathbf{P}_{\mathrm{fail}}$

\State $\mathbf{P}_{\mathrm{fail}}\gets\varnothing$
\Comment{Route pairs that fail to reach agreement}

\For{$m=1$ to $M_{\max}$}

    \State $\mathbf{P}_{\mathrm{cand}}
    \gets
    \left\{
    \{i,j\}
    \mid
    i,j\in\mathbf{S},\;
    i\neq j,\;
    \{i,j\}\notin\mathbf{P}_{\mathrm{fail}}
    \right\}$

    \If{$\mathbf{P}_{\mathrm{cand}}=\varnothing$}
        \State \textbf{break}
    \EndIf

    \State $\{u,v\}
    \gets
    \arg\max_{\{i,j\}\in\mathbf{P}_{\mathrm{cand}}}
    \mathrm{Overlap}(r_i,r_j)$

    \If{$\mathrm{Overlap}(r_u,r_v)<\tau$}
        \State \textbf{break}
    \EndIf

    \State $f_u\gets\varnothing$, \quad $f_v\gets\varnothing$
    \Comment{Participant feedback memories}

    \State $m_u\gets\varnothing$, \quad $m_v\gets\varnothing$
    \Comment{Coordinator-provided proposal messages}

    \State $\textsc{Success}\gets\textbf{false}$

    \For{$k=1$ to $K$}

        \State $(\hat{r}_u,\hat{r}_v,m_u,m_v)
        \gets
        \text{CoordinatorLLMRefinement}
        \left(
        \mathbf{F},\mathbf{G},
        r_u,r_v,
        \Sigma_u,\Sigma_v,
        \mathbf{p}_u,\mathbf{p}_v,
        f_u,f_v
        \right)$

        \If{
        \textsc{Valid}$(\hat{r}_u,\Sigma_u,\mathbf{F})$
        \textbf{and}
        \textsc{Valid}$(\hat{r}_v,\Sigma_v,\mathbf{F})$
        \textbf{and}
        $\mathrm{Overlap}(\hat{r}_u,\hat{r}_v)
        <
        \mathrm{Overlap}(r_u,r_v)$
        }

            \State $(a_u,f_u)
            \gets
            \text{ParticipantLLMFeedback}
            \left(
            \mathbf{F},\mathbf{G},
            u,r_u,\hat{r}_u,
            \Sigma_u,\mathbf{p}_u,
            m_u,f_u
            \right)$

            \State $(a_v,f_v)
            \gets
            \text{ParticipantLLMFeedback}
            \left(
            \mathbf{F},\mathbf{G},
            v,r_v,\hat{r}_v,
            \Sigma_v,\mathbf{p}_v,
            m_v,f_v
            \right)$

            \If{$a_u$ \textbf{and} $a_v$}
                \State $(r_u,r_v)\gets(\hat{r}_u,\hat{r}_v)$
                \State $\textsc{Success}\gets\textbf{true}$
                \State \textbf{break}
            \EndIf

        \EndIf

    \EndFor

    \If{\textbf{not} $\textsc{Success}$}
        \State $\mathbf{P}_{\mathrm{fail}}
        \gets
        \mathbf{P}_{\mathrm{fail}}\cup\{\{u,v\}\}$
        \Comment{Exclude this pair from later rounds}
    \EndIf

\EndFor

\State \Return $\{r_u\}_{u\in\mathbf{S}},\ \mathbf{P}_{\mathrm{fail}}$

\end{algorithmic}
\end{algorithm}

%% file: prompts/CA_system_prompt.tex
\begin{prompt}[!t]
\centering
\begin{tcolorbox}[
enhanced,
colback=gray!10!white,
colframe=gray!80!white,
arc=2mm,
boxrule=1pt,
left=1mm,
right=1mm,
top=1mm,
bottom=1mm,
]

\small

\textbf{\# Prompt 5: Coordinator System Prompt}\

You are a coordinator agent mediating route refinement in an urban sensing task.

\medskip
\textbf{Your goal:} propose rerouted paths for two overlapping workers that:
\begin{itemize}[leftmargin=1.2em,itemsep=0em,topsep=0em]
\item Reduce spatial overlap between their routes.
\item Remain feasible, including correct start and end points, speed limits, and grid bounds.
\item Respect each worker's preferences as much as possible.
\item Honor any task-specific coordinator instructions in the user message.
\item Never route through blocked cells when the task declares an \textit{area\_blocked} scenario.
\item Provide incentive messages to encourage acceptance.
\end{itemize}

\medskip
Keep the first waypoint, namely the origin, and the last waypoint, namely the destination, fixed for each worker. Workers whose origin or destination lies in a blocked cell cannot participate.

\end{tcolorbox}
\label{prompt:CA_system}
\end{prompt}

%% file: prompts/CA_route_proposal_prompt.tex
\begin{prompt}[!t]
\centering
\begin{tcolorbox}[
enhanced,
colback=gray!10!white,
colframe=gray!80!white,
arc=2mm,
boxrule=1pt,
left=1mm,
right=1mm,
top=1mm,
bottom=1mm,
]

\small

\textbf{\# Prompt 6: Coordinator Rerouting Prompt}\

Two participants have highly overlapping routes, with overlap = \textcolor{blue}{\{overlap\_ratio\}}.

\medskip
\textbf{Participant 1} (\textcolor{blue}{\{wid1\}}):\
Route: \textcolor{blue}{\{route1\}}\
Profile: \textcolor{blue}{\{profile1\}}

\medskip
\textbf{Participant 2} (\textcolor{blue}{\{wid2\}}):\
Route: \textcolor{blue}{\{route2\}}\
Profile: \textcolor{blue}{\{profile2\}}

\medskip
Prior feedback from \textcolor{blue}{\{wid1\}}: \textcolor{blue}{\{feedback1\}};\
Prior feedback from \textcolor{blue}{\{wid2\}}: \textcolor{blue}{\{feedback2\}}

\medskip
\textbf{Task constraints:}
\begin{itemize}[leftmargin=1.2em,itemsep=0em,topsep=0em]
\item Grid: \textcolor{blue}{\{grid\_x\}} $\times$ \textcolor{blue}{\{grid\_y\}}, with \textcolor{blue}{\{time\_steps\}} time steps.
\item Worker 1 data: origin = \textcolor{blue}{\{origin1\}}, destination = \textcolor{blue}{\{dest1\}}, departure time = \textcolor{blue}{\{tdep1\}}, arrival time = \textcolor{blue}{\{tarr1\}}, speed = \textcolor{blue}{\{speed1\}}.
\item Worker 2 data: origin = \textcolor{blue}{\{origin2\}}, destination = \textcolor{blue}{\{dest2\}}, departure time = \textcolor{blue}{\{tdep2\}}, arrival time = \textcolor{blue}{\{tarr2\}}, speed = \textcolor{blue}{\{speed2\}}.
\end{itemize}

\medskip
\textbf{Important instructions:}\
\textcolor{blue}{\{instructions\}}

\medskip
Propose rerouted paths that reduce overlap while respecting worker preferences. Include incentive messages tailored to each participant's economic situation.

\medskip
\textbf{\# Output Format:}
\begin{lstlisting}[style=jsonstyle]
{
    "first_worker_id": "{wid1}",
    "first_rerouted_path": [[x, y, t], ...],
    "second_worker_id": "{wid2}",
    "second_rerouted_path": [[x, y, t], ...],
    "first_incentive": "Incentive message for {wid1}",
    "second_incentive": "Incentive message for {wid2}",
    "explanation": "How the rerouting reduces overlap."
}
\end{lstlisting}

Return only a single JSON object. Do not include markdown, code fences, or extra text.

\end{tcolorbox}
\label{prompt:CA_route_proposal_prompt}
\end{prompt}

%% file: prompts/PA_negotiation_prompt.tex
\begin{prompt}[!t]
\centering
\begin{tcolorbox}[
enhanced,
colback=gray!10!white,
colframe=gray!80!white,
arc=2mm,
boxrule=1pt,
left=1mm,
right=1mm,
top=1mm,
bottom=1mm,
]
\small

\textbf{\# Prompt 7: Participant Negotiation Prompt}\

Evaluate whether the proposed rerouted path is acceptable.

\medskip
\textbf{Coordinator instructions that must remain satisfied after rerouting:}\
\textcolor{blue}{\{instructions\}}

\medskip
\textbf{Proposed path:}\
\textcolor{blue}{\{proposed\_route\}}

\medskip
\textbf{Your current path:}\
\textcolor{blue}{\{original\_route\}}

\medskip
\textbf{Your profile:}\
\textcolor{blue}{\{worker\_profile\}}

\medskip
\textbf{Incentive from the coordinator:}\
\textcolor{blue}{\{incentive\}}

\medskip
\textbf{Accumulated feedback from the negotiation partner:}\
\textcolor{blue}{\{partner\_feedback\}}

\medskip
When making your decision, consider:
\begin{itemize}[leftmargin=1.2em,itemsep=0em,topsep=0em]
\item How well the new path matches your geographic preferences.
\item Whether the incentive is acceptable given your economic situation.
\item Whether key preferred areas are preserved.
\item Whether the path still satisfies the coordinator instructions.
\end{itemize}

\medskip
\textbf{Output format:}
\begin{lstlisting}[style=jsonstyle]
{
    "agreement": true/false,
    "feedback": "Specific feedback on what you like or dislike about the proposed route."
}
\end{lstlisting}

Return only a single JSON object. Do not include markdown, code fences, or extra text.

\end{tcolorbox}
\label{prompt:PA_negotiation}
\end{prompt}

%% file: tables/nego_analysis.tex
\begin{table*}
\centering
\small
\renewcommand{\arraystretch}{1.15}

\definecolor{BeforeBG}{HTML}{F1F1F1}
\definecolor{AfterBG}{HTML}{E8F1FA}
\definecolor{AfterText}{HTML}{2F67A6}

\definecolor{OverlapAfterBG}{HTML}{DDEECD}
\definecolor{OverlapAfterText}{HTML}{3E7D32}

\definecolor{CityBG}{HTML}{F7F7F7}

\caption{
\textbf{Effect of NRR across five urban mobility datasets under the Medium scale.}
We report average maximum route overlap, coverage utility, sensing entropy, data count, and RSS before and after NRR.
}
\label{tab:negotiation_effect}

\setlength{\tabcolsep}{7pt}

\begin{tabular}{lcc|cc|cc|cc|cc}

\Xhline{0.6pt}

\multirow{2}{*}{\textbf{Metric}}
&
\multicolumn{2}{c|}{\cellcolor{CityBG}\textbf{Jakarta}}
&
\multicolumn{2}{c|}{\cellcolor{CityBG}\textbf{Beijing}}
&
\multicolumn{2}{c|}{\cellcolor{CityBG}\textbf{New York}}
&
\multicolumn{2}{c|}{\cellcolor{CityBG}\textbf{Chicago}}
&
\multicolumn{2}{c}{\cellcolor{CityBG}\textbf{London}}
\\

\cline{2-11}

&
\cellcolor{BeforeBG}\textcolor{gray}{\textbf{Before}}
&
\cellcolor{AfterBG}\textcolor{AfterText}{\textbf{After}}
&
\cellcolor{BeforeBG}\textcolor{gray}{\textbf{Before}}
&
\cellcolor{AfterBG}\textcolor{AfterText}{\textbf{After}}
&
\cellcolor{BeforeBG}\textcolor{gray}{\textbf{Before}}
&
\cellcolor{AfterBG}\textcolor{AfterText}{\textbf{After}}
&
\cellcolor{BeforeBG}\textcolor{gray}{\textbf{Before}}
&
\cellcolor{AfterBG}\textcolor{AfterText}{\textbf{After}}
&
\cellcolor{BeforeBG}\textcolor{gray}{\textbf{Before}}
&
\cellcolor{AfterBG}\textcolor{AfterText}{\textbf{After}}
\\

\Xhline{0.4pt}


\textbf{Avg. Max Overlap (\%)}
&
\cellcolor{BeforeBG}22.440
&
\cellcolor{OverlapAfterBG}\textcolor{OverlapAfterText}{\textbf{6.942}}
&
\cellcolor{BeforeBG}16.126
&
\cellcolor{OverlapAfterBG}\textcolor{OverlapAfterText}{\textbf{11.921}}
&
\cellcolor{BeforeBG}70.212
&
\cellcolor{OverlapAfterBG}\textcolor{OverlapAfterText}{\textbf{18.058}}
&
\cellcolor{BeforeBG}94.464
&
\cellcolor{OverlapAfterBG}\textcolor{OverlapAfterText}{\textbf{35.942}}
&
\cellcolor{BeforeBG}34.453
&
\cellcolor{OverlapAfterBG}\textcolor{OverlapAfterText}{\textbf{0.455}}
\\


Avg. Coverage Utility
&
\cellcolor{BeforeBG}5.237
&
\cellcolor{AfterBG}5.326
&
\cellcolor{BeforeBG}5.133
&
\cellcolor{AfterBG}5.143
&
\cellcolor{BeforeBG}5.006
&
\cellcolor{AfterBG}5.114
&
\cellcolor{BeforeBG}4.769
&
\cellcolor{AfterBG}4.860
&
\cellcolor{BeforeBG}5.010
&
\cellcolor{AfterBG}5.075
\\


Avg. Data Entropy
&
\cellcolor{BeforeBG}2.495
&
\cellcolor{AfterBG}2.603
&
\cellcolor{BeforeBG}2.448
&
\cellcolor{AfterBG}2.454
&
\cellcolor{BeforeBG}2.280
&
\cellcolor{AfterBG}2.401
&
\cellcolor{BeforeBG}1.837
&
\cellcolor{AfterBG}1.995
&
\cellcolor{BeforeBG}2.301
&
\cellcolor{AfterBG}2.407
\\


Avg. Data Count
&
\cellcolor{BeforeBG}252.4
&
\cellcolor{AfterBG}264.9
&
\cellcolor{BeforeBG}226.3
&
\cellcolor{AfterBG}228.4
&
\cellcolor{BeforeBG}212.6
&
\cellcolor{AfterBG}228.7
&
\cellcolor{BeforeBG}208.1
&
\cellcolor{AfterBG}211.9
&
\cellcolor{BeforeBG}210.8
&
\cellcolor{AfterBG}215.7
\\


Avg. RSS
&
\cellcolor{BeforeBG}0.852
&
\cellcolor{AfterBG}0.850
&
\cellcolor{BeforeBG}0.875
&
\cellcolor{AfterBG}0.863
&
\cellcolor{BeforeBG}0.646
&
\cellcolor{AfterBG}0.633
&
\cellcolor{BeforeBG}0.767
&
\cellcolor{AfterBG}0.751
&
\cellcolor{BeforeBG}0.865
&
\cellcolor{AfterBG}0.841
\\

\Xhline{0.6pt}

\end{tabular}
\end{table*}

%% file: tables/appendix_tabs/jakarta_perf.tex
\begin{table*}[!t]
\centering
\small
\renewcommand{\arraystretch}{1.1}
\newcommand{\varcell}[2]{#1 {\tiny $\pm$ #2}}
\setlength{\tabcolsep}{12pt}
\begin{tabular}{c|cc|cc|cc}
\Xhline{0.6pt}
\multirow{2}{*}{Method} 
& \multicolumn{2}{c|}{Small}
& \multicolumn{2}{c|}{Medium}
& \multicolumn{2}{c}{Large} \\
\cline{2-7}
& Cov. & RSS
& Cov. & RSS
& Cov. & RSS \\
\Xhline{0.4pt}

RN
& \varcell{4.261}{0.062} & \varcell{0.6670}{0.0096}
& \varcell{4.778}{0.061} & \varcell{0.6604}{0.0083}
& \varcell{4.866}{0.051} & \varcell{0.6566}{0.0084} \\

TVPG
& \varcell{4.364}{0.056} & \varcell{0.6642}{0.0099}
& \varcell{4.834}{0.047} & \varcell{0.6600}{0.0066}
& \varcell{4.889}{0.044} & \varcell{0.6536}{0.0077} \\

TCPG
& \varcell{4.265}{0.061} & \varcell{0.6663}{0.0109}
& \varcell{4.802}{0.052} & \varcell{0.6599}{0.0089}
& \varcell{4.869}{0.046} & \varcell{0.6567}{0.0077} \\

MSA
& \varcell{4.378}{0.042} & \varcell{0.6668}{0.0087}
& \varcell{4.860}{0.043} & \varcell{0.6606}{0.0066}
& \varcell{4.887}{0.045} & \varcell{0.6559}{0.0086} \\

GraphDP
& \varcell{4.378}{0.073} & \varcell{0.6667}{0.0089}
& \varcell{4.856}{0.062} & \varcell{0.6597}{0.0081}
& \varcell{4.902}{0.046} & \varcell{0.6551}{0.0084} \\

MAS
& \varcell{4.306}{0.089} & \varcell{0.6721}{0.0079}
& \varcell{4.816}{0.050} & \varcell{0.6685}{0.0069}
& \varcell{4.871}{0.043} & \varcell{0.6699}{0.0096} \\

Single LLM
& \varcell{4.328}{0.125} & \varcell{\textbf{0.8558}}{0.0121}
& \varcell{5.106}{0.140} & \varcell{0.8518}{0.0097}
& \varcell{4.556}{0.834} & \varcell{\textbf{0.8569}}{0.0010} \\

\textbf{CoSense (Ours)}
& \varcell{\textbf{4.443}}{0.167} & \varcell{0.8517}{0.0108}
& \varcell{\textbf{5.326}}{0.030} & \varcell{\textbf{0.8523}}{0.0082}
& \varcell{\textbf{5.498}}{0.063} & \varcell{0.8463}{0.0022} \\

\Xhline{0.6pt}
\end{tabular}
\caption{Overall performance comparison on the \textbf{Jakarta} dataset across different task scales. 
The main values denote the average performance, while the small numbers indicate the standard deviation across task instances.}
\label{tab:jakarta_overall}
\end{table*}

%% file: tables/appendix_tabs/beijing_perf.tex
\begin{table*}[!t]
\centering
\small
\renewcommand{\arraystretch}{1.1}
\newcommand{\varcell}[2]{#1 {\tiny $\pm$ #2}}
\setlength{\tabcolsep}{12pt}
\begin{tabular}{c|cc|cc|cc}
\Xhline{0.6pt}
\multirow{2}{*}{Method} 
& \multicolumn{2}{c|}{Small}
& \multicolumn{2}{c|}{Medium}
& \multicolumn{2}{c}{Large} \\
\cline{2-7}
& Cov. & RSS
& Cov. & RSS
& Cov. & RSS \\
\Xhline{0.4pt}

RN
& \varcell{4.437}{0.100} & \varcell{0.5602}{0.0219}
& \varcell{4.604}{0.153} & \varcell{0.5355}{0.0158}
& \varcell{4.924}{0.170} & \varcell{0.6045}{0.0199} \\

TVPG
& \varcell{4.449}{0.096} & \varcell{0.5568}{0.0217}
& \varcell{4.544}{0.149} & \varcell{0.5317}{0.0309}
& \varcell{5.035}{0.214} & \varcell{0.5968}{0.0176} \\

TCPG
& \varcell{4.433}{0.088} & \varcell{0.5565}{0.0206}
& \varcell{4.889}{0.110} & \varcell{0.5295}{0.0165}
& \varcell{5.411}{0.141} & \varcell{0.5974}{0.0117} \\

MSA
& \varcell{4.491}{0.101} & \varcell{0.5590}{0.0185}
& \varcell{4.914}{0.095} & \varcell{0.5279}{0.0113}
& \varcell{5.297}{0.117} & \varcell{0.5964}{0.0096} \\

GraphDP
& \varcell{\textbf{4.546}}{0.098} & \varcell{0.5556}{0.0225}
& \varcell{4.738}{0.103} & \varcell{0.5260}{0.0154}
& \varcell{5.061}{0.156} & \varcell{0.5975}{0.0177} \\

MAS
& \varcell{4.460}{0.114} & \varcell{0.6037}{0.0222}
& \varcell{4.596}{0.135} & \varcell{0.6319}{0.0217}
& \varcell{5.041}{0.187} & \varcell{0.7481}{0.0299} \\

Single LLM
& \varcell{4.372}{0.115} & \varcell{0.7464}{0.0103}
& \varcell{4.671}{0.095} & \varcell{0.7506}{0.0156}
& \varcell{4.994}{0.291} & \varcell{0.7458}{0.0072} \\

\textbf{CoSense (Ours)}
& \varcell{4.445}{0.095} & \varcell{\textbf{0.8469}}{0.0098}
& \varcell{\textbf{5.143}}{0.078} & \varcell{\textbf{0.8626}}{0.0100}
& \varcell{\textbf{6.008}}{0.086} & \varcell{\textbf{0.8436}}{0.0082} \\

\Xhline{0.6pt}
\end{tabular}
\caption{Overall performance comparison on the \textbf{Beijing} dataset across different task scales. 
The main values denote the average performance, while the small numbers in the lower-right indicate the standard deviation across task instances.}
\label{tab:beijing_overall}
\end{table*}

%% file: tables/appendix_tabs/new_york_perf.tex
\begin{table*}[!t]
\centering
\small
\renewcommand{\arraystretch}{1.1}
\newcommand{\varcell}[2]{#1 {\tiny $\pm$ #2}}
\setlength{\tabcolsep}{12pt}
\begin{tabular}{c|cc|cc|cc}
\Xhline{0.6pt}
\multirow{2}{*}{Method} 
& \multicolumn{2}{c|}{Small}
& \multicolumn{2}{c|}{Medium}
& \multicolumn{2}{c}{Large} \\
\cline{2-7}
& Cov. & RSS
& Cov. & RSS
& Cov. & RSS \\
\Xhline{0.4pt}

RN
& \varcell{4.086}{0.101} & \varcell{0.3050}{0.0266}
& \varcell{4.506}{0.146} & \varcell{0.2663}{0.0363}
& \varcell{4.885}{0.102} & \varcell{0.2475}{0.0146} \\

TVPG
& \varcell{4.313}{0.081} & \varcell{0.3039}{0.0299}
& \varcell{4.517}{0.109} & \varcell{0.2786}{0.0199}
& \varcell{4.829}{0.116} & \varcell{0.2454}{0.0191} \\

TCPG
& \varcell{4.117}{0.135} & \varcell{0.3085}{0.0291}
& \varcell{4.609}{0.167} & \varcell{0.2798}{0.0315}
& \varcell{5.075}{0.064} & \varcell{0.2511}{0.0082} \\

MSA
& \varcell{4.283}{0.096} & \varcell{0.3042}{0.0323}
& \varcell{4.695}{0.103} & \varcell{0.2708}{0.0237}
& \varcell{5.095}{0.049} & \varcell{0.2478}{0.0090} \\

GraphDP
& \varcell{\textbf{4.476}}{0.052} & \varcell{0.3382}{0.0289}
& \varcell{4.667}{0.138} & \varcell{0.2922}{0.0279}
& \varcell{5.017}{0.058} & \varcell{0.2437}{0.0111} \\

MAS
& \varcell{4.306}{0.151} & \varcell{0.3895}{0.0464}
& \varcell{4.569}{0.103} & \varcell{0.3554}{0.0434}
& \varcell{4.834}{0.135} & \varcell{0.3436}{0.0360} \\

Single LLM
& \varcell{3.791}{0.355} & \varcell{\textbf{0.5474}}{0.0293}
& \varcell{4.286}{0.214} & \varcell{\textbf{0.5190}}{0.0305}
& \varcell{4.414}{0.427} & \varcell{0.4720}{0.0348} \\

\textbf{CoSense (Ours)}
& \varcell{4.416}{0.058} & \varcell{0.5316}{0.0218}
& \varcell{\textbf{5.114}}{0.091} & \varcell{0.5126}{0.0181}
& \varcell{\textbf{5.444}}{0.063} & \varcell{\textbf{0.4781}}{0.0165} \\

\Xhline{0.6pt}
\end{tabular}
\caption{Overall performance comparison on the \textbf{New York} dataset across different task scales. 
The main values denote the average performance, while the small numbers indicate the standard deviation across task instances.}
\label{tab:new_york_overall}
\end{table*}

%% file: tables/appendix_tabs/chicago_perf.tex
\begin{table*}[!t]
\centering
\small
\renewcommand{\arraystretch}{1.1}
\newcommand{\varcell}[2]{#1 {\tiny $\pm$ #2}}
\setlength{\tabcolsep}{12pt}
\begin{tabular}{c|cc|cc|cc}
\Xhline{0.6pt}
\multirow{2}{*}{Method} 
& \multicolumn{2}{c|}{Small}
& \multicolumn{2}{c|}{Medium}
& \multicolumn{2}{c}{Large} \\
\cline{2-7}
& Cov. & RSS
& Cov. & RSS
& Cov. & RSS \\
\Xhline{0.4pt}

RN
& \varcell{3.705}{0.142} & \varcell{0.5240}{0.0535}
& \varcell{4.107}{0.106} & \varcell{0.4148}{0.0318}
& \varcell{4.516}{0.125} & \varcell{0.4534}{0.0209} \\

TVPG
& \varcell{4.066}{0.078} & \varcell{0.5068}{0.0368}
& \varcell{4.381}{0.072} & \varcell{0.4275}{0.0252}
& \varcell{4.623}{0.081} & \varcell{0.4583}{0.0146} \\

TCPG
& \varcell{3.701}{0.122} & \varcell{0.4871}{0.0454}
& \varcell{4.188}{0.159} & \varcell{0.4102}{0.0204}
& \varcell{4.693}{0.120} & \varcell{0.4560}{0.0082} \\

MSA
& \varcell{3.982}{0.098} & \varcell{0.5007}{0.0387}
& \varcell{4.340}{0.094} & \varcell{0.4204}{0.0308}
& \varcell{4.745}{0.087} & \varcell{0.4622}{0.0150} \\

GraphDP
& \varcell{\textbf{4.276}}{0.079} & \varcell{0.4716}{0.0402}
& \varcell{4.496}{0.075} & \varcell{0.3994}{0.0202}
& \varcell{4.841}{0.070} & \varcell{0.4673}{0.0171} \\

MAS
& \varcell{3.759}{0.186} & \varcell{0.7018}{0.0393}
& \varcell{4.354}{0.096} & \varcell{0.6300}{0.0316}
& \varcell{4.695}{0.071} & \varcell{0.6091}{0.0363} \\

Single LLM
& \varcell{3.223}{0.160} & \varcell{\textbf{0.7220}}{0.0402}
& \varcell{3.955}{0.185} & \varcell{0.6707}{0.0178}
& \varcell{3.908}{0.379} & \varcell{0.6214}{0.0311} \\

\textbf{CoSense (Ours)}
& \varcell{4.137}{0.106} & \varcell{0.7123}{0.0282}
& \varcell{\textbf{4.860}}{0.058} & \varcell{\textbf{0.6802}}{0.0083}
& \varcell{\textbf{5.016}}{0.089} & \varcell{\textbf{0.6227}}{0.0137} \\

\Xhline{0.6pt}
\end{tabular}
\caption{Overall performance comparison on the \textbf{Chicago} dataset across different task scales. 
The main values denote the average performance, while the small numbers indicate the standard deviation across task instances.}
\label{tab:chicago_overall}
\end{table*}

%% file: tables/appendix_tabs/london_perf.tex
\begin{table*}[!t]
\centering
\small
\renewcommand{\arraystretch}{1.1}
\newcommand{\varcell}[2]{#1 {\tiny $\pm$ #2}}
\setlength{\tabcolsep}{12pt}
\begin{tabular}{c|cc|cc|cc}
\Xhline{0.6pt}
\multirow{2}{*}{Method} 
& \multicolumn{2}{c|}{Small}
& \multicolumn{2}{c|}{Medium}
& \multicolumn{2}{c}{Large} \\
\cline{2-7}
& Cov. & RSS
& Cov. & RSS
& Cov. & RSS \\
\Xhline{0.4pt}

RN
& \varcell{4.311}{0.102} & \varcell{0.4210}{0.0166}
& \varcell{4.528}{0.175} & \varcell{0.3143}{0.0296}
& \varcell{4.790}{0.105} & \varcell{0.3002}{0.0198} \\

TVPG
& \varcell{4.452}{0.140} & \varcell{0.4192}{0.0184}
& \varcell{4.514}{0.114} & \varcell{0.3406}{0.0229}
& \varcell{4.727}{0.155} & \varcell{0.2922}{0.0285} \\

TCPG
& \varcell{4.406}{0.144} & \varcell{0.4210}{0.0206}
& \varcell{4.826}{0.147} & \varcell{0.3176}{0.0234}
& \varcell{5.121}{0.099} & \varcell{0.2918}{0.0195} \\

MSA
& \varcell{\textbf{4.508}}{0.105} & \varcell{0.4137}{0.0223}
& \varcell{4.802}{0.136} & \varcell{0.3221}{0.0195}
& \varcell{5.058}{0.092} & \varcell{0.2924}{0.0193} \\

GraphDP
& \varcell{4.494}{0.136} & \varcell{0.4171}{0.0238}
& \varcell{4.605}{0.132} & \varcell{0.3215}{0.0181}
& \varcell{4.826}{0.121} & \varcell{0.2937}{0.0240} \\

MAS
& \varcell{4.466}{0.100} & \varcell{0.4894}{0.0222}
& \varcell{4.531}{0.140} & \varcell{0.4345}{0.0349}
& \varcell{4.790}{0.146} & \varcell{0.4050}{0.0290} \\

Single LLM
& \varcell{4.127}{0.271} & \varcell{0.5932}{0.0238}
& \varcell{4.428}{0.348} & \varcell{\textbf{0.5689}}{0.0252}
& \varcell{4.435}{0.337} & \varcell{0.4968}{0.0270} \\

\textbf{CoSense (Ours)}
& \varcell{4.503}{0.086} & \varcell{\textbf{0.5951}}{0.0218}
& \varcell{\textbf{5.075}}{0.104} & \varcell{0.5649}{0.0164}
& \varcell{\textbf{5.839}}{0.046} & \varcell{\textbf{0.5130}}{0.0158} \\

\Xhline{0.6pt}
\end{tabular}
\caption{Overall performance comparison on the \textbf{London} dataset across different task scales. 
The main values denote the average performance, while the small numbers indicate the standard deviation across task instances.}
\label{tab:london_overall}
\end{table*}

%% file: tables/appendix_tabs/participant_recruitment_overlap.tex
\begin{table*}[!t]
\centering
\small
\renewcommand{\arraystretch}{1.15}
\providecommand{\varcell}[2]{#1 {\tiny $\pm$ #2}}
\setlength{\tabcolsep}{9pt}

\begin{tabular}{l|cccc|cc}
\Xhline{0.6pt}
\multirow{2}{*}{Dataset}
& \multicolumn{4}{c|}{Participant recruitment}
& \multicolumn{2}{c}{Recruitment overlap (\%)} \\
\cline{2-7}
& Candidates & GraphDP & CoSense & Shared
& Shared / GraphDP & Shared / CoSense \\
\Xhline{0.4pt}

Beijing
& 60
& \varcell{15.70}{4.81}
& \varcell{40.40}{11.30}
& \varcell{10.80}{7.07}
& \varcell{64.27}{24.69}
& \varcell{24.63}{9.82} \\

Jakarta
& 30
& \varcell{30.00}{0.00}
& \varcell{30.00}{0.00}
& \varcell{30.00}{0.00}
& \varcell{100.00}{0.00}
& \varcell{100.00}{0.00} \\

New York
& 60
& \varcell{29.00}{2.91}
& \varcell{60.00}{0.00}
& \varcell{29.00}{2.91}
& \varcell{100.00}{0.00}
& \varcell{48.33}{4.84} \\

Chicago
& 60
& \varcell{29.80}{3.52}
& \varcell{60.00}{0.00}
& \varcell{29.80}{3.52}
& \varcell{100.00}{0.00}
& \varcell{49.67}{5.87} \\

London
& 60
& \varcell{15.20}{3.52}
& \varcell{52.90}{9.40}
& \varcell{14.30}{4.85}
& \varcell{91.32}{17.48}
& \varcell{26.23}{6.38} \\

\Xhline{0.6pt}
\end{tabular}

\caption{
    \textbf{Participant recruitment and overlap across five city datasets.}
    Results are reported as mean $\pm$ sample standard deviation across ten paired tasks under the Large
    configuration. Shared participants are recruited by both GraphDP and CoSense within the same task.
    Recruitment overlap denotes the proportion of shared participants among those recruited by each method.
    Overlap percentages are calculated per task before averaging.
}
\label{appendix:tab_shared_recruitment}
\end{table*}

%% file: tables/appendix_tabs/baseline_adapt_results/RN_adapt_result.tex
\begin{table*}[!t]

\setlength{\tabcolsep}{2.0pt}
\renewcommand{\arraystretch}{1.25}

\ifdefined\scenariowidth
\else
    \newlength{\scenariowidth}
\fi

\ifdefined\metricwidth
\else
    \newlength{\metricwidth}
\fi

\setlength{\scenariowidth}{3.5cm}

\setlength{\metricwidth}{%
    (\linewidth-\scenariowidth-25\tabcolsep)/12%
}

\newcommand{\numcellwidth}{2.5em}

\newcommand{\meanbox}[1]{%
    \makebox[\numcellwidth][c]{#1}%
}

\newcommand{\stdbox}[1]{%
    \makebox[\numcellwidth][c]{$\pm$\,#1}%
}

\newcommand{\statcell}[2]{%
    \makecell[c]{%
        \rule{0pt}{2.5ex}\meanbox{#1}\\[-1.0pt]
        {\fontsize{7pt}{8pt}\selectfont
        \color{gray!75}\stdbox{#2}}\\[-0.1pt]
    }%
}

\newcommand{\statcellbold}[2]{%
    \makecell[c]{%
        \rule{0pt}{2.5ex}\textbf{\meanbox{#1}}\\[-1.0pt]
        {\fontsize{7pt}{8pt}\selectfont
        \color{gray!75}\stdbox{#2}}\\[-0.1pt]
    }%
}

\newcommand{\statcelldark}[2]{%
    \makecell[c]{%
        \rule{0pt}{2.5ex}\textbf{\meanbox{#1}}\\[-1.0pt]
        {\fontsize{7pt}{8pt}\selectfont
        \color{white!90}\stdbox{#2}}\\[-0.1pt]
    }%
}

\input{tables/metric_palette}
\caption{
\textbf{Plan adaptation performance of RN across simulated task-update scenarios.}
Results are reported as \textit{mean $\pm$ standard deviation} over 10 test instances
for each scenario and task scale using the Beijing dataset.
}
\label{tab:adaptability_rn}

{\fontsize{8pt}{9.5pt}\selectfont

\begin{tabular}{
@{}
>{\raggedright\arraybackslash}m{\scenariowidth}
*{12}{>{\centering\arraybackslash}m{\metricwidth}}
}

\Xhline{0.6pt}

\multirow{2}{*}{\makecell[l]{\textbf{Scenario}}}
& \multicolumn{3}{c}{
    \cellcolor{SRLight}
    \textcolor{SR}{{\faCheckCircle}\hspace{0.25em}\textbf{SR (\%) $\uparrow$}}
}
& \multicolumn{3}{c}{
    \cellcolor{TILight}
    \textcolor{TI}{{\faChartLine}\hspace{0.25em}\textbf{TSG $\uparrow$}}
}
& \multicolumn{3}{c}{
    \cellcolor{RCULight}
    \textcolor{RCU}{{\faIcon{map-marked-alt}}\hspace{0.25em}\textbf{RCU (\%) $\uparrow$}}
}
& \multicolumn{3}{c}{
    \cellcolor{RCCLight}
    \textcolor{RCC}{{\faCoins}\hspace{0.25em}\textbf{RCC (\%) $\downarrow$}}
}
\\

\cline{2-4}\cline{5-7}\cline{8-10}\cline{11-13}

&
\cellcolor{SRLight}\textcolor{SR}{\textbf{S}} &
\cellcolor{SRLight}\textcolor{SR}{\textbf{M}} &
\cellcolor{SRLight}\textcolor{SR}{\textbf{L}}
&
\cellcolor{TILight}\textcolor{TI}{\textbf{S}} &
\cellcolor{TILight}\textcolor{TI}{\textbf{M}} &
\cellcolor{TILight}\textcolor{TI}{\textbf{L}}
&
\cellcolor{RCULight}\textcolor{RCU}{\textbf{S}} &
\cellcolor{RCULight}\textcolor{RCU}{\textbf{M}} &
\cellcolor{RCULight}\textcolor{RCU}{\textbf{L}}
&
\cellcolor{RCCLight}\textcolor{RCC}{\textbf{S}} &
\cellcolor{RCCLight}\textcolor{RCC}{\textbf{M}} &
\cellcolor{RCCLight}\textcolor{RCC}{\textbf{L}}
\\

\Xhline{0.4pt}

\scenarioicon{AdditionColor}{user-plus} Participant Addition
&
\cellcolor{SRCell}\color{SRText}\statcellgreen{100.00}{0.00} &
\cellcolor{SRCell}\color{SRText}\statcellgreen{100.00}{0.00} &
\cellcolor{SRCell}\color{SRText}\statcellgreen{100.00}{0.00}
&
\cellcolor{NA}-- &
\cellcolor{NA}-- &
\cellcolor{NA}--
&
\cellcolor{RCUGoodStrong}\statcellbold{102.67}{1.08} &
\cellcolor{RCUGoodStrong}\statcellbold{100.55}{4.52} &
\cellcolor{RCUGoodLight}\statcell{100.19}{4.37}
&
\cellcolor{RCCBad}\statcell{4.12}{4.98} &
\cellcolor{RCCBadLight}\statcell{0.17}{0.51} &
\cellcolor{RCCNeutral}\statcell{0.00}{0.00}
\\

\scenarioicon{DropoutColor}{user-minus} Participant Dropout
&
\cellcolor{SRCell}\color{SRText}\statcellgreen{100.00}{0.00} &
\cellcolor{SRCell}\color{SRText}\statcellgreen{100.00}{0.00} &
\cellcolor{SRCell}\color{SRText}\statcellgreen{100.00}{0.00}
&
\cellcolor{NA}-- &
\cellcolor{NA}-- &
\cellcolor{NA}--
&
\cellcolor{RCUBadLight}\statcell{99.52}{0.63} &
\cellcolor{RCUGoodStrong}\statcellbold{101.80}{4.08} &
\cellcolor{RCUBadLight}\statcell{99.85}{5.07}
&
\cellcolor{RCCGoodStrong}\statcellbold{-8.11}{4.57} &
\cellcolor{RCCBadLight}\statcell{0.17}{0.51} &
\cellcolor{RCCNeutral}\statcell{0.00}{0.00}
\\

\scenarioicon{BlockedColor}{ban} Area Blocked
&
\cellcolor{SRCell}\color{SRText}\statcellgreen{100.00}{0.00} &
\cellcolor{SRCell}\color{SRText}\statcellgreen{100.00}{0.00} &
\cellcolor{SRCell}\color{SRText}\statcellgreen{100.00}{0.00}
&
\cellcolor{NA}-- &
\cellcolor{NA}-- &
\cellcolor{NA}--
&
\cellcolor{RCUBad}\statcell{97.81}{1.84} &
\cellcolor{RCUGoodStrong}\statcellbold{101.47}{2.80} &
\cellcolor{RCUGoodStrong}\statcellbold{100.52}{4.16}
&
\cellcolor{RCCGoodStrong}\statcellbold{-17.57}{8.76} &
\cellcolor{RCCBadLight}\statcell{0.17}{0.51} &
\cellcolor{RCCNeutral}\statcell{0.00}{0.00}
\\

\scenarioicon{VisitColor}{route} Mid-route Visit
&
\cellcolor{SRCell}\color{SRText}\statcellgreen{100.00}{0.00} &
\cellcolor{SR70}\statcell{70.00}{45.83} &
\cellcolor{SRBad}\statcell{10.00}{30.00}
&
\cellcolor{NA}-- &
\cellcolor{NA}-- &
\cellcolor{NA}--
&
\cellcolor{RCUGoodStrong}\statcellbold{101.02}{0.71} &
\cellcolor{RCUGoodStrong}\statcellbold{100.78}{4.59} &
\cellcolor{RCUBadLight}\statcell{99.66}{5.10}
&
\cellcolor{RCCBad}\statcell{1.64}{2.84} &
\cellcolor{RCCBadLight}\statcell{0.17}{0.51} &
\cellcolor{RCCNeutral}\statcell{0.00}{0.00}
\\

\scenarioicon{PriorityColor}{star} Priority Area Sensing
&
\cellcolor{SRCell}\color{SRText}\statcellgreen{100.00}{0.00} &
\cellcolor{SRCell}\color{SRText}\statcellgreen{100.00}{0.00} &
\cellcolor{SR60}\statcell{60.00}{48.99}
&
\cellcolor{TI1}\statcell{3.30}{1.85} &
\cellcolor{TI2}\statcell{6.70}{3.32} &
\cellcolor{TI1}\statcell{6.00}{6.57}
&
\cellcolor{RCUGoodStrong}\statcellbold{101.12}{0.80} &
\cellcolor{RCUGood}\statcell{100.32}{4.69} &
\cellcolor{RCUBadLight}\statcell{99.65}{5.10}
&
\cellcolor{RCCBad}\statcell{1.64}{2.84} &
\cellcolor{RCCBadLight}\statcell{0.17}{0.51} &
\cellcolor{RCCNeutral}\statcell{0.00}{0.00}
\\

\scenarioicon{CrimeColor}{exclamation-triangle} Risk-aware Sensing
&
\cellcolor{SRCell}\color{SRText}\statcellgreen{100.00}{0.00} &
\cellcolor{SRCell}\color{SRText}\statcellgreen{100.00}{0.00} &
\cellcolor{SRCell}\color{SRText}\statcellgreen{100.00}{0.00}
&
\cellcolor{TI2}\statcell{8.70}{2.76} &
\cellcolor{TI2}\statcell{11.10}{3.65} &
\cellcolor{TI3}\statcell{24.40}{8.18}
&
\cellcolor{RCUGoodStrong}\statcellbold{100.92}{0.83} &
\cellcolor{RCUGood}\statcell{100.41}{4.83} &
\cellcolor{RCUBadLight}\statcell{99.75}{5.13}
&
\cellcolor{RCCBad}\statcell{1.64}{2.84} &
\cellcolor{RCCBadLight}\statcell{0.17}{0.51} &
\cellcolor{RCCNeutral}\statcell{0.00}{0.00}
\\

\scenarioicon{EconomicColor}{building} Economic-aware Sensing
&
\cellcolor{SR90}\statcell{90.00}{30.00} &
\cellcolor{SRCell}\color{SRText}\statcellgreen{100.00}{0.00} &
\cellcolor{SRCell}\color{SRText}\statcellgreen{100.00}{0.00}
&
\cellcolor{TI1}\statcell{4.50}{2.46} &
\cellcolor{TI3}\statcell{26.70}{7.47} &
\cellcolor{TI5}\color{white}\statcelldark{88.40}{29.13}
&
\cellcolor{RCUGoodStrong}\statcellbold{100.87}{0.69} &
\cellcolor{RCUGood}\statcell{100.30}{4.65} &
\cellcolor{RCUBadLight}\statcell{99.76}{5.27}
&
\cellcolor{RCCBad}\statcell{1.64}{2.84} &
\cellcolor{RCCBadLight}\statcell{0.17}{0.51} &
\cellcolor{RCCNeutral}\statcell{0.00}{0.00}
\\

\scenarioicon{VegetationColor}{leaf} Vegetation-aware Sensing
&
\cellcolor{SR80}\statcell{80.00}{40.00} &
\cellcolor{SRCell}\color{SRText}\statcellgreen{100.00}{0.00} &
\cellcolor{SRCell}\color{SRText}\statcellgreen{100.00}{0.00}
&
\cellcolor{TI1}\statcell{1.80}{1.60} &
\cellcolor{TI3}\statcell{26.10}{9.29} &
\cellcolor{TI4}\statcell{44.20}{14.40}
&
\cellcolor{RCUGoodStrong}\statcellbold{101.03}{0.70} &
\cellcolor{RCUGood}\statcell{100.24}{4.53} &
\cellcolor{RCUBadLight}\statcell{99.93}{5.27}
&
\cellcolor{RCCBad}\statcell{1.64}{2.84} &
\cellcolor{RCCBadLight}\statcell{0.17}{0.51} &
\cellcolor{RCCNeutral}\statcell{0.00}{0.00}
\\

\Xhline{0.6pt}
\end{tabular}
}

\end{table*}

%% file: tables/appendix_tabs/baseline_adapt_results/TCPG_adapt_result.tex
\begin{table*}[!t]

\setlength{\tabcolsep}{2.0pt}
\renewcommand{\arraystretch}{1.25}

\ifdefined\scenariowidth
\else
    \newlength{\scenariowidth}
\fi

\ifdefined\metricwidth
\else
    \newlength{\metricwidth}
\fi

\setlength{\scenariowidth}{3.5cm}

\setlength{\metricwidth}{%
    (\linewidth-\scenariowidth-25\tabcolsep)/12%
}

\newcommand{\numcellwidth}{2.5em}

\newcommand{\meanbox}[1]{%
    \makebox[\numcellwidth][c]{#1}%
}

\newcommand{\stdbox}[1]{%
    \makebox[\numcellwidth][c]{$\pm$\,#1}%
}

\newcommand{\statcell}[2]{%
    \makecell[c]{%
        \rule{0pt}{2.5ex}\meanbox{#1}\\[-1.0pt]
        {\fontsize{7pt}{8pt}\selectfont
        \color{gray!75}\stdbox{#2}}\\[-0.1pt]
    }%
}

\newcommand{\statcellbold}[2]{%
    \makecell[c]{%
        \rule{0pt}{2.5ex}\textbf{\meanbox{#1}}\\[-1.0pt]
        {\fontsize{7pt}{8pt}\selectfont
        \color{gray!75}\stdbox{#2}}\\[-0.1pt]
    }%
}

\newcommand{\statcelldark}[2]{%
    \makecell[c]{%
        \rule{0pt}{2.5ex}\textbf{\meanbox{#1}}\\[-1.0pt]
        {\fontsize{7pt}{8pt}\selectfont
        \color{white!90}\stdbox{#2}}\\[-0.1pt]
    }%
}

\input{tables/metric_palette}
\caption{
\textbf{Plan adaptation performance of TCPG across simulated task-update scenarios.}
Results are reported as \textit{mean $\pm$ standard deviation} over 10 test instances
for each scenario and task scale using the Beijing dataset.
}
\label{tab:adaptability_tcpg}

{\fontsize{8pt}{9.5pt}\selectfont

\begin{tabular}{
@{}
>{\raggedright\arraybackslash}m{\scenariowidth}
*{12}{>{\centering\arraybackslash}m{\metricwidth}}
}

\Xhline{0.6pt}

\multirow{2}{*}{\makecell[l]{\textbf{Scenario}}}
& \multicolumn{3}{c}{\cellcolor{SRLight}\textcolor{SR}{{\faCheckCircle}\hspace{0.25em}\textbf{SR (\%) $\uparrow$}}}
& \multicolumn{3}{c}{\cellcolor{TILight}\textcolor{TI}{{\faChartLine}\hspace{0.25em}\textbf{TSG $\uparrow$}}}
& \multicolumn{3}{c}{\cellcolor{RCULight}\textcolor{RCU}{{\faIcon{map-marked-alt}}\hspace{0.25em}\textbf{RCU (\%) $\uparrow$}}}
& \multicolumn{3}{c}{\cellcolor{RCCLight}\textcolor{RCC}{{\faCoins}\hspace{0.25em}\textbf{RCC (\%) $\downarrow$}}}
\\

\cline{2-4}\cline{5-7}\cline{8-10}\cline{11-13}

&
\cellcolor{SRLight}\textcolor{SR}{\textbf{S}} &
\cellcolor{SRLight}\textcolor{SR}{\textbf{M}} &
\cellcolor{SRLight}\textcolor{SR}{\textbf{L}}
&
\cellcolor{TILight}\textcolor{TI}{\textbf{S}} &
\cellcolor{TILight}\textcolor{TI}{\textbf{M}} &
\cellcolor{TILight}\textcolor{TI}{\textbf{L}}
&
\cellcolor{RCULight}\textcolor{RCU}{\textbf{S}} &
\cellcolor{RCULight}\textcolor{RCU}{\textbf{M}} &
\cellcolor{RCULight}\textcolor{RCU}{\textbf{L}}
&
\cellcolor{RCCLight}\textcolor{RCC}{\textbf{S}} &
\cellcolor{RCCLight}\textcolor{RCC}{\textbf{M}} &
\cellcolor{RCCLight}\textcolor{RCC}{\textbf{L}}
\\

\Xhline{0.4pt}

\scenarioicon{AdditionColor}{user-plus} Participant Addition
&
\cellcolor{SRCell}\color{SRText}\statcellgreen{100.00}{0.00} &
\cellcolor{SRCell}\color{SRText}\statcellgreen{100.00}{0.00} &
\cellcolor{SRCell}\color{SRText}\statcellgreen{100.00}{0.00}
&
\cellcolor{NA}-- & \cellcolor{NA}-- & \cellcolor{NA}--
&
\cellcolor{RCUGoodStrong}\statcellbold{103.00}{1.15} &
\cellcolor{RCUGood}\statcell{100.33}{0.35} &
\cellcolor{RCUNeutral}\statcell{100.02}{0.11}
&
\cellcolor{RCCBad}\statcell{3.64}{6.22} &
\cellcolor{RCCGoodLight}\statcell{-0.17}{0.52} &
\cellcolor{RCCNeutral}\statcell{0.00}{0.00}
\\

\scenarioicon{DropoutColor}{user-minus} Participant Dropout
&
\cellcolor{SRCell}\color{SRText}\statcellgreen{100.00}{0.00} &
\cellcolor{SRCell}\color{SRText}\statcellgreen{100.00}{0.00} &
\cellcolor{SRCell}\color{SRText}\statcellgreen{100.00}{0.00}
&
\cellcolor{NA}-- & \cellcolor{NA}-- & \cellcolor{NA}--
&
\cellcolor{RCUBadLight}\statcell{99.72}{0.85} &
\cellcolor{RCUGoodLight}\statcell{100.18}{0.47} &
\cellcolor{RCUBadLight}\statcell{99.59}{0.59}
&
\cellcolor{RCCGoodStrong}\statcellbold{-7.62}{4.75} &
\cellcolor{RCCNeutral}\statcell{0.00}{0.00} &
\cellcolor{RCCGoodLight}\statcell{-0.78}{2.76}
\\

\scenarioicon{BlockedColor}{ban} Area Blocked
&
\cellcolor{SRCell}\color{SRText}\statcellgreen{100.00}{0.00} &
\cellcolor{SRCell}\color{SRText}\statcellgreen{100.00}{0.00} &
\cellcolor{SRCell}\color{SRText}\statcellgreen{100.00}{0.00}
&
\cellcolor{NA}-- & \cellcolor{NA}-- & \cellcolor{NA}--
&
\cellcolor{RCUBad}\statcell{98.10}{2.05} &
\cellcolor{RCUGood}\statcell{100.22}{0.51} &
\cellcolor{RCUBadLight}\statcell{99.76}{0.48}
&
\cellcolor{RCCGoodStrong}\statcellbold{-17.14}{8.78} &
\cellcolor{RCCBadLight}\statcell{0.38}{2.60} &
\cellcolor{RCCGoodLight}\statcell{-0.27}{2.58}
\\

\scenarioicon{VisitColor}{route} Mid-route Visit
&
\cellcolor{SR90}\statcell{90.00}{30.00} &
\cellcolor{SRBad}\statcell{40.00}{48.99} &
\cellcolor{SRBad}\statcell{40.00}{48.99}
&
\cellcolor{NA}-- & \cellcolor{NA}-- & \cellcolor{NA}--
&
\cellcolor{RCUGoodStrong}\statcellbold{101.27}{0.60} &
\cellcolor{RCUGood}\statcell{100.38}{0.50} &
\cellcolor{RCUNeutral}\statcell{100.02}{0.11}
&
\cellcolor{RCCNeutral}\statcell{0.00}{0.00} &
\cellcolor{RCCNeutral}\statcell{0.00}{0.00} &
\cellcolor{RCCNeutral}\statcell{0.00}{0.00}
\\

\scenarioicon{PriorityColor}{star} Priority Area Sensing
&
\cellcolor{SRCell}\color{SRText}\statcellgreen{100.00}{0.00} &
\cellcolor{SRCell}\color{SRText}\statcellgreen{100.00}{0.00} &
\cellcolor{SR90}\statcell{90.00}{30.00}
&
\cellcolor{TI1}\statcell{3.00}{1.55} &
\cellcolor{TI1}\statcell{4.30}{1.90} &
\cellcolor{TI2}\statcell{6.80}{4.07}
&
\cellcolor{RCUGoodStrong}\statcellbold{101.30}{0.49} &
\cellcolor{RCUGood}\statcell{100.38}{0.43} &
\cellcolor{RCUNeutral}\statcell{100.01}{0.13}
&
\cellcolor{RCCNeutral}\statcell{0.00}{0.00} &
\cellcolor{RCCNeutral}\statcell{0.00}{0.00} &
\cellcolor{RCCNeutral}\statcell{0.00}{0.00}
\\

\scenarioicon{CrimeColor}{exclamation-triangle} Risk-aware Sensing
&
\cellcolor{SRCell}\color{SRText}\statcellgreen{100.00}{0.00} &
\cellcolor{SRCell}\color{SRText}\statcellgreen{100.00}{0.00} &
\cellcolor{SRCell}\color{SRText}\statcellgreen{100.00}{0.00}
&
\cellcolor{TI2}\statcell{9.10}{3.45} &
\cellcolor{TI2}\statcell{7.60}{3.17} &
\cellcolor{TI2}\statcell{15.20}{8.80}
&
\cellcolor{RCUGoodStrong}\statcellbold{101.26}{0.54} &
\cellcolor{RCUGood}\statcell{100.34}{0.38} &
\cellcolor{RCUNeutral}\statcell{100.04}{0.15}
&
\cellcolor{RCCNeutral}\statcell{0.00}{0.00} &
\cellcolor{RCCNeutral}\statcell{0.00}{0.00} &
\cellcolor{RCCNeutral}\statcell{0.00}{0.00}
\\

\scenarioicon{EconomicColor}{building} Economic-aware Sensing
&
\cellcolor{SRCell}\color{SRText}\statcellgreen{100.00}{0.00} &
\cellcolor{SRCell}\color{SRText}\statcellgreen{100.00}{0.00} &
\cellcolor{SRCell}\color{SRText}\statcellgreen{100.00}{0.00}
&
\cellcolor{TI1}\statcell{5.00}{1.41} &
\cellcolor{TI3}\statcell{24.20}{5.58} &
\cellcolor{TI5}\color{white}\statcelldark{107.90}{14.26}
&
\cellcolor{RCUGoodStrong}\statcellbold{101.15}{0.63} &
\cellcolor{RCUGood}\statcell{100.22}{0.34} &
\cellcolor{RCUNeutral}\statcell{100.04}{0.15}
&
\cellcolor{RCCNeutral}\statcell{0.00}{0.00} &
\cellcolor{RCCNeutral}\statcell{0.00}{0.00} &
\cellcolor{RCCNeutral}\statcell{0.00}{0.00}
\\

\scenarioicon{VegetationColor}{leaf} Vegetation-aware Sensing
&
\cellcolor{SR80}\statcell{80.00}{40.00} &
\cellcolor{SRCell}\color{SRText}\statcellgreen{100.00}{0.00} &
\cellcolor{SRCell}\color{SRText}\statcellgreen{100.00}{0.00}
&
\cellcolor{TI1}\statcell{2.20}{1.78} &
\cellcolor{TI2}\statcell{15.90}{5.96} &
\cellcolor{TI4}\statcell{50.60}{22.34}
&
\cellcolor{RCUGoodStrong}\statcellbold{101.18}{0.51} &
\cellcolor{RCUGood}\statcell{100.27}{0.29} &
\cellcolor{RCUNeutral}\statcell{100.01}{0.13}
&
\cellcolor{RCCNeutral}\statcell{0.00}{0.00} &
\cellcolor{RCCNeutral}\statcell{0.00}{0.00} &
\cellcolor{RCCNeutral}\statcell{0.00}{0.00}
\\

\Xhline{0.6pt}
\end{tabular}
}

\end{table*}

%% file: tables/appendix_tabs/baseline_adapt_results/TVPG_adapt_result.tex
\begin{table*}[!t]

\setlength{\tabcolsep}{2.0pt}
\renewcommand{\arraystretch}{1.25}

\ifdefined\scenariowidth
\else
    \newlength{\scenariowidth}
\fi

\ifdefined\metricwidth
\else
    \newlength{\metricwidth}
\fi

\setlength{\scenariowidth}{3.5cm}

\setlength{\metricwidth}{%
    (\linewidth-\scenariowidth-25\tabcolsep)/12%
}

\newcommand{\numcellwidth}{2.5em}

\newcommand{\meanbox}[1]{%
    \makebox[\numcellwidth][c]{#1}%
}

\newcommand{\stdbox}[1]{%
    \makebox[\numcellwidth][c]{$\pm$\,#1}%
}

\newcommand{\statcell}[2]{%
    \makecell[c]{%
        \rule{0pt}{2.5ex}\meanbox{#1}\\[-1.0pt]
        {\fontsize{7pt}{8pt}\selectfont
        \color{gray!75}\stdbox{#2}}\\[-0.1pt]
    }%
}

\newcommand{\statcellbold}[2]{%
    \makecell[c]{%
        \rule{0pt}{2.5ex}\textbf{\meanbox{#1}}\\[-1.0pt]
        {\fontsize{7pt}{8pt}\selectfont
        \color{gray!75}\stdbox{#2}}\\[-0.1pt]
    }%
}

\newcommand{\statcelldark}[2]{%
    \makecell[c]{%
        \rule{0pt}{2.5ex}\textbf{\meanbox{#1}}\\[-1.0pt]
        {\fontsize{7pt}{8pt}\selectfont
        \color{white!90}\stdbox{#2}}\\[-0.1pt]
    }%
}

\input{tables/metric_palette}
\caption{
\textbf{Plan adaptation performance of TVPG across simulated task-update scenarios.}
Results are reported as \textit{mean $\pm$ standard deviation} over 10 test instances
for each scenario and task scale using the Beijing dataset.
}
\label{tab:adaptability_tvpg}

{\fontsize{8pt}{9.5pt}\selectfont

\begin{tabular}{
@{}
>{\raggedright\arraybackslash}m{\scenariowidth}
*{12}{>{\centering\arraybackslash}m{\metricwidth}}
}

\Xhline{0.6pt}

\multirow{2}{*}{\makecell[l]{\textbf{Scenario}}}
& \multicolumn{3}{c}{\cellcolor{SRLight}
\textcolor{SR}{{\faCheckCircle}\hspace{0.25em}\textbf{SR (\%) $\uparrow$}}}
& \multicolumn{3}{c}{\cellcolor{TILight}
\textcolor{TI}{{\faChartLine}\hspace{0.25em}\textbf{TSG $\uparrow$}}}
& \multicolumn{3}{c}{\cellcolor{RCULight}
\textcolor{RCU}{{\faIcon{map-marked-alt}}\hspace{0.25em}\textbf{RCU (\%) $\uparrow$}}}
& \multicolumn{3}{c}{\cellcolor{RCCLight}
\textcolor{RCC}{{\faCoins}\hspace{0.25em}\textbf{RCC (\%) $\downarrow$}}}
\\

\cline{2-4}\cline{5-7}\cline{8-10}\cline{11-13}

&
\cellcolor{SRLight}\textcolor{SR}{\textbf{S}} &
\cellcolor{SRLight}\textcolor{SR}{\textbf{M}} &
\cellcolor{SRLight}\textcolor{SR}{\textbf{L}}
&
\cellcolor{TILight}\textcolor{TI}{\textbf{S}} &
\cellcolor{TILight}\textcolor{TI}{\textbf{M}} &
\cellcolor{TILight}\textcolor{TI}{\textbf{L}}
&
\cellcolor{RCULight}\textcolor{RCU}{\textbf{S}} &
\cellcolor{RCULight}\textcolor{RCU}{\textbf{M}} &
\cellcolor{RCULight}\textcolor{RCU}{\textbf{L}}
&
\cellcolor{RCCLight}\textcolor{RCC}{\textbf{S}} &
\cellcolor{RCCLight}\textcolor{RCC}{\textbf{M}} &
\cellcolor{RCCLight}\textcolor{RCC}{\textbf{L}}
\\

\Xhline{0.4pt}

\scenarioicon{AdditionColor}{user-plus} Participant Addition
&
\cellcolor{SRCell}\color{SRText}\statcellgreen{100.00}{0.00} &
\cellcolor{SRCell}\color{SRText}\statcellgreen{100.00}{0.00} &
\cellcolor{SRCell}\color{SRText}\statcellgreen{100.00}{0.00}
&
\cellcolor{NA}-- & \cellcolor{NA}-- & \cellcolor{NA}--
&
\cellcolor{RCUGoodStrong}\statcellbold{101.91}{0.86} &
\cellcolor{RCUBad}\statcell{98.79}{3.22} &
\cellcolor{RCUGood}\statcell{100.32}{4.00}
&
\cellcolor{RCCBad}\statcell{3.77}{4.50} &
\cellcolor{RCCBadLight}\statcell{0.17}{0.51} &
\cellcolor{RCCGoodLight}\statcell{-0.10}{0.30}
\\

\scenarioicon{DropoutColor}{user-minus} Participant Dropout
&
\cellcolor{SRCell}\color{SRText}\statcellgreen{100.00}{0.00} &
\cellcolor{SRCell}\color{SRText}\statcellgreen{100.00}{0.00} &
\cellcolor{SRCell}\color{SRText}\statcellgreen{100.00}{0.00}
&
\cellcolor{NA}-- & \cellcolor{NA}-- & \cellcolor{NA}--
&
\cellcolor{RCUBad}\statcell{99.03}{0.78} &
\cellcolor{RCUGoodStrong}\statcellbold{101.21}{3.34} &
\cellcolor{RCUBad}\statcell{98.68}{3.30}
&
\cellcolor{RCCGoodStrong}\statcellbold{-9.65}{6.60} &
\cellcolor{RCCBadLight}\statcell{0.17}{0.51} &
\cellcolor{RCCNeutral}\statcell{0.00}{0.00}
\\

\scenarioicon{BlockedColor}{ban} Area Blocked
&
\cellcolor{SRCell}\color{SRText}\statcellgreen{100.00}{0.00} &
\cellcolor{SRCell}\color{SRText}\statcellgreen{100.00}{0.00} &
\cellcolor{SRCell}\color{SRText}\statcellgreen{100.00}{0.00}
&
\cellcolor{NA}-- & \cellcolor{NA}-- & \cellcolor{NA}--
&
\cellcolor{RCUBad}\statcell{97.42}{2.07} &
\cellcolor{RCUGoodStrong}\statcellbold{101.24}{4.11} &
\cellcolor{RCUGoodStrong}\statcellbold{100.65}{3.86}
&
\cellcolor{RCCGoodStrong}\statcellbold{-19.24}{6.85} &
\cellcolor{RCCBadLight}\statcell{0.17}{0.51} &
\cellcolor{RCCNeutral}\statcell{0.00}{0.00}
\\

\scenarioicon{VisitColor}{route} Mid-route Visit
&
\cellcolor{SRCell}\color{SRText}\statcellgreen{100.00}{0.00} &
\cellcolor{SR80}\statcell{80.00}{40.00} &
\cellcolor{SR60}\statcell{60.00}{48.99}
&
\cellcolor{NA}-- & \cellcolor{NA}-- & \cellcolor{NA}--
&
\cellcolor{RCUGoodStrong}\statcellbold{100.66}{0.48} &
\cellcolor{RCUBad}\statcell{99.03}{2.92} &
\cellcolor{RCUBad}\statcell{99.10}{1.55}
&
\cellcolor{RCCGoodLight}\statcell{-0.25}{0.75} &
\cellcolor{RCCBadLight}\statcell{0.17}{0.51} &
\cellcolor{RCCNeutral}\statcell{0.00}{0.00}
\\

\scenarioicon{PriorityColor}{star} Priority Area Sensing
&
\cellcolor{SRCell}\color{SRText}\statcellgreen{100.00}{0.00} &
\cellcolor{SRCell}\color{SRText}\statcellgreen{100.00}{0.00} &
\cellcolor{SRCell}\color{SRText}\statcellgreen{100.00}{0.00}
&
\cellcolor{TI1}\statcell{3.00}{1.73} &
\cellcolor{TI2}\statcell{6.40}{3.69} &
\cellcolor{TI2}\statcell{10.20}{5.31}
&
\cellcolor{RCUGoodStrong}\statcellbold{100.64}{0.57} &
\cellcolor{RCUBad}\statcell{99.11}{3.04} &
\cellcolor{RCUBad}\statcell{99.18}{1.48}
&
\cellcolor{RCCGoodLight}\statcell{-0.25}{0.75} &
\cellcolor{RCCBadLight}\statcell{0.17}{0.51} &
\cellcolor{RCCNeutral}\statcell{0.00}{0.00}
\\

\scenarioicon{CrimeColor}{exclamation-triangle} Risk-aware Sensing
&
\cellcolor{SRCell}\color{SRText}\statcellgreen{100.00}{0.00} &
\cellcolor{SRCell}\color{SRText}\statcellgreen{100.00}{0.00} &
\cellcolor{SRCell}\color{SRText}\statcellgreen{100.00}{0.00}
&
\cellcolor{TI2}\statcell{8.90}{2.74} &
\cellcolor{TI2}\statcell{16.20}{4.02} &
\cellcolor{TI3}\statcell{35.80}{12.48}
&
\cellcolor{RCUGoodStrong}\statcellbold{100.50}{0.50} &
\cellcolor{RCUBad}\statcell{99.30}{3.14} &
\cellcolor{RCUBad}\statcell{99.10}{1.50}
&
\cellcolor{RCCGoodLight}\statcell{-0.25}{0.75} &
\cellcolor{RCCBadLight}\statcell{0.17}{0.51} &
\cellcolor{RCCNeutral}\statcell{0.00}{0.00}
\\

\scenarioicon{EconomicColor}{building} Economic-aware Sensing
&
\cellcolor{SRCell}\color{SRText}\statcellgreen{100.00}{0.00} &
\cellcolor{SRCell}\color{SRText}\statcellgreen{100.00}{0.00} &
\cellcolor{SRCell}\color{SRText}\statcellgreen{100.00}{0.00}
&
\cellcolor{TI1}\statcell{5.60}{2.06} &
\cellcolor{TI3}\statcell{37.50}{6.79} &
\cellcolor{TI5}\color{white}\statcelldark{98.40}{16.62}
&
\cellcolor{RCUGood}\statcell{100.46}{0.62} &
\cellcolor{RCUBad}\statcell{99.01}{2.95} &
\cellcolor{RCUBad}\statcell{99.28}{1.41}
&
\cellcolor{RCCGoodLight}\statcell{-0.25}{0.75} &
\cellcolor{RCCBadLight}\statcell{0.17}{0.51} &
\cellcolor{RCCNeutral}\statcell{0.00}{0.00}
\\

\scenarioicon{VegetationColor}{leaf} Vegetation-aware Sensing
&
\cellcolor{SR80}\statcell{80.00}{40.00} &
\cellcolor{SRCell}\color{SRText}\statcellgreen{100.00}{0.00} &
\cellcolor{SRCell}\color{SRText}\statcellgreen{100.00}{0.00}
&
\cellcolor{TI1}\statcell{1.90}{1.64} &
\cellcolor{TI3}\statcell{31.40}{6.12} &
\cellcolor{TI5}\color{white}\statcelldark{69.00}{13.30}
&
\cellcolor{RCUGoodStrong}\statcellbold{100.60}{0.54} &
\cellcolor{RCUBad}\statcell{98.89}{2.89} &
\cellcolor{RCUBad}\statcell{99.34}{1.53}
&
\cellcolor{RCCGoodLight}\statcell{-0.25}{0.75} &
\cellcolor{RCCBadLight}\statcell{0.17}{0.51} &
\cellcolor{RCCNeutral}\statcell{0.00}{0.00}
\\

\Xhline{0.6pt}
\end{tabular}
}

\end{table*}

%% file: tables/appendix_tabs/baseline_adapt_results/MSA_adapt_result.tex
\begin{table*}[!t]

\setlength{\tabcolsep}{2.0pt}
\renewcommand{\arraystretch}{1.25}

\ifdefined\scenariowidth
\else
    \newlength{\scenariowidth}
\fi

\ifdefined\metricwidth
\else
    \newlength{\metricwidth}
\fi

\setlength{\scenariowidth}{3.5cm}

\setlength{\metricwidth}{%
    (\linewidth-\scenariowidth-25\tabcolsep)/12%
}

\newcommand{\numcellwidth}{2.5em}

\newcommand{\meanbox}[1]{%
    \makebox[\numcellwidth][c]{#1}%
}

\newcommand{\stdbox}[1]{%
    \makebox[\numcellwidth][c]{$\pm$\,#1}%
}

\newcommand{\statcell}[2]{%
    \makecell[c]{%
        \rule{0pt}{2.5ex}\meanbox{#1}\\[-1.0pt]
        {\fontsize{7pt}{8pt}\selectfont
        \color{gray!75}\stdbox{#2}}\\[-0.1pt]
    }%
}

\newcommand{\statcellbold}[2]{%
    \makecell[c]{%
        \rule{0pt}{2.5ex}\textbf{\meanbox{#1}}\\[-1.0pt]
        {\fontsize{7pt}{8pt}\selectfont
        \color{gray!75}\stdbox{#2}}\\[-0.1pt]
    }%
}

\newcommand{\statcelldark}[2]{%
    \makecell[c]{%
        \rule{0pt}{2.5ex}\textbf{\meanbox{#1}}\\[-1.0pt]
        {\fontsize{7pt}{8pt}\selectfont
        \color{white!90}\stdbox{#2}}\\[-0.1pt]
    }%
}

\input{tables/metric_palette}
\caption{
\textbf{Plan adaptation performance of MSA across simulated task-update scenarios.}
Results are reported as \textit{mean $\pm$ standard deviation} over 10 test instances
for each scenario and task scale using the Beijing dataset.
}
\label{tab:adaptability_msa}

{\fontsize{8pt}{9.5pt}\selectfont

\begin{tabular}{
@{}
>{\raggedright\arraybackslash}m{\scenariowidth}
*{12}{>{\centering\arraybackslash}m{\metricwidth}}
}

\Xhline{0.6pt}

\multirow{2}{*}{\makecell[l]{\textbf{Scenario}}}
& \multicolumn{3}{c}{\cellcolor{SRLight}\textcolor{SR}{{\faCheckCircle}\hspace{0.25em}\textbf{SR (\%) $\uparrow$}}}
& \multicolumn{3}{c}{\cellcolor{TILight}\textcolor{TI}{{\faChartLine}\hspace{0.25em}\textbf{TSG $\uparrow$}}}
& \multicolumn{3}{c}{\cellcolor{RCULight}\textcolor{RCU}{{\faIcon{map-marked-alt}}\hspace{0.25em}\textbf{RCU (\%) $\uparrow$}}}
& \multicolumn{3}{c}{\cellcolor{RCCLight}\textcolor{RCC}{{\faCoins}\hspace{0.25em}\textbf{RCC (\%) $\downarrow$}}}
\\

\cline{2-4}\cline{5-7}\cline{8-10}\cline{11-13}

&
\cellcolor{SRLight}\textcolor{SR}{\textbf{S}} &
\cellcolor{SRLight}\textcolor{SR}{\textbf{M}} &
\cellcolor{SRLight}\textcolor{SR}{\textbf{L}}
&
\cellcolor{TILight}\textcolor{TI}{\textbf{S}} &
\cellcolor{TILight}\textcolor{TI}{\textbf{M}} &
\cellcolor{TILight}\textcolor{TI}{\textbf{L}}
&
\cellcolor{RCULight}\textcolor{RCU}{\textbf{S}} &
\cellcolor{RCULight}\textcolor{RCU}{\textbf{M}} &
\cellcolor{RCULight}\textcolor{RCU}{\textbf{L}}
&
\cellcolor{RCCLight}\textcolor{RCC}{\textbf{S}} &
\cellcolor{RCCLight}\textcolor{RCC}{\textbf{M}} &
\cellcolor{RCCLight}\textcolor{RCC}{\textbf{L}}
\\

\Xhline{0.4pt}

\scenarioicon{AdditionColor}{user-plus} Participant Addition
&
\cellcolor{SRCell}\color{SRText}\statcellgreen{100.00}{0.00} &
\cellcolor{SRCell}\color{SRText}\statcellgreen{100.00}{0.00} &
\cellcolor{SRCell}\color{SRText}\statcellgreen{100.00}{0.00}
&
\cellcolor{NA}-- & \cellcolor{NA}-- & \cellcolor{NA}--
&
\cellcolor{RCUGoodStrong}\statcellbold{101.75}{0.72} &
\cellcolor{RCUBadLight}\statcell{99.56}{1.02} &
\cellcolor{RCUBadLight}\statcell{99.52}{1.32}
&
\cellcolor{RCCBad}\statcell{3.27}{5.13} &
\cellcolor{RCCGoodLight}\statcell{-0.15}{2.06} &
\cellcolor{RCCBad}\statcell{1.16}{2.44}
\\

\scenarioicon{DropoutColor}{user-minus} Participant Dropout
&
\cellcolor{SRCell}\color{SRText}\statcellgreen{100.00}{0.00} &
\cellcolor{SRCell}\color{SRText}\statcellgreen{100.00}{0.00} &
\cellcolor{SRCell}\color{SRText}\statcellgreen{100.00}{0.00}
&
\cellcolor{NA}-- & \cellcolor{NA}-- & \cellcolor{NA}--
&
\cellcolor{RCUBad}\statcell{98.37}{0.75} &
\cellcolor{RCUBad}\statcell{99.47}{0.73} &
\cellcolor{RCUBadLight}\statcell{99.87}{0.90}
&
\cellcolor{RCCGoodStrong}\statcellbold{-9.44}{6.46} &
\cellcolor{RCCNeutral}\statcell{0.01}{1.07} &
\cellcolor{RCCGoodLight}\statcell{-0.08}{3.03}
\\

\scenarioicon{BlockedColor}{ban} Area Blocked
&
\cellcolor{SRCell}\color{SRText}\statcellgreen{100.00}{0.00} &
\cellcolor{SRCell}\color{SRText}\statcellgreen{100.00}{0.00} &
\cellcolor{SRCell}\color{SRText}\statcellgreen{100.00}{0.00}
&
\cellcolor{NA}-- & \cellcolor{NA}-- & \cellcolor{NA}--
&
\cellcolor{RCUBad}\statcell{96.68}{1.67} &
\cellcolor{RCUBadLight}\statcell{99.70}{0.38} &
\cellcolor{RCUBadLight}\statcell{99.59}{1.18}
&
\cellcolor{RCCGoodStrong}\statcellbold{-19.04}{6.78} &
\cellcolor{RCCGoodLight}\statcell{-0.66}{1.87} &
\cellcolor{RCCBad}\statcell{0.65}{2.13}
\\

\scenarioicon{VisitColor}{route} Mid-route Visit
&
\cellcolor{SRCell}\color{SRText}\statcellgreen{100.00}{0.00} &
\cellcolor{SR80}\statcell{80.00}{40.00} &
\cellcolor{SR60}\statcell{60.00}{48.99}
&
\cellcolor{NA}-- & \cellcolor{NA}-- & \cellcolor{NA}--
&
\cellcolor{RCUGoodLight}\statcell{100.06}{0.39} &
\cellcolor{RCUBadLight}\statcell{99.90}{0.31} &
\cellcolor{RCUBadLight}\statcell{99.87}{0.17}
&
\cellcolor{RCCNeutral}\statcell{0.00}{0.00} &
\cellcolor{RCCNeutral}\statcell{0.00}{0.00} &
\cellcolor{RCCNeutral}\statcell{0.00}{0.00}
\\

\scenarioicon{PriorityColor}{star} Priority Area Sensing
&
\cellcolor{SRCell}\color{SRText}\statcellgreen{100.00}{0.00} &
\cellcolor{SR90}\statcell{90.00}{30.00} &
\cellcolor{SR90}\statcell{90.00}{30.00}
&
\cellcolor{TI1}\statcell{2.90}{1.45} &
\cellcolor{TI1}\statcell{4.90}{2.07} &
\cellcolor{TI1}\statcell{5.40}{3.04}
&
\cellcolor{RCUGoodLight}\statcell{100.15}{0.29} &
\cellcolor{RCUBadLight}\statcell{99.85}{0.23} &
\cellcolor{RCUBadLight}\statcell{99.87}{0.17}
&
\cellcolor{RCCNeutral}\statcell{0.00}{0.00} &
\cellcolor{RCCNeutral}\statcell{0.00}{0.00} &
\cellcolor{RCCNeutral}\statcell{0.00}{0.00}
\\

\scenarioicon{CrimeColor}{exclamation-triangle} Risk-aware Sensing
&
\cellcolor{SRCell}\color{SRText}\statcellgreen{100.00}{0.00} &
\cellcolor{SRCell}\color{SRText}\statcellgreen{100.00}{0.00} &
\cellcolor{SRCell}\color{SRText}\statcellgreen{100.00}{0.00}
&
\cellcolor{TI2}\statcell{9.70}{3.55} &
\cellcolor{TI2}\statcell{11.70}{3.47} &
\cellcolor{TI3}\statcell{25.00}{10.65}
&
\cellcolor{RCUGoodLight}\statcell{100.08}{0.36} &
\cellcolor{RCUBadLight}\statcell{99.86}{0.24} &
\cellcolor{RCUBadLight}\statcell{99.92}{0.16}
&
\cellcolor{RCCNeutral}\statcell{0.00}{0.00} &
\cellcolor{RCCNeutral}\statcell{0.00}{0.00} &
\cellcolor{RCCNeutral}\statcell{0.00}{0.00}
\\

\scenarioicon{EconomicColor}{building} Economic-aware Sensing
&
\cellcolor{SRCell}\color{SRText}\statcellgreen{100.00}{0.00} &
\cellcolor{SRCell}\color{SRText}\statcellgreen{100.00}{0.00} &
\cellcolor{SRCell}\color{SRText}\statcellgreen{100.00}{0.00}
&
\cellcolor{TI1}\statcell{5.20}{1.25} &
\cellcolor{TI3}\statcell{30.00}{8.38} &
\cellcolor{TI5}\color{white}\statcelldark{110.10}{13.16}
&
\cellcolor{RCUBadLight}\statcell{99.83}{0.53} &
\cellcolor{RCUBadLight}\statcell{99.84}{0.33} &
\cellcolor{RCUBadLight}\statcell{99.94}{0.22}
&
\cellcolor{RCCNeutral}\statcell{0.00}{0.00} &
\cellcolor{RCCNeutral}\statcell{0.00}{0.00} &
\cellcolor{RCCNeutral}\statcell{0.00}{0.00}
\\

\scenarioicon{VegetationColor}{leaf} Vegetation-aware Sensing
&
\cellcolor{SR80}\statcell{80.00}{40.00} &
\cellcolor{SRCell}\color{SRText}\statcellgreen{100.00}{0.00} &
\cellcolor{SRCell}\color{SRText}\statcellgreen{100.00}{0.00}
&
\cellcolor{TI1}\statcell{1.70}{1.42} &
\cellcolor{TI3}\statcell{21.10}{6.44} &
\cellcolor{TI4}\statcell{55.20}{15.64}
&
\cellcolor{RCUNeutral}\statcell{100.04}{0.32} &
\cellcolor{RCUBadLight}\statcell{99.88}{0.28} &
\cellcolor{RCUNeutral}\statcell{99.97}{0.19}
&
\cellcolor{RCCNeutral}\statcell{0.00}{0.00} &
\cellcolor{RCCNeutral}\statcell{0.00}{0.00} &
\cellcolor{RCCNeutral}\statcell{0.00}{0.00}
\\

\Xhline{0.6pt}
\end{tabular}
}

\end{table*}

%% file: tables/appendix_tabs/baseline_adapt_results/GraphDP_adapt_result.tex
\begin{table*}[!t]

\setlength{\tabcolsep}{2.0pt}
\renewcommand{\arraystretch}{1.25}

\ifdefined\scenariowidth
\else
    \newlength{\scenariowidth}
\fi

\ifdefined\metricwidth
\else
    \newlength{\metricwidth}
\fi

\setlength{\scenariowidth}{3.5cm}

\setlength{\metricwidth}{%
    (\linewidth-\scenariowidth-25\tabcolsep)/12%
}

\newcommand{\numcellwidth}{2.5em}

\newcommand{\meanbox}[1]{%
    \makebox[\numcellwidth][c]{#1}%
}

\newcommand{\stdbox}[1]{%
    \makebox[\numcellwidth][c]{$\pm$\,#1}%
}

\newcommand{\statcell}[2]{%
    \makecell[c]{%
        \rule{0pt}{2.5ex}\meanbox{#1}\\[-1.0pt]
        {\fontsize{7pt}{8pt}\selectfont
        \color{gray!75}\stdbox{#2}}\\[-0.1pt]
    }%
}

\newcommand{\statcellbold}[2]{%
    \makecell[c]{%
        \rule{0pt}{2.5ex}\textbf{\meanbox{#1}}\\[-1.0pt]
        {\fontsize{7pt}{8pt}\selectfont
        \color{gray!75}\stdbox{#2}}\\[-0.1pt]
    }%
}

\newcommand{\statcelldark}[2]{%
    \makecell[c]{%
        \rule{0pt}{2.5ex}\textbf{\meanbox{#1}}\\[-1.0pt]
        {\fontsize{7pt}{8pt}\selectfont
        \color{white!90}\stdbox{#2}}\\[-0.1pt]
    }%
}

\input{tables/metric_palette}
\caption{
\textbf{Plan adaptation performance of GraphDP across simulated task-update scenarios.}
Results are reported as \textit{mean $\pm$ standard deviation} over 10 test instances
for each scenario and task scale using the Beijing dataset.
}
\label{tab:adaptability_graphdp}

{\fontsize{8pt}{9.5pt}\selectfont

\begin{tabular}{
@{}
>{\raggedright\arraybackslash}m{\scenariowidth}
*{12}{>{\centering\arraybackslash}m{\metricwidth}}
}

\Xhline{0.6pt}

\multirow{2}{*}{\makecell[l]{\textbf{Scenario}}}
& \multicolumn{3}{c}{\cellcolor{SRLight}\textcolor{SR}{{\faCheckCircle}\hspace{0.25em}\textbf{SR (\%) $\uparrow$}}}
& \multicolumn{3}{c}{\cellcolor{TILight}\textcolor{TI}{{\faChartLine}\hspace{0.25em}\textbf{TSG $\uparrow$}}}
& \multicolumn{3}{c}{\cellcolor{RCULight}\textcolor{RCU}{{\faIcon{map-marked-alt}}\hspace{0.25em}\textbf{RCU (\%) $\uparrow$}}}
& \multicolumn{3}{c}{\cellcolor{RCCLight}\textcolor{RCC}{{\faCoins}\hspace{0.25em}\textbf{RCC (\%) $\downarrow$}}}
\\

\cline{2-4}\cline{5-7}\cline{8-10}\cline{11-13}

&
\cellcolor{SRLight}\textcolor{SR}{\textbf{S}} &
\cellcolor{SRLight}\textcolor{SR}{\textbf{M}} &
\cellcolor{SRLight}\textcolor{SR}{\textbf{L}}
&
\cellcolor{TILight}\textcolor{TI}{\textbf{S}} &
\cellcolor{TILight}\textcolor{TI}{\textbf{M}} &
\cellcolor{TILight}\textcolor{TI}{\textbf{L}}
&
\cellcolor{RCULight}\textcolor{RCU}{\textbf{S}} &
\cellcolor{RCULight}\textcolor{RCU}{\textbf{M}} &
\cellcolor{RCULight}\textcolor{RCU}{\textbf{L}}
&
\cellcolor{RCCLight}\textcolor{RCC}{\textbf{S}} &
\cellcolor{RCCLight}\textcolor{RCC}{\textbf{M}} &
\cellcolor{RCCLight}\textcolor{RCC}{\textbf{L}}
\\

\Xhline{0.4pt}

\scenarioicon{AdditionColor}{user-plus} Participant Addition
&
\cellcolor{SRCell}\color{SRText}\statcellgreen{100.00}{0.00} &
\cellcolor{SRCell}\color{SRText}\statcellgreen{100.00}{0.00} &
\cellcolor{SRCell}\color{SRText}\statcellgreen{100.00}{0.00}
&
\cellcolor{NA}-- & \cellcolor{NA}-- & \cellcolor{NA}--
&
\cellcolor{RCUGood}\statcell{100.35}{0.87} &
\cellcolor{RCUBad}\statcell{98.65}{2.39} &
\cellcolor{RCUBad}\statcell{98.03}{3.46}
&
\cellcolor{RCCBad}\statcell{4.60}{4.61} &
\cellcolor{RCCBadLight}\statcell{0.40}{3.39} &
\cellcolor{RCCGoodLight}\statcell{-0.17}{3.01}
\\

\scenarioicon{DropoutColor}{user-minus} Participant Dropout
&
\cellcolor{SRCell}\color{SRText}\statcellgreen{100.00}{0.00} &
\cellcolor{SRCell}\color{SRText}\statcellgreen{100.00}{0.00} &
\cellcolor{SRCell}\color{SRText}\statcellgreen{100.00}{0.00}
&
\cellcolor{NA}-- & \cellcolor{NA}-- & \cellcolor{NA}--
&
\cellcolor{RCUBad}\statcell{97.07}{1.01} &
\cellcolor{RCUBad}\statcell{99.49}{2.55} &
\cellcolor{RCUBad}\statcell{96.47}{2.79}
&
\cellcolor{RCCGoodStrong}\statcellbold{-8.30}{5.97} &
\cellcolor{RCCGoodLight}\statcell{-0.09}{4.02} &
\cellcolor{RCCGoodLight}\statcell{-0.12}{5.37}
\\

\scenarioicon{BlockedColor}{ban} Area Blocked
&
\cellcolor{SRCell}\color{SRText}\statcellgreen{100.00}{0.00} &
\cellcolor{SRCell}\color{SRText}\statcellgreen{100.00}{0.00} &
\cellcolor{SRCell}\color{SRText}\statcellgreen{100.00}{0.00}
&
\cellcolor{NA}-- & \cellcolor{NA}-- & \cellcolor{NA}--
&
\cellcolor{RCUBad}\statcell{95.48}{1.75} &
\cellcolor{RCUBad}\statcell{98.75}{2.42} &
\cellcolor{RCUBad}\statcell{98.22}{2.71}
&
\cellcolor{RCCGoodStrong}\statcellbold{-17.93}{7.46} &
\cellcolor{RCCGood}\statcell{-1.61}{5.58} &
\cellcolor{RCCGoodLight}\statcell{-0.77}{4.73}
\\

\scenarioicon{VisitColor}{route} Mid-route Visit
&
\cellcolor{SR90}\statcell{90.00}{30.00} &
\cellcolor{SRBad}\statcell{30.00}{45.83} &
\cellcolor{SRBad}\statcell{20.00}{40.00}
&
\cellcolor{NA}-- & \cellcolor{NA}-- & \cellcolor{NA}--
&
\cellcolor{RCUBad}\statcell{98.71}{0.46} &
\cellcolor{RCUBad}\statcell{99.17}{2.37} &
\cellcolor{RCUBad}\statcell{97.99}{3.77}
&
\cellcolor{RCCBad}\statcell{1.86}{2.94} &
\cellcolor{RCCGood}\statcell{-1.43}{5.68} &
\cellcolor{RCCGood}\statcell{-1.18}{3.66}
\\

\scenarioicon{PriorityColor}{star} Priority Area Sensing
&
\cellcolor{SR80}\statcell{80.00}{40.00} &
\cellcolor{SR80}\statcell{80.00}{40.00} &
\cellcolor{SR90}\statcell{90.00}{30.00}
&
\cellcolor{TI1}\statcell{2.40}{1.96} &
\cellcolor{TI1}\statcell{5.00}{3.69} &
\cellcolor{TI1}\statcell{5.70}{3.58}
&
\cellcolor{RCUBad}\statcell{98.50}{0.81} &
\cellcolor{RCUBad}\statcell{98.20}{1.80} &
\cellcolor{RCUBad}\statcell{97.28}{4.15}
&
\cellcolor{RCCGoodLight}\statcell{-0.52}{2.59} &
\cellcolor{RCCGoodLight}\statcell{-0.95}{4.56} &
\cellcolor{RCCGood}\statcell{-2.84}{6.86}
\\

\scenarioicon{CrimeColor}{exclamation-triangle} Risk-aware Sensing
&
\cellcolor{SRCell}\color{SRText}\statcellgreen{100.00}{0.00} &
\cellcolor{SR90}\statcell{90.00}{30.00} &
\cellcolor{SRCell}\color{SRText}\statcellgreen{100.00}{0.00}
&
\cellcolor{TI2}\statcell{6.90}{3.65} &
\cellcolor{TI2}\statcell{11.40}{5.66} &
\cellcolor{TI3}\statcell{23.50}{8.41}
&
\cellcolor{RCUBad}\statcell{98.53}{0.65} &
\cellcolor{RCUBad}\statcell{98.13}{1.71} &
\cellcolor{RCUBad}\statcell{97.71}{3.46}
&
\cellcolor{RCCBad}\statcell{1.07}{1.78} &
\cellcolor{RCCBadLight}\statcell{0.38}{2.15} &
\cellcolor{RCCGood}\statcell{-3.17}{6.91}
\\

\scenarioicon{EconomicColor}{building} Economic-aware Sensing
&
\cellcolor{SRCell}\color{SRText}\statcellgreen{100.00}{0.00} &
\cellcolor{SRCell}\color{SRText}\statcellgreen{100.00}{0.00} &
\cellcolor{SRCell}\color{SRText}\statcellgreen{100.00}{0.00}
&
\cellcolor{TI1}\statcell{4.90}{2.21} &
\cellcolor{TI3}\statcell{28.40}{6.79} &
\cellcolor{TI5}\color{white}\statcelldark{89.30}{23.90}
&
\cellcolor{RCUBad}\statcell{98.54}{0.51} &
\cellcolor{RCUBad}\statcell{98.34}{3.64} &
\cellcolor{RCUBad}\statcell{97.56}{3.71}
&
\cellcolor{RCCBadLight}\statcell{0.27}{0.81} &
\cellcolor{RCCGood}\statcell{-1.78}{7.26} &
\cellcolor{RCCBad}\statcell{0.88}{3.74}
\\

\scenarioicon{VegetationColor}{leaf} Vegetation-aware Sensing
&
\cellcolor{SR70}\statcell{70.00}{45.83} &
\cellcolor{SRCell}\color{SRText}\statcellgreen{100.00}{0.00} &
\cellcolor{SRCell}\color{SRText}\statcellgreen{100.00}{0.00}
&
\cellcolor{TI1}\statcell{1.60}{1.69} &
\cellcolor{TI3}\statcell{22.40}{6.36} &
\cellcolor{TI4}\statcell{52.40}{14.33}
&
\cellcolor{RCUBad}\statcell{98.56}{0.66} &
\cellcolor{RCUBad}\statcell{97.74}{3.32} &
\cellcolor{RCUBad}\statcell{96.78}{2.71}
&
\cellcolor{RCCBadLight}\statcell{0.26}{0.79} &
\cellcolor{RCCGoodLight}\statcell{-0.92}{6.05} &
\cellcolor{RCCGood}\statcell{-3.83}{6.24}
\\

\Xhline{0.6pt}
\end{tabular}
}

\end{table*}

%% file: tables/appendix_tabs/baseline_adapt_results/MAS_adapt_result.tex
\begin{table*}[!t]

\setlength{\tabcolsep}{2.0pt}
\renewcommand{\arraystretch}{1.25}

\ifdefined\scenariowidth
\else
    \newlength{\scenariowidth}
\fi

\ifdefined\metricwidth
\else
    \newlength{\metricwidth}
\fi

\setlength{\scenariowidth}{3.5cm}

\setlength{\metricwidth}{%
    (\linewidth-\scenariowidth-25\tabcolsep)/12%
}

\newcommand{\numcellwidth}{2.5em}

\newcommand{\meanbox}[1]{%
    \makebox[\numcellwidth][c]{#1}%
}

\newcommand{\stdbox}[1]{%
    \makebox[\numcellwidth][c]{$\pm$\,#1}%
}

\newcommand{\statcell}[2]{%
    \makecell[c]{%
        \rule{0pt}{2.5ex}\meanbox{#1}\\[-1.0pt]
        {\fontsize{7pt}{8pt}\selectfont
        \color{gray!75}\stdbox{#2}}\\[-0.1pt]
    }%
}

\newcommand{\statcellbold}[2]{%
    \makecell[c]{%
        \rule{0pt}{2.5ex}\textbf{\meanbox{#1}}\\[-1.0pt]
        {\fontsize{7pt}{8pt}\selectfont
        \color{gray!75}\stdbox{#2}}\\[-0.1pt]
    }%
}

\newcommand{\statcelldark}[2]{%
    \makecell[c]{%
        \rule{0pt}{2.5ex}\textbf{\meanbox{#1}}\\[-1.0pt]
        {\fontsize{7pt}{8pt}\selectfont
        \color{white!90}\stdbox{#2}}\\[-0.1pt]
    }%
}

\input{tables/metric_palette}
\caption{
\textbf{Plan adaptation performance of MAS across simulated task-update scenarios.}
Results are reported as \textit{mean $\pm$ standard deviation} over 10 test instances
for each scenario and task scale using the Beijing dataset.
}
\label{tab:adaptability_tradmapus}

{\fontsize{8pt}{9.5pt}\selectfont

\begin{tabular}{
@{}
>{\raggedright\arraybackslash}m{\scenariowidth}
*{12}{>{\centering\arraybackslash}m{\metricwidth}}
}

\Xhline{0.6pt}

\multirow{2}{*}{\makecell[l]{\textbf{Scenario}}}
& \multicolumn{3}{c}{\cellcolor{SRLight}\textcolor{SR}{{\faCheckCircle}\hspace{0.25em}\textbf{SR (\%) $\uparrow$}}}
& \multicolumn{3}{c}{\cellcolor{TILight}\textcolor{TI}{{\faChartLine}\hspace{0.25em}\textbf{TSG $\uparrow$}}}
& \multicolumn{3}{c}{\cellcolor{RCULight}\textcolor{RCU}{{\faIcon{map-marked-alt}}\hspace{0.25em}\textbf{RCU (\%) $\uparrow$}}}
& \multicolumn{3}{c}{\cellcolor{RCCLight}\textcolor{RCC}{{\faCoins}\hspace{0.25em}\textbf{RCC (\%) $\downarrow$}}}
\\

\cline{2-4}\cline{5-7}\cline{8-10}\cline{11-13}

&
\cellcolor{SRLight}\textcolor{SR}{\textbf{S}} &
\cellcolor{SRLight}\textcolor{SR}{\textbf{M}} &
\cellcolor{SRLight}\textcolor{SR}{\textbf{L}}
&
\cellcolor{TILight}\textcolor{TI}{\textbf{S}} &
\cellcolor{TILight}\textcolor{TI}{\textbf{M}} &
\cellcolor{TILight}\textcolor{TI}{\textbf{L}}
&
\cellcolor{RCULight}\textcolor{RCU}{\textbf{S}} &
\cellcolor{RCULight}\textcolor{RCU}{\textbf{M}} &
\cellcolor{RCULight}\textcolor{RCU}{\textbf{L}}
&
\cellcolor{RCCLight}\textcolor{RCC}{\textbf{S}} &
\cellcolor{RCCLight}\textcolor{RCC}{\textbf{M}} &
\cellcolor{RCCLight}\textcolor{RCC}{\textbf{L}}
\\

\Xhline{0.4pt}

\scenarioicon{AdditionColor}{user-plus} Participant Addition
&
\cellcolor{SRCell}\color{SRText}\statcellgreen{100.00}{0.00} &
\cellcolor{SRCell}\color{SRText}\statcellgreen{100.00}{0.00} &
\cellcolor{SRCell}\color{SRText}\statcellgreen{100.00}{0.00}
&
\cellcolor{NA}-- & \cellcolor{NA}-- & \cellcolor{NA}--
&
\cellcolor{RCUGoodStrong}\statcellbold{101.77}{1.49} &
\cellcolor{RCUBadLight}\statcell{99.60}{3.00} &
\cellcolor{RCUBadLight}\statcell{99.53}{3.32}
&
\cellcolor{RCCBad}\statcell{4.02}{4.35} &
\cellcolor{RCCNeutral}\statcell{0.00}{0.00} &
\cellcolor{RCCNeutral}\statcell{0.00}{0.00}
\\

\scenarioicon{DropoutColor}{user-minus} Participant Dropout
&
\cellcolor{SRCell}\color{SRText}\statcellgreen{100.00}{0.00} &
\cellcolor{SRCell}\color{SRText}\statcellgreen{100.00}{0.00} &
\cellcolor{SRCell}\color{SRText}\statcellgreen{100.00}{0.00}
&
\cellcolor{NA}-- & \cellcolor{NA}-- & \cellcolor{NA}--
&
\cellcolor{RCUBad}\statcell{98.79}{0.75} &
\cellcolor{RCUBad}\statcell{99.28}{3.51} &
\cellcolor{RCUBad}\statcell{99.09}{1.52}
&
\cellcolor{RCCGoodStrong}\statcellbold{-9.44}{6.46} &
\cellcolor{RCCNeutral}\statcell{0.00}{0.00} &
\cellcolor{RCCNeutral}\statcell{0.00}{0.00}
\\

\scenarioicon{BlockedColor}{ban} Area Blocked
&
\cellcolor{SRCell}\color{SRText}\statcellgreen{100.00}{0.00} &
\cellcolor{SRCell}\color{SRText}\statcellgreen{100.00}{0.00} &
\cellcolor{SRCell}\color{SRText}\statcellgreen{100.00}{0.00}
&
\cellcolor{NA}-- & \cellcolor{NA}-- & \cellcolor{NA}--
&
\cellcolor{RCUBad}\statcell{97.14}{1.98} &
\cellcolor{RCUBadLight}\statcell{99.88}{3.29} &
\cellcolor{RCUGoodStrong}\statcellbold{100.52}{2.76}
&
\cellcolor{RCCGoodStrong}\statcellbold{-19.04}{6.78} &
\cellcolor{RCCNeutral}\statcell{0.00}{0.00} &
\cellcolor{RCCNeutral}\statcell{0.00}{0.00}
\\

\scenarioicon{VisitColor}{route} Mid-route Visit
&
\cellcolor{SRCell}\color{SRText}\statcellgreen{100.00}{0.00} &
\cellcolor{SR80}\statcell{80.00}{40.00} &
\cellcolor{SR70}\statcell{70.00}{45.83}
&
\cellcolor{NA}-- & \cellcolor{NA}-- & \cellcolor{NA}--
&
\cellcolor{RCUGood}\statcell{100.26}{1.29} &
\cellcolor{RCUBad}\statcell{98.82}{3.23} &
\cellcolor{RCUNeutral}\statcell{100.04}{2.55}
&
\cellcolor{RCCBadLight}\statcell{0.26}{1.37} &
\cellcolor{RCCNeutral}\statcell{0.00}{0.00} &
\cellcolor{RCCNeutral}\statcell{0.00}{0.00}
\\

\scenarioicon{PriorityColor}{star} Priority Area Sensing
&
\cellcolor{SR90}\statcell{90.00}{30.00} &
\cellcolor{SRCell}\color{SRText}\statcellgreen{100.00}{0.00} &
\cellcolor{SR90}\statcell{90.00}{30.00}
&
\cellcolor{TI1}\statcell{2.80}{1.66} &
\cellcolor{TI2}\statcell{6.70}{3.20} &
\cellcolor{TI2}\statcell{12.10}{8.83}
&
\cellcolor{RCUGood}\statcell{100.28}{1.35} &
\cellcolor{RCUBad}\statcell{98.82}{3.40} &
\cellcolor{RCUGoodLight}\statcell{100.09}{2.51}
&
\cellcolor{RCCBadLight}\statcell{0.26}{1.37} &
\cellcolor{RCCNeutral}\statcell{0.00}{0.00} &
\cellcolor{RCCNeutral}\statcell{0.00}{0.00}
\\

\scenarioicon{CrimeColor}{exclamation-triangle} Risk-aware Sensing
&
\cellcolor{SRCell}\color{SRText}\statcellgreen{100.00}{0.00} &
\cellcolor{SRCell}\color{SRText}\statcellgreen{100.00}{0.00} &
\cellcolor{SRCell}\color{SRText}\statcellgreen{100.00}{0.00}
&
\cellcolor{TI2}\statcell{10.10}{3.65} &
\cellcolor{TI2}\statcell{16.30}{6.96} &
\cellcolor{TI3}\statcell{36.20}{11.50}
&
\cellcolor{RCUGoodLight}\statcell{100.17}{1.11} &
\cellcolor{RCUBad}\statcell{98.98}{3.50} &
\cellcolor{RCUGoodLight}\statcell{100.08}{2.57}
&
\cellcolor{RCCBadLight}\statcell{0.26}{1.37} &
\cellcolor{RCCNeutral}\statcell{0.00}{0.00} &
\cellcolor{RCCNeutral}\statcell{0.00}{0.00}
\\

\scenarioicon{EconomicColor}{building} Economic-aware Sensing
&
\cellcolor{SRCell}\color{SRText}\statcellgreen{100.00}{0.00} &
\cellcolor{SRCell}\color{SRText}\statcellgreen{100.00}{0.00} &
\cellcolor{SRCell}\color{SRText}\statcellgreen{100.00}{0.00}
&
\cellcolor{TI1}\statcell{4.20}{1.54} &
\cellcolor{TI3}\statcell{32.30}{7.34} &
\cellcolor{TI5}\color{white}\statcelldark{91.90}{19.59}
&
\cellcolor{RCUNeutral}\statcell{100.04}{1.27} &
\cellcolor{RCUBad}\statcell{98.72}{3.21} &
\cellcolor{RCUGoodLight}\statcell{100.19}{2.46}
&
\cellcolor{RCCBadLight}\statcell{0.26}{1.37} &
\cellcolor{RCCNeutral}\statcell{0.00}{0.00} &
\cellcolor{RCCNeutral}\statcell{0.00}{0.00}
\\

\scenarioicon{VegetationColor}{leaf} Vegetation-aware Sensing
&
\cellcolor{SRBad}\statcell{20.00}{40.00} &
\cellcolor{SRCell}\color{SRText}\statcellgreen{100.00}{0.00} &
\cellcolor{SRCell}\color{SRText}\statcellgreen{100.00}{0.00}
&
\cellcolor{TI1}\statcell{0.50}{1.20} &
\cellcolor{TI3}\statcell{28.20}{5.25} &
\cellcolor{TI5}\color{white}\statcelldark{60.50}{19.40}
&
\cellcolor{RCUGood}\statcell{100.28}{1.29} &
\cellcolor{RCUBad}\statcell{98.62}{3.33} &
\cellcolor{RCUGood}\statcell{100.26}{2.50}
&
\cellcolor{RCCBadLight}\statcell{0.26}{1.37} &
\cellcolor{RCCNeutral}\statcell{0.00}{0.00} &
\cellcolor{RCCNeutral}\statcell{0.00}{0.00}
\\

\Xhline{0.6pt}
\end{tabular}
}

\end{table*}

%% file: tables/appendix_tabs/baseline_adapt_results/SingleLLM_adapt_result.tex
\begin{table*}[!t]

\setlength{\tabcolsep}{2.0pt}
\renewcommand{\arraystretch}{1.25}

\ifdefined\scenariowidth
\else
    \newlength{\scenariowidth}
\fi

\ifdefined\metricwidth
\else
    \newlength{\metricwidth}
\fi

\setlength{\scenariowidth}{3.5cm}

\setlength{\metricwidth}{%
    (\linewidth-\scenariowidth-25\tabcolsep)/12%
}

\newcommand{\numcellwidth}{2.5em}

\newcommand{\meanbox}[1]{%
    \makebox[\numcellwidth][c]{#1}%
}

\newcommand{\stdbox}[1]{%
    \makebox[\numcellwidth][c]{$\pm$\,#1}%
}

\newcommand{\statcell}[2]{%
    \makecell[c]{%
        \rule{0pt}{2.5ex}\meanbox{#1}\\[-1.0pt]
        {\fontsize{7pt}{8pt}\selectfont
        \color{gray!75}\stdbox{#2}}\\[-0.1pt]
    }%
}

\newcommand{\statcellbold}[2]{%
    \makecell[c]{%
        \rule{0pt}{2.5ex}\textbf{\meanbox{#1}}\\[-1.0pt]
        {\fontsize{7pt}{8pt}\selectfont
        \color{gray!75}\stdbox{#2}}\\[-0.1pt]
    }%
}

\newcommand{\statcelldark}[2]{%
    \makecell[c]{%
        \rule{0pt}{2.5ex}\textbf{\meanbox{#1}}\\[-1.0pt]
        {\fontsize{7pt}{8pt}\selectfont
        \color{white!90}\stdbox{#2}}\\[-0.1pt]
    }%
}

\input{tables/metric_palette}
\caption{
\textbf{Plan adaptation performance of Single LLM across simulated task-update scenarios.}
Results are reported as \textit{mean $\pm$ standard deviation} over 10 test instances
for each scenario and task scale using the Beijing dataset.
}
\label{tab:adaptability_singlellm}

{\fontsize{8pt}{9.5pt}\selectfont

\begin{tabular}{
@{}
>{\raggedright\arraybackslash}m{\scenariowidth}
*{12}{>{\centering\arraybackslash}m{\metricwidth}}
}

\Xhline{0.6pt}

\multirow{2}{*}{\makecell[l]{\textbf{Scenario}}}
& \multicolumn{3}{c}{\cellcolor{SRLight}\textcolor{SR}{{\faCheckCircle}\hspace{0.25em}\textbf{SR (\%) $\uparrow$}}}
& \multicolumn{3}{c}{\cellcolor{TILight}\textcolor{TI}{{\faChartLine}\hspace{0.25em}\textbf{TSG $\uparrow$}}}
& \multicolumn{3}{c}{\cellcolor{RCULight}\textcolor{RCU}{{\faIcon{map-marked-alt}}\hspace{0.25em}\textbf{RCU (\%) $\uparrow$}}}
& \multicolumn{3}{c}{\cellcolor{RCCLight}\textcolor{RCC}{{\faCoins}\hspace{0.25em}\textbf{RCC (\%) $\downarrow$}}}
\\

\cline{2-4}\cline{5-7}\cline{8-10}\cline{11-13}

&
\cellcolor{SRLight}\textcolor{SR}{\textbf{S}} &
\cellcolor{SRLight}\textcolor{SR}{\textbf{M}} &
\cellcolor{SRLight}\textcolor{SR}{\textbf{L}}
&
\cellcolor{TILight}\textcolor{TI}{\textbf{S}} &
\cellcolor{TILight}\textcolor{TI}{\textbf{M}} &
\cellcolor{TILight}\textcolor{TI}{\textbf{L}}
&
\cellcolor{RCULight}\textcolor{RCU}{\textbf{S}} &
\cellcolor{RCULight}\textcolor{RCU}{\textbf{M}} &
\cellcolor{RCULight}\textcolor{RCU}{\textbf{L}}
&
\cellcolor{RCCLight}\textcolor{RCC}{\textbf{S}} &
\cellcolor{RCCLight}\textcolor{RCC}{\textbf{M}} &
\cellcolor{RCCLight}\textcolor{RCC}{\textbf{L}}
\\

\Xhline{0.4pt}

\scenarioicon{AdditionColor}{user-plus} Participant Addition
&
\cellcolor{SRCell}\color{SRText}\statcellgreen{100.00}{0.00} &
\cellcolor{SRCell}\color{SRText}\statcellgreen{100.00}{0.00} &
\cellcolor{SRCell}\color{SRText}\statcellgreen{100.00}{0.00}
&
\cellcolor{NA}-- & \cellcolor{NA}-- & \cellcolor{NA}--
&
\cellcolor{RCUGoodStrong}\statcellbold{101.20}{7.32} &
\cellcolor{RCUGoodStrong}\statcellbold{106.31}{8.68} &
\cellcolor{RCUBad}\statcell{75.12}{50.12}
&
\cellcolor{RCCBadLight}\statcell{0.49}{32.73} &
\cellcolor{RCCBad}\statcell{46.63}{76.20} &
\cellcolor{RCCGood}\statcell{-3.53}{115.22}
\\

\scenarioicon{DropoutColor}{user-minus} Participant Dropout
&
\cellcolor{SRCell}\color{SRText}\statcellgreen{100.00}{0.00} &
\cellcolor{SRCell}\color{SRText}\statcellgreen{100.00}{0.00} &
\cellcolor{SRCell}\color{SRText}\statcellgreen{100.00}{0.00}
&
\cellcolor{NA}-- & \cellcolor{NA}-- & \cellcolor{NA}--
&
\cellcolor{RCUNeutral}\statcell{99.97}{2.46} &
\cellcolor{RCUGoodStrong}\statcellbold{110.48}{2.22} &
\cellcolor{RCUBad}\statcell{92.90}{31.28}
&
\cellcolor{RCCGood}\statcell{-4.34}{16.44} &
\cellcolor{RCCBad}\statcell{84.73}{30.21} &
\cellcolor{RCCBad}\statcell{4.45}{108.91}
\\

\scenarioicon{BlockedColor}{ban} Area Blocked
&
\cellcolor{SRCell}\color{SRText}\statcellgreen{100.00}{0.00} &
\cellcolor{SRCell}\color{SRText}\statcellgreen{100.00}{0.00} &
\cellcolor{SRCell}\color{SRText}\statcellgreen{100.00}{0.00}
&
\cellcolor{NA}-- & \cellcolor{NA}-- & \cellcolor{NA}--
&
\cellcolor{RCUBad}\statcell{98.42}{2.98} &
\cellcolor{RCUGoodStrong}\statcellbold{108.21}{6.33} &
\cellcolor{RCUBad}\statcell{67.30}{44.65}
&
\cellcolor{RCCGoodStrong}\statcellbold{-14.34}{16.62} &
\cellcolor{RCCBad}\statcell{62.80}{65.61} &
\cellcolor{RCCGoodStrong}\statcellbold{-72.71}{29.49}
\\

\scenarioicon{VisitColor}{route} Mid-route Visit
&
\cellcolor{SRCell}\color{SRText}\statcellgreen{100.00}{0.00} &
\cellcolor{SR90}\statcell{90.00}{30.00} &
\cellcolor{SR90}\statcell{90.00}{30.00}
&
\cellcolor{NA}-- & \cellcolor{NA}-- & \cellcolor{NA}--
&
\cellcolor{RCUGoodStrong}\statcellbold{101.56}{2.13} &
\cellcolor{RCUGoodStrong}\statcellbold{108.25}{6.54} &
\cellcolor{RCUBad}\statcell{88.66}{30.23}
&
\cellcolor{RCCBad}\statcell{4.57}{14.59} &
\cellcolor{RCCBad}\statcell{66.56}{65.59} &
\cellcolor{RCCGoodStrong}\statcellbold{-35.02}{57.75}
\\

\scenarioicon{PriorityColor}{star} Priority Area Sensing
&
\cellcolor{SR90}\statcell{90.00}{30.00} &
\cellcolor{SR90}\statcell{90.00}{30.00} &
\cellcolor{SR90}\statcell{90.00}{30.00}
&
\cellcolor{TI1}\statcell{2.60}{1.69} &
\cellcolor{TI1}\statcell{4.10}{2.91} &
\cellcolor{TI2}\statcell{7.60}{8.13}
&
\cellcolor{RCUBadLight}\statcell{99.76}{4.50} &
\cellcolor{RCUGoodStrong}\statcellbold{109.46}{5.59} &
\cellcolor{RCUBad}\statcell{91.96}{31.11}
&
\cellcolor{RCCGood}\statcell{-3.60}{30.46} &
\cellcolor{RCCBad}\statcell{81.86}{47.19} &
\cellcolor{RCCGoodStrong}\statcellbold{-46.60}{26.07}
\\

\scenarioicon{CrimeColor}{exclamation-triangle} Risk-aware Sensing
&
\cellcolor{SR90}\statcell{90.00}{30.00} &
\cellcolor{SRCell}\color{SRText}\statcellgreen{100.00}{0.00} &
\cellcolor{SR70}\statcell{70.00}{45.83}
&
\cellcolor{TI1}\statcell{3.70}{1.79} &
\cellcolor{TI2}\statcell{12.20}{4.96} &
\cellcolor{TI1}\statcell{3.80}{3.94}
&
\cellcolor{RCUGoodStrong}\statcellbold{101.07}{2.24} &
\cellcolor{RCUGoodStrong}\statcellbold{109.32}{4.64} &
\cellcolor{RCUBad}\statcell{70.51}{47.97}
&
\cellcolor{RCCBad}\statcell{5.09}{14.37} &
\cellcolor{RCCBad}\statcell{73.32}{49.24} &
\cellcolor{RCCGoodStrong}\statcellbold{-12.79}{129.89}
\\

\scenarioicon{EconomicColor}{building} Economic-aware Sensing
&
\cellcolor{SR70}\statcell{70.00}{45.83} &
\cellcolor{SRCell}\color{SRText}\statcellgreen{100.00}{0.00} &
\cellcolor{SRBad}\statcell{30.00}{45.83}
&
\cellcolor{TI1}\statcell{2.10}{2.39} &
\cellcolor{TI3}\statcell{34.20}{15.66} &
\cellcolor{TIBad}\statcell{-1.00}{52.55}
&
\cellcolor{RCUGoodStrong}\statcellbold{101.36}{2.09} &
\cellcolor{RCUGoodStrong}\statcellbold{107.09}{8.17} &
\cellcolor{RCUBad}\statcell{72.14}{48.31}
&
\cellcolor{RCCBad}\statcell{5.88}{14.25} &
\cellcolor{RCCBad}\statcell{59.26}{63.57} &
\cellcolor{RCCGoodStrong}\statcellbold{-9.21}{183.68}
\\

\scenarioicon{VegetationColor}{leaf} Vegetation-aware Sensing
&
\cellcolor{SR70}\statcell{70.00}{45.83} &
\cellcolor{SR90}\statcell{90.00}{30.00} &
\cellcolor{SRBad}\statcell{30.00}{45.83}
&
\cellcolor{TI1}\statcell{1.30}{1.27} &
\cellcolor{TI2}\statcell{18.50}{9.05} &
\cellcolor{TI2}\statcell{9.50}{27.92}
&
\cellcolor{RCUGoodStrong}\statcellbold{101.43}{2.51} &
\cellcolor{RCUGoodStrong}\statcellbold{104.13}{9.21} &
\cellcolor{RCUBad}\statcell{51.58}{52.92}
&
\cellcolor{RCCBad}\statcell{4.57}{14.59} &
\cellcolor{RCCBad}\statcell{36.95}{75.67} &
\cellcolor{RCCBad}\statcell{38.38}{341.51}
\\

\Xhline{0.6pt}
\end{tabular}
}

\end{table*}